\documentclass[11pt,a4paper]{article}
\usepackage[width=155mm,top=24mm,bottom=25mm,headheight=14pt]{geometry}
\usepackage[T1]{fontenc}
\usepackage{lmodern,microtype}
\usepackage{flafter,graphicx,amsmath,amssymb,amsthm,booktabs,array,tabularx}
\usepackage{xcolor,tikz,algorithm,algpseudocode,adjustbox,pgfplots,placeins}
\usepackage[authoryear,round]{natbib}
\usepackage{xurl}
\usepackage[hidelinks,bookmarksdepth=2]{hyperref}
\usepackage[font=small,labelfont=bf,labelsep=space]{caption}
\pgfplotsset{compat=1.18}
\newcommand{\bmhead}[1]{\par\medskip\noindent\textbf{#1}\enspace\ignorespaces}

\newcommand{\doi}[1]{\href{https://doi.org/#1}{\nolinkurl{https://doi.org/#1}}}
\definecolor{okBlue}{HTML}{0072B2}\definecolor{okOrange}{HTML}{E69F00}\definecolor{okPurple}{HTML}{CC79A7}\definecolor{okVermillion}{HTML}{D55E00}
\usetikzlibrary{positioning,arrows.meta,fit,calc,patterns}
\newcommand{\figcode}{\textit{GPT via Codex assisted with figure code}}
\usepgfplotslibrary{groupplots}
\hypersetup{hidelinks,bookmarksdepth=2,pdftitle={Certifying Segmentation Performance Gains Under Benchmark Reweighting},
  pdfauthor={Trong Cuong Tran and Binh Minh Tran},pdfkeywords={model comparison, semantic segmentation, sensitivity analysis, global optimisation}}
\theoremstyle{plain}
\newtheorem{theorem}{Theorem}
\newtheorem{proposition}{Proposition}
\newtheorem{corollary}{Corollary}
\newtheorem{lemma}{Lemma}
\theoremstyle{remark}

\newcolumntype{L}[1]{>{\raggedright\arraybackslash}p{#1}}

\newcommand{\rad}{\Lambda^\star}
\newcommand{\lin}{\Lambda_{\rm lin}}
\newcommand{\ones}{\mathbf{1}}

\newcommand{\lo}{\underline{B}}
\newcommand{\hi}{\overline{B}}

\newcommand{\ProfileCount}{21}
\newcommand{\ProfileDecimals}{8}

\newcommand{\VocWidth}{0.067}

\newcommand{\BddWidth}{0.018}
\newcommand{\CocoSeconds}{46.6}
\newcommand{\CocoWidth}{0.048}
\newcommand{\VocWinnerInterval}{[1.26415,1.29202]}
\newcommand{\GroupWidthLimit}{0.001}
\newcommand{\GroupWidthPrinted}{0.00101}

\newcommand{\GroupWidePairs}{8/3 and 5/4}

\newcommand{\LossN}{380}
\newcommand{\WinN}{994}
\newcommand{\OpenN}{9}
\newcommand{\PendingN}{1003}
\newcommand{\GridN}{1383}
\newcommand{\SearchEqual}{303}
\newcommand{\SearchGap}{0.03082}
\newcommand{\PairN}{315}
\newcommand{\InitialN}{157}
\newcommand{\PositiveN}{923}
\newcommand{\AgreedN}{907}
\newcommand{\FalseV}{7}
\newcommand{\LinearRows}{0 & 216 & 53 & 0 & 0 & 1 \\
0.25 & 207 & 60 & 0 & 2 & 1 \\
0.5 & 197 & 68 & 1 & 3 & 1 \\
1 & 173 & 92 & 0 & 2 & 3 \\
2 & 146 & 121 & 1 & 1 & 1 \\}
\newcommand{\RuleRows}{Individual sign & 180 & 0/0 & 1/0 & 0/0 & 0/0 & -- & 1 \\
\quad margins & 630 & 0/6 & 4/0 & 0/6 & 0/0 & -- & 6 \\
Grouped sign & 90 & 0/0 & 0/0 & 0/0 & 0/0 & 0/0 & 0 \\
\quad margins & 293 & 2/2 & 0/0 & 0/2 & 0/0 & 0/0 & 0 \\
COCO sign & 45 & 0/1 & 1/0 & 0/1 & 0/0 & -- & 1 \\
\quad margins & 145 & 0/4 & 1/0 & 0/4 & 0/0 & -- & 1 \\}
\newcommand{\CornerN}{383}
\newcommand{\DirectionRows}{VOC & 2 & 42 & 1 & 0 & 0 \\
BDD100K & 1 & 41 & 3 & 0 & 0 \\
Cityscapes frames & 2 & 40 & 3 & 0 & 0 \\
MUSES recordings & 1 & 29 & 15 & 1 & 0 \\
Cityscapes cities & 23 & 22 & 0 & 45 & 20 \\
MUSES groups & 31 & 14 & 0 & 36 & 30 \\
COCO & 0 & 45 & 0 & 0 & 0 \\}
\newcommand{\Optimistic}{60}
\newcommand{\Cautious}{233}
\newcommand{\Overlap}{22}
\newcommand{\OverGap}{0.3098}
\newcommand{\GroupedAbove}{54}
\newcommand{\GroupedN}{90}
\newcommand{\GroupedHit}{50}
\newcommand{\GroupedNear}{81}
\newcommand{\IndividualAbove}{6}
\newcommand{\IndividualN}{225}

\newcommand{\IndividualNear}{1}
\newcommand{\FlatClose}{81}
\newcommand{\FlatFar}{233}
\newcommand{\FlatOpen}{1}
\newcommand{\ScaledClose}{173}
\newcommand{\ScaledFar}{75}
\newcommand{\ScaledOpen}{67}
\newcommand{\TwoRows}{Grouped & 90 & 0 & 22 & 46 & 383 & 282 & 353 & 355 & 358 \\
Individual & 225 & 0 & 0 & 0 & 1000 & 148 & 534 & 534 & 636 \\}
\newcommand{\DirectNear}{82}
\newcommand{\HitN}{50}
\newcommand{\ExactGrouped}{46}

\newcommand{\ReuseN}{63}
\newcommand{\ReuseOpen}{4}
\newcommand{\ReuseWins}{59}
\newcommand{\Excluded}{46}
\newcommand{\Rescued}{42}
\newcommand{\FirstThreshold}{6009/3049}
\newcommand{\SecondThreshold}{739/369}
\newcommand{\RelativeGap}{1.6}
\newcommand{\ConventionN}{405}
\newcommand{\AltN}{90}
\newcommand{\AltAbove}{44}
\newcommand{\AltDetect}{40}
\newcommand{\AltNear}{78}
\newcommand{\SpreadN}{293}
\newcommand{\SpreadR}{0.773}
\newcommand{\FogLead}{0.440762}
\newcommand{\SnowLead}{1.972277}
\newcommand{\UnsafeRows}{VOC & 3/1 & -3.98692 & -4.01367 & -3.77467 \\
VOC & 6/1 & -2.04428 & -2.10519 & -1.85526 \\
BDD100K & 6/5 & -1.82072 & -1.84281 & -1.68767 \\
Cityscapes frames & 10/5 & -1.19853 & -1.20966 & -1.14179 \\
Cityscapes frames & 9/5 & -0.92509 & -0.96010 & -0.89707 \\
MUSES recordings & 5/4 & -0.13472 & -0.14181 & -0.08918 \\}
\newcommand{\RepN}{15}
\newcommand{\RepExact}{12}
\newcommand{\RepReq}{72}
\newcommand{\RepLift}{0}

\newcommand{\RepSize}{1,464}
\newcommand{\RepModels}{6}
\newcommand{\RepKept}{14}
\newcommand{\RepChanged}{4}
\newcommand{\RepSafe}{8}
\newcommand{\RepOpen}{2}
\newcommand{\RepLead}{4.1527}
\newcommand{\RepHigh}{3.2600}
\newcommand{\RepLow}{-0.9372}
\newcommand{\RepRows}{Cohorts & 3 & 9 & 12 & 72 & 67 & 67 & 67 & 5 & 0 \\
Images & 0 & 0 & 0 & 72 & 0 & 38 & 38 & 31 & 3 \\}
\newcommand{\VocFailed}{8/4 and 8/7}
\newcommand{\BddFailed}{6/4 and 4/7}
\newcommand{\OrigN}{270}

\newcommand{\SolidLoss}{2}
\newcommand{\SolidMiss}{8}
\newcommand{\SolidOpen}{6}
\newcommand{\VLoss}{4}
\newcommand{\VetoMiss}{8}
\newcommand{\SearchSteps}{12}
\newcommand{\SmallTarget}{284}
\newcommand{\SignTarget}{57}
\newcommand{\GroupTarget}{52}
\newcommand{\SignedLimit}{31}
\newcommand{\OpenLimit}{63}

\newcommand{\RepSizes}{311, 326, 315, 319, 193}
\newcommand{\RepCohorts}{5}
\newcommand{\VerifiedVectors}{810}
\newcommand{\CaseRows}{$A$ & (576,480,1008) & (624,96,1098) & (1680,864,774) \\
$A'$ & (576,480,1008) & (880,480,970) & (1424,480,902) \\
$T$ & (886,517,960) & (886,517,960) & (886,517,960) \\}
\newcommand{\CaseLead}{14800/13293}
\newcommand{\CaseV}{10/4431}
\newcommand{\CaseOpt}{-2225/104867}
\newcommand{\CaseDiff}{5/213}
\newcommand{\InnerCases}{4/2 and 5/6}
\newcommand{\InteriorGains}{0.00077025 and 0.00003272}
\newcommand{\CityGap}{0.137}
\newcommand{\CityLow}{-0.510}
\newcommand{\CityHigh}{0.709}
\newcommand{\BootN}{180}
\newcommand{\BootCross}{25}
\newcommand{\RevN}{50}
\newcommand{\Resamples}{2,000}
\newcommand{\CutRows}{VOC & 45 & 3.2659 & 0 & 1 & 0 & 5.61 & 5.6 & 0 & 0 \\
BDD100K & 45 & 3.0529 & 0 & 1 & 0 & 10.24 & 10.2 & 0 & 0 \\
Cityscapes & 44 & 1.3902 & 0 & 1 & 8 & 3.12 & 3.1 & 0 & 0 \\
MUSES & 45 & 1.1948 & 1 & 2 & 5 & 2.06 & 2.1 & 0 & 0 \\}
\newcommand{\Resolved}{179}
\newcommand{\GapErrors}{1}
\newcommand{\GapOut}{5}
\newcommand{\ProxyOut}{0}

\newcommand{\ScaleRows}{VOC & 5 & 11 & 5.58 & 5.61 & 5.66 & 2 & 3 \\
BDD100K & 2 & 10 & 10.05 & 10.13 & 10.22 & 0 & 0 \\
Cityscapes & 12 & 23 & 3.10 & 3.11 & 3.13 & 0 & 0 \\
MUSES & 6 & 6 & 2.03 & 2.05 & 2.07 & 0 & 0 \\}
\newcommand{\DirectErrors}{2}
\newcommand{\DirectOut}{3}
\newcommand{\SELeft}{1/9 & 66.382 & 0.905 & 7.89 & 2/1 & 1.697 & 0.194 & 10.68 \\
2/1 & 3.595 & 0.437 & 6.42 & 3/1 & 5.996 & 0.253 & 10.83 \\
2/3 & 2.580 & 0.839 & 6.22 & 3/2 & 4.298 & 0.269 & 9.62 \\
2/6 & 0.526 & 0.852 & 6.40 & 4/1 & 10.091 & 0.312 & 10.46 \\
2/9 & 69.977 & 0.928 & 7.75 & 4/2 & 8.394 & 0.304 & 9.75 \\
3/1 & 1.015 & 0.858 & 5.87 & 4/3 & 4.096 & 0.287 & 9.29 \\
3/9 & 67.396 & 0.879 & 7.61 & 4/7 & 3.053 & 0.332 & 10.60 \\
4/1 & 8.215 & 0.786 & 5.33 & 5/1 & 11.354 & 0.373 & 9.43 \\
4/2 & 4.620 & 0.827 & 4.69 & 5/2 & 9.657 & 0.361 & 8.82 \\
4/3 & 7.200 & 0.825 & 5.06 & 5/3 & 5.358 & 0.334 & 8.51 \\
4/6 & 5.146 & 0.798 & 5.18 & 5/4 & 1.262 & 0.251 & 9.15 \\
4/9 & 74.597 & 0.864 & 7.35 & 5/7 & 4.315 & 0.342 & 10.42 \\
5/1 & 9.992 & 0.772 & 5.67 & 5/8 & 0.583 & 0.337 & 10.63 \\
5/2 & 6.397 & 0.752 & 4.93 & 6/1 & 11.961 & 0.348 & 10.22 \\
5/3 & 8.978 & 0.865 & 4.89 & 6/2 & 10.264 & 0.343 & 9.33 \\
5/4 & 1.777 & 0.665 & 4.12 & 6/3 & 5.965 & 0.296 & 9.32 \\
5/6 & 6.924 & 0.781 & 5.08 & 6/4 & 1.870 & 0.250 & 9.72 \\
5/7 & 0.498 & 0.879 & 5.10 & 6/5 & 0.607 & 0.240 & 10.25 \\
5/9 & 76.374 & 0.840 & 7.11 & 6/7 & 4.922 & 0.317 & 10.54 \\
6/1 & 3.069 & 0.881 & 5.88 & 6/8 & 1.190 & 0.324 & 10.57 \\
6/3 & 2.054 & 0.558 & 4.86 & 7/1 & 7.039 & 0.308 & 11.48 \\
6/9 & 69.450 & 0.818 & 7.60 & 7/2 & 5.341 & 0.282 & 11.95 \\
7/1 & 9.494 & 1.065 & 5.85 & 7/3 & 1.043 & 0.306 & 11.30 \\
7/2 & 5.899 & 1.054 & 5.38 & 8/1 & 10.771 & 0.375 & 10.61 \\
7/3 & 8.479 & 0.944 & 5.65 & 8/2 & 9.073 & 0.360 & 10.53 \\
7/4 & 1.279 & 0.904 & 5.13 & 8/3 & 4.775 & 0.350 & 10.08 \\
7/6 & 6.425 & 0.867 & 5.72 & 8/4 & 0.679 & 0.360 & 10.11 \\
7/9 & 75.876 & 0.862 & 7.14 & 8/7 & 3.732 & 0.291 & 10.13 \\
8/1 & 11.481 & 1.043 & 5.86 & 9/1 & 16.042 & 0.413 & 11.06 \\
8/2 & 7.886 & 1.024 & 5.32 & 9/2 & 14.345 & 0.428 & 10.33 \\
8/3 & 10.466 & 0.937 & 5.68 & 9/3 & 10.046 & 0.377 & 10.27 \\
8/4 & 3.266 & 0.885 & 4.95 & 9/4 & 5.951 & 0.365 & 10.11 \\
8/5 & 1.489 & 0.931 & 4.73 & 9/5 & 4.688 & 0.363 & 10.18 \\
8/6 & 8.412 & 0.863 & 5.58 & 9/6 & 4.081 & 0.346 & 10.01 \\
8/7 & 1.987 & 0.710 & 3.92 & 9/7 & 9.004 & 0.384 & 9.68 \\
8/9 & 77.862 & 0.816 & 7.06 & 9/8 & 5.271 & 0.332 & 9.95 \\
10/1 & 15.452 & 0.996 & 6.12 & 10/1 & 16.701 & 0.415 & 10.92 \\
10/2 & 11.857 & 1.009 & 5.49 & 10/2 & 15.004 & 0.420 & 10.48 \\
10/3 & 14.437 & 0.896 & 5.73 & 10/3 & 10.705 & 0.376 & 10.38 \\
10/4 & 7.237 & 0.882 & 4.91 & 10/4 & 6.610 & 0.364 & 10.08 \\
10/5 & 5.460 & 0.870 & 4.60 & 10/5 & 5.347 & 0.372 & 9.79 \\
10/6 & 12.383 & 0.814 & 5.61 & 10/6 & 4.740 & 0.350 & 9.85 \\
10/7 & 5.958 & 0.792 & 4.17 & 10/7 & 9.662 & 0.372 & 9.89 \\
10/8 & 3.971 & 0.706 & 3.81 & 10/8 & 5.930 & 0.341 & 9.94 \\
10/9 & 81.834 & 0.641 & 7.09 & 10/9 & 0.659 & 0.253 & 10.13 \\}
\newcommand{\SERight}{2/1 & 2.193 & 0.469 & 2.83 & 2/1 & 4.254 & 0.631 & 2.20 \\
3/1 & 4.635 & 0.408 & 3.22 & 2/7 & 2.201 & 0.803 & 2.07 \\
3/2 & 2.442 & 0.413 & 2.78 & 3/1 & 8.111 & 0.630 & 2.31 \\
4/1 & 5.309 & 0.501 & 3.02 & 3/2 & 3.857 & 0.639 & 2.26 \\
4/2 & 3.116 & 0.385 & 3.06 & 3/7 & 6.058 & 0.856 & 2.12 \\
4/3 & 0.675 & 0.301 & 3.14 & 4/1 & 12.978 & 0.709 & 2.18 \\
5/1 & 6.294 & 0.543 & 3.07 & 4/2 & 8.724 & 0.620 & 2.22 \\
5/2 & 4.101 & 0.501 & 2.74 & 4/3 & 4.867 & 0.629 & 2.00 \\
5/3 & 1.660 & 0.345 & 2.83 & 4/7 & 10.925 & 0.963 & 2.10 \\
5/4 & 0.985 & 0.343 & 2.93 & 4/8 & 4.121 & 0.714 & 2.32 \\
5/6 & 0.267 & 0.303 & 3.07 & 5/1 & 14.031 & 0.934 & 1.94 \\
5/7 & 0.729 & 0.279 & 3.79 & 5/2 & 9.777 & 0.865 & 1.91 \\
5/8 & 0.312 & 0.395 & 3.02 & 5/3 & 5.920 & 0.862 & 1.91 \\
6/1 & 6.027 & 0.469 & 3.14 & 5/4 & 1.053 & 0.597 & 2.03 \\
6/2 & 3.834 & 0.416 & 2.95 & 5/7 & 11.978 & 1.214 & 1.86 \\
6/3 & 1.393 & 0.260 & 3.42 & 5/8 & 5.175 & 0.838 & 2.13 \\
6/4 & 0.718 & 0.267 & 3.40 & 6/1 & 15.053 & 0.886 & 2.03 \\
6/7 & 0.462 & 0.331 & 3.52 & 6/2 & 10.800 & 0.881 & 1.99 \\
6/8 & 0.045 & 0.417 & 3.12 & 6/3 & 6.943 & 0.773 & 1.99 \\
7/1 & 5.565 & 0.560 & 3.10 & 6/4 & 2.076 & 0.536 & 2.30 \\
7/2 & 3.372 & 0.494 & 3.01 & 6/5 & 1.022 & 0.585 & 1.93 \\
7/3 & 0.931 & 0.399 & 3.31 & 6/7 & 13.001 & 1.096 & 2.16 \\
7/4 & 0.256 & 0.394 & 3.21 & 6/8 & 6.197 & 0.835 & 2.23 \\
8/1 & 5.982 & 0.611 & 2.99 & 7/1 & 2.053 & 0.814 & 2.14 \\
8/2 & 3.789 & 0.463 & 3.07 & 8/1 & 8.857 & 0.857 & 2.32 \\
8/3 & 1.347 & 0.461 & 2.93 & 8/2 & 4.603 & 0.738 & 2.36 \\
8/4 & 0.673 & 0.470 & 2.80 & 8/3 & 0.746 & 0.668 & 2.36 \\
8/7 & 0.416 & 0.317 & 3.17 & 8/7 & 6.804 & 0.869 & 2.05 \\
9/1 & 6.700 & 0.628 & 3.05 & 9/1 & 15.226 & 1.322 & 2.04 \\
9/2 & 4.506 & 0.520 & 3.03 & 9/2 & 10.972 & 1.336 & 2.16 \\
9/3 & 2.065 & 0.493 & 3.00 & 9/3 & 7.115 & 1.366 & 2.05 \\
9/4 & 1.390 & 0.535 & 2.82 & 9/4 & 2.248 & 1.323 & 1.89 \\
9/5 & 0.405 & 0.410 & 3.36 & 9/5 & 1.195 & 1.414 & 1.84 \\
9/6 & 0.672 & 0.443 & 2.97 & 9/6 & 0.173 & 1.322 & 1.86 \\
9/7 & 1.134 & 0.388 & 3.28 & 9/7 & 13.173 & 1.604 & 2.07 \\
9/8 & 0.718 & 0.323 & 3.40 & 9/8 & 6.369 & 1.439 & 1.94 \\
9/10 & 0.137 & 0.306 & 3.54 & 10/1 & 17.970 & 1.304 & 2.05 \\
10/1 & 6.562 & 0.640 & 3.26 & 10/2 & 13.716 & 1.355 & 2.12 \\
10/2 & 4.369 & 0.531 & 3.32 & 10/3 & 9.860 & 1.247 & 2.06 \\
10/3 & 1.928 & 0.477 & 3.27 & 10/4 & 4.993 & 1.289 & 1.85 \\
10/4 & 1.253 & 0.516 & 3.11 & 10/5 & 3.939 & 1.331 & 1.76 \\
10/5 & 0.268 & 0.415 & 3.58 & 10/6 & 2.917 & 1.272 & 1.75 \\
10/6 & 0.535 & 0.433 & 3.37 & 10/7 & 15.917 & 1.525 & 2.03 \\
10/7 & 0.997 & 0.382 & 3.60 & 10/8 & 9.114 & 1.266 & 1.94 \\
10/8 & 0.580 & 0.284 & 4.08 & 10/9 & 2.744 & 0.910 & 1.92 \\}
\newcommand{\OutMissed}{4/2, 7/2 and 10/8}
\newcommand{\MatchedN}{90}
\newcommand{\MatchedWidths}{VOC & P & 0.0125 & 0.0300 & 0.0667 & 0.1175 & 0.2024 & 0.809 \\
VOC & I & 0.0074 & 0.2056 & 0.6051 & 1.0174 & 1.9836 & 0.831 \\
VOC & O & 1.3783 & 1.9293 & 2.2160 & 2.6039 & 3.5789 & 0.808 \\
BDD100K & P & 0.0014 & 0.0091 & 0.0179 & 0.0452 & 0.1318 & 4.221 \\
BDD100K & I & 0.1159 & 0.3218 & 0.4860 & 0.6401 & 1.2480 & 4.294 \\
BDD100K & O & 0.9841 & 1.5505 & 1.7153 & 1.9170 & 2.4461 & 4.219 \\}
\newcommand{\MatchedContrasts}{VOC & I & 36 & 9 & 0 & 0.5309 & 15 & 0 \\
VOC & O & 45 & 0 & 0 & 2.1748 & 46 & 0 \\
BDD100K & I & 45 & 0 & 0 & 0.4516 & 13 & 0 \\
BDD100K & O & 45 & 0 & 0 & 1.6826 & 48 & 0 \\}
\newcommand{\MatchedWins}{VOC & 0.00 & 0 & 11 & 34/0 & 30/4 & 26/8 \\
VOC & 0.25 & 0 & 11 & 33/1 & 30/4 & 25/9 \\
VOC & 0.50 & 1 & 11 & 33/0 & 30/3 & 22/11 \\
VOC & 1.00 & 2 & 12 & 30/1 & 28/3 & 21/10 \\
VOC & 2.00 & 7 & 11 & 27/0 & 24/3 & 17/10 \\
BDD100K & 0.00 & 0 & 10 & 35/0 & 35/0 & 27/8 \\
BDD100K & 0.25 & 0 & 10 & 35/0 & 32/3 & 26/9 \\
BDD100K & 0.50 & 0 & 10 & 35/0 & 31/4 & 22/13 \\
BDD100K & 1.00 & 4 & 9 & 31/1 & 28/4 & 20/12 \\
BDD100K & 2.00 & 9 & 12 & 23/1 & 20/4 & 16/8 \\
\midrule
Total &  & 23 & 107 & 316/4 & 288/32 & 222/98 \\}

\newcommand{\MatchedEligible}{427}
\newcommand{\MatchedLoss}{107}
\newcommand{\MatchedFits}{459}
\newcommand{\ReplayOld}{153}

\newcommand{\Padded}{28}

\newcommand{\PSigns}{69}
\newcommand{\ISigns}{65}
\newcommand{\OSigns}{53}
\newcommand{\Pwin}{316}
\newcommand{\Iwin}{288}
\newcommand{\Owin}{222}
\newcommand{\InnerRows}{Halfway & 21 & 10 & 11 & 10 & 10 & 21 & 21 & 21 \\
95\% & 21 & 4 & 4 & 4 & 5 & 21 & 21 & 21 \\
Near $U$ & 21 & 0 & 0 & 0 & 0 & 17 & 17 & 17 \\
\midrule
All & 63 & 14 & 15 & 14 & 15 & 59 & 59 & 59 \\
Excluded & 46 & 0 & 0 & 0 & 1 & 42 & 42 & 42 \\}

\newcommand{\AnchorExcluded}{42}
\newcommand{\PairGain}{19}
\newcommand{\PairLoss}{9}
\newcommand{\OpenP}{4}

\newcommand{\RenewedPair}{8/4}

\newcommand{\ExtraSigns}{4}

\newcommand{\CtxIndividual}{810}
\newcommand{\CtxGroup}{383}
\newcommand{\CtxCoco}{190}
\newcommand{\CtxOriginalRequests}{1,193}

\newcommand{\CtxPrimarySize}{90}
\newcommand{\CtxPractical}{765}
\newcommand{\CtxCityLowA}{0.045}
\newcommand{\CtxCityLowB}{0.090}
\newcommand{\CtxCityLowC}{0.092}
\newcommand{\CtxMainN}{171}
\newcommand{\CtxMainPositive}{146}
\newcommand{\CtxMainLoss}{25}
\newcommand{\CtxMainPct}{17.1}
\newcommand{\CtxMainRev}{50}
\newcommand{\CtxAllN}{180}
\newcommand{\CtxAllPositive}{155}
\newcommand{\CtxAllLoss}{25}
\newcommand{\CtxAllPct}{16.1}

\newcommand{\CtxCompositionRows}{VOC, excluding 9 & 1,449 & 36 & 31 & 25 & 6 & 0 & 5.32\\
BDD100K & 6,994 & 45 & 43 & 35 & 8 & 0 & 10.13\\
Cityscapes & 500 & 45 & 33 & 21 & 11 & 1 & 3.11\\
MUSES & 107 & 45 & 39 & 39 & 0 & 0 & 2.05\\
\midrule Primary total & & 171 & 146 & 120 & 25 & 1 & --\\
\midrule VOC, all & 1,449 & 45 & 40 & 34 & 6 & 0 & 5.61\\
All four, all & & 180 & 155 & 129 & 25 & 1 & --\\}
\newcommand{\CtxTriple}{586}
\newcommand{\CtxFixedWins}{436}

\newcommand{\CtxGroupMore}{119}

\newcommand{\CtxLowerGain}{1.84\times 10^{-7}}

\newcommand{\CtxStrictMargin}{84}
\newcommand{\CtxStrictFixed}{5}

\newcommand{\CtxMarginRows}{$>0$ & 0 & 106 & 94/11/1 & 106/0/0 & 94/11/1\\
$>0$ & 0.25 & 106 & 94/12/0 & 106/0/0 & 94/12/0\\
$>0$ & 0.5 & 106 & 91/14/1 & 105/1/0 & 91/14/1\\
$>0$ & 1 & 98 & 81/15/2 & 98/0/0 & 81/14/3\\
$>0$ & 2 & 91 & 76/15/0 & 85/6/0 & 76/15/0\\
\midrule
$>\tau$ & 0.25 & 98 & 94/4/0 & 98/0/0 & 94/4/0\\
$>\tau$ & 0.5 & 92 & 89/2/1 & 92/0/0 & 89/2/1\\
$>\tau$ & 1 & 84 & 78/5/1 & 84/0/0 & 78/5/1\\
$>\tau$ & 2 & 71 & 69/2/0 & 71/0/0 & 69/2/0\\}
\newcommand{\CtxCityGroup}{0.092}
\newcommand{\CtxCityFixed}{0.997}
\newcommand{\CtxWeatherGroup}{0.453}
\newcommand{\CtxWeatherFixed}{0.878}

\newcommand{\CtxFogGroup}{0.129}
\newcommand{\CtxFogFixed}{0.977}
\newcommand{\CtxReuseN}{1,348}
\newcommand{\CtxGains}{92}
\newcommand{\CtxProfileLow}{0.41}
\newcommand{\CtxProfileMid}{0.47}
\newcommand{\CtxProfileHigh}{0.53}

\newcommand{\FrontFogLead}{3.083}
\newcommand{\FrontFogLow}{1.131}
\newcommand{\FrontFogHigh}{6.971}
\newcommand{\FrontFogGroup}{2.179}
\newcommand{\FrontFogFixedLower}{0.560}
\newcommand{\FrontFogFixedUpper}{0.602}
\newcommand{\FrontFogWitness}{0.602}
\newcommand{\FrontFogExactFixed}{0.601600}
\newcommand{\FrontFogExactFull}{0.601579}

\newcommand{\StakesRangeGain}{44}
\newcommand{\StakesRangePairs}{23}
\newcommand{\StakesRangeSigns}{7}
\newcommand{\StakesSeparateGain}{28}
\newcommand{\StakesSeparatePairs}{19}
\newcommand{\StakesSeparateSigns}{4}
\newcommand{\StakesBothGain}{21}
\newcommand{\StakesBothPairs}{16}

\newcommand{\StakesRangeWins}{272}

\newcommand{\StakesRangePending}{24}
\newcommand{\StakesWidthR}{0.9112}
\newcommand{\StakesWidthI}{0.5134}
\newcommand{\StakesWidthP}{0.0389}
\newcommand{\StakesOverlapRows}{0 & 90 & 21 & 59 & 3 & 6 & 1 & 0\\
0.25 & 90 & 21 & 58 & 1 & 4 & 5 & 1\\
0.5 & 89 & 21 & 56 & 1 & 5 & 6 & 0\\
1 & 84 & 21 & 49 & 0 & 7 & 5 & 2\\
2 & 74 & 23 & 43 & 2 & 1 & 4 & 1\\
\midrule All & 427 & 107 & 265 & 7 & 23 & 21 & 4\\}

\newcommand{\StakesWinnerP}{1.26415}
\newcommand{\StakesWinnerH}{1.29202}
\newcommand{\StakesOtherRival}{0.9437}
\newcommand{\StakesStageRows}{Search & 0 & 0 & 0 & 320 & 37.77\\
Search, R & 69 & 0 & 272 & 48 & 111.75\\
Search, R, P & 69 & 24 & 316 & 4 & 189.56\\
Search, P & 0 & 69 & 316 & 4 & 232.78\\}
\newcommand{\StakesRangeTime}{73.98}
\newcommand{\StakesPairedTime}{77.81}
\newcommand{\StakesStageTime}{189.56}
\newcommand{\StakesDirectTime}{232.78}
\newcommand{\StakesSearchPairs}{69}
\newcommand{\StakesPositive}{106}
\newcommand{\StakesCaps}{0, 1, 8 and 11}
\newcommand{\StakesReversals}{11}
\newcommand{\StakesMaxLow}{0.397}
\newcommand{\StakesCityLow}{0.0453}
\newcommand{\StakesCityD}{0.5803}
\newcommand{\StakesCityU}{-0.5714}
\newcommand{\StakesDecisionRows}{$>0$ & Deficit $>0$ & 106 & 11 & 94 & 1\\
$>0$ & Deficit $>0.25$ & 106 & 7 & 99 & 0\\
$>0$ & Deficit $>0.5$ & 106 & 1 & 105 & 0\\
$>0$ & Deficit $>1$ & 106 & 0 & 106 & 0\\
\midrule
$>0$ & Lead $\le 1$ & 98 & 14 & 82 & 2\\
$>1$ & Lead $\le 1$ & 84 & 5 & 78 & 1\\}
\newcommand{\StakesRetained}{78}
\newcommand{\StakesMarginDetails}{Cityscapes & 2/1 & 1.2900 & 2.0184 & 0.8633 & 0.8718 & Lost\\
Cityscapes & 5/3 & 1.0995 & 1.5820 & 0.6809 & 0.6865 & Lost\\
Cityscapes & 9/3 & 1.1308 & 1.9019 & 0.5814 & 0.5971 & Lost\\
MUSES & 6/4 & 1.0207 & 1.4816 & 0.8353 & 0.9694 & Lost\\
Foggy Driving & 3/1 & 1.1314 & 2.1794 & 0.5605 & 0.6016 & Lost\\
Foggy Driving & 3/2 & 1.3657 & 2.0794 & 0.9983 & 1.0458 & Open\\}

\begin{document}
\begin{center}
{\LARGE\bfseries Certifying Segmentation Performance Gains\\[3pt] Under Benchmark Reweighting\par}
\vspace{12pt}
{\large Trong Cuong Tran\textsuperscript{1,*}\quad Binh Minh Tran\textsuperscript{1,2}\par}
\vspace{6pt}
{\small \textsuperscript{1}School of Computer Science, The University of Sydney, Australia\\
\textsuperscript{2}Centre for Computational Biomedical Sciences, John Curtin School of Medical Research,\\
The Australian National University, Australia\\[3pt]
\textsuperscript{*}Correspondence: \href{mailto:ttra0551@uni.sydney.edu.au}{\texttt{ttra0551@uni.sydney.edu.au}}\par}
\end{center}
\begin{abstract}
A segmentation model can stay ahead of a rival yet lose the
performance margin required to justify replacing it. We investigate how
changes in the composition of a fixed benchmark affect comparisons
based on pooled mean intersection over union. We distinguish changes
in the relative frequencies of recorded groups from changes in the
observations representing each group. Across the Cityscapes, MUSES and
Foggy Driving datasets, allowing one observation to carry twice the weight of
another permitted 40 of 135 pairwise rankings to reverse. Preserving
the original group proportions still permitted 39 of these reversals,
whereas changing only group weights permitted six.
We bound the difference between the two pooled scores under a common
reweighting. We show how to reuse a verified bound across weight ratios
and characterise the limits of retuning it. At a twofold cap, search and
competing proofs left 35 of 631 eligible claims open. The paired
bound resolved 28 of these across 21 model pairs. In a retrospective comparison,
only the paired bound established a quarter-point gain on all three matched
Cityscapes fits. In a separate five-seed test fixed before training,
counterexamples alone ruled out replacement. These decisions concern
fixed predictions on recorded observations. They show how the required
gain and the choice of admissible weights affect whether a replacement
can be justified.
\end{abstract}
\noindent\textbf{Keywords}\enspace model comparison, sensitivity analysis, semantic segmentation, robust evaluation, global optimisation\par
\smallskip\noindent{\footnotesize\textbf{Acknowledgements.} This work used resources of the National Computational Infrastructure
(NCI Australia), an NCRIS capability supported by the Australian Government.\par}
\section{Introduction}\label{sec:intro}

Suppose a benchmark organiser requires a new segmentation model to
improve mean intersection over union (mIoU) by more than one percentage
point before replacing the incumbent. In a retrospective example on Foggy Driving, SegFormer B2
exceeds B0 by \FrontFogLead{} points. Even if the relative weights of
dense-fog and other scenes vary by a factor of two, the improvement
remains at least \FrontFogGroup{} points. Yet preserving the original
proportions of these two groups while allowing the same variation
between individual images can reduce the improvement to \FrontFogWitness{}
points. The challenger remains ahead under this weighting, but the
evidence for replacing the incumbent depends on which changes in
benchmark composition are allowed.

A paired bootstrap resamples the same images for both models,
allowing the proportions of the two groups to vary. We retain
draws with all class scores defined. The central 95\% interval
for the original lead starts at
\FrontFogLow{} points, just above the proposed requirement. That
endpoint is sensitive to the resampling draws (Section~\ref{sec:stakes-extra}).
An organiser who wants the improvement to hold for \emph{every}
admissible mix of the images faces a different question. A single
admissible mix yielding about \FrontFogWitness{} points rules out
the one-point guarantee, regardless of its sampling probability.

Studies of benchmark rankings have shown that the choice of test
cases and the way scores are aggregated can change a winner
\citep{maierhein2018rankings,wiesenfarth2021challenger,wang2023finegrain}.
We keep the images, labels, predictions and metric fixed. This lets
us ask how much their relative frequencies would have to change to
erase a given improvement. The organiser specifies the largest
allowed ratio between two weights, which we call the \emph{cap}.

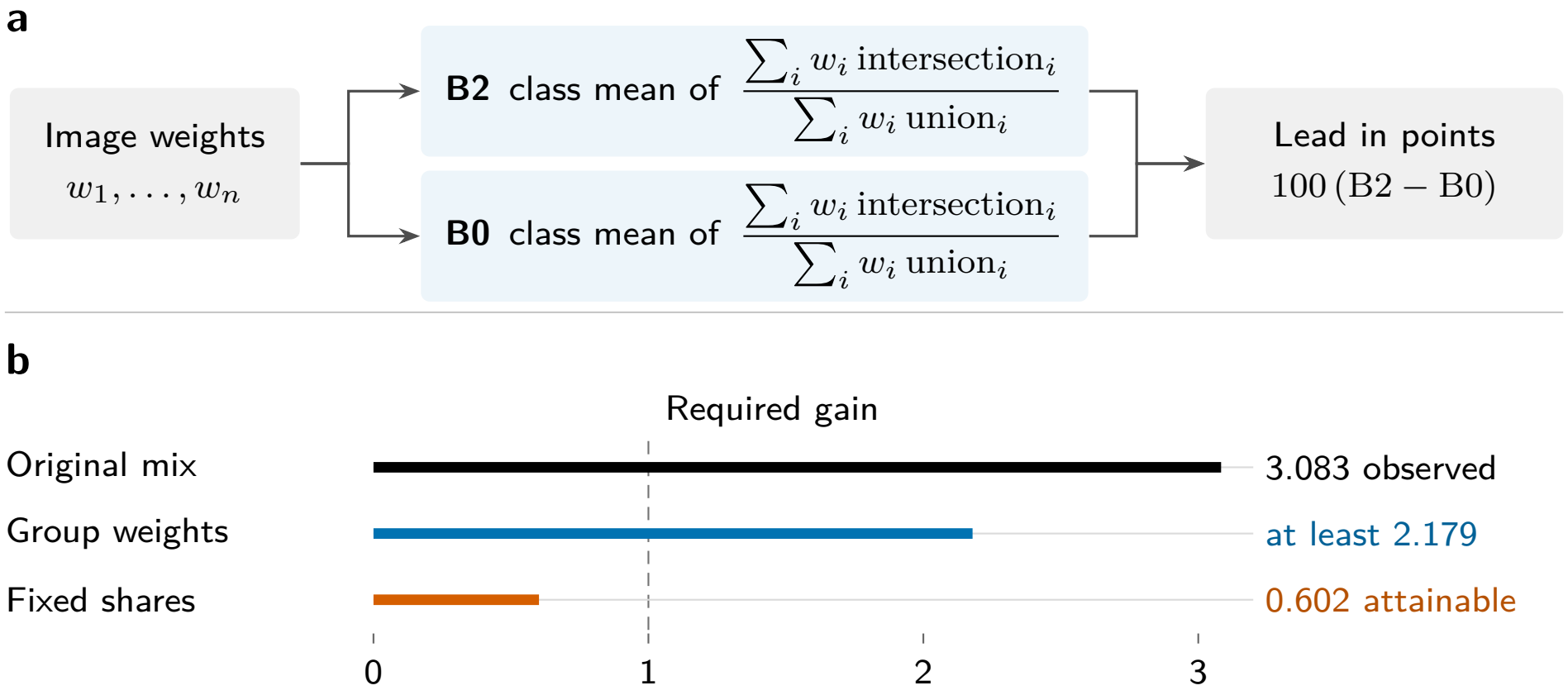
\begin{figure}[tb]
\centering
\begin{tikzpicture}[x=1cm,y=1cm,font=\sffamily\fontsize{8}{9.5}\selectfont,
  hdr/.style={font=\sffamily\bfseries\small,anchor=west,inner sep=0pt},
  box/.style={rounded corners=2pt,inner sep=3pt,align=center},
  link/.style={-{Stealth[length=1.7mm]},line width=.6pt,draw=black!70}]
\node[hdr] at (0,0) {a};
\node[box,fill=black!6,minimum width=2.32cm,minimum height=1.21cm] (w) at (1.20,-1.14)
 {Image weights\\[2pt]$w_1,\ldots,w_n$};
\foreach \model/\yy/\lab in {B2/-.56/a,B0/-1.72/b}{
  \node[box,fill=okBlue!7,minimum width=5.34cm,minimum height=.84cm] (\lab) at (6.0,\yy)
    {\textbf{\model}\enspace class mean of\enspace
      $\dfrac{\sum_i w_i\,\mathrm{intersection}_i}{\sum_i w_i\,\mathrm{union}_i}$};
  \draw[link] (w.east) -- (2.75,-1.14) |- (\lab.west);
}
\node[box,fill=black!6,minimum width=2.86cm,minimum height=1.21cm] (d) at (11.04,-1.14)
 {Lead in points\\[2pt]$100\,(\mathrm{B2}-\mathrm{B0})$};
\foreach \lab in {a,b}{\draw[link] (\lab.east) -- ++(.38,0) |- (d.west);}
\draw[black!22] (0,-2.33)--(12.47,-2.33);
\node[hdr] at (0,-2.7) {b};
\draw[black!55,densely dashed] (5.15,-3.36)--(5.15,-4.94);
\node[anchor=west,font=\sffamily\fontsize{8}{9.5}\selectfont] at (5.15,-3.12) {Required gain};
\foreach \y/\lab/\val/\col/\txt in {
 -3.57/Original mix/\FrontFogLead/black/{\FrontFogLead{} observed},
 -4.10/Group weights/\FrontFogGroup/okBlue/{at least \FrontFogGroup},
 -4.63/Fixed shares/\FrontFogWitness/okVermillion/{\FrontFogWitness{} attainable}}{
   \node[anchor=west,inner sep=0] at (0,\y) {\lab};
   \draw[black!14] (2.95,\y)--(9.99,\y);
   \draw[line width=2.4pt,\col] (2.95,\y)--({2.95+2.2*\val},\y);
   \node[anchor=west,text=\col!85!black,inner sep=0pt] at (10.08,\y) {\txt};
}
\foreach \n in {0,1,2,3}{
  \draw[black!60] ({2.95+2.2*\n},-4.9)--++(0,-.08) node[below,text=black] {\n};
}
\end{tikzpicture}
\caption{Foggy Driving. In (a) both models use the same image weights
and each class uses its own pixel counts. In (b) the dashed line
marks the one-point requirement. At a twofold cap, varying the two group weights
preserves the required gain. The last row shows one attainable
lead with the original group shares fixed. It is an upper bound
on the smallest lead, rounded up. \figcode}
\label{fig:pooled}
\end{figure}

For pooled mIoU, each image contributes pixels to the intersection
and union for many classes. An image with a large union for one
class can have little effect on another. Its weight nonetheless
applies to every class and to both models (Fig.~\ref{fig:pooled}).
Combining the leader's worst score with the rival's best can imply
a gap that no single benchmark can produce. We bound the score
difference directly, preserving cancellation between the two scores.

\paragraph{Three questions for an evaluator.}
\emph{Which gains survive a change of composition?}
We define the first weight ratio at which a specified gain can be
lost. At a given cap, a feasible weighting can refute the gain
and a lower bound can certify it. If neither test succeeds, the
claim remains open. Starting from our earlier unpublished bound at one cap, we
derive a profile for smaller caps and a ceiling on what retuning
the same quadratic can prove. Over 1,348 requests, centring
the stored fit proved 71 more claims than transferring its scalar
bound. Once both placements were retuned, centring added three
(Sections~\ref{sec:problem}--\ref{sec:method} and~\ref{sec:computations}).

\emph{Does preserving group proportions protect a ranking?}
Of 40 demonstrated reversals on three benchmarks, 39 remain
possible at fixed group shares and one remains unresolved.
Changing only group weights allows six. Direct bounds on group
weights and feasible counterexamples establish all 33 contrasts.
In a separate test, retuning with the share constraints settled
one of six open claims (Sections~\ref{sec:groups} and~\ref{sec:computations}).

\emph{When does a stronger proof affect a decision?}
At a fixed twofold cap, pairing certified 28 additional claims
among 631 eligible requests across 141 pairs. The gains span
21 pairs. A retrospective comparison of three Cityscapes fits
shows how the proof affects a quarter-point requirement
(Section~\ref{sec:decoder-fits}). In a separate
five-seed test fixed before training, counterexamples alone ruled
out switching the loss. Section~\ref{sec:related} distinguishes our
contribution from earlier sensitivity analyses and our prior work.

We fixed a test for the existence of a contrast between the two
group restrictions before evaluating 101 Foggy Driving images.
Eight pairs met it. Their original intervals all included zero.
The opening illustration and the analysis of random
reassignments were retrospective. The guarantees describe the recorded predictions.
They do not assign probabilities to reversals on future images.

\section{Related work}\label{sec:related}

\paragraph{Reliability of a model ranking.}
Comparisons across datasets \citep{demsar2006comparisons},
repeated training runs \citep{bouthillier2021variance} and
uncertainty in estimated ranks
\citep{everingham2013bootstrap,wiesenfarth2021challenger,mogstad2024inference}
address different sources of variability. Even when gains often
persist under natural shifts
\citep{recht2019imagenet,taori2020natural,miller2021line}, two
models can swap order. In segmentation, test conditions
\citep{dejorge2023reliability} and the pooling of counts
\citep{csurka2013evaluation,wang2023finegrain} both matter.

Rankings can depend on weights on criteria \citep{asudeh2018rankings},
case selection \citep{maierhein2018rankings}, example difficulty
\citep{mishra2021robust}, pairwise preferences
\citep{oyarhoseini2026leaderboards} and distribution shift
\citep{upadhyay2026rankstability}. For additive scores,
\citet{alzhrani2026} compares bootstrap intervals with targeted
case removal. Here all models and classes share the same
positive weights, and each class ratio changes its denominator.

\paragraph{The size of a perturbation.}
Breakdown frontiers and stability measures locate changes that
invalidate a conclusion \citep{masten2020breakdown,namkoong2026stability}.
The $s$-value uses Kullback--Leibler divergence to measure the
shift needed for a parameter to reach zero \citep{gupta2023svalue}.
Robust training can minimise worst-case loss within a divergence
ball \citep{duchi2021uniform} or over predefined groups
\citep{sagawa2020group}. Evaluators can vary selected parts of a
distribution \citep{subbaswamy2021evaluating} or assess worst-case
performance over subpopulations defined by chosen attributes
and comprising at least a specified share of the population
\citep{li2021worstcase}.
Parametric robustness sets support second-order approximations
under specified changes to a data-generating process
\citep{thams2022robustness}. Importance-weighted cross-validation
targets prediction under covariate shift \citep{sugiyama2007covariate}.
We specify no target distribution. In causal sensitivity analysis, \citet{tan2006distributional}
bounds departures from baseline treatment odds. \citet{sahoo2026} study learning
under bounded selection bias conditional on covariates. Our cap compares
any two unit weights and keeps every unit present.

\paragraph{Influence and certification.}
\citet{koh2019group} found that predicted and actual effects of
removing groups of training points could correlate strongly despite
large errors in magnitude. Local influence can identify deletions
that may overturn a conclusion \citep{giordano2026influence}.
In least squares regression, \citet{moitra2023auditing} allow
fractional removals when asking how much data must be removed
for a coefficient to reach zero. \citet{freund2023auditing} study
sets of observations whose removal reverses a coefficient's sign.
For a fixed number of deletions, \citet{rubinstein2025auditing}
bound the largest change in the coefficient vector along a chosen
direction.
Here the models stay fixed. Reweighting changes the denominators
of the pooled scores. We check the first-order estimate against
both a guaranteed lead and a feasible weighting.

\paragraph{Weighted means and computational complexity.}
Bounds on selection probabilities lead to sensitivity analyses of
weighted means \citep{aronow2013interval,zhao2019sensitivity}.
Shape constraints can sharpen bounds on a population mean
\citep{miratrix2018shape}. Under a marginal sensitivity model,
restrictions on unmeasured confounding yield sharp bounds on the
range of compatible treatment effects \citep{dorn2023sharp,dorn2025doubly}.
For one model and class,
multiplying by the positive denominator makes a threshold test
linear in the weights \citep{dinkelbach1967nonlinear}.
\citet{matsui1996hardness} proved that maximising $1/x_1+1/x_2$
under linear constraints ensuring positive denominators is NP-hard.
\citet{freund2001sum} established hardness for minimising a convex
term plus a fraction with positive convex numerator and positive
concave denominator.
Neither result settles the complexity of our pooled scores on a box.

\paragraph{Optimising a sum of ratios.}
The pooled lead is a signed sum of linear ratios on a box.
Fixing group shares adds linear equalities. Specialist
branch-and-bound methods allow both shared variables and linear constraints.
For maximisation, \citet{kuno2002ratios} subdivides ratio ranges
and uses a concave polyhedral upper bound. For minimisation,
\citet{zhang2025relaxation} retain one ratio, relax the others
using its denominator and solve linear programmes. Within each
class we subtract the changes in the two ratios before bounding them.
One of the two products in \eqref{eq:pair} then vanishes if the
normalised union vectors agree. We tested a direct formulation in
SCIP \citep{hojny2025scip}. We also tightened the two
upper planes for each signed ratio and branched on its range
(Section~\ref{sec:contest}). This tests one specialist relaxation under a
time limit.

\paragraph{Quadratic bounds and verification.}
Semidefinite programmes can optimise perturbations of binary
quadratics \citep{billionnet2009qcr}. The diagonal shift of
$\alpha$BB gives a convex lower bound on a box
\citep{androulakis1995alphabb,adjiman1998alphabb}. For quadratics,
\citet{anstreicher2012convex} shows that a semidefinite relaxation
with diagonal constraints is at least as tight. We apply the shift
to the coupled quadratic obtained after pairing. On a fixed box,
Theorem~\ref{thm:ceiling} equates the minimum of this convex function with
the best lower bound from translating the separable concave
quadratic in Lemma~\ref{lem:diag}. With fixed shares the analogous
equality concerns supporting planes. Our upper bound across scales
holds the anchor, square rows and diagonal fixed.
Accurate numerical proposals can yield rational sums of squares
under strict feasibility \citep{peyrl2008rational}, and floating-point error
bounds can certify positive definiteness \citep{rump2006verification}.

\paragraph{Prior analyses and scope of this work.}
The first author's Honour Thesis (The University of Sydney, 2026,
Section~6.2) examined selected deletions and resampling in an
evaluation of training methods.
We reuse predictions from public checkpoints and exclude the thesis-trained panel.
The matched decoder comparisons in Section~\ref{sec:decoder-fits}
use new fits. An earlier software release covers related
benchmark analyses.

Our earlier unpublished single-cap calculation already used the
paired expansion \eqref{eq:pair}, a translated quadratic and an
integer matrix check with a separate rounding allowance. Here
we derive lower bounds across caps from one checked quadratic
(Theorem~\ref{thm:profile}) and limits on retuning its chords
(Theorem~\ref{thm:ceiling} and Corollary~\ref{cor:restricted}).
The comparison at two measures what pairing adds at a single
cap. The reuse study asks what the same fit can prove at other
caps. The group comparison instead uses bounds over group weights
and explicit reweightings within groups.

\section{Benchmark reweighting and performance margins}\label{sec:problem}

\subsection{The score and the allowed change}

Fix two prediction rules and a list of $n$ units. A unit might be
an image, an entire recording or all frames from one city. For
model $j\in\{0,1\}$ and class $k\in\{1,\ldots,K\}$, let
$t_{jk},u_{jk}\in\mathbb{N}_0^n$ contain the intersection and
union pixel counts. We require $0\le t_{jk}\le u_{jk}$ coordinatewise
and $\ones^\top u_{jk}>0$. Keep the class list fixed. Since all
weights are positive, every pooled ratio remains defined even if
the class is absent from some images. Table~\ref{tab:notation} lists
our notation. With model 0 the original
leader, set
\begin{align}
 R_{jk}(w)&=\frac{t_{jk}^{\top}w}{u_{jk}^{\top}w},&
 F(w)&=\frac{100}{K}\sum_{k=1}^K\{R_{0k}(w)-R_{1k}(w)\}, \label{eq:score}\\
 D&=F(\ones)>0,&
 B_\Lambda&=\min_{w\in[1,\Lambda]^n}F(w). \label{eq:worst}
\end{align}
Scores and leads are in percentage points. Both models see the
same weighted benchmark. Weighting after pooling, or averaging
per-image IoUs, generally gives a different score. The inputs
are counts. No model fitting or prediction is needed once they
are available.

A relative frequency vector with largest-to-smallest ratio at most
$\Lambda$ can be divided by its smallest coordinate. Since
$F(sw)=F(w)$ for $s>0$, this gives exactly the range in
\eqref{eq:worst}. At $\Lambda=2$ one image can be worth twice
another. It need not double its share of the normalised total.
The factor describes relative frequencies. It does not estimate
how frequently any condition will arise in deployment.

For a subset with original share $p$, the extreme shares follow
by assigning opposite endpoint weights inside and outside it. Thus
\[
 \frac{p}{p+\Lambda(1-p)}\ \le\ p'\ \le\
 \frac{\Lambda p}{\Lambda p+1-p}.
\]
At two, a quarter of the benchmark can account for 14.29 to
40 percent. Maximising either change over $p$ bounds
$|p'-p|$ by $(\sqrt{\Lambda}-1)/(\sqrt{\Lambda}+1)$, a special
case of the total variation bound of \citet{cohenfausti2023}.
Additional group restrictions can narrow this range.

\begin{table}[tb]
\centering
\caption{Notation for one comparison. A lead is measured in
percentage points. A factor and a threshold are dimensionless.}
\label{tab:notation}
\small
\begin{tabularx}{\linewidth}{@{}lX@{}}
\toprule
Symbol & Meaning\\\midrule
$n,K$ & Numbers of weighted units and scored classes\\
$w,v,z$ & Shared weights, feasible anchor and displacement $w-v$\\
$F(w),D$ & Weighted lead and original lead $F(\ones)$\\
$\tau,\Lambda,A$ & Required lead, requested ratio and outer factor for one proof\\
$B_\Lambda$ & Smallest lead over all weights at that ratio cap\\
$\lo_\Lambda,\hi_\Lambda$ & Verified lower and feasible upper endpoints for $B_\Lambda$\\
$\rad,\lin$ & First loss of a strict win and its linear approximation\\
$g,p_i$ & Gradient at equal weights and unit score $D+ng_i$\\
$h_r,l_r,t_r$ & Two coefficient vectors and the scale of product row $r$\\
$W,E,y$ & Matrix of square terms, diagonal bound and translation\\
$\hat\sigma$ & Paired bootstrap standard deviation of the original lead\\
$H_s$ & Convex lower bound on a box rescaled by $s$\\
$P,Q_A$ & Quadratic lower bound on the box and its scalar profile\\
$\rho$ & Relative half-width $(\Lambda-1)/(\Lambda+1)$\\
\bottomrule
\end{tabularx}
\end{table}

\subsection{Guarantees, counterexamples and unresolved claims}

At a fixed cap, a lower bound above the required lead $\tau$ proves
that the improvement survives. An admissible vector with $F(w)\le\tau$
refutes it. A lower bound at or below the requirement alone leaves the claim
open. For instance, the two group weights in Fig.~\ref{fig:pooled}
give a guarantee above one point. With the shares fixed, the
illustrated image weights refute that requirement.

We can also fix $\tau<D$ and ask when the guarantee first fails.
Define
\begin{equation}\label{eq:radius}
 \rad(\tau)=\inf\{\Lambda\ge1:B_\Lambda\le\tau\},
 \qquad \rad=\rad(0),\qquad \inf\varnothing=\infty.
\end{equation}
We call $\rad$ the reversal threshold for brevity. If the original
lead is zero, a strict win is already absent at one. We exclude
that case from the calculations. The usual conclusion sought is
$F(w)>\tau$ for every allowed $w$. Ties at the threshold therefore
matter even if no strictly negative value is attained.

\begin{proposition}\label{prop:cont}
$B_\Lambda$ is nonincreasing and continuous on every bounded
factor interval. At a finite threshold $B_{\rad(\tau)}=\tau$.
If a verified lower bound at $\ell$ exceeds $\tau$ and a feasible
weight vector at $u$ gives $F(w)\le\tau$, then
$\ell<\rad(\tau)\le u$. A strict witness makes the second
inequality strict.
\end{proposition}
\begin{proof}
The boxes are nested and compact. Write
$w=\ones+(\Lambda-1)\eta$, $\eta\in[0,1]^n$. On a bounded factor interval
the resulting function of $(\Lambda,\eta)$ is uniformly continuous,
since every denominator is bounded away from zero. Taking minima
over the common compact set of $\eta$ preserves continuity.
The claims follow from $B_1=D>\tau$ and the intermediate value
theorem.
\end{proof}

A certificate is a lower inequality checked over a continuous box.
A witness is a single weight vector with a directly evaluated
score. We use both. A nonpositive lower bound does not show that
any weighting can reverse the lead. Conversely, a search that
returns a positive score leaves open the possibility of a smaller
one. A report that stops at a cap $A$ can say $\rad>A$ only
when it proves positivity at $A$. Otherwise a missing upper
endpoint remains unresolved.

\subsection{Guarantees for the winner and the full order}\label{sec:rank}

Number the models in decreasing order of their distinct original
scores for this paragraph only. Let $B_{ij,\Lambda}$ and
$\rad_{ij}(\tau)$ refer to the lead of $i$ over $j$ for $i<j$.
Use the same unit definition and weight set for every comparison.
The smallest surviving lead of the original winner and its first
loss of the required margin satisfy
\begin{equation}\label{eq:winner}
 B^{\rm win}_\Lambda=\min_{j>1}B_{1j,\Lambda},\qquad
 \rad_{\rm win}(\tau)=\min_{j>1}\rad_{1j}(\tau).
\end{equation}
Indeed the minimum over weights and the finite minimum over rivals
commute. A single rival suffices to refute a guarantee. Different
rivals may determine the two endpoints of an enclosure. The runner-up
at the original weights need not be the most dangerous competitor.

For the first loss of the complete strict order it suffices to take
$\min_i\rad_{i,i+1}(0)=\min_{i<j}\rad_{ij}(0)$. At any fixed weights all adjacent strict
wins imply every other strict win by transitivity. This argument
requires neither independent pairs nor a weighting that reverses
several pairs simultaneously.

\subsection{The first-order screen}\label{sec:linear}

A cheap approximation helps locate a possible counterexample.
It also provides a baseline for assessing how often the exact
decision differs. Let $g=\nabla F(\ones)$, so $\sum_i g_i=0$. Call the first-order
approximation on weights normalised to mean one \emph{Linear}.
For individual weights, put $p_i=D+n g_i$. Then
\begin{equation}\label{eq:lin}
 F_{\rm lin}(w)=\frac{\sum_i w_i p_i}{\sum_i w_i},
 \qquad
 \lin(\tau)=1+\frac{n(D-\tau)}{\sum_i(\tau-p_i)_+}.
\end{equation}
A zero denominator gives infinity for $\tau<D$. The smallest
numerator of $F_{\rm lin}-\tau$ after clearing its positive
denominator is $n(D-\tau)-(\Lambda-1)\sum_i(\tau-p_i)_+$.
Assigning the largest weight to negative coefficients attains it.
At zero the threshold is total positive unit score divided by
total absolute negative score. This inverts the bounded-weight mean
problem studied by \citet{aronow2013interval}. The residual calculation
above is exact for additive scores.
For pooled mIoU the denominators depend on both the class and the model.

If all units in group $J$ receive one weight, sum the $p_i$ within
each group and replace $\tau$ inside the positive part by $n_J\tau$,
where $n_J$ is the group size. This restricts the original Linear
score to the allowed changes. Normalising the group weights by
their own mean instead gives the same derivative at equal weights
but a different extrapolation. We check both conventions. Both
use original count sums for the exact objective.

\subsection{Limits of the first-order approximation}\label{sec:identification}

Two comparisons can respond identically to an infinitesimal
change in weight and disagree about a finite change. To see
what information a derivative loses, for a single class write $U=\ones^\top u$ and $R(w)=t^\top w/(u^\top w)$.
Direct subtraction gives
\[
 R(w)-R(\ones)=
 \frac{\nabla R(\ones)^\top w}{(u/U)^\top w}.
\]
Thus the gradient gives the numerator. How each image contributes
to the union determines the denominator.

\begin{proposition}\label{prop:info}
Even with the true class counts on every image and both pooled
confusion matrices, the gradients of all model and class scores at
equal weights need not determine whether $\rad$ is finite.
\end{proposition}
\begin{proof}
Take two images indexed by $s=\pm1$, each with 40 pixels of
each of three classes. Use the following confusion matrix with
true classes on the rows,
\[
 C(x,y,z)=\begin{pmatrix}
 x&20-x/2&20-x/2\\
 y&z&40-y-z\\
 y&40-y-z&z
 \end{pmatrix}.
\]
In comparisons $+$ and $-$ respectively, model 0 has matrices
\[
 C(20+14s,10+9s,20-4s),\qquad C(20+2s,10-9s,20+2s).
\]
Model 1 uses $C(h,20-h/2,20)$ on both images for $h=18$ or $14$.
All entries are positive integers and all row sums are 40. For each
$h$ the two comparisons have identical pooled matrices.

Let $\eta=(w_+-w_-)/(w_++w_-)$. Only the first class contributes to
the lead. Its union for model 0 is $60\pm18s$ and the intersection
minus a third of the union is $8s$ in both comparisons. Hence
\[
 F_\pm(w)=\frac{100}{3}
 \left(\frac13-\frac{h}{80-h}+\frac{8\eta}{60\pm18\eta}\right).
\]
All other class ratios equal $1/3$. In either comparison the
derivative of model 0's first ratio with respect to $w_s$ at
$\ones$ is $s/15$. The attainable range of $\eta$ is
$[-\rho,\rho]$, where $\rho=(\Lambda-1)/(\Lambda+1)$. Both leads
increase with $\eta$, so the minimum occurs at $\eta=-\rho$. For $0\le\tau<D$ put
$\delta=3(D-\tau)/100$. The crossing occurs at
$\rho_\pm=60\delta/(8\pm18\delta)$. The mean-one weights are
$(1+\eta,1-\eta)$, so Linear replaces $60\pm18\eta$ by 60 and gives
$\rho_{\rm lin}=60\delta/8$.
A crossing below one gives the factor $(1+\rho)/(1-\rho)$.
Otherwise no finite factor suffices. At $\tau=0$ this gives
\[
\begin{array}{c|cccc}
 h&D&\lin&\rad_+&\rad_-\\ \hline
 18&400/279&41/21&11/6&19/9\\
 14&400/99&21&6&\infty
\end{array}\,.
\]
Thus at $h=14$ only one comparison admits a finite threshold.
\end{proof}

At $h=18$ even the signs at factor two differ. The example
establishes a worst case. Integer constraints can recover the
union shares from exact class gradients and additional counts,
as they did on our two image panels (supplement).

\paragraph{One exact evaluation can also agree.}
In a second construction, both comparisons share the pooled
matrices, true class counts and gradients. At factor two, Linear
selects the same weights and even the exact score there agrees.
Yet the reversal factors are $\FirstThreshold$ and
$\SecondThreshold$, a difference of about $\RelativeGap\%$.
They straddle two because another weighting can reduce one lead
further. Section~\ref{sec:rescore} gives the counts and proof. These constructed
examples say nothing about the frequency of this discrepancy.

\section{Certifying improvements in pooled mIoU}\label{sec:method}

A search can exhibit a difficult mix of observations. To approve
a replacement we also need to know how much worse the lead could
be on any other admissible mix. We first show how to answer many
such queries from one lower bound. We then construct that bound
by pairing the models and show when its precision is exhausted.

Suppose that on $[1,A]^n$, $A>1$, we have a checked inequality
\begin{equation}\label{eq:minorant}
 F(w)\ \ge\ P(w)=c+b^\top w-\sum_{i=1}^n d_i w_i^2,
 \qquad d_i\ge0 .
\end{equation}
The construction in Section~\ref{sec:paired} supplies such an
inequality without a dense matrix of order $n$. A \emph{fit}
chooses the parameters of one quadratic. Its \emph{profile} is
a scalar lower bound for every cap through $A$.

\subsection{One lower bound for a range of weight ratios}

Multiplying every weight by the same number leaves each pooled
ratio unchanged. We can therefore centre a smaller box of weights
inside the one on which the bound was checked. The next theorem
turns that observation into a lower bound on the first loss of a
specified margin.

\begin{theorem}[Simultaneous lower profile]\label{thm:profile}
Let $m=(1+A)/2$, $\rho=(\Lambda-1)/(\Lambda+1)$ and
$\rho_A=(A-1)/(A+1)$. Given \eqref{eq:minorant}, define
\[
 c_0=P(m\ones),\qquad c_1=m\sum_i |b_i-2m d_i|,\qquad
 c_2=m^2\sum_i d_i .
\]
For every $1\le\Lambda\le A$,
\begin{equation}\label{eq:profile}
 B_\Lambda\ \ge\ Q_A(\rho)=c_0-c_1 \rho-c_2 \rho^2 .
\end{equation}
At $A$, this equals the minimum of $P$ on the original box.
When $c_0>\tau$ and $c_1+c_2>0$, write
\begin{equation}\label{eq:inverse}
 \rho_0=\frac{2(c_0-\tau)}
 {c_1+\sqrt{c_1^2+4c_2(c_0-\tau)}} .
\end{equation}
All factors in range with $\rho<\rho_0$ preserve a lead strictly above
$\tau$. In particular, if $\rho_0\le \rho_A$, then
$\rad(\tau)\ge (1+\rho_0)/(1-\rho_0)$. If $\rho_0>\rho_A$, then
$\rad(\tau)>A$.
\end{theorem}
\begin{proof}
Multiply every weight by $2m/(1+\Lambda)$. This maps the whole
box bijectively onto $[m(1-\rho),m(1+\rho)]^n$ without changing $F$.
The new box is contained in $[1,A]^n$. With $w_i=m+\xi_i$ the
nonconstant part of coordinate $i$ is
$(b_i-2m d_i)\xi_i-d_i \xi_i^2$. This is concave, so its minimum on
$[-m\rho,m\rho]$ occurs at an endpoint. The smaller value is
$-m\rho|b_i-2m d_i|-m^2\rho^2 d_i$. The coordinates now separate.
Summing proves \eqref{eq:profile}. At $\rho=\rho_A$ the centred
box is the original one. The quadratic decreases for positive
$\rho$ unless both coefficients vanish. Solving $Q_A(\rho)=\tau$
gives \eqref{eq:inverse}, including the linear case $c_2=0$.
\end{proof}

If $c_1=c_2=0$, the bound is constant. If $c_0\le\tau$, this
proof supplies no strictly safe factor, even though $D>\tau$
is known. A zero of the lower profile alone never proves an
attainable tie. For integer verification we compare the polynomial
with $\tau$ at rational factors, avoiding a rounded square root.

At one we know $B_1=D$ exactly, whereas $Q_A(0)=c_0$ can be
smaller. Across the \CtxPrimarySize{} pairs on PASCAL Visual Object
Classes (VOC) and Berkeley DeepDrive (BDD100K), the fraction $(D-c_0)/(D-Q_2(1/3))$ ranged from \CtxProfileLow{}
to \CtxProfileHigh{} (median \CtxProfileMid{}). Thus even at
one the stored profile retains about half the drop in its twofold
lower bound. This is slack in the proof.

\paragraph{Why the position of the box matters.}
Keeping the lower face fixed means minimising $P$ directly
on $[1,\Lambda]^n$.
Suppose, however, that one coordinate has the same small value
at 1 and $A$. It contributes that value throughout the nested
family if 1 remains an endpoint. The centred family moves
\emph{both} endpoints into the interior, where strict concavity
raises the smaller value. For instance the minimum of
$(w_i-1)(A-w_i)$ remains zero on $[1,\Lambda]$ and is strictly
positive on the centred interval for $\Lambda<A$. This improvement
uses the homogeneity of the score. The minorant itself need not
be homogeneous. We do not assert that centring is optimal among
all rescalings or that it improves every minorant.

\subsection{A paired quadratic lower bound}\label{sec:paired}

The key step is to subtract the two changes in each class score
before bounding the error of a linear approximation. When the
models give similar union counts, part of that error cancels.
Bounding each model separately can lose this cancellation.

Choose any anchor $v\in[1,A]^n$ and put $z=w-v$. Within a
class suppress $k$ and define the residual and the union share
vectors
\begin{equation}\label{eq:residual}
 x_j=\frac{t_j-R_j(v)u_j}{u_j^\top v},\qquad
 \beta_j=\frac{u_j}{u_j^\top v},\qquad \nu_j=\beta_j^\top w,\qquad
 a=x_0-x_1 .
\end{equation}
We have $\beta_j^\top v=1$,
$x_j^\top v=0$, and $R_j(w)-R_j(v)=x_j^\top z/\nu_j$.
A direct subtraction gives
\begin{equation}\label{eq:pair}
 \frac{x_0^\top z}{\nu_0}-\frac{x_1^\top z}{\nu_1}
 =a^\top z
 -\frac{(a^\top z)(\beta_1^\top z)}{\nu_1}
 -\frac{(x_0^\top z)((\beta_0-\beta_1)^\top z)}{\nu_0\nu_1}.
\end{equation}
To see the cancellation, write the left side as
$a^\top z/\nu_1+x_0^\top z(1/\nu_0-1/\nu_1)$ and use
$\nu_1=1+\beta_1^\top z$. If the models have identical counts the
two products vanish, so the exact lead is zero. If their normalised unions agree, only the
first product is needed. Treating the model scores independently
would lose this cancellation.

Index these products by row $r$, two per class. Write each
subtracted term as $\gamma_r(w)\psi_r\zeta_r$ with
$\psi_r=h_r^\top z$ and $\zeta_r=l_r^\top z$. In the order of
\eqref{eq:pair}, $(h_r,l_r)$ are $(a,\beta_1)$ and
$(x_0,\beta_0-\beta_1)$. Since $w_i\ge1$, the positive
coefficients $\gamma_r(w)$ have respective ceilings $G_r$ of
$1/\sum_i \beta_{1i}$ and $1/[(\sum_i \beta_{0i})(\sum_i \beta_{1i})]$.
For each row choose a scale $t_r>0$. Then
\begin{equation}\label{eq:square}
 \gamma_r(w)\psi_r\zeta_r\le G_r(t_r\psi_r+\zeta_r)^2/(4t_r).
\end{equation}
For $\psi_r\zeta_r<0$ this follows by sign. Otherwise it follows
from $(t_r\psi_r-\zeta_r)^2\ge0$. Form a matrix $W$ with row
$\sqrt{G_r/(4t_r)}(t_r h_r+l_r)^\top$. Put $a_\Sigma=\sum_k a_k$ and $f=KF(v)/100$. Before restoring
the factor $100/K$, the paired score is bounded below by
\[
             f+a_\Sigma^\top z-\|Wz\|^2.
\]
This bound still couples the coordinates. The next step bounds the error of
replacing the coupled quadratic with a separable one.

\begin{lemma}[Diagonal certificate]\label{lem:diag}
For a positive diagonal matrix $E=\operatorname{diag}(e_i)$
satisfying $I-WE^{-1}W^\top\succeq0$ and any vector $y$,
\begin{equation}\label{eq:diag}
 \frac{K}{100}F(w)\ge
 f+\|Wy\|^2+(a_\Sigma-2W^\top Wy)^\top z-\sum_i e_i(z_i-y_i)^2 .
\end{equation}
\end{lemma}
\begin{proof}
The Schur complement of either diagonal block of
$\left(\begin{smallmatrix}E&W^\top\\ W&I\end{smallmatrix}\right)$
shows that the hypothesis is equivalent to $E-W^\top W\succeq0$.
Apply the latter inequality to $z-y$, expand and use the preceding
lower bound.
\end{proof}

After translating $z=w-v$ and restoring score units,
\eqref{eq:diag} has form \eqref{eq:minorant}. The row scales, $E$ and $y$ affect tightness. The proof requires a valid matrix
inequality, regardless of how the parameters were found.
Forming the small matrix costs $O(nK^2)$ arithmetic operations
and its factorisation $O(K^3)$. Storing the rows costs $O(nK)$.
These are operation counts. The cost of exact arithmetic also
depends on integer length. Once the three coefficients in
\eqref{eq:profile} are available, a further factor needs only
a scalar evaluation.

\subsection{Limits of retuning a stored bound}

Refitting changes the quadratic used to bound the score. Retuning
keeps that quadratic and adjusts the simpler function used to
bound it. A ceiling on the latter tells us when further effort
within this family cannot prove the requested margin.\label{sec:tune}

The translation $y$ in Lemma~\ref{lem:diag} is usually chosen to
give a good bound on the outer box. Keeping it fixed can disadvantage
a smaller box with one face at one. Before attributing a gain to
centring, we ask how far \emph{any} translation and admissible placement can
take the same quadratic. This separates the value of refitting the
bound from the value of reusing it.

Write $q(z)=f+a_\Sigma^\top z-\|Wz\|^2$ in the units of
Lemma~\ref{lem:diag}, and $M=E-W^\top W\succeq0$. With $v,W,E$
fixed, the translated separable bound is
$P_y(z)=q(z)-(z-y)^\top M(z-y)$.
For a requested ratio $\Lambda\le A$ choose $1\le s\le A/\Lambda$.
By homogeneity we may use the displacement box
$Z_s=[l,u]$ with $l=s\ones-v$ and $u=s\Lambda\ones-v$.
The following result uses the diagonal shift of
\citet{adjiman1998alphabb}.

\begin{theorem}[Limit of reusing a quadratic]\label{thm:ceiling}
Fix the anchor $v$, square rows $W$ and diagonal $E$.
For $1\le s\le A/\Lambda$ define
\[
 H_s(z)=q(z)+\sum_i e_i(z_i-l_i)(z_i-u_i),\qquad
 T(s)=\sup_{y\in\mathbb{R}^n}\min_{z\in Z_s}P_y(z).
\]
Then $T(s)=\min_{z\in Z_s}H_s(z)$. For any
$x\in[1,\Lambda]^n$,
\begin{equation}\label{eq:ceiling}
 \max_{1\le s\le A/\Lambda} T(s)\le \max_{1\le s\le A/\Lambda}
 \left\{q(sx-v)+s^2\sum_i e_i(x_i-1)(x_i-\Lambda)\right\}.
\end{equation}
The right side is the maximum of a concave quadratic in one variable.
\end{theorem}

\begin{proof}
The Hessian of $H_s$ is $2M$. Its supporting plane at $y$ is
$P_y(z)+\sum_i e_i(z_i-l_i)(z_i-u_i)$. This plane and $P_y$
agree at every vertex. Both attain their box minimum at a vertex,
so their minima coincide and are at most $\min H_s$.
At a minimiser $y$ of $H_s$ the first-order condition
$\nabla H_s(y)^\top(z-y)\ge0$ makes the plane attain $\min H_s$.
Thus the supremum is attained inside the box. Substituting $sx-v\in Z_s$ bounds each
minimum above. The coefficient of $s^2$ is
$-\|Wx\|^2+\sum_i e_i(x_i-1)(x_i-\Lambda)\le0$.
\end{proof}

For a fixed scale the translation optimum is exact. Across
scales a given $x$ supplies an upper bound that can be loose.
For a feasible $y$, the distance between $H_s(y)$ and the achieved
lower bound is exactly
$\max_{z\in Z_s}\nabla H_s(y)^\top(y-z)$.
Its computation separates over coordinates. To check
\eqref{eq:ceiling} one needs only the two endpoints and any
interior maximum. We apply the same constant rounding allowance
to both sides and restore the factor $100/K$.
If this upper bound on the best certificate is at most $\tau$,
no translation or common scaling within the original box in this
separable family can
certify the request. The actual lead can still exceed $\tau$.
This restriction keeps the rounding allowance valid because
$|w_i-v_i|\le A-1$. In exact arithmetic the product ceilings remain
valid for all $w_i\ge1$, so a larger scale could be tested with
a new error allowance. The limit does not cover such tests, other
diagonals or methods that minimise the coupled quadratic directly.

\begin{corollary}[Retuning at fixed group shares]\label{cor:restricted}
At a fixed scale let $C_s$ contain the $z\in Z_s$ for which
$w=v+z$ has the same mean in every group. Let
$L_y(z)=H_s(y)+\nabla H_s(y)^\top(z-y)$. Then
\[
 \max_{y\in\mathbb R^n}\min_{z\in C_s} L_y(z)
   = \min_{z\in C_s} H_s(z).
\]
For any $y\in C_s$, the gap between $H_s(y)$ and $\min_{C_s}L_y$
is $\max_{z\in C_s}\nabla H_s(y)^\top(y-z)$.
\end{corollary}
\begin{proof}
The common-mean equalities cut out a compact convex set containing
constant weights in weight coordinates. Every plane lies below
$H_s$. At a constrained minimiser the first-order condition makes
the plane attain the same minimum on $C_s$. Subtracting its
minimum from its value at $y$ gives the gap.
\end{proof}

The plane is the sum of the coordinate chords of $P_y$, including
the constant. It gives a lower bound because each chord lies below
its concave quadratic on the interval. The equalities can create
vertices inside box edges, where the chord is strictly lower.
Consequently the corollary need not give the best minimum of
$P_y$ itself (Section~\ref{sec:restricted-extra}). A translation fitted without the
equalities still gives a valid plane on $C_s$. Only a feasible
evaluation of $H_s$ supplies the corresponding ceiling by this
argument. Both endpoints use the same allowance and units.

\begin{corollary}[Best chord bound across scales]\label{cor:scale}
Fix $q,v,W,E$ and the rounding allowance. Let $1\le\Lambda\le A$
and $\mathcal S=[1,A/\Lambda]$. Suppose the allowed weights at
scale $s\in\mathcal S$ are $sX$ for a common nonempty closed
convex set $X\subseteq[1,\Lambda]^n$. Write $J(s,x)=H_s(sx-v)$.
The best supporting plane at scale $s$ gives the bound
$T_X(s)=\max_{y\in\mathbb R^n}\min_{z\in sX-v}L_y(z)$. Then
\[
 \max_{s\in\mathcal S} T_X(s)
 =\max_{s\in\mathcal S}\min_{x\in X}J(s,x)
 =\min_{x\in X}\max_{s\in\mathcal S}J(s,x).
\]
\end{corollary}
\begin{proof}
The first-order argument of Corollary~\ref{cor:restricted}
applies to the compact convex set $sX-v$, giving the first
equality. In $x$ the Hessian of $J$ is $2s^2M\succeq0$.
In $s$ the quadratic coefficient is
$-\|Wx\|^2+\sum_i e_i(x_i-1)(x_i-\Lambda)\le0$.
Thus $J$ is continuous, convex in $x$ and concave in $s$ on a
product of compact convex sets. The minimax theorem of
\citet[Theorem~3.4]{sion1958minimax} gives the second equality.
Compactness and continuity ensure attainment.
\end{proof}

On the full box $T_X(s)=T(s)$, so minimising the right side of
\eqref{eq:ceiling} over $x$ makes the inequality exact.
Rescaling preserves both equal group means and equal weights
within groups. The result therefore applies to either restriction.
At fixed shares the result concerns the chord bound. All six
constrained fits in Section~\ref{sec:restricted-extra} have $A=\Lambda=2$, hence only
$s=1$ is available. The multiscale statement for these constraints
is theoretical. Section~\ref{sec:si-check} shows how to check a proposed scale
and weight vector.

\subsection{Finding and checking the endpoints}\label{sec:algorithm}

\paragraph{Feasible weights (Search).}
Start with all weights one. At each step assign weight $A$ to
coordinates with negative derivative of $F$ at the current point,
and one to the rest. Evaluate up to twelve points, stopping if the
next point is unchanged, and retain the smallest observed lead.
This is a proposal. The nonlinear score can have a better solution
between vertices. We pool the integer counts again at the retained
weights and compute the resulting ratios exactly.

\paragraph{Lower proof.}
We use a heuristic search for the positive scales, diagonal and
translation in Lemma~\ref{lem:diag}. We then check an integer
matrix inequality, subtract an explicit allowance for rounding,
and compare rational numbers at the endpoints. supplement,
Section~\ref{sec:si-check}, specifies the updates and error bound. The check uses
no tolerance on the sign. We make no claim that these fits maximise the lower endpoint.
A failed matrix check produces no lower
certificate. In particular, neither stationarity of a proposed
weight vector nor agreement between two optimisers establishes a
global lower bound.

\par\medskip
\noindent\fbox{\begin{minipage}{\dimexpr\linewidth-2\fboxsep-2\fboxrule\relax}
\small
\textbf{Audit of a strict lead.}
Supply the paired counts and fix the unit, admissible weights,
cap $A$ and margin $\tau$.
\begin{enumerate}
\setlength{\itemsep}{0pt}
\item \textbf{Refuted.} Check $D$, then run Search if $D>\tau$.
Stop when an admissible weighting gives an exact score
$F(w)\le\tau$. Equality suffices.
\item \textbf{Protected.} Stop if a verified lower bound exceeds
$\tau$. This proves the claim for every allowed weighting.
For a few group weights use subdivision to refine the bound.
\item \textbf{Open.} At the work limit report the verified bounds
and best witness. Failure to find a counterexample leaves the
claim undecided unless step 2 succeeds.
\end{enumerate}
\end{minipage}}
\par\medskip
For a threshold with $D>\tau$ and a witness, bisect between one
and its factor. At $A=2$ we try 20 midpoints. An unsuccessful
search changes the next trial only. Fit a quadratic at the
smallest witnessed factor $u$ and invert it on a $2^{-20}$ grid.
Use the greatest factor $\ell$ proved safe by either profile or
the original win at one. Report $(\ell,u]$. Grid resolution alone
cannot guarantee a tight bracket.
Section~\ref{sec:si-check} gives the counts for a small example and an independently
replayable rounded proof, including rejection checks.

\subsection{Refinement for a small number of groups}\label{sec:boxes}

When the same weight applies to every observation in a group,
we can sum the counts first and refine an unresolved bound by
subdividing a low-dimensional box. A ratio of sums need not attain
its minimum difference from another ratio at a vertex.
We therefore enclose the entire continuous domain.

Consider one sub-box, choose an anchor $v$ inside it, and use
\eqref{eq:residual} on its grouped counts. Let
$h(w)=\ones^\top w/\ones^\top v$ and $b_j=h(w)/\nu_j$.
Multiplying the change in a class lead by $h(w)$ gives a linear
form in $w-v$ whose coefficients depend on $w$. Its coefficient
vector admits three equivalent expressions,
\begin{equation}\label{eq:pairedsec}
 b_0x_0-b_1x_1
 = b_1a+(b_0-b_1)x_0
 = b_0a+(b_0-b_1)x_1 .
\end{equation}
A direct interval evaluation of the left side treats the two
multipliers as free to vary separately. When the models have
similar unions this loses information. The identity
$b_0-b_1=b_0(1-\nu_0/\nu_1)$ lets us bound the difference using
a single ratio of linear forms. If the normalised unions coincide
the difference is identically zero. If the residuals coincide as
well, the entire change vanishes.

For each coordinate intersect the intervals from all three
expressions and sum over classes, including $100/K$. Write the
result as $[p_i,q_i]$ and the box as $[l,u]$. For any
$0<h_{\min}\le\min_w h(w)$,
\begin{equation}\label{eq:groupbound}
 F(w)\ \ge\ F(v)+
 \frac{\sum_i\min\{0,p_i(u_i-v_i),q_i(l_i-v_i)\}}{h_{\min}}.
\end{equation}
Indeed each term in braces bounds the corresponding product from
below after taking the minimum. Their sum is nonpositive, so
division by the smallest allowed multiplier is safe.
Each ratio needed for the intervals has positive denominator.
To bound it, test whether the numerator minus a candidate value
times the denominator keeps its sign on the box. This is a linear
test with an endpoint choice per coordinate.

We take the better of this bound and a direct bound on the
unscaled change. We split the box with the smallest lower
endpoint, retaining a feasible upper value throughout. Online
Resource~1 specifies the integer rounding, stopping rule and
coordinate reductions. The method targets a small number of groups.
The number of boxes can grow rapidly with dimension.

\section{Experimental design}\label{sec:design}

\paragraph{Panels and eligibility.}
We begin with ten prediction rules on each of four datasets.
PASCAL VOC 2012 has 1,449 validation images and 21 classes including
background \citep{everingham2010voc,voc2012official}. Its six
semantic checkpoints and four instance checkpoints share a scoring
rule. The instance checkpoints require a semantic decoder.
For BDD100K \citep{yu2020bdd100k}, we retained 6,994 of the
7,000 training images after the exclusions in Section~\ref{sec:si-data}.
We scored 19 classes. We evaluated Cityscapes-trained checkpoints
from three families \citep{xie2021,cheng2022mask2former,jain2023oneformer}
on this pool, 500 Cityscapes validation frames \citep{cordts2016}
and 1,500 MUSES training frames \citep{brodermann2024muses}.
We use the archived grouping of the latter into 107 recordings.
Section~\ref{sec:si-data} of supplement specifies the processing and
provenance limitations, including a historical BDD100K checksum
discrepancy.

Common Objects in Context (COCO) contributes 5,000 validation images with
133 semantic categories
\citep{coco2014lin,kirillov2019panoptic}. Foggy Driving contributes
101 images, 21 in the published dense-fog subset
\citep{sakaridis2018fog,sakaridis2018dense}. The matched training
comparisons use the same Cityscapes and MUSES evaluation units.

On the original grids we list the leader first.
For the practical comparison we exclude
VOC model 9 after inspecting its anomalous score of 3.24 mIoU and
use of only three foreground labels. We retain its nine comparisons
as a sensitivity check and in the complete grids for comparing methods.
Table~\ref{tab:composition} gives both counts. All counts describe these panels.

\bmhead{Comparison sets}
Each request specifies a pair, a weighting scheme, a cap and a required
margin $\tau$. It is eligible when the original lead $D>\tau$.
At a twofold cap we test margins of $0,0.25,0.5,1,2$ points. The
\CtxMainN{} primary pairs yield \CtxPractical{} eligible requests.
Restoring VOC model 9 gives \CtxIndividual{} across \CtxAllN{} pairs.
Group weights on Cityscapes and MUSES add \CtxGroup{} across 90 pairs,
bringing the six schemes to \CtxOriginalRequests{} across \OrigN{} pairs.
COCO adds \CtxCoco{} across 45 pairs for a total of \GridN{}.

Three overlapping comparisons answer different questions.
Adding Foggy Driving to Cityscapes and MUSES gives \CtxTriple{}
eligible requests per restriction across 135 pairs. The proof comparison
on VOC, BDD100K, COCO and six matched decoder pairs covers 631 requests
across 141 pairs. The reuse comparison tests four caps and four positive
margins on \CtxPrimarySize{} VOC and BDD100K pairs, yielding \CtxReuseN{}
eligible requests. The opening guide to supplement lists the
denominators.

\bmhead{Model key}
On the four driving panels, IDs 1--6 are SegFormer B0--B5,
7--9 Mask2Former Swin-T/S/L and 10 OneFormer Swin-L.
On VOC, 1--2 are fully convolutional networks (FCN) with
ResNet-50/101. Model 3 uses lite reduced atrous spatial pyramid pooling
(LR-ASPP) with MobileNetV3-Large. Models 4--6 use DeepLabV3 with those
three backbones in order, and 7--10 use Mask2Former Swin-T/S/B/L.
On COCO, 1--4 are MaskFormer Swin-T/S/B/L, 5--7 Mask2Former Swin-T/S/B
and 8--10 the encoder-only mask transformer (EoMT) S/B/L.

\bmhead{Comparison of proofs}
For each claim that survives the same search, we take the
strongest lower bound from a range bound, separate expansions,
earlier proofs where available and the linear relaxation
(Section~\ref{sec:contest}). We compare pairing with this combined
control and, separately, with the relaxation under equal time limits.

\bmhead{Design and selection}
We developed the method on these panels. Earlier analyses
settled 89 of 90 signs at two on VOC and BDD100K. We fixed
the margin grid, discrepancy criteria and handling of open
cases before computing the missing Linear results on Cityscapes
and MUSES. The winner margins, limits on retuning and final
grouped refinements followed inspection of pairwise results.

We fixed the Foggy Driving existence check before prediction
(Section~\ref{sec:fog}) and the five-seed pooling policy before
training (Section~\ref{sec:choice}). Those five pairs are separate
from the six decoder pairs above. We selected the examples of margin
requirements in Section~\ref{sec:practical} retrospectively.

\bmhead{AI-assisted research}
We used Claude (Anthropic) and GPT models through Codex (OpenAI) to
suggest experimental comparisons and alternative analyses, assist
with mathematical derivations, implement software and check computations. Numerical guarantees were established using
the integer and rational arithmetic checks described in
Section~\ref{sec:algorithm} and supplement. Reported results
were checked against archived computational records.

\section{Sensitivity of segmentation comparisons}\label{sec:results}
\subsection{Positive resampling intervals can coexist with reversals}

We draw \Resamples{} paired bootstrap samples of the original
size with replacement. Each draw uses the same units for both
models and keeps the original leader fixed. We recompute the
pooled lead and call the interval positive if its 2.5th percentile
exceeds zero. On Foggy Driving we retain draws with positive
unions for every class in both models (Section~\ref{sec:fog}).

This describes repeated independent draws from the pooled empirical
distribution. Group counts can vary. A design that samples a fixed
number from each group would require resampling within groups.
Our fixed-share audit instead asks which gains survive every
admissible weighting of the recorded units. Related scenes can
be dependent. The descriptive intervals give no simultaneous,
selected-winner or optimised-score coverage guarantee. Even a positive interval can
be close to zero. On Cityscapes, the lower limits for 10/8, 9/8
and 4/3 are \CtxCityLowA{}, \CtxCityLowB{} and \CtxCityLowC{} points.

\begin{table}[tb]
\centering\small
\caption{Individual weights at two. Protected (P), strictly reversed
(R) and open (O) counts partition the positive intervals. The last
column gives the median drop from $D$ to the midpoint of the verified
range for $B_2$, in bootstrap standard deviations of $D$ over all
pairs in each row. Units are images, frames or MUSES recordings.}
\label{tab:composition}
\setlength{\tabcolsep}{4pt}
\begin{tabular}{@{}lrrrrrrr@{}}
\toprule
Panel & Units & Pairs & Positive & P & R & O & Drop/SD\\\midrule
\CtxCompositionRows
\bottomrule
\end{tabular}
\end{table}

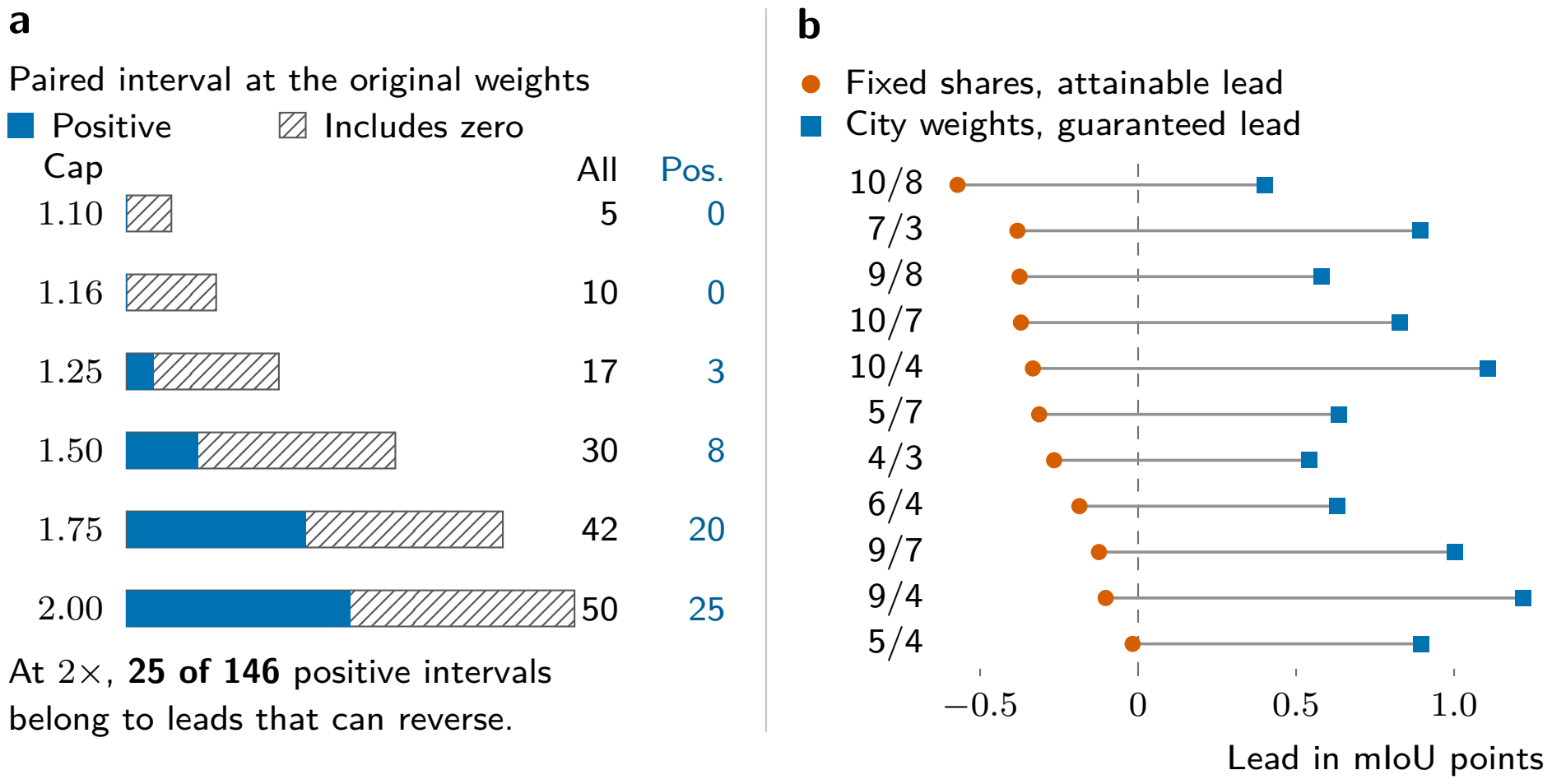
\begin{figure}[tb]
\centering
\begin{tikzpicture}[x=1cm,y=1cm,font=\sffamily\fontsize{8}{9.5}\selectfont,
 header/.style={font=\small\sffamily\bfseries,anchor=west,inner sep=0pt}]
\node[header] at (0,0) {a};
\node[anchor=west,inner sep=0pt] at (0,-.47) {Paired interval at the original weights};
\fill[okBlue] (0,-.92) rectangle (.21,-.72);
\node[anchor=west] at (.22,-.82) {Positive};
\fill[pattern=north east lines,pattern color=black!65,draw=black!65] (2.19,-.92) rectangle (2.40,-.72);
\node[anchor=west] at (2.41,-.82) {Includes zero};
\foreach \i/\c/\pos/\all in {0/1.10/0/5,1/1.16/0/10,2/1.25/3/17,3/1.50/8/30,4/1.75/20/42,5/2.00/25/50}{
  \pgfmathsetmacro\yy{-1.53-.635*\i}
  \node[anchor=east] at (.91,\yy) {$\c$};
  \fill[pattern=north east lines,pattern color=black!65,draw=black!65] (.96,{\yy-.145})rectangle({.96+.072*\all},{\yy+.145});
  \fill[okBlue] (.96,{\yy-.145})rectangle({.96+.072*\pos},{\yy+.145});
  \node[anchor=east] at (5.05,\yy) {\all};
  \node[anchor=east,text=okBlue!84!black] at (5.91,\yy) {\pos};
}
\node[anchor=east,font=\sffamily\fontsize{8}{9.5}\selectfont] at (.91,-1.17) {Cap};
\node[anchor=east,font=\sffamily\fontsize{8}{9.5}\selectfont] at (5.05,-1.17) {All};
\node[anchor=east,font=\sffamily\fontsize{8}{9.5}\selectfont,text=okBlue!84!black] at (5.91,-1.17) {Pos.};
\node[anchor=west,inner sep=0pt] at (0,-5.23) {At $2\times$, \textbf{25 of 146} positive intervals};
\node[anchor=west,inner sep=0pt] at (0,-5.61) {belong to leads that can reverse.};
\draw[black!22] (6.1,.12)--(6.1,-5.7);
\node[header] at (6.34,0) {b};
\fill[okVermillion] (6.46,-.49) circle (2.1pt);
\node[anchor=west] at (6.60,-.49) {Fixed shares, attainable lead};
\fill[okBlue] (6.38,-.91) rectangle (6.54,-.75);
\node[anchor=west] at (6.60,-.83) {City weights, guaranteed lead};
\draw[black!55,dashed] (9.09,-1.13)--(9.09,-5.21);
\foreach \i/\pair/\a/\b in {0/{10/8}/-.57140/.40156,1/{7/3}/-.38171/.89264,2/{9/8}/-.37503/.57947,3/{10/7}/-.37083/.82697,4/{10/4}/-.33286/1.10577,5/{5/7}/-.31304/.63657,6/{4/3}/-.26566/.54126,7/{6/4}/-.18572/.63014,8/{9/7}/-.12376/1.00274,9/{9/4}/-.10257/1.21776,10/{5/4}/-.01742/.89698}{
  \pgfmathsetmacro\yy{-1.30-.369*\i}
  \node[anchor=east] at (7.50,\yy) {\pair};
  \draw[black!43,line width=.68pt] ({9.09+2.54*\a},\yy)--({9.09+2.54*\b},\yy);
  \fill[okVermillion] ({9.09+2.54*\a},\yy) circle (1.85pt);
  \fill[okBlue] ({9.09+2.54*\b-.063},{\yy-.063})rectangle ++(.126,.126);
}
\foreach \x/\tick in {-.5/-0.5,0/0,.5/0.5,1/1.0}{
\draw[black!55] ({9.09+2.54*\x},-5.19)--++(0,-.06)node[below,text=black]{$\tick$};}
\node[anchor=east,inner sep=0pt] at (12.36,-5.93) {Lead in mIoU points};
\end{tikzpicture}
\caption{Reversals on the four primary panels. Panel (a) counts reversals
among 171 pairs at six caps. Solid bars mark positive intervals and
hatched bars mark intervals that include zero. The analysis excludes the
nine comparisons with VOC model 9. Including them gives 25 reversals
among 155 positive intervals at two, with unchanged reversal counts
at all six caps. Panel (b) shows the 11 Cityscapes reversals with
positive intervals at $2\times$. Each row links a feasible lead at fixed city
shares to a lower bound under city weights. Model numbers follow
Section~\ref{sec:design}, leader first. Each pair can use different
weights. \figcode}
\label{fig:composition}
\end{figure}

At a twofold cap, \CtxMainRev{} of \CtxMainN{} leads can reverse, including
\CtxMainLoss{} of \CtxMainPositive{} with a positive interval
(\CtxMainPct\%, Table~\ref{tab:composition}). Among the remaining
121 positive intervals, 120 leads are protected and one is open.
Restoring the nine comparisons with VOC 9 gives \CtxAllLoss{} of
\CtxAllPositive{} (\CtxAllPct\%). All nine are protected at two.
Under either inclusion rule, the positive-interval reversal counts
at 1.25, 1.50 and 1.75 are 3, 8 and 20 (Fig.~\ref{fig:composition}a).
At two, 21, 13, 8 and 4 of those 25 leads can fall more than
0.25, 0.5, 1 and 2 points behind, respectively.

\paragraph{Scale of the change.}
Write $\hat\sigma$ for the paired bootstrap standard deviation of $D$.
Within each complete panel a fitted cutoff on $D/\hat\sigma$ separates
all resolved signs. The cutoffs differ. For a small increase
$\delta$ above one, raising weights with $g_i<0$ to the cap
gives a first-order drop of $\delta\|g\|_1/2$ since $\sum_i g_i=0$.
The corresponding multinomial standard deviation is $\|g\|_2$
(Section~\ref{sec:controls}). For $g\ne0$ their ratio is
\[
 \frac{\delta\|g\|_1}{2\|g\|_2}
 =\frac{\delta\sqrt n}{2}\,
 \frac{n^{-1}\sum_i |g_i|}{\sqrt{n^{-1}\sum_i g_i^2}} .
\]
Thus a common cap can move a lead by many more standard deviations
on a larger panel. Table~\ref{tab:composition} reports the measured
drops at two. The formula is local.

\paragraph{A change of winner.}
On BDD100K, OneFormer-L leads Mask2Former Swin-L by 0.659 points
with a paired interval of $[0.166,1.162]$. Its first loss as
winner occurs in $(1.20555,1.20556]$. At 1.25 a feasible
weighting puts Swin-L ahead by 0.128 points. Under that cap no
subset can change its normalised share by more than 5.573
percentage points. This limits the mass shifted, while many
images may change weight. A different pair, SegFormer B3 over
Mask2Former Swin-T, starts 3.053 points or 9.19 bootstrap
standard deviations ahead and can still reverse at two.

\subsection{Most reversals remain possible at fixed group shares}\label{sec:groups}

Do quotas for cities or weather conditions prevent a reversal?
We compare changing each group's share with changing its
composition while holding its share fixed.

If $J(i)$ gives a recorded group, imposing $w_i=\omega_{J(i)}$
replaces each count vector by its sums within groups.
Group means would change the equal-weight benchmark.
Because each grouped weighting is also feasible before grouping,
\[
 B^{\rm group}_\Lambda\ge B_\Lambda,\qquad
 \rad_{\rm group}(\tau)\ge\rad(\tau).
\]
A feasible loss with individual weights and a proved win at
the same ratio under grouping therefore have a precise
interpretation. Every such loss must involve some variation
within a group.

\paragraph{Holding group shares fixed.}
For a group $J$ with $n_J$ members we require
$\sum_{i\in J}w_i=n_J\bar w$, where $\bar w$ is the mean of all
weights. This keeps each share at $n_J/n$ and permits exchanges
within groups. We sort the coefficients of each linear search
step within groups. The same operation minimises the linear lower
bound obtained by joining the endpoints of each concave quadratic
term (Section~\ref{sec:si-groups}). Neither restriction contains the other.

On MUSES each unit is a recording. The constraint fixes each
weather and time group's share of total recording weight.
Recordings contain 1 to 81 frames, so shifting weight to longer
recordings can change a group's share of weighted frames.
For each of the 45 twofold examples we measured the largest
absolute change across groups. The median was 2.73 percentage
points and the maximum was 4.52 (Section~\ref{sec:si-groups}).

Table~\ref{tab:three} matches each pair across the three
restrictions. All six group-only reversals can also occur with
group shares fixed. Another 33 require some within-group
variation and can occur through that variation alone. Of the
40 unrestricted reversals, 39 therefore persist. MUSES 9/4 is
unresolved at fixed shares. Cityscapes 8/3 is open under both
individual-weight regimes. Each pair can use different weights.

\begin{table}[tb]
\centering\small
\caption{Retrospective comparison at twofold weights. Each triple
counts protected, strictly reversed and open leads among the same
45 pairs. The last column counts pairs protected under group
weights yet reversible at fixed shares. Sections~\ref{sec:si-groups} and \ref{sec:fog}
give the cap and margin results.}
\label{tab:three}
\setlength{\tabcolsep}{4pt}
\begin{tabular}{@{}lrrrr@{}}
\toprule
Panel & Unrestricted & Group only & Fixed shares & Joint cases\\\midrule
Cityscapes & 21/23/1 & 44/1/0 & 21/23/1 & 22\\
MUSES & 39/6/0 & 43/2/0 & 39/5/1 & 3\\
Foggy Driving & 34/11/0 & 42/3/0 & 34/11/0 & 8\\\midrule
All three & 94/40/1 & 129/6/0 & 94/39/2 & 33\\
\bottomrule
\end{tabular}
\end{table}

\paragraph{Variation within and between groups.}
Let $\bar p_J$ be the group mean of the unit scores in
\eqref{eq:lin}. With fixed shares,
\[
 F_{\rm lin}(w)-D
 =\frac{1}{n\bar w}\sum_J\sum_{i\in J}(w_i-\bar w)(p_i-\bar p_J).
\]
The group totals of $w_i-\bar w$ vanish, leaving only variation
within groups. With group-only weights, $w_i=\omega_J$ instead, the
numerator becomes $\sum_J n_J(\omega_J-\bar w)(\bar p_J-D)$, using
only differences between means. In the four-unit example in Section~\ref{sec:si-groups},
rearranging two equal-sized groups interchanges the worst leads
of $50/9$ and $-50/13$ points.

At a twofold cap, 22 of 45 Cityscapes comparisons are protected against
every city-only change yet reverse at fixed city shares.
All 11 reversals among the 33 positive intervals persist with
those shares fixed (Fig.~\ref{fig:composition}b). All 33 are
protected even through five when only city weights change.
On MUSES the corresponding contrast occurs in three of 45
comparisons and none of the 39 with positive intervals. All 39
survive unrestricted twofold recording weights. A quota fixes
the proportion of frames or recordings, leaving the class
denominators free to change within each group.

\begin{table}[tb]
\centering
\caption{First loss of the winner and of the complete order.
Each row uses ten models. Winner thresholds are rounded outwards.
The last column gives the midpoint of a bracket narrower than
0.000003 for the first loss of any adjacent comparison.}
\label{tab:winners}
\small\setlength{\tabcolsep}{4pt}
\begin{tabular}{@{}lrrr@{}}
\toprule
Panel and unit & Winner threshold & Linear & Order\\\midrule
VOC images & $(2.38183,2.66183]$ & 2.31402 & 1.07528\\
BDD100K images & $(1.20555,1.20556]$ & 1.20526 & 1.12414\\
Cityscapes frames & $(1.09370,1.09371]$ & 1.09355 & 1.02635\\
Cityscapes cities & $(4.32836,4.32857]$ & 4.63752 & 1.18026\\
MUSES recordings & $(2,2.50406]$ & 2.34070 & 1.04856\\
MUSES weather and time & $>5$ & 4.70781 & 1.07707\\
\bottomrule
\end{tabular}
\end{table}

For Cityscapes 4/3, SegFormer B3 leads B2 by 0.67474 points.
At two, city weights preserve at least 0.54134 points. Fixed
city shares permit a deficit of 0.26566. With rounded city
proportions alone a reader can verify a city-weight lead above
half a point (Section~\ref{sec:matched-groups}). Replaying the fixed-share
example requires the authorised frame counts.

Each of the 33 contrasts follows from subdivision over group
weights and one checked counterexample at fixed shares. Across
five margins, the unrestricted bound already protects
\CtxFixedWins{} of \CtxTriple{} eligible requests. Group-only
weights protect \CtxGroupMore{} more. At fixed shares, the original chords
added no guarantees beyond the unrestricted proofs. Their median
gain over the best unrestricted bound was only $\CtxLowerGain$
points across all pairs (Section~\ref{sec:matched-groups}). Six requests were
unresolved at this stage. Retuning closed one of the six
(Section~\ref{sec:computations}).

\subsection{A stable winner can hide a fragile order}
Table~\ref{tab:winners} applies \eqref{eq:winner} to the full
panels. On MUSES, the winner retains more than 1.521 points
at two under weather and time changes and remains ahead through
five. The full order already fails near 1.077.
Mask2Former Swin-L leads SegFormer B5 by 0.173 points.
Doubling the weights for fog at night and rain during the day
reverses this lead. For the first loss of the complete order,
Linear is within 0.002 of the threshold in all six schemes.

\paragraph{A concrete choice for the organiser.}
Equalising the three Cityscapes shares requires a ratio of
$267/59\approx4.53$ because their sizes are 267, 59 and 174.
This change preserves the winner, increasing its lead over
OneFormer-L from 0.137 to 0.398 points. It reverses just one
pair, SegFormer B5 over Mask2Former Swin-S. Keeping the original
shares instead, the winner can lose to two rivals at 1.25 and
six at two, each with its own weighting. The MUSES winner
survives both restrictions at two. Different groupings change
the number of free weights and the available directions. These
comparisons cannot identify a causal effect of geography or weather.

On Cityscapes the linear estimate of the winner threshold falls
from 4.638 to 3.103 if we normalise by the mean city weight
instead of the mean frame weight. The verified threshold is near
4.329 (Section~\ref{sec:si-groups}).

A separate VOC study failed its pre-set test. The new bound
proved \RepExact{} of \RepN{} cohort minima exact without adding
a decision. A retrospective check found individual weights
reversing \RepChanged{} of \RepKept{} leads protected by the
image-ID cohorts (Section~\ref{sec:rescore}). Training histories are unknown
and these cohorts need not represent real shifts.

\subsection{The contrast on previously unevaluated images}
After seeing Cityscapes and MUSES, we fixed the groups, models
and decision rule before predicting on Foggy Driving
(Section~\ref{sec:fog}). One lead protected under group weights
yet reversible at fixed shares sufficed. Ruling this out for
every pair would give a negative result. Otherwise, without
a demonstrated case, the test would be inconclusive.

Eight of 45 qualified. Six could fall more than half a point
behind. All eight resampling intervals included zero. The 34
leads with positive intervals survived even unrestricted twofold
weights. Two pairs are sensitive to the estimated lower percentile
(Section~\ref{sec:stakes-extra}).

The original winner illustrates why an organiser might still
check a particular weighting. Doubling the dense subset's
weight raised its share from 20.8\% to 34.4\%. OneFormer-L's
0.06735-point lead over Mask2Former Swin-L became a deficit
of 0.00134 points. This changes the strict winner by a negligible
margin. With both shares fixed, a different weighting put
OneFormer-L more than 1.27 points behind.

\subsection{An improvement can fall short while the ranking survives}\label{sec:severity}
Among the \StakesPositive{} leads with positive original intervals,
we verified \StakesCaps{} reversals at fixed shares under caps of
1.25, 1.50, 1.75 and 2, respectively. At 1.25 one unit can carry
at most 25\% more weight than another. Only the last cap left a sign
open after retuning.
All \StakesReversals{} reversals occur on Cityscapes and their original
lower percentiles lie below \StakesMaxLow{} points. Only 10/8 can
finish more than half a point behind. Its original lead of
\StakesCityD{} points, with lower percentile \StakesCityLow{}, falls
to about $\StakesCityU$ at one feasible weighting. The bounds rule
out a deficit of a full point for all \StakesPositive{}
(Table~\ref{tab:clear}).

An organiser might require an improvement of more than one point
before replacing a model. Of \CtxStrictMargin{} eligible leads whose
original intervals clear one point, the fixed-share calculation
protected \StakesRetained{}, refuted \CtxStrictFixed{} and left one open.
In all five refutations, including the opening Foggy Driving example,
the leader is guaranteed to stay ahead. Group-only changes preserve all \CtxStrictMargin{}
margins. These counts depend on estimated percentiles. Replacing the estimated
lower percentile by either end of a pointwise simulation
interval changed the number of one-point refutations from
five to three or six. At zero,
the count of reversals moved from 11 to as many as 13, including
two on Foggy Driving. The verified decisions for individual
pairs are unchanged (Section~\ref{sec:stakes-extra}).

\begin{table}[tb]
\centering\small
\caption{Fixed shares at two on the three panels after retuning. The lower limit
is the original paired interval's 2.5th percentile. A feasible
lead below $-d$ demonstrates a deficit greater than $d$. A lower
bound of at least $-d$ rules it out. The last two rows require
$D>1$ and count a lead of exactly one as losing the required margin.
Rows overlap. All thresholds are in points.}
\label{tab:clear}
\setlength{\tabcolsep}{4pt}
\begin{tabular}{@{}llrrrr@{}}
\toprule
Lower limit & Event & Pairs & Demonstrated & Ruled out & Open\\\midrule
\StakesDecisionRows
\bottomrule
\end{tabular}
\end{table}

\paragraph{Where the lead changes.}
In the opening example, train, wall, bus and rider accounted
for 47.4\% of the decline under the reported weights and
1.2\% of the original leader's summed class unions. For
Cityscapes 4/3, the four largest contributors accounted for
54.6\% on 2.0\% of unions. The eight largest contributed
86.2\%. By contrast, the five classes with the largest unions
contributed 4.6\% on 88.2\% of unions. Each class receives
equal weight in mIoU. These decompositions describe particular
counterexamples (Section~\ref{sec:matched-groups}).

\subsection{The role of group membership and group size}
For $\Lambda>1$, after normalising away common scale, fixing
$G$ nonempty group shares removes $G-1$ of $n-1$ free directions. In Cityscapes, MUSES and
Foggy Driving this removes 2 of 499, 7 of 106 and 1 of 100.
At two, the median fraction of the unrestricted first-order drop
remaining at fixed shares was \CtxCityFixed{}, \CtxWeatherFixed{}
and \CtxFogFixed{}, respectively. With group-only weights the
fractions were \CtxCityGroup{}, \CtxWeatherGroup{} and
\CtxFogGroup{}. These medians compare separate optimisations.
The fractions need not sum to one.

To separate group membership from the number of free weights,
we repeated both calculations on 199 partitions per panel,
keeping group sizes fixed (Section~\ref{sec:matched-groups}). On Cityscapes and
Foggy Driving every partition reproduced the fixed-share
reversals. The recorded counts of 22 and eight joint cases
matched the respective medians. The identities were less stable.
Only 16 Foggy Driving partitions reproduced the same eight pairs.

On MUSES the recorded groups gave three joint cases, with at
most one more possible. Of 199 reassignments, 158 gave five.
The mean drop attained across the 45 pairs was larger under
the recorded group weights than under any reassignment
(1.208 versus at most 0.955 points), and smaller at fixed shares
(1.739 versus at least 1.906). The bounds on the true mean worst
drops overlap. All 199 controls reversed 9/4 at fixed shares.
Whether the recorded shares prevent this reversal remains open.

\paragraph{Groups based on image content.}
Could organisers protect more leads by grouping observations with
similar class counts? In a retrospective test, fixing the shares of
eight clusters left 0.928, 0.843, 0.771 of the unrestricted first-order drop
on Cityscapes, MUSES and Foggy Driving, respectively (medians
across pairs). The corresponding values were 0.991, 0.955, 0.949 for random
groups of the same sizes and 0.811, 0.604, 0.722 when sorted using each
pair's own influence values. The latter requires knowing the
comparison. Of 146 requests already refuted without quotas,
feasible examples still refuted 131 under clustering and 143
under grouping by rare-class presence. Neither rule met the
criteria for further testing (Section~\ref{sec:strat-study}).

\section{Practical value of certification}\label{sec:practical}
\subsection{Additional guarantees for rankings and required gains}\label{sec:added}

When search finds no counterexample, what does a tighter
bound add? We tested 45 pairs on each of VOC, BDD100K and COCO
and six matched decoder pairs at a twofold cap. Of 705 requests
at 0, 0.25, 0.5, 1 and 2 points, 631 passed at the original weights.

Search refuted 254 claims. Of the remaining 377, the combined
controls proved 342 and pairing proved 370 (Table~\ref{tab:decisions26}).
The 28 additional guarantees span 21 pairs, with 14 guarantees
on seven COCO pairs. They settle 28 of the 35 outstanding claims
(80\%) and account for 4.4\% of all 631 eligible claims.

Each pair contributes one sign and up to four positive margins.
Pairing added 7 of 141 eligible signs (4.96\%) and 21 of 490
eligible positive margins (4.29\%). Among the claims still open
after search and the controls, the corresponding counts were
7 of 9 and 21 of 26. The larger number of margin gains therefore
does not establish a higher success rate for margins. These
requests share models, observations and thresholds.

\begin{table}[tb]
\centering\small
\caption{Twofold guarantees at the five margins. The last four
columns partition eligible claims. The first block groups claims by
panel and the second by requirement. Controls combine all competing
proofs. Pairing proves every control claim plus the additional ones. Section~\ref{sec:contest} gives the individual methods
and budgets.}
\label{tab:decisions26}
\setlength{\tabcolsep}{4pt}
\begin{tabular}{@{}lrrrrr@{}}
\toprule
Panel or requirement & Eligible & Refuted & Controls & Additional & Open\\\midrule
VOC & 215 & 56 & 152 & 5 & 2\\
BDD100K & 212 & 51 & 154 & 5 & 2\\
COCO & 190 & 141 & 33 & 14 & 2\\
Decoder fits & 14 & 6 & 3 & 4 & 1\\\midrule
Sign & 141 & 53 & 79 & 7 & 2\\
Positive margin & 490 & 201 & 263 & 21 & 5\\\midrule
All & 631 & 254 & 342 & 28 & 7\\
\bottomrule
\end{tabular}
\end{table}

\paragraph{How far the guaranteed gain extends.}
A fixed grid can miss differences between bounds. Let $L_C$ and
$L_P$ be the best competing and paired lower bounds. If $L_P>L_C$,
only pairing certifies requirements in $[L_C,L_P)\cap[0,D)$.
Exchange the two methods if $L_C>L_P$.

Within zero to two points, pairing extended the certified range
on 31 pairs, by at least a quarter point on 19. The controls
extended it on two pairs, by less than 0.004 points each.
Over all nonnegative margins the counts were 73 and 11, with
57 ties. Nine control gains concerned the anomalous VOC pipeline
at margins above 59 points. These retrospective ranges show
where decisions can differ, without assuming how often an
organiser requests any particular gain (Section~\ref{sec:contest}).

\begin{table}[tb]
\centering\small
\caption{Strict improvement requirements at a twofold cap.
Lower bounds round down and feasible upper bounds round up
in mIoU points. For a winner take the smallest endpoint across
its nine rivals. For the loss change take the smallest across
the three matched seeds. The last column gives examples
chosen to illustrate where the methods differ.}
\label{tab:policy26}
\setlength{\tabcolsep}{4pt}
\begin{tabular}{@{}lrrrl@{}}
\toprule
Comparison & $L_C$ & $L_P$ & Feasible & Only pairing proves\\\midrule
BDD100K B3 over B2 & 0.71194 & 1.42503 & 1.43833 & One point\\
VOC winner & 1.00322 & 1.26415 & 1.29202 & 1.2 points\\
COCO winner & $-0.57511$ & 0.21883 & 0.27759 & A positive lead\\
Cityscapes loss change & 0.14295 & 0.38631 & 0.38924 & A quarter point\\
\bottomrule
\end{tabular}
\end{table}

On BDD100K the controls establish that SegFormer B3 beats B2.
Their lower bound of 0.71194 leaves a one-point gain open.
Pairing raises it to 1.42503, settling the stronger claim
(Table~\ref{tab:policy26}). The opening guide in supplement
explains how to verify this decision.

\subsection{A quarter-point guarantee across matched training runs}
\label{sec:decoder-fits}

We chose the quarter-point example after examining the results.
The losses, seeds and training schedule were fixed before fitting
(Section~\ref{sec:decoder-extra}).
For each of three seeds we trained two decoders from the same
initialisation on one frozen SegFormer-B0 encoder. Adding a
Lov\'asz-Softmax term \citep{berman2018lovasz} to cross-entropy
improved the original Cityscapes score by 0.89 to 0.94 points.

For the first seed the lead was 0.936 points. The range bound
guaranteed 0.21587 points and separate expansions gave no positive
guarantee. Bounding the difference directly put the worst lead
between 0.448 and 0.451 points. Only pairing established the
quarter-point margin for all three seeds.

\begin{figure}[tb]
\centering
\begin{tikzpicture}[x=1cm,y=1cm,font=\sffamily\fontsize{8}{9.5}\selectfont]
\begin{scope}[shift={(3.05,-.54)},x=21.5cm]
\foreach \x/\t in {0/0,.1/0.10,.2/0.20,.3/0.30,.4/0.40}{
 \draw[black!14] (\x,.05)--(\x,-1.54) node[below,text=black]{\t};
}
\draw[black!70,densely dashed] (.25,.05)--(.25,-1.54);
\node[above] at (.25,.03) {0.25 required};
\foreach \y/\txt/\v/\col in {-.31/Best control/0.14295/black,-.97/Paired bound/0.38631/okBlue}{
 \node[anchor=east] at (0,\y) {\txt};
 \draw[line width=3pt,\col] (0,\y)--(\v,\y);
 \draw[\col,line width=.9pt] (\v,{\y-.10})--(\v,{\y+.10});
 \node[above left,inner sep=2pt,text=\col] at (\v,{\y+.02}) {\v};
}
\draw[okVermillion,line width=.9pt] (.38924,-1.05)--(.38924,-1.30)--(.361,-1.30)
 node[left,text=okVermillion!75!black,fill=white,inner sep=1pt]{Feasible upper bound 0.38924};
\end{scope}
\draw[black!25] (0,-2.72)--(12.45,-2.72);
\node[anchor=west,inner sep=0,font=\sffamily\bfseries\fontsize{8}{9.5}\selectfont] at (0,-3.08)
 {Strict requirement (mIoU points)};
\foreach \x/\v/\txt/\col in {1.39/0.10/Both methods/black,4.67/0.25/Pairing alone/okBlue,7.97/0.388/Open/black,11.05/0.40/Refuted/okVermillion}{
 \node[font=\sffamily\bfseries\small] at (\x,-3.51) {$>\v$};
 \node[text=\col!83!black] at (\x,-3.92) {\txt};
}
\foreach \x in {2.99,6.34,9.54}{\draw[black!20] (\x,-3.31)--(\x,-4.07);}
\end{tikzpicture}
\caption{Changing the loss on Cityscapes. The dashed line marks the
quarter-point requirement. At a twofold cap the
smallest gain across three matched seeds lies in
$[0.38631,0.38924]$ mIoU points. A gain above 0.388 remains open.
One seed admits a gain below 0.40, refuting the claim that all
three clear 0.40. Of these four illustrative thresholds, only
0.25 belongs to the five-margin comparison. \figcode}
\label{fig:decisions}
\end{figure}
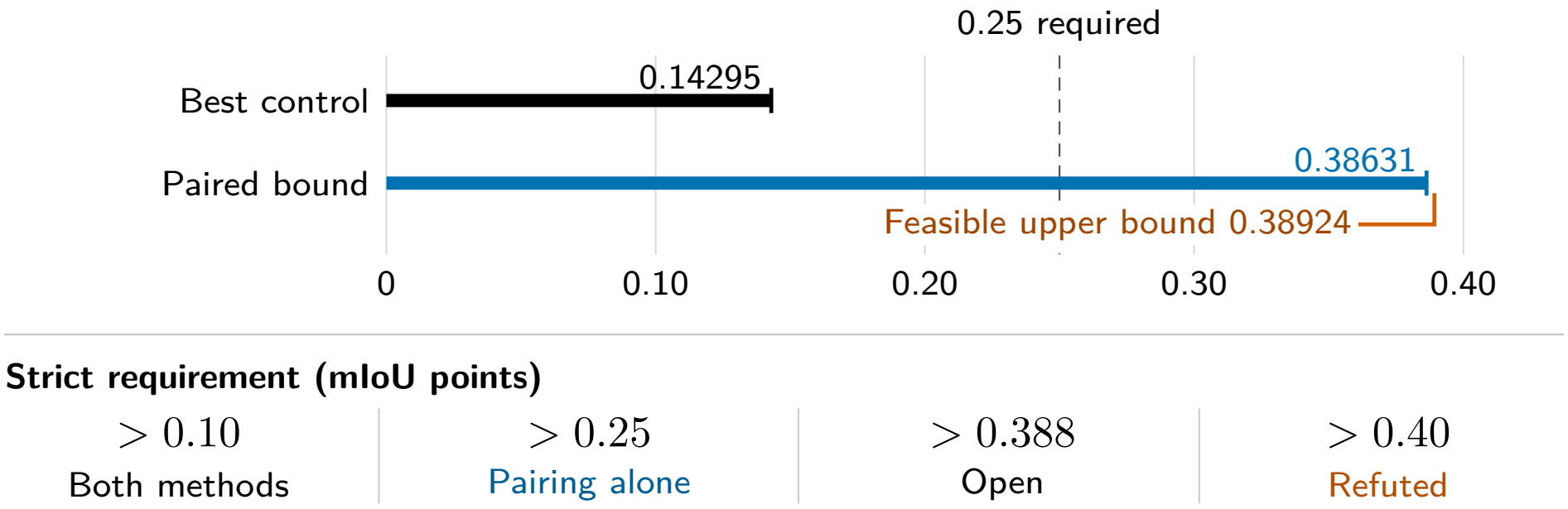

For these same fits, both approaches establish a tenth of a
point. The paired lower bound and the feasible upper bound
leave less than 0.003 points of uncertainty about the smallest
gain (Fig.~\ref{fig:decisions}). A requirement inside
that interval can still remain open.

On MUSES, cross-entropy alone led for all three seeds. Under
twofold reweighting of recordings, pairing proved one lead
survived, a feasible weighting reversed another and the third
remained open. Across both panels, pairing proved seven of 14
eligible claims, including all three proved by the controls.
Six were refuted. Several claims concern the same pair.
These new fits test the proofs on familiar data and cannot
predict which loss will transfer better (Section~\ref{sec:decoder-extra}).

\paragraph{A replacement decision fixed before training.}
We then compared two ways to pool the same loss on five new
Cityscapes fits per method. An organiser gives every frame
one vote and permits up to one extra vote through fractional
membership in a priority subset. This gives exactly the twofold
box. We would switch from per-image to minibatch pooling only
if the gain exceeded 0.10 points for every allowed weighting
on each fit. A tenth of a point is one displayed increment
in the evaluation script. A larger gain rules out a rounded
tie (Section~\ref{sec:choice}).

At equal weights all five gains cleared the threshold, ranging
from 0.245 to 0.659 points. For each fit, Search found weights
under which minibatch pooling lost by at least 0.21 points.
The rule therefore retains per-image pooling. The paired proof
placed each worst difference within 0.014 points of its witness.
The witnesses alone determined the choice. The requirement is
a proposed reporting policy on familiar images.

\subsection{The COCO winner survives twofold reweighting}\label{sec:coco}

In this retrospective comparison, pairing placed EoMT Large's
smallest lead over its nine rivals in $[0.2188,0.2776]$ points.
Linear also predicts a win. A quarter point remains open.
Pairing added 14 guarantees on seven pairs, including five of
the six previously unresolved signs (Section~\ref{sec:stakes-extra}).

Across the 45 pairs, Linear agreed on 43 of the 44 resolved signs.
For MaskFormer Swin Base over Tiny it predicted a worst lead of
$-0.1485$ points. The checked interval is $[0.0147,0.0604]$.
The guarantee changes the sign decision for this pair.
A feasible weighting rules out a quarter-point lead. One sign remains open.
Section~\ref{sec:si-coco} gives the full decision counts and processing details.

\subsection{A first-order screen can miss a required margin}

\begin{table}[tb]
\centering
\caption{Twofold weights. The first block compares Linear with
the audit on \OrigN{} pairs per requirement. The \emph{both decline}
column includes \InitialN{} requests that fail at the original weights.
The second block excludes initial failures and reports false
assurances/missed guarantees. Each sign row tests zero. Each
margins row pools four positive requirements. COCO is separate.}
\label{tab:tau}
\small
\begin{tabular}{@{}rrrrrr@{}}
\toprule
Required & Both & Both & False & Missed & Open\\
points & protect & decline & assurances & guarantees & \\
\midrule
\LinearRows
\bottomrule
\end{tabular}\par\smallskip
\setlength{\tabcolsep}{3.8pt}
\begin{tabular}{@{}lrrrrrrr@{}}
\toprule
Weights & Eligible & Linear & Rescore & Veto & Search & Corners & Open\\
\midrule
\RuleRows
\bottomrule
\end{tabular}
\end{table}

On the original six schemes Linear predicted every resolved sign
correctly. Of \PositiveN{} eligible positive-margin requests,
it agreed with the audit on \AgreedN{}, gave \SolidLoss{} false
assurances and missed \SolidMiss{} guarantees. The audit left
\SolidOpen{} open (Table~\ref{tab:tau}).
On VOC and BDD100K, Linear fell within half a point of
the required lead on 40 eligible requests. It disagreed with
four of the 36 resolved decisions. Within a quarter point the
counts were three disagreements among 19 resolved and three
open. These are retrospective subsets of repeated requests.

\paragraph{Evidence from a short search.}
We compared four alternatives retrospectively. Rescore evaluates
the pooled lead at Linear's weights. Veto requires both estimates
to exceed the margin. Search tries up to \SearchSteps{} weight
vectors. Corners tries every endpoint combination for small groups.
Rescoring corrected both grouped false assurances but introduced
\VLoss{} on the original individual panels at positive margins.
Veto removed the false assurances while retaining \VetoMiss{}
missed guarantees. Search agreed on every resolved request,
including COCO. A feasible score is always at least the true
minimum, so Rescore, Search and Corners cannot miss a guarantee.
Their false assurances measure what a search can overlook.
Section~\ref{sec:controls} describes these checks and simple gap cutoffs.

\paragraph{A missed guarantee for the winner.}
On VOC the certified interval for the smallest lead of Swin-L over
all nine rivals is $\VocWinnerInterval$ points. Swin-S determines both
endpoints. This changes the answer at a one-point requirement
(Linear predicts 0.893 points). This is the only winner decision that differs from Linear
across the six schemes and five requirements at two. The earlier
affine and classwise method also proves this margin (Section~\ref{sec:stakes-extra}).
Removing VOC model 9 preserves the winner interval, all eleven
VOC reversals and all \CtxGains{} gains from centring without
retuning (Section~\ref{sec:computations}). Restricting evaluation
to the six semantic models
removes both Swin-L and Swin-S. DeepLabV3 ResNet-101 then wins,
and its first loss is between 1.57367 and 1.57376.
The example concerns complete prediction pipelines, including
the decoder.

Both false assurances concern grouped MUSES. For example,
a predicted lead of 0.561 points falls to 0.441 under an
admissible weighting, refuting a half-point requirement.
Neither failure changes the sign (Sections~\ref{sec:si-groups} and \ref{sec:controls}).

\subsection{Accuracy of the estimated reversal thresholds}\label{sec:radii}

For all 21 individual-weight reversals through two on VOC and
BDD100K, threshold brackets are at most 0.0061 wide in weight
ratio. Five linear thresholds are too high and sixteen too low.
In eleven cases both endpoints are within 0.01 of the estimate.
The largest established overstatement is about 0.0115.

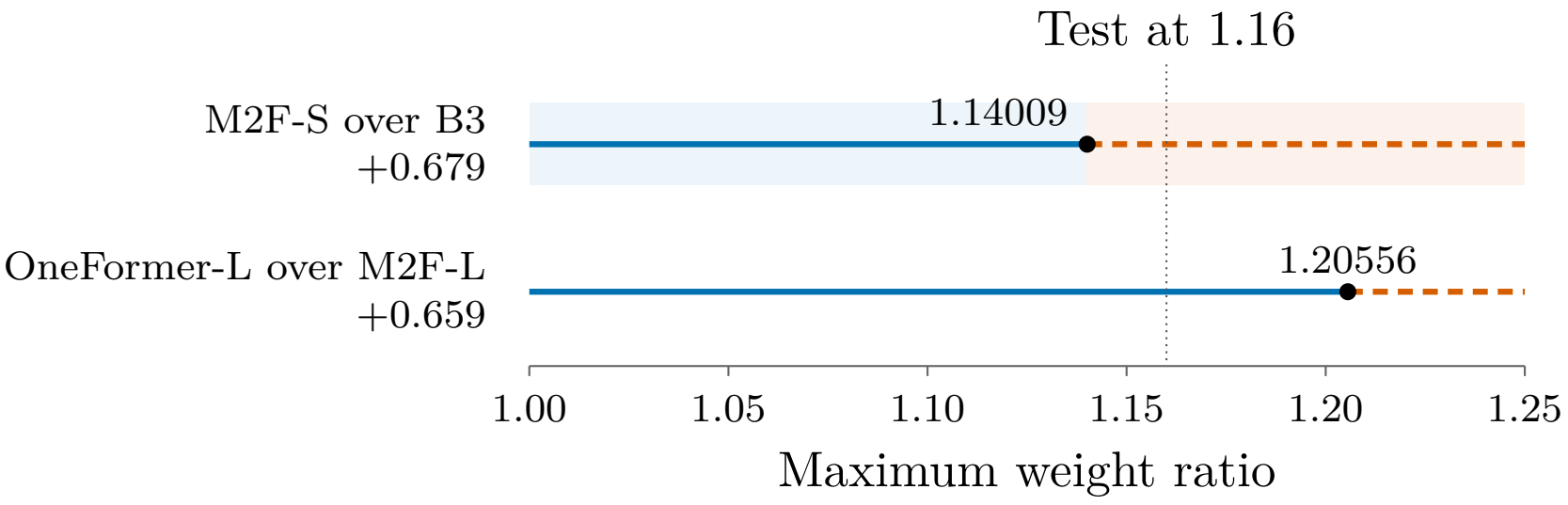
\begin{figure}[tb]
\centering
\begin{tikzpicture}[x=28cm,y=0.78cm,font=\small]
\fill[okBlue!7] (0,-0.37) rectangle (0.14,0.37);
\fill[okVermillion!8] (0.14,-0.37) rectangle (0.25,0.37);
\foreach \y/\r in {0/0.1400924,-1.33/0.2055574}{
 \draw[okBlue,very thick] (0,\y)--(\r,\y);
 \draw[okVermillion,very thick,densely dashed] (\r,\y)--(.25,\y);
 \fill (\r,\y) circle[radius=1.7pt];
}
\draw[black!65,densely dotted] (.16,.72)--(.16,-1.95);
\node[above] at (.16,.72){Test at $1.16$};
\node[anchor=east,align=right,font=\fontsize{8}{9.5}\selectfont] at (-.006,0){M2F-S over B3\\$+0.679$};
\node[anchor=east,align=right,font=\fontsize{8}{9.5}\selectfont] at (-.006,-1.33){OneFormer-L over M2F-L\\$+0.659$};
\node[above left,font=\fontsize{8}{9.5}\selectfont] at (.140092,0){1.14009};
\node[above,font=\fontsize{8}{9.5}\selectfont] at (.205557,-1.33){1.20556};
\draw[black!60] (0,-2)--(.25,-2);
\foreach \r/\t in {0/1.00,.05/1.05,.1/1.10,.15/1.15,.2/1.20,.25/1.25}
 \draw[black!60] (\r,-2)--(\r,-2.09)node[below,text=black,font=\fontsize{8}{9.5}\selectfont]{\t};
\node[below] at (.125,-2.6){Maximum weight ratio};
\end{tikzpicture}
\caption{Two BDD100K comparisons. The solid segment denotes a guaranteed
win and the dashed segment a feasible strict reversal. The dots cover
intervals narrower than $10^{-6}$ in weight ratio. M2F abbreviates
Mask2Former and B3 denotes SegFormer B3. The two original leads are
in mIoU points. \figcode}\label{fig:opening}
\end{figure}

On VOC the threshold of DeepLabV3 MobileNetV3 over FCN ResNet-50
lies in $(1.494791,1.494797]$, while Linear gives 1.50627.
At 1.50 a feasible lead is $-0.025668$ points. Both are semantic checkpoints. In the opposite direction
on BDD100K, Linear puts the threshold of SegFormer B3 against
Mask2Former Swin-T at 1.7384. A certified lead above 0.2098
points survives at 1.75.

A different contrast on BDD100K shows why the original gap can
mislead (Fig.~\ref{fig:opening}). At 1.16 the larger of two leads
can reverse and the smaller is protected. Linear predicts both
signs correctly. For the Swin-S reversal the witness upweights
3,856 images. Bus, rider and truck together account for about
0.286 points of its 0.769-point loss. Section~\ref{sec:si-groups} gives the
attribution calculation for these weights.

Across all six schemes, the verified endpoints establish five
overestimates and ten underestimates of at least 0.05 in weight
ratio. All five overestimates concern groups. For 201 of 270
comparisons, even the direction of the error remains unresolved.
Section~\ref{sec:si-wide} reports the search through five and the effect of
the normalisation choice.

\subsection{Computational cost and selective certification}\label{sec:cost}
The combined controls draw on proofs with different budgets.
Under equal time limits, the linear relaxation proved 180 claims
at the root and 198 after branching, against 370 for pairing.
Earlier controls already covered 144 of the 172 differences.
On COCO, branching reduced the median gap to a feasible score
from 4.98 to 4.84 points. Pairing gave 0.048 points. The root
was cheaper (Section~\ref{sec:contest}).

The range bound permits separate worst values for each coordinate.
Separate expansions bound each model's remainder before subtraction.
Pairing subtracts first, preserving cancellation. On VOC and
BDD100K, the range bound and separate expansions together proved
295 of \MatchedEligible{} claims. Pairing retained these and proved
\Pwin{} in total. With earlier proofs the controls reached 306,
leaving nine additional margins and one sign. Excluding VOC 9
removes 45 guarantees from both sides and preserves all ten gains.

Trying the range bound first would retain all \Pwin{} proofs
while requiring paired fits on just \StakesRangePending{} pairs.
The measured components sum to \StakesStageTime{} seconds,
compared with \StakesDirectTime{} for direct fitting after Search.
These are retrospective sums (Section~\ref{sec:stakes-extra}).

In a separate comparison, all 90 tightened SCIP runs on VOC and
BDD100K timed out. At 60 seconds the median gap to a checked
score was 2.799 points. The 46 positive dual estimates were
numerical, whereas all 21 losses had verified witnesses. Median
certificate widths were $\VocWidth$ and $\BddWidth$ respectively.
Budgets and hardware differed (Sections~\ref{sec:si-wide} and \ref{sec:controls}).

For three or eight groups, subdivision protected 82 of 90 pairs
through five and bracketed the other eight thresholds to less
than $\GroupWidthLimit$ in ratio. At two, the refinement
\eqref{eq:pairedsec} raised the count reaching 0.0001 points
within 240,000 boxes from 86 to 90. It used fewer boxes in
every case, reducing the MUSES median from 33,540 to 262.
Starts, tolerances and branching matched. The refinement
followed inspection of difficult cases (Section~\ref{sec:si-groups}).

\section{Reusing and refining guarantees}\label{sec:computations}

For 21 VOC and BDD100K reversals we chose three ratios relative
to the smallest witnessed loss factor $U\le2$. Two lay 50\%
and 95\% of the way to $U$ from one. The third lay $1/1024$
below $U$ (Section~\ref{sec:si-check}). A fit at $U$ matched the \ReuseWins{}
wins of separate fits in \ReuseN{} trials. Both left \ReuseOpen{}
open. This diagnostic assumes that $U$ is already available.

Starting instead from the quadratic at two, Theorem~\ref{thm:ceiling}
excluded every admissible translation and common scaling in the
fixed family on \Excluded{} requests. Fresh fits proved
\Rescued{} of them. On VOC 6/1 at a ratio near 1.49382,
the family's best bound cannot exceed $-0.2006$ points while a
fresh fit proves more than 0.0047. Changing the anchor, diagonal
or scales leaves this family (Section~\ref{sec:controls}).
For 186 positive-margin requests selected by witness availability,
refitting at the witnessed factor reduced median bracket width
from 0.0980 to $2^{-20}$, with the largest still 0.458.

\paragraph{Repeated queries at fixed ratios.}
On VOC and BDD100K, 1,348 requests met the required margin
at the original weights. Carrying the 247 twofold guarantees
to four ratios gave 988 proofs. A stronger comparison uses
only the original lead and the twofold lower bound. Taking the
better of the carried bound and the transfer in Eq.~(S1)
gave 1,009 proofs (Section~\ref{sec:controls}). Centring the stored
quadratic retained all of them and added 71, reaching 1,080.

How much does placement matter after retuning the translation
in Theorem~\ref{thm:ceiling}? With one face fixed, retuning
proved 1,084 claims, including every win from stored centring.
Retuning with centring added three, reaching 1,087. Fresh fits
proved 1,097. The value of centring depends on which parts of
the stored fit can change.

For all ratios together, stored centring, retuned centring and
fresh fits cost about 668, 705 and 1,159 seconds by summing
measured components (Section~\ref{sec:controls}). Fresh fits were cheaper for the
first query. Across the full grid, the ceiling ruled out any proof
in the stored family for 12 requests without a refutation.
Fresh fits settled 8 of these. This identifies cases where
recomputing the quadratic matters even after tuning its placement.

\paragraph{One additional guarantee at fixed shares.}

Of 586 fixed-share requests, six remained open with the original
chord bounds (Section~\ref{sec:groups}). We retuned their
translations at two, keeping the same quadratics.
For MUSES 10/9 the original lower bound was 0.98698 points.
Fitting the translation without group constraints and then
imposing them on the linear step still left the one-point
claim open. Fitting with the constraints raised the bound to
1.01459. Even the best translation of this chord family falls
short for the other five requests (Corollary~\ref{cor:restricted}).
This leaves 437 protected, 144 refuted and five open among 586.
The true protected count lies between 437 and 442.

The ceiling concerns the straight lines joining coordinate
endpoints. With shares fixed, some weights can lie between those
endpoints even at a vertex. We therefore minimised the concave
polynomial itself at each reconstructed translation (Section~\ref{sec:restricted-extra}).
All six lower bounds exceeded their chord ceilings. The largest
increase over the fitted chord was 0.00613 points. No further
decision changed. Other translations of the polynomial remain
untested by this check.

On three MUSES pairs the new lower bound at fixed shares
exceeds a score attained without restrictions. This proves increases
of at least 0.109, 0.016 and 0.011 points on 9/4, 10/6 and 10/9,
respectively (Section~\ref{sec:restricted-extra}). For 10/9 we still cannot tell
whether removing the constraint would erase the one-point margin.

\section{Discussion and practical recommendations}\label{sec:limits}

\subsection{What a quota protects}

For Foggy Driving, every permitted change in the two group
weights preserves the one-point improvement. Yet the lead can
fall to about \FrontFogWitness{} points while the dense-fog
share stays at $21/101$ (Fig.~\ref{fig:pooled}). Fixing that
share leaves each class union free to change. Four classes
account for almost half of the drop at the illustrated weights
(Section~\ref{sec:severity}). This explains how that counterexample
works. An actual change in weather might affect other classes.

On Cityscapes and Foggy Driving, randomly formed groups of the
same sizes usually leave similar freedom to reweight observations.
On MUSES, membership matters for the attained drops, although the
bounds on the true means overlap. Grouping by label content still
allowed most losses. Grouping by each pair's influence requires
the outcomes in advance. An organiser therefore has little basis
here for adopting a common set of quotas as a safeguard.

\subsection{When a proof affects model selection}

On the original grid including COCO, Search
found all \LossN{} losses among \GridN{} eligible requests.
It supplied candidates to the audit, so agreement is partly
by design. Proofs confirmed \WinN{} of its \PendingN{} other
predictions, leaving \OpenN{} open. Search is within 0.10 points
of the minimum on at least 286 of 315 pairs. On 12 pairs a
better feasible value changes its prediction for some margin
outside the grid (Section~\ref{sec:controls}).

In the five-seed pooling experiment, a counterexample sufficed
to rule out switching. A tighter proof only narrowed the loss.
In the three-seed comparison, approving a new loss required
evidence that \emph{every} weighting preserved the improvement.
There the choice of proof mattered at a quarter point.

\begin{table}[tb]
\centering\small
\caption{An evaluation procedure for a fixed benchmark. Specify the
unit, the allowed changes and the required gain before the audit.
Only the third and fourth rows can establish a guarantee over
all allowed weights.}\label{tab:practice}
\begin{tabularx}{\linewidth}{@{}L{3.6cm}X@{}}
\toprule
Objective & Action and interpretation\\\midrule
Describe the lead & Report pooled mIoU, the gain and the unit. Give a paired interval if the sampling assumptions hold.\\[2pt]
Check for failure & Search for shared weights. Recompute the scores. A lead at or below the requirement refutes the claim.\\[2pt]
Establish a gain & Subdivide for a few groups. For many units, try the range bound before pairing. Require a lower bound strictly above the margin.\\[2pt]
Answer further queries & Reuse or retune. If the ceiling rules out a needed proof, fit a fresh quadratic. Report open cases.\\[2pt]
Assess transfer & Evaluate on independent data from the intended setting.\\
\bottomrule
\end{tabularx}
\end{table}

Table~\ref{tab:practice} gives a stopping rule. On VOC and BDD100K,
trying the range bound first would save 45 of 69 fits. For repeated
queries, retuning at a fixed face matched or exceeded the decisions
from centring the stored profile.

\subsection{Sampling variation and scope of the evidence}

A common cap has different effects in bootstrap standard deviations
as panel size and influence patterns change. Reversal fractions
therefore have no common sampling scale across panels. On the four complete
panels, \BootCross{} of \BootN{}
original-lead intervals included zero. All occurred among the
\RevN{} reversals at two. A panel-specific rule based on interval
width predicted all \Resolved{} resolved signs under pair omission.
Using the median drop in bootstrap standard deviations gave
\DirectOut{} omission errors. This differs from fitting the
separating cutoff on $D/\hat\sigma$ retrospectively (Section~\ref{sec:controls}).
The Cityscapes winner's \CityGap-point lead had a
central 95\% range of $[\CityLow,\CityHigh]$. This gives no
confidence level for a selected winner or threshold.
In an earlier study
a one-sided sample adjustment exceeded its population approximation
in 7.67\% of VOC and 10.32\% of BDD100K attempts against a 2.5\%
target (Section~\ref{sec:si-history}). Independent panels are needed to learn
how often certification changes a decision elsewhere.

We evaluated multiple margins on shared observations and developed
the bounds on familiar panels. One Foggy Driving contrast sufficed
for the prospective check. Its recurrence establishes existence
under the stated conditions, leaving the frequency of such cases
on independent panels uncertain. The time-limited solver comparison
also leaves room for other relaxations and longer searches.

\section{Conclusion}

A ranking can survive a change in benchmark composition while
the improvement falls below the gain required for replacement.
At a twofold cap, fixing group proportions still allowed 39 of
40 demonstrated reversals. The remaining case is open.

At the same cap, pairing certified 28 additional claims across
21 pairs among 631 eligible claims. The relative gains for signs
and positive margins were similar. For the three Cityscapes fits,
the choice of proof mattered at a quarter point. For the separate
five-seed policy, a counterexample sufficed. These findings show
when a proof can change a benchmark decision. How often it will
do so on other benchmarks remains unknown.

Report the required gain, unit, weight cap and group restrictions
alongside the original lead. Give the verified range of the
smallest lead and, for unrestricted weights, the first loss
threshold or its bracket. Where appropriate, express the drop
in bootstrap standard deviations to compare caps across panels.
Distinguish guarantees from counterexamples and open cases.

\bmhead{Supplementary material}
Supplementary proofs, dataset and model specifications, numerical
checks and sensitivity analyses for the benchmark comparisons.

\bmhead{Software archive}
Verification code, aggregate records and a complete synthetic example
with 128 units.

\section*{Statements and Declarations}

\bmhead{Funding}
This research did not receive any specific grant from funding agencies in
the public, commercial, or not-for-profit sectors.

\bmhead{Competing interests}
The authors have no relevant financial or non-financial interests to
disclose.

\bmhead{Ethics approval and consent to participate}
We used existing benchmark data, public checkpoints and newly fitted
decoders. We collected no new participant or animal data.

\bmhead{Consent for publication}
Not applicable.

\bmhead{Data availability}
The \href{https://github.com/cuongisme04/pooled-iou-margins/releases/tag/v1.0.0}{earlier software and aggregate release (v1.0.0)}
covers previous analyses. The supplement gives the results and
identifies the inputs in Sections~\ref{sec:si-data}, \ref{sec:si-coco} and \ref{sec:fog}.
Obtain images, labels and checkpoints from the original providers
under their terms. Foggy Driving permits non-commercial research
with attribution and prohibits redistribution. Replaying a benchmark
proof requires regenerating the ordered counts from authorised inputs.

\bmhead{Code availability}
The \href{https://github.com/cuongisme04/pooled-iou-margins/releases/tag/v2.0.0}{software and results archive (v2.0.0)}
provides verification code, aggregate endpoints,
pooled Cityscapes totals and a synthetic proof. See \texttt{VERIFY.md}
for the scope of each check. We exclude per-observation counts, model
parameters, individual weights and partition records that could reveal
a single observation.

\pdfbookmark[1]{Author contributions and AI disclosure}{authorroles}
\bmhead{Author contributions}
Trong Cuong Tran: conceptualization, data curation, formal analysis,
investigation, methodology, project administration, software, validation,
visualization, writing of the original draft, and review and editing. Binh Minh Tran:
investigation, methodology, resources, visualization, and review and
editing.

\bmhead{AI use declaration}
The authors used Claude (Anthropic) and GPT models through Codex
(OpenAI) to propose and revise text, restructure the manuscript for
clarity and academic presentation, and critically assess drafts.
GPT via Codex assisted with the \LaTeX{} code for the diagrams and
plots of the reported results. Section~\ref{sec:design} describes
research uses. The authors take full responsibility for the accuracy,
originality and integrity of the work.

\clearpage
\phantomsection
\addcontentsline{toc}{part}{Supplementary material}
\begin{center}
{\Large\bfseries Supplementary material\par}
\vspace{4pt}
{\large Certifying Segmentation Performance Gains Under Benchmark Reweighting\par}
\end{center}
\setcounter{section}{0}
\renewcommand{\thesection}{S\arabic{section}}
\renewcommand{\theHsection}{S.\arabic{section}}
\setcounter{table}{0}
\renewcommand{\thetable}{S\arabic{table}}
\renewcommand{\theHtable}{S.\arabic{table}}
\setcounter{figure}{0}
\renewcommand{\thefigure}{S\arabic{figure}}
\renewcommand{\theHfigure}{S.\arabic{figure}}
\setcounter{equation}{0}
\renewcommand{\theequation}{S\arabic{equation}}
\renewcommand{\theHequation}{S.\arabic{equation}}
\setcounter{footnote}{0}
\setcounter{subsection}{0}
\setcounter{subsubsection}{0}
\noindent\textbf{Guide to the evidence.}
For the decision examples in the article, see
\hyperref[tab:policy26]{Table~7} and \hyperref[fig:decisions]{Fig.~3}. For the opening
example, see Sections~\ref{sec:fog} and~\ref{sec:stakes-extra}.
For the comparison of 631 claims, start with
Section~\ref{sec:contest}. The separate five-seed decision is in
Section~\ref{sec:choice}.
\begin{center}
\footnotesize
\begin{tabularx}{\linewidth}{@{}lXr@{}}
\toprule
Section & Evidence & Page\\ \midrule
\ref{sec:si-why} & First derivatives, count constructions and integer recovery. & \pageref{sec:si-why}\\
\ref{sec:si-check} & Certificate construction, inversion, rounding and verification. & \pageref{sec:si-check}\\
\ref{sec:si-data} & Model numbers, inputs and processing choices. & \pageref{sec:si-data}\\
\ref{sec:si-panels} & Primary decisions, threshold proofs and resampling intervals. & \pageref{sec:si-panels}\\
\ref{sec:si-groups} & Cityscapes and MUSES under three weight restrictions. & \pageref{sec:si-groups}\\
\ref{sec:si-wide} & Wider search, solver comparisons and remaining uncertainty. & \pageref{sec:si-wide}\\
\ref{sec:si-history} & Earlier statistical experiment and limits of inference. & \pageref{sec:si-history}\\
\ref{sec:si-coco} & COCO results, remaining signs and larger matrix checks. & \pageref{sec:si-coco}\\
\ref{sec:controls} & Search accuracy, matched bounds and repeated queries. & \pageref{sec:controls}\\
\ref{sec:rescore} & Single-evaluation bound and separate VOC replication. & \pageref{sec:rescore}\\
\ref{sec:fog} & Prospective Foggy Driving check. & \pageref{sec:fog}\\
\ref{sec:matched-groups} & Matched reassignments and the Cityscapes replay. & \pageref{sec:matched-groups}\\
\ref{sec:strat-study} & Observable strata, matched controls and search limits. & \pageref{sec:strat-study}\\
\ref{sec:stakes-extra} & Combined controls, COCO transfer, costs and sizes of losses. & \pageref{sec:stakes-extra}\\
\ref{sec:restricted-extra} & Translation at fixed shares and the six open cases. & \pageref{sec:restricted-extra}\\
\ref{sec:decoder-extra} & Matched decoder fits and margin checks. & \pageref{sec:decoder-extra}\\
\ref{sec:contest} & Proofs, branching and continuous margin ranges on 141 pairs. & \pageref{sec:contest}\\
\ref{sec:choice} & A separate decision across five matched fits, with direction fixed. & \pageref{sec:choice}\\
\bottomrule
\end{tabularx}
\end{center}

\noindent\textbf{Comparison sets and denominators.}
Except in Section~\ref{sec:choice}, the first model is the
original leader. A request specifies the pair, weighting scheme,
cap and required margin. Rows overlap. The first two rows separate
the primary analysis from the full four-panel grid at two.
\begin{center}
\footnotesize
\begin{tabularx}{\linewidth}{@{}Xrrr@{}}
\toprule
Comparison set & Pairs & Requests & Eligible\\\midrule
Primary individual comparison, excluding VOC 9 & 171 & 855 & 765\\
Four panels, individual units & 180 & 900 & 810\\
Two additional group schemes & 90 & 450 & 383\\
Six schemes, positive margins only & 270 & 1,080 & 923\\
COCO & 45 & 225 & 190\\
All seven schemes, all five margins & 315 & 1,575 & 1,383\\\midrule
VOC and BDD100K, matched twofold proofs & 90 & 450 & 427\\
Known reversals, three inner ratios & 21 & 63 & 63\\
VOC and BDD100K, four fixed caps and four positive margins & 90 & 1,440 & 1,348\\
Foggy Driving, per scheme and cap & 45 & 225 & 203\\
Three grouped panels at two, per scheme & 135 & 675 & 586\\
Matched decoder fits, three seeds on two panels & 6 & 30 & 14\\
Combined proof comparison (Section~\ref{sec:contest}) & 141 & 705 & 631\\
\bottomrule
\end{tabularx}
\end{center}
Eligibility requires $D>\tau$. The last row combines VOC,
BDD100K, COCO and the six decoder pairs. The five subsequent
pooling comparisons use one requirement and a fixed direction.

\medskip
\noindent\textbf{Reading the tables.}
For a required gain $\tau$ and an enclosure $[L,H]$ of the
smallest lead, $L>\tau$ proves the claim. An attained $H\le\tau$
refutes it. Otherwise it remains open. A bracket $(\ell,u]$
uses weight ratios instead of points. The gain holds at $\ell$
and can fail at $u$.

\medskip
\noindent\textbf{Verifying the main examples.}
Use Python 3.11 from the extracted verification archive (v2.0.0).
The commands below use the packaged records. For input formats,
checkpoint details and the limits of each check, see
\texttt{VERIFY.md} and Section~\ref{sec:si-data}.

\smallskip
\noindent\textit{Which decisions change?}
Run \texttt{python3 -IB study/recount28.py}. The saved endpoints
give seven additional signs and 21 additional positive margins
(Section~\ref{sec:contest}). On BDD100K 4/3, the best competing
lower bound is 0.71194 points. Pairing gives 1.42503, above the
one-point requirement. The same check recovers 1,009 proofs by
scalar transfer and 1,080 by stored centring
(Section~\ref{sec:controls}). It checks the decisions given the
bounds. It cannot establish those bounds from predictions.

\smallskip
\noindent\textit{What needs the original counts?}
With authorised BDD100K intersections and unions for B3 and B2,
\texttt{study/compare43.py} fits and checks the paired and separate
bounds. The threshold replay for 10/9 uses different models.
For Cityscapes 4/3, \texttt{python3 -IB study/city23.py} verifies
a city-only lead above half a point and a negative weighted lead
from aggregate records. Linking the latter to individual frames
requires the authorised counts and city codes
(Section~\ref{sec:matched-groups}).

\smallskip
\noindent\textit{How can the proof itself be checked?}
Run \texttt{python3 -IB replay/check.py} to verify a complete
128-unit certificate using synthetic counts. Sections~\ref{sec:replay-demo}
and~\ref{sec:paired-demo} give the worked calculations.

\section{Independent checks of the motivating examples}\label{sec:si-why}

\subsection{Transfer of a margin interval to a nearby factor}

Write $x=(\Lambda-1)/(\Lambda+1)$ and
$M(x)=B_{(1+x)/(1-x)}$. By scaling the box, all admissible
scores can be obtained with $w_i=1+x z_i$, $|z_i|\le1$. Fix a
model, class and direction $z$. Under the probability mass
$u_i/\sum_j u_j$ let $Y_i=t_i/u_i$, taking zero when $u_i=0$.
The latter units have zero mass. Put $b=E z$ and
$c=\operatorname{Cov}(z,Y)$. Then
\[
 R(x)=R(0)+\frac{x c}{1+x b}.
\]
Its numerator after normalising by the original union is
$E Y+xE(zY)$ and its denominator is $1+xb$. For $0<s,t<1$
the signed difference from the secant extrapolated to $t$ is
\[
 R(t)-R(0)-\frac{t}{s}\{R(s)-R(0)\}
   =\frac{t(s-t)bc}{(1+tb)(1+sb)}.
\]
As $Y\in[0,1]$, we have $|c|\le E[(z-b)_+]$.
The chord through $-1,1$ of the convex function $(z-b)_+$
lies above it, giving $E[(z-b)_+]\le (1-b^2)/2$.
Maximising $|b|(1-b^2)/2$ gives $1/(3\sqrt3)$. After averaging
over classes and subtracting models in points, the bound becomes
\begin{equation}\label{eq:si-transfer}
 \left|M(t)-D-\frac{t}{s}\{M(s)-D\}\right|
 \le \frac{200t|t-s|}{3\sqrt3(1-t)(1-s)} .
\end{equation}
This last step uses a uniform bound in $z$ and $t/s>0$.
For functions $h,k$ with $|h(z)-k(z)|\le e$ on the same
domain, their infima differ by at most $e$. The minimising
directions at $s$ and $t$ need not coincide.

\paragraph{Applying the check.}
Use $s=1/21$ and $t=2/27$, corresponding to factors 1.10 and
1.16. The multiplier is $14/9$ and the remainder is below 0.086
points. On BDD100K the starting intervals at 1.10 for 8/4 and
10/9 were $[0.161516,0.185058]$ and $[0.308845,0.323378]$.
The original leads are 0.67943030 and 0.65882234 to eight
decimal places. With unrounded values and a 0.086 allowance,
\eqref{eq:si-transfer} gives an upper bound below $-0.0035$
for 8/4 and a lower bound above $0.0284$ for 10/9 at 1.16.
Thus both signs can be checked without the new quadratic profile.

For an explicit feasible change, use the saved integer weights
$w$ at 1.10 and let $a=\min_i w_i$. The vector $8w-3a\ones$
has minimum $5a$ and maximum at most $5.8a$. Direct pooling gives
$-0.08913882$ for 8/4 and $0.13628410$ for 10/9. A positive
witness for 10/9 would be insufficient by itself. The transferred
lower bound supplies the missing inequality. The independent
quadratic procedure uses its own anchor, which explains the
directly computed intervals $[-0.089378,-0.089377]$ and
$[0.136093,0.136094]$ points at 1.16.

\subsection{A reproducible two-image check}

For a binary image with 60 pixels per class and correct counts
$(r,s)$, the unions are $(120-s,120-r)$. Construct two arrays
in unit, model, class order. The first binary comparison has the following intersections and unions.
\begin{center}
\small
\begin{tabular}{@{}lrrrr@{}}
\toprule
Unit & $t_A$ & $u_A$ & $t_B$ & $u_B$\\ \midrule
1 & $(30,30)$ & $(90,90)$ & $(17,17)$ & $(103,103)$\\
2 & $(30,30)$ & $(90,90)$ & $(36,36)$ & $(84,84)$\\
\bottomrule
\end{tabular}
\end{center}
For the other comparison replace the first two model columns by
$(60,0),(120,60)$ on image 1 and $(0,60),(60,120)$ on image 2.
Each original lead is $2800/561$ points. Both gradients give the
same linearised minimum at two, $67600/104907$ points. The
analytical minima are $400/813$ and $-185/542$. The standalone
checker returned the outward intervals $[0.49200491,0.49200493]$
and $[-0.341418,-0.341328]$. Thus it distinguishes the cases
on which the linear information agrees.

To reproduce this check in the supplied code directory run
\begin{quote}\small\ttfamily
python3 -IB audit.py demo example-output
\end{quote}
The output location must be new. The two subdirectories contain
candidate proofs and exact fractions in the report. The verifier
tests containment of the analytical values. Floating proposals
on another machine may differ. Section~\ref{sec:si-check} gives
the corresponding procedure for authorised arrays.

\subsection{When class gradients recover the missing counts}\label{sec:si-int}

The three-class construction in the article is reproducible with
{\small\texttt{python3 -IB check\_example.py}}. The program constructs both
confusion matrices for each image, compares all pooled cells and
class gradients, and obtains each threshold by cross-multiplying
the first class ratio. The two minima at factor two for $h=18$ are
$-1600/7533$ and $800/9207$ points.

In a separate retrospective check we asked whether the omitted
union shares could be recovered on our image panels. For a single
model and class, suppose the exact pooled totals $T,U$, the
gradient of $R$ at equal weights, and an upper bound $M$ on the
number of labelled pixels in each image are available. Write
$T/U=a/b$ in lowest terms. The integer
\[
 e_i=bU\,\partial_i R(\ones)=bt_i-au_i
\]
is then known. If every $e_i$ vanishes, the ratio is constant.
Otherwise $0<a<b$ and
\[
 u_i\equiv -a^{-1}e_i\pmod b,\qquad
 \max\{0,-e_i/a,e_i/(b-a)\}\le u_i\le M.
\]
In particular $b>M$ ensures uniqueness. More generally, if the
admissible counts are $m_i+bj_i$ with $0\le j_i\le c_i$, then
$\sum_i j_i=(U-\sum_i m_i)/b$. Subtracting the other coordinates'
ranges from this total and intersecting with $[0,c_i]$ tightens
each range. A unique $u_i$ fixes $t_i=(e_i+au_i)/b$.

With $M=10^6$, this calculation recovered 190 of the 193
nonconstant model--class ratios on VOC and all 190 on BDD100K.
For the remaining cases, let $N_i$ be the known number of labelled
pixels in image $i$. Each pixel has one true and one predicted
label, giving $\sum_k(t_{ik}+u_{ik})=2N_i$ for each model.
We used $N_i$ as the cap and alternated tightening from this
identity and the class totals, rounding inward to each admissible
progression. All 193 nonconstant VOC ratios were then recovered.
We checked the resulting counts against the original arrays.
These checks use exact gradients for every class and model aligned
by image. The single gradient of the overall lead used by Linear
contains less information.

\section{Certificate construction and independent replay}\label{sec:si-check}

\subsection{Input, sign and feasible endpoints}

Take intersections and unions of shape $n\times2\times K$, with
the original leader first. Require integer counts with $0\le T\le U$
and a strictly positive column sum for every union. Reject an
original tie. Swap the input columns before running if the second
model leads. For
positive integer weights $q$, compute each ratio by integer dot
products and divide as fractions. For a query $A=a/b$ in lowest
terms, the proposed vertices use integer values $b,a$.
Homogeneity makes division by $b$ unnecessary when evaluating the
score. The verifier checks $\min q>0$ and $b\max q\le a\min q$.
An anchor for the proof also satisfies $b\le q_i\le a$ and uses
$v=q/b$. The code checks that the fastest integer dot products
fit in signed 64 bits. The independent reader uses Python integers.

For each trial point the proposal evaluates
\[
 \partial_i F(w)=\frac{100}{K}\sum_{j,k}(-1)^j
 \frac{T_{ijk}-R_{jk}(w)U_{ijk}}{U_{\cdot jk}^\top w}.
\]
At numerical zero it selects the smaller weight. It keeps the
first lowest value over the twelve evaluated points, including
the unit start. A later point may increase the objective or
repeat a previous vertex. Checking the selected vertex as a
fraction removes any dependence of validity on that comparison.

\paragraph{Linear comparison.}
The gradient for this comparator is calculated at one with
integer arithmetic. A common multiple of the squared pooled
unions clears all ratio derivatives. With $p_i$ as in the
article, solve $\min_w\sum_iw_i(p_i-r)=0$ for the minimum
normalised linear score. Start at the current weighted
average and put the larger weight on $p_i<r$. Recompute the
weighted average and stop when the minimum residual is zero.
Every nonzero step strictly lowers the average, and there are
finitely many vertices \citep{dinkelbach1967nonlinear}.
For the threshold itself only the residual at zero is needed.

\subsection{Proposing the quadratic}

This subsection records how an efficient candidate was obtained.
The guarantee in the next subsection can be checked without
these updates. Let $r=1,\ldots,2K$ index the two products per
class in the paired identity. Write the two vectors in product
$r$ as $h_r,l_r$, its ceiling as $G_r$, and $s_r=\sqrt{G_r}/2$.
We use $W_{r,:}=s_r(\sqrt{t_r}h_r+l_r/\sqrt{t_r})^\top$.
Here $g$ denotes the paired residual sum $a_\Sigma$ from the article before conversion to points,
and $z$ is the displacement from the anchor. Put
$L_i=1-v_i$, $H_i=A-v_i$, $a_i=H_i-L_i$, $m_i=(H_i+L_i)/2$.

The initial translation is $y=0$, the auxiliary matrix is
$M=10^{-5}I$ and
$\lambda_i=\max(|g_i|,10^{-13},10^{-3}n^{-1}\sum_j|g_j|)$.
For each row initialise
\[
 t_r=\sqrt{\frac{\sum_i l_{ri}^2/\lambda_i+10^{-20}}
                 {\sum_i h_{ri}^2/\lambda_i+10^{-20}}}
\]
and clip to $[10^{-6},10^6]$. Use the rounded gradient described
below. Repeat the following 180 times with zero-based step $j$.
\begin{enumerate}
\item Form $W$, $N=MW$, $q_i=\max(0,\sum_rW_{ri}N_{ri})$ and
$\delta=g-2W^\top Wy$. Form the diagonal proposal
\[
 d_i=\max(10^{-15},\sqrt{\delta_i^2+4q_i}/a_i),\qquad
 Z=W\operatorname{diag}(1/d_i)W^\top .
\]
Set $e_i=1.00001\max(1,\lambda_{\max}(Z))d_i$.
\item Replace $y_i$ by $m_i-\delta_i/(2d_i)$ clipped to $[L_i,H_i]$.
With $p=Wy$, score the candidate by
\[
 \|p\|^2+\sum_i\min_{u\in\{L_i,H_i\}}
 \{(g-2W^\top p)_i u-e_i(u-y_i)^2\}.
\]
Keep the first highest score and the associated $t,e,y,W$.
\item Set $B=(Z+I)/2$. Replace $M$ by the symmetrised $BMB^\top$
plus $10^{-19}I$. From $j=25$ onwards put
\[
 T_{ri}=(N_{ri}/d_i+p_r y_i)s_r
 (\sqrt{t_r}h_{ri}-l_{ri}/\sqrt{t_r}).
\]
Subtract from $\log t_r$ the quantity
$0.08\sum_i T_{ri}/[(10^{-18}+\sum_i|T_{ri}|)\sqrt{1+0.02(j-25)}]$.
Clip the result to the initial log scale plus or minus two.
\end{enumerate}
At the retained proposal update the clipped translation 40
more times with $e_i$ replacing $d_i$. The largest eigenvalue
and all these search updates guide the proposal only.

\subsection{Integer proof and rounding allowance}

Set $S=10^{18}$, $H=25\cdot2^{40}$ and $R=10^{36}$.
The denominator $H$ represents the benchmark vertices, the
29/25 factor and the dyadic threshold grid exactly. Round each
translation to the nearest multiple of $1/H$. For the proof,
regard each positive floating $t_r$ as its exact binary rational.
Starting from the integer counts and anchor, compute all
normalised shares, residuals and ceilings as fractions.

\paragraph{Gradient and squares.}
Floor each class contribution to $g_i$ to the grid $1/S$
before summation. Since $|z_i|\le A-1$ the resulting absolute
error in the linear part is at most $Kn(A-1)/S$.
Round $\sqrt{G_r/(4t_r)}$ upwards to a multiple of $1/S$
by integer square root and one extra grid step. Applying this
common multiplier to the entire row $t_r h_r+l_r$ can only
increase its squared product with $z$. Then floor each signed
entry on the grid $1/S$ and call the resulting row $V_{r,:}/S$.
The latter change is covered by subtracting
\begin{equation}\label{eq:si-error}
 \epsilon=\frac{Kn(A-1)}{S}+
 \frac{n(A-1)^2}{S^2}\sum_r(2\|V_{r,:}\|_1+n).
\end{equation}
Indeed the row product changes by at most $n(A-1)/S$. The
absolute value after flooring is at most
$(A-1)\|V_{r,:}\|_1/S$. Expanding the squared difference
gives the second term. This allowance covers the entire box
before scaling by $100/K$. It is fixed when the box is shrunk.

\paragraph{Small matrix check.}
Convert each positive proposed diagonal entry to an integer
$E_i=\max(1,\lceil S e_i\rceil)$. For the rounded matrix
$V/S$ and diagonal $E_i/S$, require
\begin{equation}\label{eq:si-psd}
 RS I-\sum_i \left\lceil R/E_i\right\rceil V_iV_i^\top
 \succ0 ,
\end{equation}
where $V_i$ is column $i$. Rounding the whole reciprocal upwards
multiplies a positive semidefinite outer product. The resulting
condition implies the required Schur inequality. Entrywise
upward rounding of a matrix would not justify this argument.
For the original six schemes, verify positive leading principal minors by fraction-free
elimination and check exact divisibility. If this fails, try
$E_i+\lfloor E_i/10\rfloor+1$ once and reject a failed retry.
The accepted integers themselves define the diagonal. There is
no requirement to recover an unrounded diagonal or translation.

\paragraph{From the proof to the three scalars.}
Let $\tilde g$ be the rounded gradient,
$Z=V/S$, $\Delta=\operatorname{diag}(E_i/S)$,
$y$ the rounded translation, and $f=KF(v)/100$. Expand
\[
 P(w)=\frac{100}{K}\{f-\epsilon+\|Zy\|^2+
  (\tilde g-2Z^\top Zy)^\top(w-v)
  -(w-v-y)^\top\Delta(w-v-y)\}.
\]
This is the polynomial used in Theorem~1. For $m=(1+A)/2$
the coefficients can equivalently be read directly as
\[
 c_0=P(m\ones),\qquad c_1=m\|\nabla P(m\ones)\|_1,\qquad
 c_2=\frac{100m^2}{K}\sum_i E_i/S .
\]
With $\rho=(\Lambda-1)/(\Lambda+1)$ the profile is $c_0-c_1\rho-c_2\rho^2$. At the outer factor the centred value must equal the sum of
the coordinate minima at the original endpoints. At a smaller
factor $L$ the reader checks the same calculation at endpoints
$(1+A)/(1+L)$ and $L(1+A)/(1+L)$. The calculations agree as
fractions at the retained grid point and, where in range, the
next one. The grid test brackets the zero of the lower
polynomial. The feasible score is still needed to bracket the
true threshold.

\subsection{Replay with authorised data}

The portable entry point accepts an archive with named integer
arrays \texttt{T} and \texttt{U} as defined above. Run
\begin{quote}\small\ttfamily
python3 -IB audit.py pair.npz audit-output
\end{quote}
The procedure first checks the original win. It then writes
the factor-two proof and, for an observed loss, the proof at
the final feasible factor after 20 trials. A proof contains
the integer anchor, row scales, diagonal, translation and
fractions for the lower calculations. The anchor doubles as
the feasible witness. With counts in the same order the
checker can reconstruct the entire inequality. The upper
bound must be re-evaluated with those counts. Permuting only
the weights breaks that correspondence.

Two implementations evaluated the endpoint inequalities. The
proposal used the upper triangle of the small integer matrix.
The reader rebuilt its lower triangle from the counts, checked
the pivots and evaluated the polynomial at the endpoints.
They share the mathematical construction and the saved count
arrays. Agreement cannot validate upstream labels or prediction
code. Across the original 270 unit and grouped comparisons we checked two
quadratic certificates per comparison, plus two at 1.16. All
542 passed. The twofold thresholds on the primary panels were
also replayed starting from one and two without input from the
earlier screening bounds. All 21 final factors and weight
vectors matched. No proof relies on solver termination status.

\subsection{A fair comparison of three ways to reuse a proof}\label{sec:si-fit}

The original experiment inverted a polynomial at the smallest
witnessed factor $U$. The column labelled \emph{Left} in
Section~\ref{sec:si-panels} keeps its translation unchanged.
This favours centring when the
two endpoints of a coordinate have similar values. For a concave
quadratic with equal values at 1 and $U$, retaining the left
endpoint gives exactly the original minimum on every smaller
interval. That column describes reuse without retuning.

The new comparison starts with a different common object, the
checked twofold quadratic, before translation. For each of the
21 comparisons use queries at $1+(U-1)/2$,
$1+0.95(U-1)$ and $U-1/1024$. Round down to multiples of
$2^{-20}$. Keep the outer anchor, coefficients, square rows,
diagonal and rounding allowance. With $A=2$ and requested ratio
$\Lambda$, choose either $s=1$ or $s=3/(1+\Lambda)$. First
evaluate the stored translation. Then independently retune it for
each choice of $s$. Finally construct a fresh bound directly at
the requested ratio, starting its witness search from equal weights
and running the same 180-step fitting procedure as at two.

For displacement endpoints $l=s\ones-v$, $u=s\Lambda\ones-v$,
let $m=(l+u)/2$. To minimise $H_s$ start with $y=z=m$.
At step $j=0,\ldots,511$ compute
\[
 y'=\operatorname{clip}_{[l,u]}
   \{m+E^{-1}(W^\top Wz-a_\Sigma/2)\},\qquad
 z\gets y'+\frac{j}{j+3}(y'-y),\qquad y\gets y'.
\]
The update uses the diagonal metric since
$0\preceq\nabla^2H_s\preceq2E$. Only the resulting feasible
iterate enters the proof. Round its coordinates to the common
denominator given by the least common multiple of $25\cdot2^{40}$
and the scale endpoints' denominators, clipping in integers.
Evaluate the two endpoint choices of every coordinate exactly.
Reconstruct $H_s(y)$ separately and subtract its first-order
gap. Both calculations gave the same lower endpoint on all
126 fits.

\paragraph{Bounding every scale.}
The following step was added after the comparison. For each of
the two feasible iterates form $x=(v+y)/s$. The shifted objective
at $rx-v$ is a quadratic in $r$. With $q(z)=f+a_\Sigma^\top z-
\|Wz\|^2$ its coefficients in increasing powers are
\[
 q(-v),\quad a_\Sigma^\top x+2(Wv)^\top Wx,\quad
 \sum_i e_i(x_i-1)(x_i-\Lambda)-\|Wx\|^2 .
\]
Use the integer-rounded coefficients from the stored proof and
subtract its original constant allowance. Maximise the polynomial
on $[1,2/\Lambda]$ with fractions. The smaller of the two maxima
bounds the best possible guarantee in this family from above.
The fresh lower bound exceeded this upper bound in all 63
queries, irrespective of whether it crossed the decision boundary.
Table~\ref{tab:si-fit} shows how often a fresh fit proved a
positive lead when no translation or scale could do so with
the stored quadratic. The family excludes changes in $v,W,E$
or the construction of the coupled bound.

\paragraph{Checking the gap across scales.}
The two trial vectors above need not attain the minimum in
Corollary~2 of the article. Let $X$ be the allowed weights before
rescaling. For any $s\in\mathcal S=[1,A/\Lambda]$ and $x\in X$,
set $h=J(s,x)=H_s(sx-v)$ and
$g=\nabla_x J(s,x)=s\nabla H_s(sx-v)$. The best chord bound
lies between the minimum of $h+g^\top(\xi-x)$ over $\xi\in X$
and the maximum of $J(r,x)$ over $r\in\mathcal S$. Subtracting
the first endpoint from the second gives
\[
 \left[\max_{r\in\mathcal S}J(r,x)-h\right]
 +\max_{\xi\in X}g^\top(x-\xi).
\]
The first term measures the gain from changing scale at this $x$.
The second is the gap to the supporting plane's minimum at this
scale. Both are nonnegative and vanish together exactly at a
saddle point. The common allowance cancels in the width, which
we multiply by $100/K$ to express in points.

For the six fixed-share requests in Section~\ref{sec:restricted-extra},
$A=\Lambda=2$ leaves only $s=1$. The first term is therefore
zero and the second gives the entire width for each constrained
fit. The upper endpoint bounds what the chords can prove.
It cannot by itself establish a tie or loss in the pooled score.

\begin{table}[htbp]
\centering
\caption{Positive lower bounds and an upper limit on the best attainable guarantee
from the twofold quadratic. Rows contain 21 queries. The last two
columns count cases with a nonpositive upper limit on the guarantee
and the subset proved positive by refitting from scratch.}
\label{tab:si-fit}
\small\setlength{\tabcolsep}{3pt}
\begin{tabular}{@{}lrrrrrrr@{}}
\toprule
Query & Stored & Stored & Tuned & Tuned & Fresh & Limit & Fresh wins\\
 & fixed & centred & fixed & centred && $\le0$ & within limit\\\midrule
50\% & 0 & 10 & 10 & 11 & 21 & 8 & 8\\
95\% & 0 & 2 & 4 & 4 & 21 & 17 & 17\\
Near $U$ & 0 & 0 & 0 & 0 & 17 & 21 & 17\\
\bottomrule
\end{tabular}
\end{table}

The median measured times for retuning and evaluating the fixed
and centred placements were 0.037 and 0.039 seconds, conditional
on already having the twofold ingredients. The corresponding
fresh calculation took 0.726 seconds including the new proposal
and proof construction. These are single measurements per
query, excluding the separate replay. A stored profile can be
evaluated directly without either iterative calculation.

\paragraph{Conditional reuse at the witness.}
Retuning favoured the centred placement in 50 of 63 trials and
the fixed lower face in 13. Both translations came within
$4.0\times10^{-10}$ points of their placement optima. Neither
gave a positive proof at the nearest query to $U$. A separate
profile fitted after finding $U$ matched the successes of fresh
fits in all three rows. The same four cases remained unresolved
(BDD100K \BddFailed{}, VOC \VocFailed{}). See Section~S9 for
queries chosen without knowledge of $U$.

\subsection{Positive margins and selection of the threshold cases}

At two, each of 270 comparisons was checked at
$\tau\in\{0.25,0.5,1,2\}$. The initial numbers already at or below
the requirement were 6, 21, 50 and 80. The first pass gave
725 guarantees, 186 witnessed losses among initially eligible
pairs and 12 open decisions. The later grouped refinement
settled six of those open decisions. The threshold comparison
uses only the original 186 losses, preserving its selection rule.

At each margin keep the best certified endpoint from the original
twofold profile and a profile fitted at the smallest observed
witness factor after 20 midpoint steps. Check the next grid
point whenever the endpoint lies below the factor. The largest
remaining width was 0.45770. For MUSES groups 9/4 the half-point
threshold lies in $(1.9484,1.9508]$ and Linear gives 2.0610.
For 10/9 the two-point threshold lies in $(1.8918,1.9490]$
and Linear gives 2.0242. These are enclosures for losing the
specified lead. Their endpoints do not imply loss of the original
ordering.

\newcommand{\replayGroups}{3}
\newcommand{\replayClasses}{2}
\newcommand{\replayUnits}{6}
\newcommand{\replayOriginal}{41675/5661}
\newcommand{\replayOuter}{2}
\newcommand{\replayAnchor}{(1,1,2)}
\newcommand{\replayCzero}{\frac{3901}{800}}
\newcommand{\replayCone}{\frac{7981}{600}}
\newcommand{\replayCtwo}{\frac{2025}{64}}
\newcommand{\replaySafe}{8/5}
\newcommand{\replayLower}{32889/270400}
\newcommand{\replayLoss}{5/3}
\newcommand{\replayWitness}{(3,3,5)}
\newcommand{\replayUpper}{-2025/58786}
\newcommand{\replayOuterLower}{-8851/2880}
\newcommand{\replayGrouped}{-11/4}

\subsection{A certificate with synthetic counts}\label{sec:replay-demo}

In the accompanying \texttt{example} directory, run
\texttt{python3 -IB verify.py}. The checker starts from paired confusion
matrices for $\replayUnits$ synthetic observations in $\replayGroups$
groups. Each group receives one weight. The original lead across
$\replayClasses$ classes is $\replayOriginal$ points.

Each observation has four pixels of each true class. Its correct counts
$(a,b)$ give confusion rows $(a,4-a)$ and $(4-b,b)$, with unions
$(8-b,8-a)$. Sum the two observations in each column before weighting.
\begin{center}
\small
\begin{tabular}{@{}lccc@{}}
\toprule
Model & Group 1 & Group 2 & Group 3\\
\midrule
0 & $(4,3),(3,3)$ & $(3,1),(2,3)$ & $(1,1),(1,1)$\\
1 & $(3,2),(2,2)$ & $(1,1),(0,1)$ & $(3,2),(2,3)$\\
\bottomrule
\end{tabular}
\end{center}
Use scales $(t_r)=(3,1,3,1)$ in class then product order and
$E=\operatorname{diag}(1/8,1/8,1/32)$ for this exact calculation.

At $A=\replayOuter$ the anchor is $v=\replayAnchor$ and $y=0$.
For each row in the paired construction, the checker adds
$G(th+l)(th+l)^\top/(4t)$ to $W^\top W$. This avoids square roots.
Positive elimination pivots of $E-W^\top W$ verify the diagonal
inequality exactly, so this example needs no rounding allowance.
The resulting profile is
\[
 Q_{\replayOuter}(\rho)=\replayCzero-\replayCone\rho-\replayCtwo\rho^2 .
\]
Evaluating the profile at the smaller factor and pooling the counts
at the integer weights $q=\replayWitness$ gives
\[
 B_{\replaySafe}\ge\replayLower>0,\qquad
 B_{\replayLoss}\le F(q)=\replayUpper<0 .
\]
Thus $\replaySafe<\rad<\replayLoss$. The strict upper inequality
uses the negative score and continuity.

At the outer factor the profile gives only $\replayOuterLower$ points.
A separate grouped check closes the gap. In the unscaled change for
each class, multiplying the coefficient of $w_i-v_i$ by
$\nu_0\nu_1>0$ gives the linear
form $(x_{0i}\beta_1-x_{1i}\beta_0)^\top w$. The checker minimises
this form for $v_i=1$ and its negative for $v_i=A$ over the entire
box. Every minimum is nonnegative, so every term in the change
from $v$ is nonnegative. Hence $B_{\replayOuter}=F(v)=\replayGrouped$.
Run \texttt{python3 -IB test\_verify.py} to check rejection of a
changed coefficient, shifted endpoints and a permuted witness.

\subsection{A full paired proof with 128 weights}\label{sec:paired-demo}

The folder \texttt{replay} contains a second, fully synthetic
example with 19 classes and $512\times256$ pixels per unit.
The two confusion matrices for each unit have the same true
class totals. Common changes in difficulty correlate their
errors. The record includes the 128 unit identifiers in order,
both matrices for each unit, the resulting intersections and
unions, a feasible weight vector and the fitted parameters.
The witness doubles 53 units. It reduces the original lead of
2.08515 points to at most 1.34428. The paired lower bound is
1.34404, compared with 1.26838 for the range bound and
1.14333 for separate expansions. Despite the different widths,
all three certify the same four requests and the witness
refutes the two-point margin. For a further illustration chosen
afterwards, only the paired bound proves a 1.30-point lead among
these three methods.

From the extracted directory run \texttt{python3 -IB replay/check.py}.
The independent reader uses integers and fractions to reconstruct
the score, the paired and separate matrix checks, the range bound
and all five decisions. It checks all 38 leading minors for
each matrix test. The original paired reader in
\texttt{replay/archived.py} provides a second check.
The tests in \texttt{replay/test\_check.py} change the counts,
the assignment of weights and the rounded proof in turn.
This example tests the calculation at a realistic dimension.
It contributes no empirical comparisons.

\subsection{Replay of the rounded certificates}\label{sec:rounded-demo}

Using the three groups and counts of Section~\ref{sec:replay-demo},
the production code fits a quadratic at two and
refits at the smallest factor with a witnessed loss after 20 bisections. In
\texttt{example\_rounded}, run \mbox{\texttt{python3 -IB replay.py}}.
An independent reader reconstructs the rounded rows, subtracts
\eqref{eq:si-error}, checks \eqref{eq:si-psd} and compares the profile
with the minimum of the polynomial over all eight corners of each
tested box.

The second fit proves a positive lead at the lower
endpoint. At the next grid point, weights $(524288,524288,871795)$
give a negative lead. By continuity,
\[
 1743589/2^{20}<\rad<1743590/2^{20}.
\]
Run \mbox{\texttt{python3 -IB test\_replay.py}} to test rejection of altered
proofs, including a diagonal that fails the matrix check.

\paragraph{Authorised reconstruction.}
For BDD100K 10/9, follow Section~\ref{sec:si-data} and keep the
eligible images in the specified order. The accompanying
\texttt{example\_rounded/README.md} gives the commands to check the
ordered identifier and count digests, regenerate the two proofs and
compare the weight digests. The package omits the individual benchmark
counts and weights. Matching digests establish agreement with the saved
inputs but cannot validate how predictions or labels were produced.

\section{Inputs and model identities}\label{sec:si-data}

The checkpoint analyses start with saved intersection and union
counts. We describe how the recorded arrays were produced below.
Model numbers are local to a prediction panel.
Sections~\ref{sec:decoder-extra} and~\ref{sec:choice}
describe six and ten additional decoder fits, respectively. Each audit holds its predictions fixed.

\subsection{PASCAL VOC 2012}

We used the official PASCAL VOC 2012 validation list for semantic
segmentation~\citep{everingham2010voc,voc2012official}. The full 1,449 images
passed category and geometry checks. We compared decoded RGB
hashes within the set and against 10,000 BDD100K, 500 Cityscapes,
1,500 MUSES, 5,000 COCO and 2,000 ADE20K images and found no exact
matches. This does not rule out near duplicates or exposure in
training. We kept the 20 foreground classes and background, ignored
void label 255 and evaluated at native resolution. The least
frequent class (sheep) occurred on 57 images.

\paragraph{Prediction rules.}
The six semantic models
(\url{https://docs.pytorch.org/vision/main/models.html}) used the default COCO weights with VOC
categories, in order FCN with ResNet-50 and ResNet-101, LR-ASPP
with MobileNetV3-Large, and DeepLabV3 with ResNet-50, ResNet-101
and MobileNetV3-Large. The weight-specific transform rescales the
short edge to 520 and normalises RGB inputs. Resize logits
bilinearly to native size without aligning corners and take the
largest class logit. The weight files have SHA-256 prefixes
\texttt{1167a1af}, \texttt{7ecb50ca}, \texttt{d234d4ea},
\texttt{cd0a2569}, \texttt{586e9e4e} and \texttt{fc3c493d}.

We also used four Mask2Former COCO instance checkpoints with
Swin tiny, small, base and large backbones~\citep{cheng2022mask2former}.
Use each pinned PIL processor, and take the most probable class
per query, including the null class in the competition. Keep
non-null winners of probability at least 0.5. Resize mask logits
bilinearly to the native grid before applying the sigmoid. At
each pixel, among masks with probability at least 0.5, choose
the highest product of class and mask probabilities. Unclaimed
pixels and non-VOC labels become background. Match foreground
classes by their VOC names. In VOC order 1 through 20 the
zero-based COCO model indices are
$4,1,14,8,39,5,2,15,56,19,60,16,17,3,0,58,18,57,6,62$.
The PIL processor uses a $384\times384$ input for each of these
four checkpoints. The repositories are
\texttt{facebook/mask2former-swin-X-coco-instance} with X equal to
tiny, small, base and large. The respective revision prefixes are
\texttt{22c4a2f15dc8}, \texttt{1b7ac418a0f3},
\texttt{e3169bb2cdc9} and \texttt{d8f2bced294e}.
Models 1--6 follow the semantic order above and models 7--10
follow the instance order. The four instance rules share a decoder.
Under this decoder model 9 scored just 3.24 mIoU and used three
foreground labels. The panel therefore compares the recorded
rules as complete pipelines. It cannot separate a model's
capability from decoding choices. The analysis of resampled leads
sets these nine pairs aside and also reports the original complete
panel. The repeated-query grid is kept intact for comparison with
the earlier calculations. Section~\ref{sec:controls} gives the
effect of excluding these nine pairs from that grid.

\paragraph{Check of the low VOC score.}
After scoring, we sampled 32 images without replacement with
PCG64 seed vector $(20261215,114,32)$. Repeating prediction for
Swin Small, Base and Large and decoding one query at a time
reproduced all 96 sets of counts. Before pixel assignment the
three checkpoints retained 89, 28 and 98 VOC queries, respectively.
Their masks yielded scored foreground on 32, 11 and 32 images.
Using the processor's default instance postprocessing with the
same label map gave foreground on 32, 10 and 32 images.
The anomaly therefore persisted under a second mask assignment
rule. Both checks share preprocessing, model code and weights.
They do not identify the cause.

\subsection{BDD100K}

\paragraph{Population.}
We used the legacy BDD100K~\citep{yu2020bdd100k} 10K archive
and 167 MB segmentation maps with 19 Cityscapes train IDs, ignoring
255. The SHA-256 values below match our earlier acquisition.
The image file differs from a historical MD5 record, so the
original download remains unauthenticated.

Before prediction we checked identifiers, geometry, label support
and decoded bytes. We excluded four training images with mismatched
dimensions. Finding identical images with different masks led us to
exclude both members of that group by a pre-inference amendment.
No invalid IDs, all-void masks or validation duplicates required
exclusion. We retained 6,994 of the 7,000 training images for
this study, all $720\times1280$.
The rarest class, \emph{train}, appeared in 47. Distinct images may belong to the same drive. The train split is
a fixed evaluation pool for these previously trained checkpoints.
No inference about independent drives is drawn.

\paragraph{Input identities.}
Match training JPEG stems to train-ID PNGs. Compare RGB and label
bytes in row order with Pillow 10.2.0, retaining the first ID
for identical image--label pairs. Sort eligible stems in case-sensitive
lexicographic order. Hash each UTF-8 stem followed by one line feed
as a single stream. Join each pair of digest lines below.

\begin{center}
\small
\begin{tabular}{@{}ll@{}}
\toprule
Input & SHA-256\\
\midrule
\texttt{bdd100k\_images\_10k.zip} & \texttt{fd95e3ba04afeb89f724e080ea738185}\\
 & \texttt{decaefe0250471a3a340c19f1f79a118}\\[2pt]
\texttt{bdd100k\_seg\_maps.zip} & \texttt{d6642e9efeeb30b4eac351a06f83753b}\\
 & \texttt{87a6f8bd4def1baf940908159c322efe}\\[2pt]
Eligible list & \texttt{ce2426b6103567ef0c24568bf6b6a888}\\
 & \texttt{420c3d0f5f2d13def9c3d4c3f2b786b5}\\
\bottomrule
\end{tabular}
\end{center}

\noindent The following model revisions are in inference order.
Their unweighted full-pool scores in this order are 37.012,
38.709, 43.008, 47.103, 48.366, 48.973, 44.050, 47.783,
53.054 and 53.713 points.
The repositories are \texttt{nvidia/segformer-bX-finetuned-cityscapes-1024-1024}
for SegFormer BX, \texttt{facebook/mask2former-swin-Y-cityscapes-semantic}
for Mask2Former (Y is tiny, small or large), and
\texttt{shi-labs/oneformer\_cityscapes\_swin\_large}.
\begin{center}
\footnotesize
\begin{tabular}{@{}ll@{}}\toprule
Checkpoint & Repository revision\\\midrule
SegFormer B0 & \texttt{21b3847fae21ddee674abd31129307b6a1235bd9}\\
SegFormer B1 & \texttt{ec86afeba68e656629ccf47e0c8d2902f964917b}\\
SegFormer B2 & \texttt{d633b2072669ca68d8f8e309de9b52bfdbf6bf72}\\
SegFormer B3 & \texttt{7fd6d07f04d2511d4efd22e0fd99c004555433b6}\\
SegFormer B4 & \texttt{9c9bb743f6c9e271a1d2a606296eafa9e2abddba}\\
SegFormer B5 & \texttt{2c6f153e4c23c229e2fa2b188eb250607e030cd8}\\
M2F Swin-T & \texttt{01a04783d1e2981b13cf5aace8cd87774012de27}\\
M2F Swin-S & \texttt{91281d0492f2175fc409c66a231bc2ff9c4ebaf0}\\
M2F Swin-L & \texttt{062c2c0cf95dd6080a50b56ffc1fe2ad2d63513e}\\
OneFormer-L & \texttt{8ed649db2cc1756b8bc36f0cad00b0812e333027}\\
\bottomrule
\end{tabular}
\end{center}

\paragraph{Prediction and controls.}
We used the checkpoint revisions listed above.
Each model ran in evaluation mode in single precision on an
NVIDIA V100 with PyTorch 2.12.0a0 and Transformers 5.5.4.
For SegFormer, resize the image bilinearly to fit
$2048\times1024$ while preserving its aspect ratio, normalise
with the checkpoint statistics, average overlapping logits from
$1024\times1024$ windows at stride 768 and resize back before
taking the largest logit. For Mask2Former and OneFormer use the
PIL-based image processors (short edge 1,024, long edge capped
at 2,048 pixels), native-size semantic post-processing
and, for OneFormer, the semantic task with the checkpoint tokenizer.
All comparisons use pixel counts at the original label resolution.

\subsection{Additional panels and recorded groups}

Models 1--6 correspond to SegFormer B0--B5
\citep{xie2021}. Models 7--9 are Mask2Former Swin-T, S and L
\citep{cheng2022mask2former}. Model 10 is OneFormer-L
\citep{jain2023oneformer}. This numbering also applies to the
Cityscapes and MUSES panels. An earlier processing pipeline
produced these two sets of predictions, with sliding windows
for SegFormer and one full-resolution pass for the other models.
Small differences across pipelines can matter for close comparisons.
The grouped analyses re-use the exact counts of their own
ungrouped version, so no change in processing is confounded
with imposing a group constraint.

On Cityscapes \citep{cordts2016}, the 500 validation frames give
267 from Frankfurt, 59 from Lindau and 174 from M\"unster.
For MUSES \citep{brodermann2024muses}, the 1,500 training frames
are already aggregated into 107 recordings. We use the archived
recording assignments. In weather order clear, fog, rain and
snow, with day then night within each weather, the eight cell
sizes are 18, 16, 7, 10, 18, 6, 23 and 9. For each pair
we summed all four count arrays by group and checked the
resulting unweighted totals and lead against the original.
The analysis assumes that the recorded group labels are correct.

For the separate COCO panel we used the panoptic annotations.
Section~\ref{sec:si-coco} links to the category list and explains
how we converted the segment labels to semantic classes.

\paragraph{What can be checked without the images.}
The two-image example and the aggregate tables can be inspected
without any benchmark licence. Reconstructing a particular
image-level proof requires the original per-unit counts or an
authorised regeneration. In particular, knowing only a model's
unweighted class totals does not identify which images carried
a shift. The computed bounds depend on the input counts and
cannot establish their independent provenance.

\section{Primary pairwise results}\label{sec:si-panels}

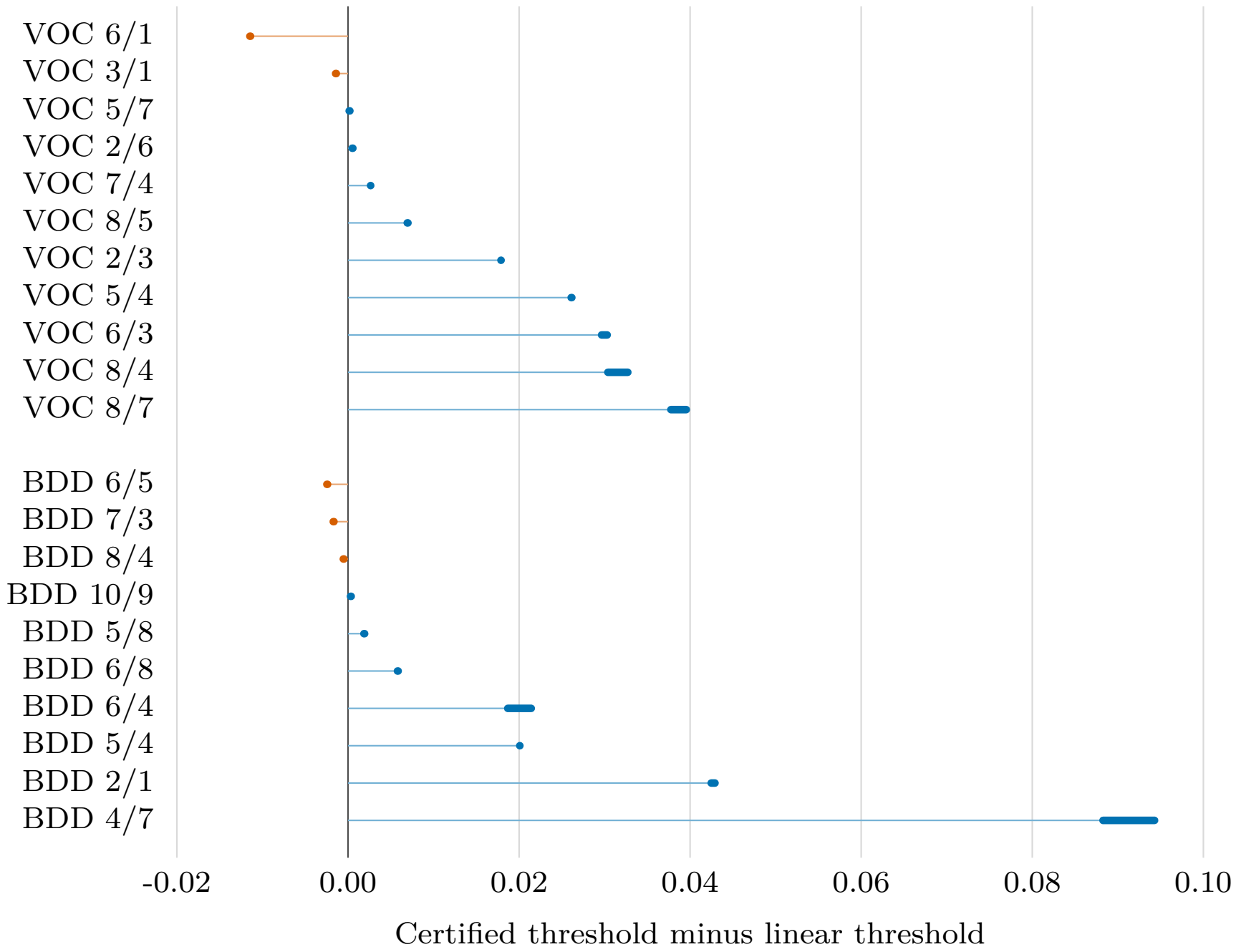
\begin{figure}[tb]\centering
\begin{tikzpicture}[x=79cm,y=0.345cm,font=\fontsize{8}{9.5}\selectfont]
\draw[black!15] (-0.02,0)--(-0.02,22.8);
\node[below] at (-0.02,0){-0.02};
\draw[black!70] (0,0)--(0,22.8);
\node[below] at (0,0){0.00};
\draw[black!15] (0.02,0)--(0.02,22.8);
\node[below] at (0.02,0){0.02};
\draw[black!15] (0.04,0)--(0.04,22.8);
\node[below] at (0.04,0){0.04};
\draw[black!15] (0.06,0)--(0.06,22.8);
\node[below] at (0.06,0){0.06};
\draw[black!15] (0.08,0)--(0.08,22.8);
\node[below] at (0.08,0){0.08};
\draw[black!15] (0.1,0)--(0.1,22.8);
\node[below] at (0.1,0){0.10};
\node[anchor=east] at (-.021,22){VOC 6/1};
\draw[okVermillion!55] (0,22)--(-0.0114784585,22);
\draw[okVermillion,line width=2pt,line cap=round] (-0.0114784585,22)--(-0.0114727365,22);
\node[anchor=east] at (-.021,21){VOC 3/1};
\draw[okVermillion!55] (0,21)--(-0.0014503395,21);
\draw[okVermillion,line width=2pt,line cap=round] (-0.0014503395,21)--(-0.0014493858,21);
\node[anchor=east] at (-.021,20){VOC 5/7};
\draw[okBlue!55] (0,20)--(0.0001395326,20);
\draw[okBlue,line width=2pt,line cap=round] (0.0001395326,20)--(0.0001404863,20);
\node[anchor=east] at (-.021,19){VOC 2/6};
\draw[okBlue!55] (0,19)--(0.0004898483,19);
\draw[okBlue,line width=2pt,line cap=round] (0.0004898483,19)--(0.0004908019,19);
\node[anchor=east] at (-.021,18){VOC 7/4};
\draw[okBlue!55] (0,18)--(0.0026367567,18);
\draw[okBlue,line width=2pt,line cap=round] (0.0026367567,18)--(0.0026520155,18);
\node[anchor=east] at (-.021,17){VOC 8/5};
\draw[okBlue!55] (0,17)--(0.0069217506,17);
\draw[okBlue,line width=2pt,line cap=round] (0.0069217506,17)--(0.0069265189,17);
\node[anchor=east] at (-.021,16){VOC 2/3};
\draw[okBlue!55] (0,16)--(0.0178891159,16);
\draw[okBlue,line width=2pt,line cap=round] (0.0178891159,16)--(0.0178910233,16);
\node[anchor=east] at (-.021,15){VOC 5/4};
\draw[okBlue!55] (0,15)--(0.0260934490,15);
\draw[okBlue,line width=2pt,line cap=round] (0.0260934490,15)--(0.0261726040,15);
\node[anchor=east] at (-.021,14){VOC 6/3};
\draw[okBlue!55] (0,14)--(0.0296493297,14);
\draw[okBlue,line width=2pt,line cap=round] (0.0296493297,14)--(0.0303064113,14);
\node[anchor=east] at (-.021,13){VOC 8/4};
\draw[okBlue!55] (0,13)--(0.0303780984,13);
\draw[okBlue,line width=2pt,line cap=round] (0.0303780984,13)--(0.0327174615,13);
\node[anchor=east] at (-.021,12){VOC 8/7};
\draw[okBlue!55] (0,12)--(0.0377561827,12);
\draw[okBlue,line width=2pt,line cap=round] (0.0377561827,12)--(0.0395548124,12);
\node[anchor=east] at (-.021,10){BDD 6/5};
\draw[okVermillion!55] (0,10)--(-0.0024655309,10);
\draw[okVermillion,line width=2pt,line cap=round] (-0.0024655309,10)--(-0.0024645773,10);
\node[anchor=east] at (-.021,9){BDD 7/3};
\draw[okVermillion!55] (0,9)--(-0.0017199407,9);
\draw[okVermillion,line width=2pt,line cap=round] (-0.0017199407,9)--(-0.0017189871,9);
\node[anchor=east] at (-.021,8){BDD 8/4};
\draw[okVermillion!55] (0,8)--(-0.0005555762,8);
\draw[okVermillion,line width=2pt,line cap=round] (-0.0005555762,8)--(-0.0005546225,8);
\node[anchor=east] at (-.021,7){BDD 10/9};
\draw[okBlue!55] (0,7)--(0.0002932098,7);
\draw[okBlue,line width=2pt,line cap=round] (0.0002932098,7)--(0.0002941635,7);
\node[anchor=east] at (-.021,6){BDD 5/8};
\draw[okBlue!55] (0,6)--(0.0018564430,6);
\draw[okBlue,line width=2pt,line cap=round] (0.0018564430,6)--(0.0018573966,6);
\node[anchor=east] at (-.021,5){BDD 6/8};
\draw[okBlue!55] (0,5)--(0.0057802135,5);
\draw[okBlue,line width=2pt,line cap=round] (0.0057802135,5)--(0.0057811671,5);
\node[anchor=east] at (-.021,4){BDD 6/4};
\draw[okBlue!55] (0,4)--(0.0186702705,4);
\draw[okBlue,line width=2pt,line cap=round] (0.0186702705,4)--(0.0214225745,4);
\node[anchor=east] at (-.021,3){BDD 5/4};
\draw[okBlue!55] (0,3)--(0.0200783931,3);
\draw[okBlue,line width=2pt,line cap=round] (0.0200783931,3)--(0.0200917446,3);
\node[anchor=east] at (-.021,2){BDD 2/1};
\draw[okBlue!55] (0,2)--(0.0424588874,2);
\draw[okBlue,line width=2pt,line cap=round] (0.0424588874,2)--(0.0429080680,2);
\node[anchor=east] at (-.021,1){BDD 4/7};
\draw[okBlue!55] (0,1)--(0.0882741632,1);
\draw[okBlue,line width=2pt,line cap=round] (0.0882741632,1)--(0.0943023386,1);
\node[below,font=\fontsize{8}{9.5}\selectfont] at (.04,-1.35){Certified threshold minus linear threshold};
\end{tikzpicture}
\caption{The 21 comparisons with feasible reversals by twofold reweighting. Thick segments show brackets shifted by the linear prediction. Tiny intervals appear as dots. Values to the left of zero mean that the approximation overstates stability. Labels use the model numbers in supplement, Section~S3. \figcode}\label{fig:err}
\end{figure}

Table~\ref{tab:roots} gives the exact lower and upper bracket
numerators for the 21 reversals. Figure~\ref{fig:err} shows
each bracket relative to the linear prediction.
Tables~\ref{tab:voc} and~\ref{tab:bdd} give the factor-two
results for the complete panels. A pair written 6/1 refers
to model 6 over model 1. The two panels have different
model lists. $D$ is the original gap and $B^{\rm lin}_2$ is
the minimum of the mean-normalised linear score, in points.
The linear threshold and the last column are ratios of
weights. The calculation of the threshold column uses no first-order
prediction. We include every VOC comparison to keep the method
comparisons matched. In the practical analysis the nine pairs
involving the anomalous VOC model 9 are a sensitivity check.
All nine have positive original intervals and protected leads at two.
Excluding them leaves \CtxMainLoss{} reversals among
\CtxMainPositive{} positive intervals across the four individual
panels. Restoring them gives \CtxAllLoss{} among \CtxAllPositive{}.

\paragraph{Worked comparison.}
On VOC 6/1 the safe and feasible endpoints are
$1567402/1048576$ and $1567408/1048576$. Their difference
is $6/1048576$. At the upper endpoint the witness lead
is about $-1.56\times10^{-6}$ points. This small magnitude is why
we evaluate the dot products as integers. At 1.5, comfortably
above both endpoints, an independently evaluated vertex gives
$-0.025668$ points. The corresponding linear threshold is
about 1.50627. On BDD100K 4/7 the proof at the upper endpoint
evaluated at 1.75 gives about $0.20984$ points. The linear
threshold is only 1.73837.

\paragraph{Precision and aggregation.}
Comparisons with the first-order zero use the exact rational
value and the unrounded endpoints. Across the primary panels
the first-order minimum at two is above the interval twice on
VOC and once on BDD100K. It is below 42 VOC and 41 BDD100K
intervals. The one remaining VOC and three BDD100K intervals
contain the linear value. We treat containment as inconclusive
about equality. Neither a small lead nor a narrow threshold
bracket implies a precise estimate of stability on another
collection of images.

\subsection{Descriptive intervals for the original gap}

Fix the original unweighted leader before resampling. For each
panel draw 2,000 samples with replacement of the original size.
Resample whole images for VOC and BDD100K, frames for Cityscapes
and recordings for MUSES. Use one common resample for all ten
models on a panel. We used NumPy PCG64 with the seed vector
$(20261215,116,j)$, where $j=0,1,2,3$ in this order.
Repeat the original pooling of intersections and unions, then
subtract the two mIoUs. No resample lost support for a scored
class. We checked the resampling stream hashes and all pairwise
quantiles and recomputed 720 selected paired gaps by integer pooling.

The columns headed \emph{Resampled $D$} give the 2.5th and 97.5th
percentiles by linear interpolation, rounded to two decimals.
Grouped rows use the same original gap as the individual rows.
The lower percentile exceeded zero for 40, 43, 33 and 39 of the
45 comparisons in the four panels respectively. On Cityscapes,
pairs 10/8, 9/8 and 4/3 had lower limits of \CtxCityLowA{},
\CtxCityLowB{} and \CtxCityLowC{} points. Any interpretation as
sampling uncertainty is conditional on independent units. Frames and
images may share a drive. We lack verified drive identifiers for
a drive-level analysis. The descriptive intervals condition on
the original direction, do not adjust for winner selection and
do not measure the uncertainty of a minimum or first crossing.

\paragraph{What a discrepancy denotes.}
For a checked threshold bracket $(l,u]$ and a finite estimate $z$,
a guaranteed discrepancy of at least $\delta$ requires
$z-u\ge\delta$ or $l-z\ge\delta$. Only the latter can be
established without an upper endpoint. Infinite linear estimates
are refuted by finite witnesses and remain indeterminate otherwise.
We used $\delta=0.05$ in weight ratio. At a fixed factor we
instead check the requested lead in mIoU points. Even a small
error can change a decision close to this requirement.

\paragraph{Counts before and after refinement.}
The first pass at two left Cityscapes frames 8/3 and MUSES
groups 8/3 unresolved at zero. All 268 settled signs agreed with
Linear. Among the 1,080 positive-margin checks there were two
false assurances, six missed guarantees and twelve open cases.
Continuous group refinement resolved the MUSES sign and six
positive-margin cases, including two further missed guarantees
on Cityscapes. For the primary linear convention, the missed
guarantees after refinement occur on VOC 10/8 at one point,
BDD100K 5/7 at 0.25 and 0.5 and 8/7 at 0.5, Cityscapes frames
6/3 at 0.5, MUSES recordings 7/1 at 0.25, and Cityscapes
cities 2/1 at two and 9/7 at one. Both false assurances occur
on MUSES groups (Section~\ref{sec:si-groups}).

\paragraph{Precision.}
Use the underlying fractions for comparisons. Deterministic
brackets printed with rounded endpoints contain the calculated
bounds. Counts of separated orders, threshold widths and signs
near a printed endpoint can change if read back from rounded
tables. The aggregate package records additional digits and the
integer threshold numerators for the primary reversals.

\begin{table}[!htbp]\centering
\caption{The \ProfileCount{} primary reversal brackets, ordered by safe endpoint within each panel.}\label{tab:roots}
\scriptsize\setlength{\tabcolsep}{3.3pt}
\newcommand{\PrimaryProfileRows}{%
VOC & 2/6 & 0.5264 & 0.26572224 & 0.00010397 & 201.91559530 & 1127517 & 1127518 & 1.00000 \\
VOC & 5/7 & 0.4980 & 0.24950708 & 0.00000463 & 157.67393282 & 1135456 & 1135457 & 1.00000 \\
VOC & 3/1 & 1.0147 & 0.50301354 & 0.00000017 & 110.72516303 & 1200141 & 1200142 & 1.00000 \\
VOC & 7/4 & 1.2794 & 0.64171338 & 0.00001761 & 67.33056542 & 1275461 & 1275477 & 1.00000 \\
VOC & 8/5 & 1.4885 & 0.74775494 & 0.00010379 & 52.09008844 & 1334040 & 1334045 & 1.00000 \\
VOC & 2/3 & 2.5804 & 1.35859019 & 0.00000557 & 44.00728419 & 1495597 & 1495599 & 1.00000 \\
VOC & 6/1 & 3.0687 & 1.52549366 & 0.00019171 & 38.78142710 & 1567402 & 1567408 & 1.49460 \\
VOC & 5/4 & 1.7774 & 0.91007291 & 0.00017495 & 18.31589729 & 1650122 & 1650205 & 1.00000 \\
VOC & 8/7 & 1.9866 & 1.03230079 & 0.00422606 & 16.76544275 & 1740239 & 1742125 & 1.00000 \\
VOC & 8/4 & 3.2659 & 1.68662255 & 0.00532043 & 25.75462135 & 1769431 & 1771884 & 1.00000 \\
VOC & 6/3 & 2.0540 & 1.05714340 & 0.00043939 & 16.00878678 & 1773816 & 1774505 & 1.00000 \\
BDD & 5/8 & 0.5830 & 0.29165967 & 0.00000007 & 85.38946388 & 1178748 & 1178749 & 1.00000 \\
BDD & 8/4 & 0.6794 & 0.33959258 & 0.00004619 & 79.24845812 & 1195473 & 1195474 & 1.00000 \\
BDD & 6/5 & 0.6071 & 0.30783348 & 0.00000505 & 38.61486850 & 1254178 & 1254179 & 1.00000 \\
BDD & 10/9 & 0.6588 & 0.33249327 & 0.00000873 & 38.27827646 & 1264118 & 1264119 & 1.00000 \\
BDD & 7/3 & 1.0428 & 0.52459689 & 0.00001977 & 47.57487385 & 1294632 & 1294633 & 1.00000 \\
BDD & 6/8 & 1.1901 & 0.60371264 & 0.00000569 & 39.57189438 & 1344109 & 1344110 & 1.28182 \\
BDD & 5/4 & 1.2625 & 0.63849164 & 0.00011084 & 18.01276506 & 1534981 & 1534995 & 1.00000 \\
BDD & 6/4 & 1.8695 & 0.98692520 & 0.00029530 & 14.25435646 & 1797406 & 1800292 & 1.00000 \\
BDD & 2/1 & 1.6975 & 0.89186624 & 0.00012955 & 11.59721713 & 1853290 & 1853761 & 1.00000 \\
BDD & 4/7 & 3.0529 & 1.61066039 & 0.00331046 & 18.82116198 & 1915377 & 1921698 & 1.00000 \\
}
\begin{adjustbox}{max width=\linewidth}
\begin{tabular}{@{}llrrrrrrr@{}}\toprule
Pool & Pair & $D$ & $c_0$ & $c_1$ & $c_2$ & $j_-$ & $j_+$ & Left \\
\midrule
\PrimaryProfileRows
\bottomrule\end{tabular}
\end{adjustbox}
\par\smallskip\begin{minipage}{0.98\linewidth}\footnotesize
$D$ gives the original lead in points. The bracket is $(j_-/2^{20},j_+/2^{20}]$. For the centred profile fitted
at the witnessed upper endpoint, we round $c_0$ down and $c_1,c_2$ up
to \ProfileDecimals{} decimal places. With $\rho=(j-2^{20})/(j+2^{20})$,
the printed $Q=c_0-c_1\rho-c_2\rho^2$ is positive at $j_-$.
At $j_-+1$, even $Q+10^{-\ProfileDecimals}(1+\rho+\rho^2)$ is negative.
This tests the limit of this profile. A feasible loss establishes $j_+$.
Left gives the safe factor rounded down with the lower face fixed at one.
A value of one uses only the original win.
\end{minipage}
\end{table}

\begin{table}[!htbp]\centering
\caption{VOC. Original leads and twofold bounds before the additional checks of open cases, leader first. See Section~\ref{sec:si-wide} for the updated bounds.}\label{tab:voc}
\scriptsize\setlength{\tabcolsep}{3pt}
\begin{adjustbox}{max width=\linewidth}
\begin{tabular}{@{}lrrrrrr@{}}\toprule
Pair & $D$ & Resampled $D$ & $B_2$ & $B_2^{\rm lin}$ & $\lin$ & $\rad$ \\
\midrule
2/1 & 3.595 & $[2.72,4.44]$ & $[0.776,0.802]$ & 0.674 & 2.31598 & $>2$ \\
3/1 & 1.015 & $[-0.72,2.62]$ & $[-4.032,-4.013]$ & -3.987 & 1.14599 & $(1.144543,1.144545]$ \\
4/1 & 8.215 & $[6.58,9.75]$ & $[4.020,4.041]$ & 3.926 & 3.64679 & $>2$ \\
5/1 & 9.992 & $[8.51,11.49]$ & $[5.610,5.627]$ & 5.511 & 4.53343 & $>2$ \\
6/1 & 3.069 & $[1.41,4.82]$ & $[-2.126,-2.105]$ & -2.044 & 1.50627 & $(1.494791,1.494797]$ \\
7/1 & 9.494 & $[7.49,11.54]$ & $[3.208,3.318]$ & 3.131 & 2.73933 & $>2$ \\
8/1 & 11.481 & $[9.40,13.53]$ & $[5.341,5.390]$ & 5.282 & 3.45001 & $>2$ \\
1/9 & 66.382 & $[64.63,68.20]$ & $[59.193,59.282]$ & 58.851 & 31.32192 & $>2$ \\
10/1 & 15.452 & $[13.41,17.35]$ & $[9.347,9.361]$ & 9.193 & 5.11074 & $>2$ \\
2/3 & 2.580 & $[0.97,4.30]$ & $[-2.665,-2.618]$ & -3.083 & 1.40842 & $(1.426312,1.426315]$ \\
4/2 & 4.620 & $[2.98,6.19]$ & $[0.721,0.762]$ & 0.567 & 2.19392 & $>2$ \\
5/2 & 6.397 & $[4.97,7.99]$ & $[2.670,2.701]$ & 2.508 & 3.08839 & $>2$ \\
2/6 & 0.526 & $[-1.13,2.27]$ & $[-4.937,-4.913]$ & -5.373 & 1.07479 & $(1.075284,1.075285]$ \\
7/2 & 5.899 & $[3.88,7.95]$ & $[0.165,0.291]$ & 0.025 & 2.00555 & $>2$ \\
8/2 & 7.886 & $[5.93,10.00]$ & $[2.407,2.474]$ & 2.267 & 2.60659 & $>2$ \\
2/9 & 69.977 & $[68.20,71.76]$ & $[62.735,62.837]$ & 62.437 & 32.30279 & $>2$ \\
10/2 & 11.857 & $[9.84,13.83]$ & $[6.311,6.325]$ & 6.103 & 4.00043 & $>2$ \\
4/3 & 7.200 & $[5.60,8.85]$ & $[2.988,3.056]$ & 2.726 & 2.84003 & $>2$ \\
5/3 & 8.978 & $[7.36,10.74]$ & $[4.730,4.758]$ & 4.362 & 3.42460 & $>2$ \\
6/3 & 2.054 & $[0.98,3.15]$ & $[-0.674,-0.644]$ & -0.802 & 1.66199 & $(1.691642,1.692300]$ \\
7/3 & 8.479 & $[6.74,10.30]$ & $[3.072,3.212]$ & 2.800 & 2.68588 & $>2$ \\
8/3 & 10.466 & $[8.72,12.43]$ & $[5.100,5.195]$ & 4.791 & 3.27592 & $>2$ \\
3/9 & 67.396 & $[65.61,69.10]$ & $[60.664,60.753]$ & 60.656 & 37.37944 & $>2$ \\
10/3 & 14.437 & $[12.75,16.32]$ & $[9.286,9.318]$ & 8.839 & 5.02866 & $>2$ \\
5/4 & 1.777 & $[0.51,3.14]$ & $[-0.982,-0.941]$ & -1.141 & 1.54759 & $(1.573678,1.573759]$ \\
4/6 & 5.146 & $[3.58,6.71]$ & $[0.980,1.048]$ & 0.706 & 2.19486 & $>2$ \\
7/4 & 1.279 & $[-0.44,3.02]$ & $[-3.415,-3.294]$ & -3.654 & 1.21374 & $(1.216374,1.216390]$ \\
8/4 & 3.266 & $[1.55,5.07]$ & $[-1.189,-1.043]$ & -1.333 & 1.65708 & $(1.687460,1.689801]$ \\
4/9 & 74.597 & $[72.89,76.24]$ & $[68.172,68.318]$ & 68.032 & 42.19880 & $>2$ \\
10/4 & 7.237 & $[5.56,8.99]$ & $[2.885,2.935]$ & 2.604 & 2.85709 & $>2$ \\
5/6 & 6.924 & $[5.46,8.52]$ & $[2.930,2.988]$ & 2.675 & 2.86423 & $>2$ \\
5/7 & 0.498 & $[-1.26,2.18]$ & $[-4.023,-3.952]$ & -4.248 & 1.08272 & $(1.082855,1.082857]$ \\
8/5 & 1.489 & $[-0.32,3.25]$ & $[-3.007,-2.830]$ & -3.220 & 1.26532 & $(1.272239,1.272245]$ \\
5/9 & 76.374 & $[74.72,78.04]$ & $[70.346,70.456]$ & 70.163 & 45.13372 & $>2$ \\
10/5 & 5.460 & $[3.81,7.17]$ & $[1.422,1.489]$ & 1.031 & 2.31402 & $>2$ \\
7/6 & 6.425 & $[4.73,8.19]$ & $[1.388,1.531]$ & 1.156 & 2.28518 & $>2$ \\
8/6 & 8.412 & $[6.75,10.13]$ & $[3.529,3.656]$ & 3.263 & 2.90784 & $>2$ \\
6/9 & 69.450 & $[67.83,70.96]$ & $[63.187,63.277]$ & 63.190 & 43.31012 & $>2$ \\
10/6 & 12.383 & $[10.91,14.02]$ & $[7.799,7.841]$ & 7.376 & 4.65405 & $>2$ \\
8/7 & 1.987 & $[0.65,3.43]$ & $[-0.851,-0.733]$ & -0.943 & 1.62187 & $(1.659621,1.661420]$ \\
7/9 & 75.876 & $[74.25,77.60]$ & $[69.618,69.821]$ & 69.416 & 43.66873 & $>2$ \\
10/7 & 5.958 & $[4.47,7.55]$ & $[2.604,2.701]$ & 2.336 & 3.04008 & $>2$ \\
8/9 & 77.862 & $[76.31,79.51]$ & $[72.003,72.203]$ & 71.812 & 54.96695 & $>2$ \\
10/8 & 3.971 & $[2.62,5.35]$ & $\VocWinnerInterval$ & 0.893 & 2.40316 & $>2$ \\
10/9 & 81.834 & $[80.56,83.12]$ & $[77.223,77.353]$ & 77.106 & 121.71951 & $>2$ \\
\bottomrule
\end{tabular}
\end{adjustbox}
\end{table}

\begin{table}[!htbp]\centering
\caption{BDD100K. Original leads and twofold bounds before the additional checks of open cases, leader first. See Section~\ref{sec:si-wide} for the updated bounds.}\label{tab:bdd}
\scriptsize\setlength{\tabcolsep}{3pt}
\begin{adjustbox}{max width=\linewidth}
\begin{tabular}{@{}lrrrrrr@{}}\toprule
Pair & $D$ & Resampled $D$ & $B_2$ & $B_2^{\rm lin}$ & $\lin$ & $\rad$ \\
\midrule
2/1 & 1.697 & $[1.32,2.08]$ & $[-0.379,-0.367]$ & -0.497 & 1.72498 & $(1.767435,1.767885]$ \\
3/1 & 5.996 & $[5.53,6.50]$ & $[3.255,3.263]$ & 3.070 & 3.69215 & $>2$ \\
4/1 & 10.091 & $[9.54,10.72]$ & $[6.827,6.832]$ & 6.500 & 5.13692 & $>2$ \\
5/1 & 11.354 & $[10.67,12.10]$ & $[7.835,7.845]$ & 7.453 & 5.22639 & $>2$ \\
6/1 & 11.961 & $[11.30,12.66]$ & $[8.402,8.417]$ & 8.121 & 5.80441 & $>2$ \\
7/1 & 7.039 & $[6.46,7.64]$ & $[3.495,3.510]$ & 3.360 & 3.52632 & $>2$ \\
8/1 & 10.771 & $[10.09,11.53]$ & $[6.793,6.797]$ & 6.523 & 4.68824 & $>2$ \\
9/1 & 16.042 & $[15.24,16.88]$ & $[11.473,11.476]$ & 11.157 & 6.27561 & $>2$ \\
10/1 & 16.701 & $[15.92,17.54]$ & $[12.173,12.175]$ & 11.863 & 6.55086 & $>2$ \\
3/2 & 4.298 & $[3.79,4.82]$ & $[1.695,1.730]$ & 1.586 & 2.85944 & $>2$ \\
4/2 & 8.394 & $[7.83,9.02]$ & $[5.428,5.433]$ & 5.119 & 4.64064 & $>2$ \\
5/2 & 9.657 & $[8.97,10.36]$ & $[6.470,6.476]$ & 6.103 & 4.86319 & $>2$ \\
6/2 & 10.264 & $[9.61,10.93]$ & $[7.057,7.061]$ & 6.778 & 5.49599 & $>2$ \\
7/2 & 5.341 & $[4.81,5.93]$ & $[1.966,1.985]$ & 1.915 & 2.87219 & $>2$ \\
8/2 & 9.073 & $[8.40,9.80]$ & $[5.281,5.289]$ & 5.058 & 4.14552 & $>2$ \\
9/2 & 14.345 & $[13.54,15.21]$ & $[9.919,9.923]$ & 9.614 & 5.70803 & $>2$ \\
10/2 & 15.004 & $[14.21,15.85]$ & $[10.599,10.610]$ & 10.314 & 6.05215 & $>2$ \\
4/3 & 4.096 & $[3.54,4.63]$ & $[1.425,1.439]$ & 1.127 & 2.50334 & $>2$ \\
5/3 & 5.358 & $[4.69,6.00]$ & $[2.505,2.524]$ & 2.105 & 2.87448 & $>2$ \\
6/3 & 5.965 & $[5.39,6.52]$ & $[3.197,3.215]$ & 2.913 & 3.42121 & $>2$ \\
7/3 & 1.043 & $[0.44,1.62]$ & $[-2.422,-2.404]$ & -2.422 & 1.23638 & $(1.234657,1.234659]$ \\
8/3 & 4.775 & $[4.07,5.46]$ & $[1.241,1.259]$ & 1.065 & 2.39631 & $>2$ \\
9/3 & 10.046 & $[9.32,10.78]$ & $[6.175,6.185]$ & 5.893 & 4.37988 & $>2$ \\
10/3 & 10.705 & $[9.97,11.43]$ & $[6.791,6.805]$ & 6.556 & 4.64182 & $>2$ \\
5/4 & 1.262 & $[0.78,1.76]$ & $[-1.059,-1.019]$ & -1.231 & 1.44379 & $(1.463871,1.463886]$ \\
6/4 & 1.870 & $[1.35,2.35]$ & $[-0.582,-0.533]$ & -0.630 & 1.69547 & $(1.714139,1.716893]$ \\
4/7 & 3.053 & $[2.41,3.72]$ & $[-0.492,-0.442]$ & -0.868 & 1.73837 & $(1.826645,1.832675]$ \\
8/4 & 0.679 & $[-0.02,1.39]$ & $[-3.000,-2.929]$ & -2.995 & 1.14065 & $(1.140091,1.140093]$ \\
9/4 & 5.951 & $[5.25,6.68]$ & $[2.237,2.289]$ & 2.214 & 2.87056 & $>2$ \\
10/4 & 6.610 & $[5.91,7.32]$ & $[2.922,2.964]$ & 2.882 & 3.17605 & $>2$ \\
6/5 & 0.607 & $[0.13,1.07]$ & $[-1.871,-1.842]$ & -1.821 & 1.19854 & $(1.196077,1.196079]$ \\
5/7 & 4.315 & $[3.67,4.98]$ & $[0.745,0.768]$ & 0.234 & 2.07045 & $>2$ \\
5/8 & 0.583 & $[-0.08,1.25]$ & $[-3.063,-2.930]$ & -3.281 & 1.12229 & $(1.124141,1.124143]$ \\
9/5 & 4.688 & $[4.01,5.39]$ & $[0.978,1.012]$ & 1.004 & 2.37515 & $>2$ \\
10/5 & 5.347 & $[4.62,6.08]$ & $[1.694,1.725]$ & 1.701 & 2.66994 & $>2$ \\
6/7 & 4.922 & $[4.29,5.56]$ & $[1.563,1.596]$ & 1.157 & 2.40206 & $>2$ \\
6/8 & 1.190 & $[0.56,1.83]$ & $[-2.261,-2.209]$ & -2.422 & 1.27606 & $(1.281842,1.281844]$ \\
9/6 & 4.081 & $[3.42,4.75]$ & $[0.594,0.648]$ & 0.532 & 2.19811 & $>2$ \\
10/6 & 4.740 & $[4.08,5.42]$ & $[1.282,1.312]$ & 1.193 & 2.46134 & $>2$ \\
8/7 & 3.732 & $[3.18,4.31]$ & $[0.760,0.806]$ & 0.468 & 2.18449 & $>2$ \\
9/7 & 9.004 & $[8.25,9.76]$ & $[5.267,5.302]$ & 4.818 & 3.72816 & $>2$ \\
10/7 & 9.662 & $[8.95,10.39]$ & $[5.953,6.012]$ & 5.589 & 4.10884 & $>2$ \\
9/8 & 5.271 & $[4.61,5.93]$ & $[1.931,2.002]$ & 1.771 & 2.69112 & $>2$ \\
10/8 & 5.930 & $[5.26,6.64]$ & $[2.507,2.569]$ & 2.334 & 2.89436 & $>2$ \\
10/9 & 0.659 & $[0.17,1.16]$ & $[-1.949,-1.851]$ & -1.954 & 1.20526 & $(1.205556,1.205558]$ \\
\bottomrule
\end{tabular}
\end{adjustbox}
\end{table}

\FloatBarrier

\section{Grouped comparisons and feasible explanations}\label{sec:si-groups}

Every table gives the original leader first, using the model
numbers in Section~\ref{sec:si-data}. All decisions use
unrounded fractions.

\subsection{Enclosing a group box}

Any positive vector in $[1,A]^n$ can be divided by its smallest
coordinate without changing any score. Cover the normalised domain
by $n$ faces, fixing a different weight to one in each. We used
$n=3$ or $8$. The smallest of all vertex values is a candidate.
We also run a box-constrained L-BFGS-B search starting at its
vertex, using the analytic gradient, at most 150 iterations and
function and gradient tolerances of $10^{-14}$ and $10^{-10}$.
Clip and round to a denominator of $2^{24}$, then recompute the
lead. The search supplies only a feasible point.

For each class and model on a sub-box $[l,u]$, enclose
$R=t^\top w/(b^\top w)$, with $b$ the union vector.
Starting at the lower corner ratio $r$, minimise
$(t-rb)^\top w$ by coefficient sign. A zero minimum certifies
$r$. Otherwise update $r$ to the ratio at the chosen vertex.
It decreases strictly, and only finitely many vertices exist.
Reverse the sign for the maximum. All denominators are positive.

Bound each derivative $(t_i-R b_i)/(b^\top w)$ using these
extrema and $[b^\top l,b^\top u]$. Sum signed contributions before
checking a coordinate. A nonnegative derivative throughout allows
fixing that coordinate at its lower endpoint, and a nonpositive
derivative allows the upper endpoint. Simultaneous fixings are
valid since each sign holds on the entire parent box. Repeat
until there is no further change. Clip the best weight vector into
the box to obtain an anchor $v$. Check the feasible value there.

\paragraph{Two bounds with the same branching rule.}
For the first bound use the exact identity
\[
 R(w)-R(v)=\sum_i (w_i-v_i)
 \frac{t_i-R(v)b_i}{b^\top w}.
\]
Enclose each coefficient, sum their signed intervals, then take
the smaller endpoint product per coordinate. For the additional
paired bound, compute extrema of $h/\nu_0,h/\nu_1$ and
$\nu_0/\nu_1$ by the same linear-fractional iteration.
Intersect the interval for $b_0-b_1$ obtained by subtraction
with the interval from $b_0(1-\nu_0/\nu_1)$ in the article's
notation. Use the three equivalent residual forms in the article
and take $h_{\min}=\ones^\top l/\ones^\top v$. Retain the larger
lower bound. A proved sub-box lower bound also holds on each child.

Bisect a longest free side of the box with the smallest lower
endpoint. Both children include the splitting point. Continue
until the global width is at most $10^{-4}$ points, a sign is
settled for a sign-only query, a node limit is reached or no
integer split remains. The last two conditions give only the
current enclosure. The integer lattice describes box boundaries
and feasible proposals. Every lower bound covers the real
points between them.

\paragraph{Implementation and replay.}
The integer enclosure uses a scale of $10^{13}$ for scores and
slopes before conversion to points. It floors lower endpoints
and ceilings upper endpoints, including signed divisions.
Each class has total union at most $10^{10}$ pixels, checked on
entry. Numerators and denominators at a weight vector are bounded
by $5\cdot 2^{24}\cdot 10^{10}$. Cross-products use signed 128-bit
integers. For a normalised ratio, first enclose each of the two
ratios relative to its anchor before dividing. Both lie in
$[1/5,5]$. This avoids multiplying an unscaled cross-product
by the arithmetic precision. Re-evaluate witnesses with arbitrary
precision integers and fractions, also after assigning each group
weight to its original units.

\begin{table}[htbp]
\centering\small
\caption{Number of processed boxes at factor two. Both runs use
the same feasible seed, stopping width and limit of 240,000 boxes.
The paired run also retains the direct bound.}
\label{tab:si-nodes}
\begin{tabular}{@{}lrrrr@{}}
\toprule
 & \multicolumn{2}{c}{Median boxes} & \multicolumn{2}{c}{Within $10^{-4}$ points}\\
Grouping & Direct & Paired & Direct & Paired\\\midrule
Three cities & 53 & 5 & 45 & 45\\
Eight weather and time cells & 33,540 & 262 & 41 & 45\\
\bottomrule
\end{tabular}
\end{table}

\paragraph{Selection history.}
A first pass used only the direct bound. For thresholds we checked
five when needed and then bisected the ratio range with sign checks
until its width was at most 0.001. We allowed up to 140,000 boxes
at five and 100,000 per intermediate query. Four twofold widths
and six threshold searches missed their targets, affecting eight
distinct comparisons. We then developed the paired bound.
For these cases we allowed up to 460,000 boxes for a lead and
655,000 for a threshold query. We searched for a smaller witness
and tested a factor just under 0.001 below the best witness, or
five when no witness existed. The reported bracket intersects
all demonstrated endpoints. The separate comparison in
Table~\ref{tab:si-nodes} reran all 90 twofold cases at the original
limit. It does not use the extra budget. We report node counts
because the additional computations change the cost per box.
We replayed all 269 recorded group queries and proposals, including
the refinement, with exact witness evaluations. The replay uses
the same subdivision code for lower bounds.

\paragraph{An interior counterexample to a vertex search.}
In five twofold comparisons the smallest value over all vertices
exceeded a feasible value from the continuous search. For
Cityscapes 6/1, the best vertex gives 5.829884 points. The
weights $(1,2,22665332/16777216)$ give about 5.826258 points.
The difference is small but a vertex-only minimum would be
incorrect. The three groups are Frankfurt, Lindau and M\"unster
in order.

\subsection{Examples of specified changes}

The first three rows below are the complete grouped reversals
at two. The last two show losses of positive requirements.
The eight MUSES weights follow the order in Section~\ref{sec:si-data}.
\begin{center}\small
\begin{tabular}{@{}llrrl@{}}
\toprule
Panel & Pair & $D$ & Witness & Weights\\ \midrule
Cityscapes & 6/8 & 0.0454 & $-0.1474$ & $(1,2,2)$\\
MUSES & 9/5 & 1.1948 & $-0.6091$ & $(2,1,2,2,2,1,1,1)$\\
MUSES & 9/6 & 0.1725 & $-1.4473$ & $(1,1,1,2,2,1,1,1)$\\
MUSES & 9/4 & 2.2482 & $0.4408$ & $(2,1,1,2,2,1,2,1)$\\
MUSES & 10/9 & 2.7443 & $1.9723$ & $(2,1,1,1,1,2,2,2)$\\
\bottomrule
\end{tabular}
\end{center}

For Cityscapes 6/8 the share of Frankfurt changes from $267/500$
to $267/733$. For the winner against the runner-up (9/10),
weights proportional to $(4538827,1048576,1048576)$ yield
approximately $-2.54\times10^{-9}$ points, a strict reversal
of negligible magnitude. At factor two the ungrouped 8/3
comparison is unresolved on Cityscapes. On MUSES the same
pair reverses under recording weights but has a grouped lead
of at least 0.19888 points.

\paragraph{The weight convention matters.}
On Cityscapes the original winner, Mask2Former Swin-L, leads
OneFormer-L by only \CityGap{} points. With one weight per city,
Linear puts the first loss at 4.638. Normalising Linear by
the mean of the three city weights gives 3.103. The continuous
box calculation places it near 4.329. More than fourfold
weight on Frankfurt relative to Lindau and M\"unster is a
large stress test. The result exposes the sensitivity of the
extrapolation even with just three groups. On grouped MUSES,
Swin-S against B2 has a threshold in $(2.50725,2.50826]$,
below both linear estimates of 2.774 and 2.632.

\paragraph{Attribution under a particular witness.}
Normalise the smallest weight to one. The loss of lead
$F(\ones)-F(w)$ is the sum over units of
\[
 \frac{100(w_i-1)}{K}\sum_{j,k}(-1)^{j+1}
 \frac{t_{jki}-R_{jk}(\ones)u_{jki}}{u_{jk}^{\top} w}.
\]
This follows by subtracting the ratios at unit weights.
For BDD100K 8/4 at 1.16 the largest 70 contributions account
for 28.9\% of the positive loss. Upweighting these images
alone would change the denominators again. The decomposition
does not identify a smallest influential subset.

\subsection{Preserving recorded shares}\label{sec:quota}
Let $G$ partition the $n$ weighted units. For a group $g$ with
$n_g$ units, fixing its share at $n_g/n$ requires a common mean
weight $c$ across groups. Put $w_i=1+(\Lambda-1)z_i$ for
$\Lambda>1$. We need $0\le z_i\le1$ and
$\sum_{i\in g} z_i=n_g t$ for a common $t\in[0,1]$.
Then $c=1+(\Lambda-1)t$. Fixing $c=1$ would leave only equal
weights. At $\Lambda=1$ evaluate the original scores.

\paragraph{Recording shares on MUSES.}
For recording lengths $m_i$, a group's weighted frame share is
$\sum_{i\in g}m_iw_i/\sum_i m_iw_i$. Preserving that share would
require its equality to $\sum_{i\in g}m_i/\sum_i m_i$, a different
constraint. We checked the 45 stored twofold witnesses by
recomputing the score and the recording shares with integer
arithmetic. In every case at least one frame share changed.
The largest absolute change per witness ranged from 0.654 to
4.523 percentage points across pairs, with median 2.725.
These are changes at the stored weights, not extrema over the
feasible set.

\paragraph{Exact linear step.}
To minimise $a^\top z$ at a fixed $t$, put mass on the lowest
coefficients within each group first. Moving mass from a larger
coefficient to an unfilled smaller one cannot increase the
objective. Hence a minimiser fills the first $\lfloor n_g t\rfloor$
coordinates in sorted order, with any remainder on the next.
The sum of the group costs is continuous and piecewise linear
with knots at the union of $j/n_g$, $0\le j\le n_g$.
A smallest value is attained at one of those knots. Our routine
uses the first nonnegative right slope, or the last knot if
all slopes are negative. A separate check enumerates the knots
by prefix sums. This calculation solves the linear step only.

\paragraph{Feasible values and proofs.}
Starting at ones we take up to twelve proposals using the current
gradient as the linear objective, stopping at repetition. The
gradient orders the proposals. We pool the counts exactly at
the proposed weights, retain the smallest value and check the
ratio and every group equality by integer cross-products.
For a lower bound use the checked twofold polynomial on each
smaller box with the same rounding allowance. If
$P_i(w_i)=b_iw_i-d_iw_i^2$ with $d_i\ge0$, concavity gives
\[
 P_i(1+(\Lambda-1)z_i)\ \ge\
 (1-z_i)P_i(1)+z_i P_i(\Lambda).
\]
Minimise the sum of the chords plus the constant by the linear
step. We reconstruct the gradient, matrix test and endpoint
allowances independently. We retain stronger unrestricted proofs
at the same or larger caps, and feasible weights at smaller caps.
For smaller caps, 32 Cityscapes and 11 MUSES zero-margin wins
use an archived sign when the numerical bound alone is
insufficient. These signs add no numerical margin.
A group-only lower bound cannot be transferred to fixed shares.

\paragraph{Scope of the comparison.}
Table~\ref{tab:share-report} uses the original orientation and
grouping for all pairs. We designed this analysis after observing
the contrast between individual and group weights. A pair can
leave the joint column as the cap grows because group protection
can fail. This happens to MUSES 9/5 between 1.50 and 1.75.
Before the additional fits in Section~S15, the twofold
fixed-share intervals still containing zero were
$[-0.014347,0.009636]$ for Cityscapes 8/3 and
$[-0.262177,0.236531]$ for MUSES 9/4, rounded outwards.
With a positive original interval, seven of the eleven Cityscapes
reversals have a demonstrated deficit exceeding 0.25 points, one
exceeds 0.5 and none of the eleven witnesses exceeds one point.
The other 12 Cityscapes pairs all have intervals containing zero
and all reverse at fixed shares. These are separate witnesses.
\paragraph{Reproducible illustration.}
In \texttt{experiments}, run \texttt{python3 -IB compare\_shares.py demo}.
The two groups each contain the same two synthetic observations.
For the one scored class, the leader has intersections $(80,20)$
and unions $(100,80)$ in each group. Its rival has $(50,46)$
and $(100,92)$. Every group-only weighting gives a lead of
$50/9$ points. Assigning weights $(1,2)$ inside each group
keeps the shares equal and gives $-50/13$ points. The command
also accepts authorised integer counts and an ordered group vector.

\paragraph{The same sizes with different membership.}
Call the two observations above A and B, and start with two
copies of each. In the partition AB$|$AB, every group contains
equal numbers of A and B. Its group-only lead is therefore
$50/9$. At fixed shares the largest possible ratio of total B
weight to total A weight at two is two, attained by the displayed
weights. The leader's IoU decreases as this ratio rises, while
the rival's stays at $1/2$. Thus the minimum is $-50/13$. Repartitioning as AA$|$BB
exchanges the two minima. Equal group shares force equal total A
and B weights, while group-only weights now permit twice as much
weight on B. The dimension of either feasible set stays unchanged.
\begin{table}[htbp]
\centering\small
\setlength{\tabcolsep}{4.5pt}
\caption{Fixed-share results by cap and required lead. Each triple counts
protected, refuted and open strict claims, in that order. Full lets unit
weights vary within the cap. Group uses one weight per group. Fixed preserves the
observed group shares. A joint case has group-only protection and a
strictly negative fixed-share witness at the same cap.}
\label{tab:share-report}
\begin{tabular*}{\linewidth}{@{\extracolsep{\fill}}llrrrrrr@{}}
\toprule
 & & \multicolumn{4}{c}{All 45 pairs} & \multicolumn{2}{c}{Positive interval}\\
\cmidrule(lr){3-6}\cmidrule(l){7-8}
Panel & Cap & Full & Group & Fixed & Joint & Fixed & Joint\\
\midrule
Cityscapes & 1.25 & 38/7/0 & 44/1/0 & 38/7/0 & 6 & 33/0/0 & 0\\
 & 1.50 & 32/13/0 & 44/1/0 & 32/13/0 & 12 & 32/1/0 & 1\\
 & 1.75 & 25/20/0 & 44/1/0 & 25/20/0 & 19 & 25/8/0 & 8\\
 & 2 & 21/23/1 & 44/1/0 & 21/23/1 & 22 & 21/11/1 & 11\\
\addlinespace
MUSES & 1.25 & 44/1/0 & 44/1/0 & 44/1/0 & 0 & 39/0/0 & 0\\
 & 1.50 & 42/3/0 & 44/1/0 & 42/3/0 & 2 & 39/0/0 & 0\\
 & 1.75 & 42/3/0 & 43/2/0 & 42/3/0 & 1 & 39/0/0 & 0\\
 & 2 & 39/6/0 & 43/2/0 & 39/5/1 & 3 & 39/0/0 & 0\\
\bottomrule
\end{tabular*}

\medskip
\begin{tabular*}{\linewidth}{@{\extracolsep{\fill}}lrrrrrr@{}}
\toprule
 & & & \multicolumn{4}{c}{Fixed shares among pairs with $D>\tau$}\\
\cmidrule(l){4-7}
Panel & $\tau$ & $D\le\tau$ & 1.25 & 1.50 & 1.75 & 2\\
\midrule
Cityscapes & 0.25 & 2 & 21/9/13 & 21/17/5 & 21/21/1 & 21/22/0\\
 & 0.5 & 9 & 20/8/8 & 20/13/3 & 20/15/1 & 20/16/0\\
 & 1 & 20 & 16/4/5 & 16/5/4 & 16/8/1 & 16/9/0\\
 & 2 & 27 & 13/2/3 & 13/3/2 & 13/3/2 & 13/5/0\\
\addlinespace
MUSES & 0.25 & 1 & 39/0/5 & 39/2/3 & 39/4/1 & 39/5/0\\
 & 0.5 & 1 & 37/2/5 & 37/4/3 & 37/4/3 & 37/6/1\\
 & 1 & 2 & 34/3/6 & 34/3/6 & 34/6/3 & 34/7/2\\
 & 2 & 5 & 33/4/3 & 33/6/1 & 33/6/1 & 33/7/0\\
\bottomrule
\end{tabular*}

\medskip
\begin{minipage}{\linewidth}
\footnotesize
The upper block tests a zero margin. The original paired intervals
were positive for 33 Cityscapes and 39 MUSES pairs. All fixed-share
refutations at zero were strict reversals. Full and Group use the
archived grid and twofold bounds, including the refined group bound
on MUSES 8/3. Below two, 43 fixed-share wins use only the sign of an
unrestricted guarantee. The lower block uses numerical bounds for
positive margins in points and separates failures at the original weights.
\end{minipage}
\end{table}

\paragraph{Individual and grouped bounds.}
Table~\ref{tab:cityframe} compares frames with cities on Cityscapes.
Table~\ref{tab:muses} compares recordings with weather and time
groups on MUSES. Unit intervals show the original ungrouped
computation. Group intervals intersect the earlier checks with
the continuous refinement above. A dagger on a lower endpoint
indicates no recorded loss and no proof through five.

\begin{table}[!htbp]\centering
\caption{Cityscapes. Initial frame bounds and refined city bounds, leader first. Section~\ref{sec:si-wide} includes the later check of the open frame comparison.}\label{tab:cityframe}
\scriptsize\setlength{\tabcolsep}{3pt}
\begin{adjustbox}{max width=\linewidth}
\begin{tabular}{@{}lrrrrrr@{}}\toprule
Pair & $D$ & Resampled $D$ & Unit $B_2$ & Group $B_2$ & Unit $\rad$ & Group $\rad$ \\
\midrule
2/1 & 2.193 & $[1.29,3.14]$ & $[0.863,0.871]$ & $[2.0184,2.0185]$ & $(2.441,3.088]$ & $>5.00000$ \\
3/1 & 4.635 & $[3.93,5.57]$ & $[3.320,3.323]$ & $[4.5291,4.5292]$ & $>5.000$ & $>5.00000$ \\
4/1 & 5.309 & $[4.42,6.44]$ & $[3.795,3.796]$ & $[5.0705,5.0706]$ & $>5.000$ & $>5.00000$ \\
5/1 & 6.294 & $[5.39,7.55]$ & $[4.626,4.627]$ & $[6.1590,6.1591]$ & $>5.000$ & $>5.00000$ \\
6/1 & 6.027 & $[5.21,7.07]$ & $[4.557,4.558]$ & $[5.8261,5.8263]$ & $>5.000$ & $>5.00000$ \\
7/1 & 5.565 & $[4.56,6.77]$ & $[3.822,3.831]$ & $[5.5038,5.5039]$ & $>4.658^{\dagger}$ & $>5.00000$ \\
8/1 & 5.982 & $[4.86,7.29]$ & $[4.151,4.158]$ & $[5.9309,5.9310]$ & $>4.820^{\dagger}$ & $>5.00000$ \\
9/1 & 6.700 & $[5.61,8.05]$ & $[4.782,4.785]$ & $[6.5990,6.5991]$ & $>5.000$ & $>5.00000$ \\
10/1 & 6.562 & $[5.43,7.95]$ & $[4.472,4.477]$ & $[6.3829,6.3830]$ & $>4.360^{\dagger}$ & $>5.00000$ \\
3/2 & 2.442 & $[1.73,3.35]$ & $[1.290,1.295]$ & $[2.3798,2.3799]$ & $(3.000,4.346]$ & $>5.00000$ \\
4/2 & 3.116 & $[2.48,4.03]$ & $[1.936,1.938]$ & $[3.0306,3.0307]$ & $>3.731^{\dagger}$ & $>5.00000$ \\
5/2 & 4.101 & $[3.30,5.25]$ & $[2.726,2.727]$ & $[4.0100,4.0101]$ & $>4.620^{\dagger}$ & $>5.00000$ \\
6/2 & 3.834 & $[3.13,4.71]$ & $[2.605,2.608]$ & $[3.7066,3.7067]$ & $>4.619^{\dagger}$ & $>5.00000$ \\
7/2 & 3.372 & $[2.52,4.42]$ & $[1.884,1.891]$ & $[3.2726,3.2727]$ & $>3.117^{\dagger}$ & $>5.00000$ \\
8/2 & 3.789 & $[3.02,4.80]$ & $[2.367,2.370]$ & $[3.6857,3.6858]$ & $>3.698^{\dagger}$ & $>5.00000$ \\
9/2 & 4.506 & $[3.63,5.57]$ & $[2.928,2.931]$ & $[4.3159,4.3160]$ & $>4.079^{\dagger}$ & $>5.00000$ \\
10/2 & 4.369 & $[3.48,5.51]$ & $[2.605,2.608]$ & $[4.1907,4.1908]$ & $>3.444^{\dagger}$ & $>5.00000$ \\
4/3 & 0.675 & $[0.09,1.28]$ & $[-0.277,-0.267]$ & $[0.5412,0.5414]$ & $(1.644,1.646]$ & $>5.00000$ \\
5/3 & 1.660 & $[1.10,2.41]$ & $[0.680,0.687]$ & $[1.5820,1.5821]$ & $(2.468,3.306]$ & $>5.00000$ \\
6/3 & 1.393 & $[0.92,1.91]$ & $[0.502,0.507]$ & $[1.2234,1.2235]$ & $(2.329,3.016]$ & $>5.00000$ \\
7/3 & 0.931 & $[0.19,1.78]$ & $[-0.390,-0.383]$ & $[0.8926,0.8928]$ & $(1.633,1.634]$ & $>5.00000$ \\
8/3 & 1.347 & $[0.49,2.30]$ & $[-0.015,0.009]$ & $[1.3058,1.3059]$ & $(1.985,2.010]$ & $>5.00000$ \\
9/3 & 2.065 & $[1.13,3.04]$ & $[0.581,0.589]$ & $[1.9019,1.9020]$ & $(2.170,2.633]$ & $>5.00000$ \\
10/3 & 1.928 & $[0.99,2.89]$ & $[0.354,0.385]$ & $[1.7723,1.7724]$ & $(2.113,2.357]$ & $>5.00000$ \\
5/4 & 0.985 & $[0.40,1.71]$ & $[-0.020,-0.018]$ & $[0.8969,0.8970]$ & $(1.972,1.975]$ & $>5.00000$ \\
6/4 & 0.718 & $[0.19,1.26]$ & $[-0.193,-0.186]$ & $[0.6301,0.6302]$ & $(1.732,1.734]$ & $>5.00000$ \\
7/4 & 0.256 & $[-0.52,1.02]$ & $[-1.015,-1.004]$ & $[0.1043,0.1044]$ & $(1.151,1.152]$ & $(3.52270,3.52328]$ \\
8/4 & 0.673 & $[-0.26,1.54]$ & $[-0.655,-0.631]$ & $[0.5240,0.5241]$ & $(1.434,1.435]$ & $>5.00000$ \\
9/4 & 1.390 & $[0.30,2.41]$ & $[-0.128,-0.106]$ & $[1.2177,1.2178]$ & $(1.895,1.904]$ & $>5.00000$ \\
10/4 & 1.253 & $[0.24,2.23]$ & $[-0.366,-0.338]$ & $[1.1057,1.1058]$ & $(1.732,1.735]$ & $>5.00000$ \\
5/6 & 0.267 & $[-0.22,0.96]$ & $[-0.665,-0.661]$ & $[0.1807,0.1808]$ & $(1.222,1.223]$ & $>5.00000$ \\
5/7 & 0.729 & $[0.24,1.31]$ & $[-0.347,-0.313]$ & $[0.6365,0.6367]$ & $(1.611,1.612]$ & $>5.00000$ \\
5/8 & 0.312 & $[-0.37,1.23]$ & $[-0.886,-0.875]$ & $[0.2112,0.2113]$ & $(1.198,1.199]$ & $>5.00000$ \\
9/5 & 0.405 & $[-0.51,1.10]$ & $[-0.985,-0.960]$ & $[0.3058,0.3059]$ & $(1.242,1.243]$ & $>5.00000$ \\
10/5 & 0.268 & $[-0.64,0.99]$ & $[-1.229,-1.209]$ & $[0.1806,0.1807]$ & $(1.142,1.143]$ & $>5.00000$ \\
6/7 & 0.462 & $[-0.24,1.07]$ & $[-0.708,-0.697]$ & $[0.2780,0.2781]$ & $(1.325,1.326]$ & $>5.00000$ \\
6/8 & 0.045 & $[-0.80,0.83]$ & $[-1.260,-1.250]$ & $[-0.1474,-0.1473]$ & $(1.026,1.027]$ & $(1.18026,1.18027]$ \\
9/6 & 0.672 & $[-0.19,1.55]$ & $[-0.654,-0.634]$ & $[0.5341,0.5342]$ & $(1.436,1.438]$ & $>5.00000$ \\
10/6 & 0.535 & $[-0.29,1.44]$ & $[-0.940,-0.907]$ & $[0.4593,0.4595]$ & $(1.300,1.301]$ & $>5.00000$ \\
8/7 & 0.416 & $[-0.24,1.03]$ & $[-0.596,-0.578]$ & $[0.4119,0.4121]$ & $(1.344,1.345]$ & $>5.00000$ \\
9/7 & 1.134 & $[0.31,1.84]$ & $[-0.153,-0.128]$ & $[1.0027,1.0028]$ & $(1.864,1.870]$ & $>5.00000$ \\
10/7 & 0.997 & $[0.25,1.74]$ & $[-0.389,-0.372]$ & $[0.8269,0.8270]$ & $(1.665,1.666]$ & $>5.00000$ \\
9/8 & 0.718 & $[0.09,1.36]$ & $[-0.384,-0.377]$ & $[0.5794,0.5795]$ & $(1.589,1.590]$ & $>5.00000$ \\
10/8 & 0.580 & $[0.05,1.19]$ & $[-0.590,-0.573]$ & $[0.4015,0.4016]$ & $(1.430,1.431]$ & $>5.00000$ \\
9/10 & 0.137 & $[-0.51,0.71]$ & $[-0.951,-0.942]$ & $[0.0646,0.0647]$ & $(1.093,1.094]$ & $(4.32836,4.32857]$ \\
\bottomrule
\end{tabular}
\end{adjustbox}
\end{table}

\begin{table}[!htbp]\centering
\caption{MUSES. Initial recording bounds and refined group bounds, leader first. For \GroupWidePairs, outward rounding widens the group threshold brackets from less than $\GroupWidthLimit$ to $\GroupWidthPrinted$ in ratio.}\label{tab:muses}
\scriptsize\setlength{\tabcolsep}{3pt}
\begin{adjustbox}{max width=\linewidth}
\begin{tabular}{@{}lrrrrrr@{}}\toprule
Pair & $D$ & Resampled $D$ & Unit $B_2$ & Group $B_2$ & Unit $\rad$ & Group $\rad$ \\
\midrule
2/1 & 4.254 & $[2.95,5.38]$ & $[2.824,2.905]$ & $[3.3926,3.3927]$ & $>2.790^{\dagger}$ & $>5.00000$ \\
3/1 & 8.111 & $[6.87,9.31]$ & $[6.527,6.779]$ & $[7.5153,7.5155]$ & $>4.095^{\dagger}$ & $>5.00000$ \\
4/1 & 12.978 & $[11.44,14.26]$ & $[11.342,11.521]$ & $[12.2367,12.2369]$ & $>5.000$ & $>5.00000$ \\
5/1 & 14.031 & $[12.02,15.70]$ & $[12.143,12.288]$ & $[13.1544,13.1546]$ & $>5.000$ & $>5.00000$ \\
6/1 & 15.053 & $[13.19,16.62]$ & $[13.185,13.332]$ & $[14.1876,14.1878]$ & $>5.000$ & $>5.00000$ \\
7/1 & 2.053 & $[0.55,3.72]$ & $[0.287,0.331]$ & $[1.3672,1.3674]$ & $(2.124,2.287]$ & $>5.00000$ \\
8/1 & 8.857 & $[7.14,10.45]$ & $[6.798,6.934]$ & $[7.9673,7.9675]$ & $>3.306^{\dagger}$ & $>5.00000$ \\
9/1 & 15.226 & $[12.41,17.61]$ & $[12.506,12.546]$ & $[13.0421,13.0422]$ & $>5.000$ & $>5.00000$ \\
10/1 & 17.970 & $[15.13,20.19]$ & $[15.296,15.308]$ & $[15.8192,15.8193]$ & $>5.000$ & $>5.00000$ \\
3/2 & 3.857 & $[2.66,5.26]$ & $[2.361,2.461]$ & $[3.3412,3.3414]$ & $>2.440^{\dagger}$ & $>5.00000$ \\
4/2 & 8.724 & $[7.44,9.92]$ & $[7.320,7.383]$ & $[7.8985,7.8987]$ & $>5.000$ & $>5.00000$ \\
5/2 & 9.777 & $[8.04,11.36]$ & $[8.123,8.134]$ & $[8.8315,8.8317]$ & $>5.000$ & $>5.00000$ \\
6/2 & 10.800 & $[9.02,12.53]$ & $[9.036,9.062]$ & $[9.7458,9.7460]$ & $>5.000$ & $>5.00000$ \\
2/7 & 2.201 & $[0.56,3.74]$ & $[0.429,0.644]$ & $[1.5303,1.5305]$ & $(2.000,2.669]$ & $>5.00000$ \\
8/2 & 4.603 & $[3.17,6.12]$ & $[2.821,2.906]$ & $[3.8447,3.8449]$ & $>2.371^{\dagger}$ & $>5.00000$ \\
9/2 & 10.972 & $[8.36,13.59]$ & $[8.072,8.092]$ & $[8.5932,8.5933]$ & $>3.941^{\dagger}$ & $>5.00000$ \\
10/2 & 13.716 & $[11.13,16.24]$ & $[10.831,10.858]$ & $[11.3388,11.3389]$ & $>5.000$ & $>5.00000$ \\
4/3 & 4.867 & $[3.46,5.98]$ & $[3.554,3.661]$ & $[4.3717,4.3718]$ & $>3.258^{\dagger}$ & $>5.00000$ \\
5/3 & 5.920 & $[4.03,7.39]$ & $[4.241,4.306]$ & $[5.2853,5.2855]$ & $>3.576^{\dagger}$ & $>5.00000$ \\
6/3 & 6.943 & $[5.30,8.32]$ & $[5.390,5.414]$ & $[6.1348,6.1350]$ & $>4.541^{\dagger}$ & $>5.00000$ \\
3/7 & 6.058 & $[4.29,7.57]$ & $[4.172,4.306]$ & $[5.4263,5.4265]$ & $>2.742^{\dagger}$ & $>5.00000$ \\
8/3 & 0.746 & $[-0.56,2.03]$ & $[-0.891,-0.770]$ & $[0.1988,0.1990]$ & $(1.396,1.397]$ & $(2.50725,2.50826]$ \\
9/3 & 7.115 & $[4.33,9.66]$ & $[4.309,4.318]$ & $[5.0318,5.0319]$ & $>2.782^{\dagger}$ & $>5.00000$ \\
10/3 & 9.860 & $[7.25,12.01]$ & $[7.290,7.292]$ & $[7.7277,7.7278]$ & $>3.810^{\dagger}$ & $>5.00000$ \\
5/4 & 1.053 & $[-0.15,2.19]$ & $[-0.177,-0.141]$ & $[0.5316,0.5318]$ & $(1.842,1.853]$ & $(3.80434,3.80535]$ \\
6/4 & 2.076 & $[1.02,3.11]$ & $[0.835,0.855]$ & $[1.4816,1.4818]$ & $(2.082,3.259]$ & $>5.00000$ \\
4/7 & 10.925 & $[8.81,12.62]$ & $[8.815,8.995]$ & $[9.9308,9.9310]$ & $>5.000$ & $>5.00000$ \\
4/8 & 4.121 & $[2.62,5.44]$ & $[2.407,2.519]$ & $[3.5472,3.5474]$ & $>2.343^{\dagger}$ & $>5.00000$ \\
9/4 & 2.248 & $[-0.27,4.85]$ & $[-0.263,-0.229]$ & $[0.4407,0.4408]$ & $(1.862,1.870]$ & $(2.42700,2.42773]$ \\
10/4 & 4.993 & $[2.42,7.45]$ & $[2.598,2.611]$ & $[3.0961,3.0962]$ & $(2.373,4.304]$ & $>5.00000$ \\
6/5 & 1.022 & $[-0.06,2.21]$ & $[-0.122,-0.098]$ & $[0.6339,0.6340]$ & $(1.868,1.883]$ & $>5.00000$ \\
5/7 & 11.978 & $[9.38,14.17]$ & $[9.595,9.838]$ & $[10.8257,10.8258]$ & $>5.000$ & $>5.00000$ \\
5/8 & 5.175 & $[3.43,6.67]$ & $[3.383,3.390]$ & $[4.6514,4.6516]$ & $>2.713^{\dagger}$ & $>5.00000$ \\
9/5 & 1.195 & $[-1.30,4.10]$ & $[-1.420,-1.395]$ & $[-0.6092,-0.6091]$ & $(1.365,1.366]$ & $(1.56748,1.56749]$ \\
10/5 & 3.939 & $[1.46,6.63]$ & $[1.578,1.604]$ & $[2.3922,2.3923]$ & $(2.159,3.294]$ & $>5.00000$ \\
6/7 & 13.001 & $[10.61,14.95]$ & $[10.580,10.695]$ & $[11.6444,11.6445]$ & $>5.000$ & $>5.00000$ \\
6/8 & 6.197 & $[4.44,7.66]$ & $[4.301,4.362]$ & $[5.3786,5.3788]$ & $>3.049^{\dagger}$ & $>5.00000$ \\
9/6 & 0.173 & $[-2.30,2.77]$ & $[-2.326,-2.242]$ & $[-1.4474,-1.4472]$ & $(1.048,1.049]$ & $(1.07707,1.07708]$ \\
10/6 & 2.917 & $[0.46,5.40]$ & $[0.666,0.728]$ & $[1.5218,1.5219]$ & $(2.045,2.505]$ & $>5.00000$ \\
8/7 & 6.804 & $[5.06,8.38]$ & $[4.973,5.070]$ & $[6.0849,6.0851]$ & $>3.310^{\dagger}$ & $>5.00000$ \\
9/7 & 13.173 & $[9.86,16.02]$ & $[9.847,9.858]$ & $[10.6570,10.6572]$ & $>4.278^{\dagger}$ & $>5.00000$ \\
10/7 & 15.917 & $[12.62,18.60]$ & $[12.827,12.828]$ & $[13.2595,13.2596]$ & $>5.000$ & $>5.00000$ \\
9/8 & 6.369 & $[3.47,9.04]$ & $[3.572,3.581]$ & $[4.2979,4.2980]$ & $>2.586^{\dagger}$ & $>5.00000$ \\
10/8 & 9.114 & $[6.55,11.45]$ & $[6.649,6.663]$ & $[7.1708,7.1710]$ & $>3.822^{\dagger}$ & $>5.00000$ \\
10/9 & 2.744 & $[0.94,4.58]$ & $[0.986,1.004]$ & $[1.9722,1.9723]$ & $(2.000,3.065]$ & $>5.00000$ \\
\bottomrule
\end{tabular}
\end{adjustbox}
\end{table}

\FloatBarrier

\section{A broader retrospective search}\label{sec:si-wide}

\subsection{Limits of the fixed-factor comparison}

For the general solver we used one common variable $w_i\in[1,A]$
per unit. Within a model and class let $U=\sum_i u_i$. Introduce
$1\le d\le A$ and $0\le r\le1$ and impose
\[
 d=\sum_i u_iw_i/U,\qquad rd=\sum_i t_iw_i/U .
\]
Minimise $100/K$ times the signed sum of the $r$ variables.
The normalisation keeps the denominator variables on the scale
of the image weights. We used the SCIP optimisation suite
\citep{hojny2025scip}, one thread, wall-clock timing, a
ten-second solve limit and a 3,000 MB solver memory limit.
The unit-weight feasible point was supplied. We used the
default search strategy. After clipping the incumbent to
$[1,A]$ and rounding to a grid of $10^{-6}$ we checked its
admissibility and recomputed the objective with integers.
That value is a feasible endpoint. The dual estimate can be
affected by numerical tolerances. Its difference from the
recomputed feasible value is a diagnostic.

All 92 calls, comprising the two complete panels at two and
the two additional BDD100K comparisons at 1.16, reached the time limit.
The longest observed twofold solve lasted 10.231 seconds
after rounding up. On 8/4 at 1.16 the dual estimate and
recomputed incumbent were $-1.014$ and $-0.089$ points.
On 10/9 they were $-0.872$ and $0.136$. The latter call
did not establish the strict win. We made one timed run
per case in CPU batches. Timings include the proposal and
the small matrix check for our procedure. They exclude
reading input files, loading libraries and a subsequent
verification by another implementation. We do not infer
precise speed ratios from these measurements.

\paragraph{Comparison with the previous reference intervals.}
For the same unweighted leaders, we matched each calculation to
the twofold reference interval retained for the earlier sample
study. Those intervals used a mixture of affine lower bounds,
a separate classwise bound and feasible search, with additional
quadratic checks on difficult BDD100K cases. Their median widths
were 0.443 and 1.099 points on VOC and BDD100K, respectively.
The old intervals settled 33 wins and 11 reversals on VOC and
35 wins and 10 reversals on BDD100K. Only VOC 7/2 remained open.
These reference calculations had different budgets. We compare
the saved evidence, without inferring relative speeds.

\subsection{Tightening the general solver comparison}

The first formulation leaves each class ratio between zero and
one. For the second formulation we solved the two single-ratio
problems on $[1,2]^n$ for each model and class using integer
residuals, then expanded the endpoints outwards by one floating
point step within $[0,1]$. A separate check sorted the nonzero
union contributions by $t_i/u_i$, scanned the prefixes in both
directions and evaluated the exact residual at the chosen extrema.
Every bound agreed. The denominator bounds $[1,2]$ are already
sharp since both constant weight vectors are feasible.
We assigned branching priority 1,000 to the $4K$ ratio and
denominator variables, leaving the weight variables at default
priority. This favours branching on these auxiliaries. It does
not forbid other branches.

We supplied the original weighting and the twelve-point search
candidate. Both starts were accepted on all 90 pairs. We used
SCIP 10.0 through PySCIPOpt 6.0.0 with one solver and LP thread,
a 3,100 MB memory limit and a wall clock. The nominal ten and
sixty second observations come from continuing each solve.
The median preparation time was 0.496 seconds separately.
Every call reached its time limit. The clocks ran slightly past
their targets, with maximum observed wall times of 10.226 and
60.110 seconds rounded upwards. At ten seconds 45 runs had
visited only the root node. At sixty every run had visited at
least ten nodes. Each rounded incumbent was checked against
the integer counts. Table~\ref{tab:si-scip} compares both
formulations at ten seconds and tracks the tightened one
through sixty seconds.

\begin{table}[htbp]
\centering\small
\caption{Twofold solver diagnostics. Positive dual estimates are
numerical. A loss requires an exactly evaluated feasible weighting.
The first row uses the original formulation with class ratios
in $[0,1]$. All rows use the same 90 input pairs.}
\label{tab:si-scip}
\begin{tabular}{@{}lrrr@{}}
\toprule
Setup & Positive duals & Losses & Root only\\\midrule
Original, 10 seconds & 23 & 20 & 45 \\
Tightened, 10 seconds & 45 & 21 & 45\\
Tightened, 60 seconds & 46 & 21 & 0\\
\bottomrule
\end{tabular}
\end{table}

The median checked incumbent minus dual fell from 3.186 to
2.799 points between the two tightened checkpoints. The warm
start already contains feasible losses, so this count is not
evidence that the solver discovered them independently. Neither
the initial nor the strengthened comparison identifies the effect
of any one modelling choice.

Four comparisons were selected for continuation to 600 seconds
on the basis of known disagreements. On VOC 6/1 and 10/8 the
final numerical dual and checked lead were $(-3.494,-2.105)$
and $(0.384,1.292)$ points. On BDD100K 5/7 and 8/7 they were
$(-2.634,0.767)$ and $(-2.907,0.806)$ points. These calls
also timed out, taking at most 600.042 seconds. The numerical
lower estimates for the last three do not establish the one-point
VOC or the half-point BDD100K guarantees.

\paragraph{Time accounting and earlier feasible points.}
The original quadratic timing in the last two tables uses the
sum of the feasible proposal time and the time to produce the
verified twofold lower value, excluding output and a separate
reader pass. Its maximum was 6.797254 seconds rounded up,
displayed as 6.80 for BDD100K 6/3. Including profile inversion
and writing the proof gives a maximum of 6.802 seconds rounded
up. These are measurements on different workers and single
runs. The earlier interval on VOC 7/2 was $[-0.3677,0.2907]$.
The new construction supplies a positive lower endpoint but
its own upper endpoint of 0.2910 is weaker. Reporting each
method's own feasible point makes the comparison reproducible.
For a practical guarantee retain the best verified endpoints.

\paragraph{An additional check of open cases.}
Seven ungrouped decisions still lacked a sign relative to their
requested margin after the group-only refinement. They concerned
VOC 7/2 and 4/6, BDD100K 9/5 and 9/8, Cityscapes 8/3 and
MUSES 2/7 and 10/9. We increased the fit from 180 to 720
iterations and tried box-constrained local optimisation from
the previous proposal and the midpoint. Exact replay of the new
proofs and rounded candidate scores left all seven open.
This follow-up is excluded from the timing comparison.

\subsection{Search through a factor of five}\label{par:affine26}

The extended analysis uses more calculations than the direct
procedure through two. It neither enters the timing comparison
nor supplies the 21 primary upper endpoints. It retains
the strongest actual certificates and feasible scores from
the following retrospective steps. Table~\ref{tab:wide-five}
reports how many thresholds we could bracket and how often
their order contradicted the order of the original leads.

\paragraph{Outer factors.}
Start with two and five, and include 29/25 on the primary panels.
Seek smaller feasible losses by midpoint trials on a $1/1024$
grid. Seek larger safe factors separately. At any trial a
nonpositive lower bound or a positive witness changes the
schedule only. Keep the greatest proven safe factor and the
smallest witnessed loss across all the trials, irrespective of
the order in which the computed bounds succeeded. For a
witnessed loss refine the upper trial to the $2^{-20}$ grid
using direct integer pooling. Evaluate the quadratic at two
and at that last witness, or at five if no loss was found.
Take the maximum over the previously safe endpoints and the
verified left-fixed and centred profiles. Use the two additional
BDD100K proofs at 1.16 on their own pairs. There is no assumption
that heuristic searches find all possible changes of sign.

\begin{table}[!tbp]
\centering
\caption{What was established through five. Every component of the
first three numeric columns is a count of comparisons. The last
two columns concern pairs of comparisons with provably ordered
thresholds. An inversion means that the original gap was larger
for the less stable comparison.}\label{tab:wide-five}
\small\setlength{\tabcolsep}{4pt}
\begin{tabular}{@{}lrrrrr@{}}
\toprule
Pool & Bracketed & Beyond five & Open & Ordered & Inversions\\
\midrule
VOC & 31 & 10 & 4 & 814 & 27\\
BDD100K & 29 & 1 & 15 & 643 & 3\\
\bottomrule
\end{tabular}
\end{table}

\paragraph{Initial lower bounds.}
We describe the two initial checks because they affect the
wide-factor table. The first fixes coordinates with known
derivative sign. On each subbox minimise and maximise each
class ratio by the signed-residual iteration of
Section~\ref{sec:si-check}. The denominator lies between its
values at the lower and upper corner. In the signed derivative
$(\pm1)(t_i-r u_i)/(u^\top w)$ choose the smallest numerator,
then the lower denominator for a negative numerator or the
upper denominator otherwise. Repeat for the negative derivative.
Sum across classes and models. When the derivative is everywhere
nonnegative, the low endpoint minimises in that coordinate for
every setting of the others. A nonpositive derivative selects
the high endpoint. All fixes in one pass hold on the entire
pre-pass box, so applying them consecutively preserves a
minimiser. Stop after 16 passes or when no further change occurs.

Clip the trial vertex to the reduced box and call it $v$.
For each term the difference in ratio from $v$ is
$(t-R(v)u)^\top(w-v)/(u^\top w)$. Bound the denominator as
above and sum bounds on each signed coefficient and its negative.
For each coordinate take the minimum of zero and each directional
lower coefficient times the available distance in its direction.
Add these changes to the lead at $v$. Also evaluate without
coordinate fixing. Scale the factor to integer endpoints $b,a$
when $A=a/b$ and take downward floors at $10^{-15}$ for each
signed lower contribution before summing.

\paragraph{An affine relaxation.}
For one class use the article's residuals and shares at $\ones$.
Set $P=x_0-x_1$, $Q=\beta_0-\beta_1$, $V=x_1$, $C=\beta_1$, $B=\beta_0$,
$q=Q^\top w$ and $y=V^\top w/(C^\top w)$. The classwise
change equals $r=(P^\top w-yq)/(B^\top w)$.
Let $\alpha\le y\le\beta$, $s\le q\le t$ and $u\le r\le v$.
Bound $q$ by its two box extrema, $y$ by ratio iteration and
$r$ by ratio iteration at both endpoints of the $y$ interval.
Since $s\le0\le t$ and $C^\top w\le A$,
\begin{align*}
 yq&\le \alpha q+t\{\beta-\alpha+(V-\beta C)^\top w/A\},\\
 yq&\le \beta q+s\{\alpha-\beta+(V-\alpha C)^\top w/A\}.
\end{align*}
These follow by expanding the nonnegative products
$(y-\alpha)(t-q)$ and $(\beta-y)(q-s)$, respectively.
Subtract either right side from $P^\top w$ to get
$H(w)\le rB^\top w$. This yields two affine lower bounds
$u+(H(w)-uB^\top w)/A$ and $v+H(w)-vB^\top w$.
For the first, $r-u\ge0$ and $B^\top w\le A$.
For the second, $r-v\le0$ and $B^\top w\ge1$.
Include the constant $u$ as a fifth lower bound.

Use any convex combination per class, add the original score
and minimise the summed affine function by coefficient sign.
For reproducibility start uniformly. At each of 96 iterations
take the minimising vertex of the mixture, breaking zero slopes
towards one. For each class subtract the mean of its five
plane values from each value and divide by the largest absolute
centred value or $10^{-10}$, whichever is larger. If $z$ is
a resulting component, multiply its share by
$\exp(2z/\sqrt j)$ at iteration $j$ starting at one, and
renormalise within class. Keep the first best pre-update weights.
Floor plane coefficients and intercepts at $10^{-15}$. Floor the
shares on a $2^{-32}$ grid and assign the remainder to the first
largest floored share. Check nonnegativity and the unit sum.
The final affine minimum uses integer arithmetic. A separate
reader recomputes the strongest retained check for each stored
box. The 741 retained checks cover endpoints and designated
factors, not every intermediate search proposal.

\paragraph{Ordering by thresholds.}
An ordered comparison of comparisons requires an upper endpoint
for the less stable member but only a safe endpoint for the other.
Since the lead there is strictly positive, equality of the two
numeric endpoints suffices for a strict ordering of thresholds.
Pairs of comparisons can share a model and many observations.
The ordering counts therefore describe the particular tables.
The absence of a linear ordering inversion among separated
comparisons does not extend to overlapping brackets.

\paragraph{A sensitivity check.}
When VOC model 9 is removed, the 36 comparisons permit
630 possible orders. We can still establish 535 of them, including
all 27 inversions by original lead. None of the separated orders
in either full panel or this smaller list contradicts the linear
order. The comparison concerns the rank order of thresholds.
It does not imply that the quantitative linear thresholds fall
inside their certified intervals.

\subsection{Decisions that require closer inspection}

\paragraph{Wider changes.}
The search through five combines the quadratic profiles with
earlier bounds and additional feasible searches.
Among 90 VOC and BDD100K pairs it brackets 60 thresholds, proves
eleven leads safe through five and leaves nineteen open at five.
No provably separated threshold order within either panel
contradicts Linear. Across the six schemes we recorded
discrepancies of at least 0.05 in ratio whenever a checked
endpoint established that size of error. Five estimates overstated
and ten understated stability. All five overstatements involved
groups. Just one remains demonstrably that large under the
equal-group convention. For 201 of the 270 comparisons the
available endpoints do not identify the direction of the error.
The 0.05 criterion describes the audit. It has no universal
interpretation as a meaningful change in performance.

Table~\ref{tab:exceptions} lists every disagreement and open
question for the original six schemes at two. An original lead, a bound
at a fixed ratio and the first loss are different quantities.
For example, on VOC 7/2 the lead remains positive at two,
but the interval still straddles a quarter point. No sign error
is needed for the stronger decision to remain unresolved.

\begin{table}[!htbp]\centering
\caption{Disagreements and unresolved decisions at two for the original six schemes. Intervals include grouped refinement and further checks of open cases. Linear uses the source units. Equal uses the mean over groups where applicable. The final column compares the source convention with the checked interval. A missed guarantee is a proved lead declined by Linear. A false assurance has a feasible counterexample. Open means neither outcome has a proof.}\label{tab:exceptions}
\scriptsize\setlength{\tabcolsep}{3pt}
\begin{adjustbox}{max width=\linewidth}
\begin{tabular}{@{}lrrrrrr@{}}\toprule
Panel & Pair & $\tau$ & Linear & Equal & $B_2$ & Decision \\
\midrule
VOC & 7/2 & 0.25 & 0.02477 & --- & $[0.17401,0.29066]$ & Open \\
VOC & 4/6 & 1 & 0.70627 & --- & $[0.98310,1.04727]$ & Open \\
VOC & 10/8 & 1 & 0.89283 & --- & $\VocWinnerInterval$ & Missed \\
BDD100K & 5/7 & 0.25 & 0.23427 & --- & $[0.74588,0.76720]$ & Missed \\
BDD100K & 5/7 & 0.5 & 0.23427 & --- & $[0.74588,0.76720]$ & Missed \\
BDD100K & 9/5 & 1 & 1.00359 & --- & $[0.98173,1.01149]$ & Open \\
BDD100K & 8/7 & 0.5 & 0.46827 & --- & $[0.76060,0.80581]$ & Missed \\
BDD100K & 9/8 & 2 & 1.77097 & --- & $[1.93269,2.00165]$ & Open \\
City frames & 6/3 & 0.5 & 0.46340 & --- & $[0.50207,0.50665]$ & Missed \\
City frames & 8/3 & 0 & -0.06019 & --- & $[-0.01435,0.00893]$ & Open \\
Recordings & 7/1 & 0.25 & 0.19652 & --- & $[0.28712,0.33017]$ & Missed \\
Recordings & 2/7 & 0.5 & 0.56120 & --- & $[0.43007,0.64374]$ & Open \\
Recordings & 10/9 & 1 & 0.83571 & --- & $[0.98698,1.00357]$ & Open \\
Cities & 2/1 & 2 & 1.97749 & 2.01230 & $[2.01842,2.01843]$ & Missed \\
Cities & 9/7 & 1 & 0.98667 & 0.98505 & $[1.00274,1.00275]$ & Missed \\
Weather and time & 9/4 & 0.5 & 0.56113 & 0.39779 & $[0.44076,0.44077]$ & False \\
Weather and time & 10/9 & 2 & 2.01156 & 2.00014 & $[1.97220,1.97228]$ & False \\
\bottomrule
\end{tabular}
\end{adjustbox}
\end{table}

\paragraph{Sensitivity to discrepancy size.}
Using the source convention after refinement, the checked
thresholds establish six overstatements and 28 understatements
by at least 0.01 in ratio. At 0.05 the corresponding counts are
five and ten, and at 0.10 they are five and three. Separately,
for the worst lead at two the counts of overstatements and
understatements are 11 and 96 at 0.10 points, two and 39 at
0.25 points, and zero and one at 0.50 points. Each count is
a lower bound because some intervals are still wide. A large
difference need not change the answer for a particular margin.
Tables~\ref{tab:vocmore} and~\ref{tab:bddmore} give the solver
results at two and the extended search results through five
for each VOC and BDD100K pair, respectively.
\begin{table}[!htbp]\centering
\caption{VOC. Numerical solver comparison at two and extended range through five.}\label{tab:vocmore}
\scriptsize\setlength{\tabcolsep}{3.3pt}
\begin{adjustbox}{max width=\linewidth}
\begin{tabular}{@{}lrrrrrrr@{}}\toprule
Pair & Dual & Feas. & Nodes & Build & Check & Width & $\rad$ to 5 \\
\midrule
2/1 & -4.030 & 0.801 & 437 & 0.09 & 0.76 & 0.0250 & $(2.219,2.443]$ \\
3/1 & -8.198 & -4.014 & 638 & 0.09 & 0.80 & 0.0175 & $(1.144,1.145]$ \\
4/1 & 0.280 & 4.041 & 584 & 0.08 & 0.84 & 0.0200 & $(3.264,4.222]$ \\
5/1 & 2.058 & 5.627 & 655 & 0.08 & 0.96 & 0.0164 & $>3.939^{\dagger}$ \\
6/1 & -5.968 & -2.105 & 635 & 0.07 & 0.98 & 0.0198 & $(1.494,1.495]$ \\
7/1 & -0.077 & 3.317 & 656 & 0.08 & 0.98 & 0.1091 & $(2.513,2.942]$ \\
8/1 & 2.297 & 5.389 & 707 & 0.08 & 0.74 & 0.0481 & $(3.045,3.898]$ \\
1/9 & 57.671 & 59.281 & 1266 & 0.06 & 0.76 & 0.0878 & $>5$ \\
10/1 & 6.760 & 9.360 & 616 & 0.06 & 0.73 & 0.0128 & $>4.785^{\dagger}$ \\
2/3 & -6.726 & -2.618 & 707 & 0.06 & 0.87 & 0.0460 & $(1.426,1.427]$ \\
4/2 & -2.841 & 0.761 & 671 & 0.06 & 0.86 & 0.0393 & $(2.153,2.309]$ \\
5/2 & -0.767 & 2.700 & 515 & 0.06 & 0.85 & 0.0300 & $(2.903,3.518]$ \\
2/6 & -8.662 & -4.914 & 804 & 0.06 & 0.98 & 0.0228 & $(1.075,1.076]$ \\
7/2 & -2.894 & 0.291 & 612 & 0.06 & 0.86 & 0.1256 & $(2.023,2.076]$ \\
8/2 & -0.579 & 2.473 & 675 & 0.06 & 0.99 & 0.0665 & $(2.423,2.819]$ \\
2/9 & 61.406 & 62.837 & 1036 & 0.05 & 1.01 & 0.1017 & $>5$ \\
10/2 & 3.896 & 6.324 & 638 & 0.06 & 0.99 & 0.0125 & $>3.839^{\dagger}$ \\
4/3 & -0.569 & 3.056 & 902 & 0.06 & 0.87 & 0.0679 & $(2.792,3.228]$ \\
5/3 & 1.289 & 4.758 & 740 & 0.07 & 0.76 & 0.0273 & $(3.523,4.261]$ \\
6/3 & -5.044 & -0.645 & 758 & 0.07 & 0.74 & 0.0291 & $(1.691,1.693]$ \\
7/3 & -0.093 & 3.211 & 799 & 0.07 & 0.74 & 0.1383 & $(2.579,3.045]$ \\
8/3 & 2.043 & 5.194 & 769 & 0.07 & 0.74 & 0.0940 & $(3.143,3.972]$ \\
3/9 & 59.646 & 60.752 & 1382 & 0.05 & 0.82 & 0.0878 & $>5$ \\
10/3 & 6.507 & 9.318 & 855 & 0.06 & 0.70 & 0.0314 & $>5$ \\
5/4 & -4.236 & -0.941 & 927 & 0.12 & 0.76 & 0.0398 & $(1.573,1.574]$ \\
4/6 & -2.477 & 1.047 & 755 & 0.06 & 0.76 & 0.0667 & $(2.185,2.358]$ \\
7/4 & -6.481 & -3.294 & 977 & 0.06 & 0.70 & 0.1199 & $(1.216,1.217]$ \\
8/4 & -4.011 & -1.044 & 868 & 0.12 & 0.74 & 0.1444 & $(1.687,1.690]$ \\
4/9 & 67.381 & 68.318 & 1090 & 0.05 & 0.70 & 0.1453 & $>5$ \\
10/4 & 0.576 & 2.934 & 1273 & 0.06 & 0.70 & 0.0485 & $(2.864,3.423]$ \\
5/6 & -0.452 & 2.988 & 681 & 0.12 & 0.71 & 0.0570 & $(2.832,3.236]$ \\
5/7 & -6.754 & -3.952 & 356 & 0.12 & 0.71 & 0.0706 & $(1.082,1.083]$ \\
8/5 & -5.725 & -2.831 & 1419 & 0.06 & 0.70 & 0.1755 & $(1.272,1.273]$ \\
5/9 & 69.634 & 70.455 & 1576 & 0.05 & 0.73 & 0.1085 & $>5$ \\
10/5 & -1.047 & 1.488 & 1183 & 0.05 & 0.70 & 0.0655 & $(2.381,2.662]$ \\
7/6 & -1.779 & 1.531 & 828 & 0.06 & 0.74 & 0.1419 & $(2.210,2.467]$ \\
8/6 & 0.620 & 3.655 & 1092 & 0.06 & 0.75 & 0.1267 & $(2.797,3.361]$ \\
6/9 & 62.037 & 63.277 & 1236 & 0.05 & 0.74 & 0.0890 & $>5$ \\
10/6 & 5.138 & 7.840 & 999 & 0.06 & 0.71 & 0.0403 & $>4.728^{\dagger}$ \\
8/7 & -3.891 & -0.733 & 910 & 0.06 & 0.72 & 0.1175 & $(1.659,1.662]$ \\
7/9 & 68.888 & 69.821 & 1312 & 0.05 & 0.72 & 0.2024 & $>5$ \\
10/7 & 0.242 & 2.701 & 1212 & 0.06 & 0.71 & 0.0958 & $(3.114,3.957]$ \\
8/9 & 71.323 & 72.203 & 1249 & 0.06 & 0.72 & 0.1999 & $>5$ \\
10/8 & -1.289 & 1.292 & 1063 & 0.07 & 0.70 & 0.0279 & $(2.451,2.960]$ \\
10/9 & 76.610 & 77.352 & 1784 & 0.05 & 0.69 & 0.1291 & $>5$ \\
\bottomrule\end{tabular}
\end{adjustbox}
\par\smallskip\begin{minipage}{0.98\linewidth}\footnotesize Dual is the numerical SCIP lower estimate. Feas.\ is its re-evaluated incumbent. Build is SCIP model construction and Check is our fixed-factor call in seconds. Width is the certified twofold margin width in points. The final column uses the expanded search. A dagger flags an unresolved cap at five. A bare $>5$ requires a positive proof there.\end{minipage}
\end{table}

\begin{table}[!htbp]\centering
\caption{BDD100K. Numerical solver comparison at two and extended range through five.}\label{tab:bddmore}
\scriptsize\setlength{\tabcolsep}{3.3pt}
\begin{adjustbox}{max width=\linewidth}
\begin{tabular}{@{}lrrrrrrr@{}}\toprule
Pair & Dual & Feas. & Nodes & Build & Check & Width & $\rad$ to 5 \\
\midrule
2/1 & -12.026 & -0.367 & 1 & 0.91 & 5.72 & 0.0114 & $(1.767,1.768]$ \\
3/1 & -8.313 & 3.263 & 1 & 0.90 & 6.50 & 0.0076 & $(2.595,4.859]$ \\
4/1 & -4.725 & 6.831 & 1 & 0.88 & 6.46 & 0.0043 & $>3.792^{\dagger}$ \\
5/1 & -3.626 & 7.845 & 1 & 0.90 & 6.46 & 0.0091 & $>4.128^{\dagger}$ \\
6/1 & -3.177 & 8.416 & 1 & 0.90 & 6.48 & 0.0141 & $>4.263^{\dagger}$ \\
7/1 & -7.864 & 3.510 & 1 & 0.94 & 6.13 & 0.0145 & $(2.416,4.110]$ \\
8/1 & -4.444 & 6.796 & 1 & 0.92 & 6.49 & 0.0033 & $>3.240^{\dagger}$ \\
9/1 & 0.196 & 11.476 & 1 & 0.92 & 6.75 & 0.0020 & $>4.639^{\dagger}$ \\
10/1 & 0.822 & 12.175 & 1 & 0.90 & 6.65 & 0.0014 & $>5$ \\
3/2 & -10.218 & 1.729 & 1 & 0.90 & 6.75 & 0.0337 & $(2.200,3.208]$ \\
4/2 & -6.530 & 5.432 & 1 & 0.89 & 6.48 & 0.0040 & $>3.417^{\dagger}$ \\
5/2 & -5.348 & 6.476 & 1 & 0.93 & 6.73 & 0.0047 & $>3.835^{\dagger}$ \\
6/2 & -4.899 & 7.061 & 1 & 0.92 & 6.47 & 0.0028 & $>3.983^{\dagger}$ \\
7/2 & -9.704 & 1.984 & 1 & 0.95 & 6.50 & 0.0179 & $(2.110,3.042]$ \\
8/2 & -6.272 & 5.288 & 1 & 0.97 & 5.47 & 0.0070 & $>2.941^{\dagger}$ \\
9/2 & -2.955 & 9.922 & 1 & 0.97 & 6.75 & 0.0031 & $>4.300^{\dagger}$ \\
10/2 & -1.035 & 10.610 & 1 & 1.01 & 6.21 & 0.0104 & $>4.649^{\dagger}$ \\
4/3 & -11.408 & 1.438 & 1 & 0.98 & 6.39 & 0.0133 & $(2.083,2.980]$ \\
5/3 & -10.163 & 2.523 & 1 & 0.93 & 3.82 & 0.0173 & $(2.386,3.963]$ \\
6/3 & -9.686 & 3.215 & 1 & 0.95 & 6.80 & 0.0168 & $(2.582,4.792]$ \\
7/3 & -14.856 & -2.404 & 1 & 0.96 & 6.48 & 0.0172 & $(1.234,1.235]$ \\
8/3 & -11.208 & 1.259 & 1 & 0.95 & 5.48 & 0.0173 & $(2.165,2.586]$ \\
9/3 & -6.356 & 6.184 & 1 & 0.94 & 5.40 & 0.0085 & $>3.117^{\dagger}$ \\
10/3 & -5.744 & 6.805 & 1 & 0.94 & 4.77 & 0.0130 & $>3.279^{\dagger}$ \\
5/4 & -15.953 & 1.262 & 1 & 0.90 & 4.00 & 0.0384 & $(1.463,1.464]$ \\
6/4 & -14.643 & -0.534 & 1 & 0.89 & 3.93 & 0.0484 & $(1.714,1.717]$ \\
4/7 & -17.400 & -0.443 & 1 & 0.92 & 3.73 & 0.0486 & $(1.826,1.833]$ \\
8/4 & -21.512 & -2.921 & 1 & 0.93 & 3.56 & 0.0702 & $(1.140,1.141]$ \\
9/4 & -11.376 & 2.288 & 1 & 1.46 & 3.41 & 0.0505 & $(2.263,3.077]$ \\
10/4 & -10.760 & 2.963 & 1 & 0.95 & 2.98 & 0.0406 & $(2.441,3.452]$ \\
6/5 & -16.208 & -1.843 & 1 & 0.92 & 3.47 & 0.0281 & $(1.196,1.197]$ \\
5/7 & -11.717 & 0.767 & 1 & 0.92 & 3.64 & 0.0213 & $(2.211,2.333]$ \\
5/8 & -21.065 & -2.931 & 1 & 0.93 & 4.15 & 0.1318 & $(1.124,1.125]$ \\
9/5 & -12.921 & 1.011 & 1 & 0.93 & 4.29 & 0.0327 & $(2.068,2.408]$ \\
10/5 & -22.516 & 5.347 & 1 & 0.93 & 4.32 & 0.0293 & $(2.153,2.740]$ \\
6/7 & -11.122 & 1.596 & 1 & 0.93 & 4.38 & 0.0327 & $(2.000,2.814]$ \\
6/8 & -15.696 & -2.209 & 1 & 0.93 & 4.38 & 0.0512 & $(1.281,1.282]$ \\
9/6 & -13.291 & 0.647 & 1 & 0.91 & 4.44 & 0.0525 & $(2.089,2.272]$ \\
10/6 & -12.712 & 1.311 & 1 & 0.95 & 4.38 & 0.0283 & $(2.044,2.596]$ \\
8/7 & -16.545 & 3.732 & 1 & 0.98 & 4.52 & 0.0452 & $(2.185,2.431]$ \\
9/7 & -15.204 & 9.004 & 1 & 0.96 & 4.44 & 0.0345 & $>2.829^{\dagger}$ \\
10/7 & -6.632 & 6.012 & 1 & 0.97 & 4.51 & 0.0585 & $>3.026^{\dagger}$ \\
9/8 & -19.768 & 2.002 & 1 & 0.95 & 4.40 & 0.0707 & $(2.160,3.020]$ \\
10/8 & -11.683 & 5.930 & 1 & 0.96 & 4.37 & 0.0612 & $(2.291,3.341]$ \\
10/9 & -27.779 & -1.852 & 1 & 0.96 & 4.35 & 0.0964 & $(1.205,1.206]$ \\
\bottomrule\end{tabular}
\end{adjustbox}
\par\smallskip\begin{minipage}{0.98\linewidth}\footnotesize Dual is the numerical SCIP lower estimate. Feas.\ is its re-evaluated incumbent. Build is SCIP model construction and Check is our fixed-factor call in seconds. Width is the certified twofold margin width in points. The final column uses the expanded search. A dagger flags an unresolved cap at five. A bare $>5$ requires a positive proof there.\end{minipage}
\end{table}

\FloatBarrier

\section{What the previous sample study could not establish}\label{sec:si-history}

Earlier work on the same pools asked whether a decision made
from a sample transfers to the population used to draw it.
Here we preserve the main adverse results to clarify the
scope of the fixed-benchmark claims. This is a summary of
the previous experiment. It supplies no evidence about
coverage of the deterministic profile.

\paragraph{Unit of analysis.}
For each pool, 500 draws of 500 images with replacement gave
22,500 pair attempts at a factor. All 45 pairs shared a
draw. The original protocol chose a leader within each
sampled pair and tested a lower limit for that direction.
The older statistical approximation labelled Paired used
both models' class residuals and union discrepancies. A
comparison labelled Piecewise bounded the error of a
first-order approximation. Both subtracted a sampling
allowance. Neither used the centred profile in this article.

\begin{table}[htbp]
\centering
\caption{Earlier statistical decisions at twofold reweighting.
Correct counts are confirmed positive declarations under the
reference checks then available. The last column concerns
a different target from the sign check.}\label{tab:history}
\small
\begin{tabular}{@{}lrrr@{}}
\toprule
Panel & Paired & Piecewise & Paired approximation exceeded\\
\midrule
VOC & 7,620 & 7,342 & 1,725/22,500 (7.67\%)\\
BDD100K & 7,064 & 7,298 & 2,323/22,500 (10.32\%)\\
\bottomrule
\end{tabular}
\end{table}

In Table~\ref{tab:history}, Paired gave 278 more correct signs
than Piecewise on VOC, but fewer on BDD100K.
The low-scoring VOC instance model contributed
4,500 correct signs to each VOC column. Removing it leaves
3,120 and 2,842. Removing the two ResNet DeepLabV3 models
instead changed the difference to $-27$. For full-pool
VOC gaps between two and five points, Paired found just
one of 1,500 confirmed opportunities and Piecewise found
none. Zero observed wrong signs in the primary VOC
comparison therefore coexisted with a very selective rule.

\paragraph{The statistical failure.}
The last column measures how often the adjusted lower limit
exceeded the population version of the same approximation.
Both rates exceeded its one-sided 2.5\% nominal error.
A lower approximation can have slack relative to the true
minimum. A failure against that approximation need not
be a failure against the minimum. At a secondary 1.1-fold
shift, the BDD100K miss rate for the minimum itself was
at least 6.44\%. We therefore do not translate the fixed-pool
bounds to a confidence claim for future images.

A separate earlier comparison on BDD100K reported 3,836
correct declarations for a joint search with an uncertainty
penalty. It failed its broader comparison against simpler
procedures. A linear statistical screen returned 12,770
correct declarations and 17 incorrect ones among 5,000
nonpositive attempts, along with at least 1,330 overstated
margins. This screen includes sampling adjustments, unlike
the exact linear zero evaluated on all images in the present
article. New proofs of the full-pool signs do not retrospectively
change these earlier sample decisions or their original
evaluation criteria.

\section{A retrospective check on 133 COCO categories}\label{sec:si-coco}

\smallskip\noindent\textbf{Scope and inputs.}
We knew the original scores and earlier twofold intervals when we
fixed the panel, weight ratios, required leads and treatment of
open cases. We retained all 5,000
COCO 2017 validation images in increasing ID order
\citep{coco2014lin,kirillov2019panoptic}. The
\href{https://github.com/cocodataset/panopticapi/blob/7bb4655548f98f3fedc07bf37e9040a992b054b0/panoptic_coco_categories.json}{official COCO panoptic category list}
distinguishes 80 \emph{thing} categories (countable objects)
and 53 \emph{stuff} categories (regions such as sky).
We assigned each labelled pixel its segment's category, including
crowd, and ignored void. We pooled intersections and unions for each
of the 133 categories and averaged their IoUs. The rarest category
occurs in eight images.
This evaluates semantic predictions without matching instances.

Models 1--4 are MaskFormer Swin Tiny, Small, Base and Large
\citep{cheng2021maskformer}, 5--7 are Mask2Former Swin Tiny,
Small and Base \citep{cheng2022mask2former}, and 8--10 are EoMT
Small, Base and Large \citep{kerssies2025eomt}. All use COCO
panoptic supervision. We used the Transformers 5.5.4 semantic processors
for both Swin families. For EoMT we restored the logits to the
padded square, cropped to the measured resized rectangle and
interpolated to the original image. One image had an unpadded
longer edge of 639 pixels. The original code assumed 640. We checked
the crop with a uniform image at all 603 geometries and retained it.
For each pixel we took the class with the largest sum over queries
of sigmoid mask values times class probabilities, excluding the
no-object channel. We checked the archived counts against all
1,000 source blocks. The accompanying model key gives checkpoint
revisions and original scores.

\smallskip\noindent\textbf{What changed at two.}
The earlier calculation combined classwise bounds and affine
lower bounds with feasible weightings. It settled 39 signs.
The quadratic calculation used its own endpoints throughout.
Table~\ref{tab:coco-six} gives the six earlier open comparisons.
Every previously settled sign agreed. The median interval width
over all 45 pairs fell from 1.199 to $\CocoWidth$ points. The computations
had different budgets. Some earlier feasible bounds were tighter.
The median elapsed time per pair was $\CocoSeconds$ seconds,
including setup and any threshold search. The timed operations
and the number of concurrent workers differ from the VOC and
BDD100K measurements in the article.

\begin{table}[!htbp]\centering
\caption{COCO at twofold image weighting. The top panel reports all six
previously unresolved signs, with the original leader first.
$D$ is the original gap. Linear estimates the worst lead.
Intervals in points round outwards. The lower panel includes all
45 pairs at each required lead. The decline column includes
requirements that already fail at the original weights.}
\label{tab:coco-six}
\small\setlength{\tabcolsep}{4pt}
\begin{tabular}{@{}lrrrr@{}}\toprule
Pair & $D$ & Linear & Earlier interval & New interval\\
\midrule
10/4 & $3.5636$ & $0.1040$ & $[-0.6713,0.2768]$ & $[0.2188,0.2776]$\\
3/1 & $3.2435$ & $-0.1485$ & $[-0.9847,0.0604]$ & $[0.0147,0.0604]$\\
4/1 & $4.1715$ & $0.5266$ & $[-0.3627,0.7581]$ & $[0.7067,0.7589]$\\
4/8 & $4.9067$ & $0.1542$ & $[-0.8024,0.4566]$ & $[0.4105,0.4567]$\\
9/8 & $4.0975$ & $0.4232$ & $[-0.4128,0.6512]$ & $[0.5907,0.6512]$\\
4/5 & $4.1466$ & $-0.2313$ & $[-1.2996,0.0500]$ & $[-0.0242,0.0509]$\\
\bottomrule\end{tabular}

\medskip
\begin{tabular}{@{}rrrrrr@{}}\toprule
Required & Both & Both & False & Missed & Open\\
points & protect & decline & assurances & guarantees & \\
\midrule
0 & 12 & 31 & 0 & 1 & 1\\
0.25 & 10 & 33 & 0 & 1 & 1\\
0.5 & 9 & 35 & 0 & 1 & 0\\
1 & 6 & 37 & 0 & 2 & 0\\
2 & 5 & 40 & 0 & 0 & 0\\
\bottomrule\end{tabular}
\end{table}

\smallskip\noindent\textbf{Winner and order.}
EoMT Large led MaskFormer Large by 3.564 points. Pair 10/4 gives
both ends of the worst winner interval. The winner survives through
two, but the full order first changes at a ratio in
$(1.0047607,1.0047617]$ because 5/1 starts just 0.02486 points
apart. Of 45 sign thresholds, 31 have two endpoints by two,
13 exceed two and one remains open at two (4/5).

Of 180 positive requirements, 35 failed at the original weights.
Among the remaining 145, Linear agreed with 140 decisions and missed
four guarantees (4/8 at 0.25, 9/8 at 0.50, 10/3 and 10/9 at one).
The winner's quarter-point lead over model 4 remained open.
Model 4 can reduce the lead below 0.5, so neither missed
one-point guarantee changes the decision for the winner.

\smallskip\noindent\textbf{Limits of the approximation.}
On the grid 1.10, 1.16, 1.25, 1.50, 1.75 and 2, Linear missed three guaranteed wins in
270 checks (4/9 at 1.16, 3/5 at 1.75 and 3/1 at two).
One check stayed open and no false assurance was established on
this grid. Between grid points, 9/3 admits a loss by 1.023339,
just below the linear threshold of 1.0233405. Only 3/1, 3/8
and 4/5 have a proved discrepancy of at least 0.05 in ratio.
Linear understates stability in each case.

\smallskip\noindent\textbf{Numerical checks.}
For the order-266 matrix $\mathcal M$ on the left of \eqref{eq:si-psd},
we used two sufficient integer tests. A rounded integer factor $L$ proposed
by Cholesky decomposition passes if $2^{108}\mathcal M-RSLL^\top$ has
positive diagonal and is strictly diagonally dominant by rows.
A second calculation rebuilds the matrix from row products. After
each positive pivot it replaces the exact Schur complement $H$ of
order $m$ by $\lfloor H\rfloor-mI$, flooring entrywise. The
difference has diagonal at least $m$ and off-diagonal magnitudes
below one. It is positive definite, so it suffices to verify
positive definiteness of the replacement. Both tests passed for 45 twofold proofs
and 31 additional proofs at feasible loss ratios. We re-evaluated
each weighting using integer counts. The two checks share the
centring formulas and cannot validate the original predictions.

\FloatBarrier
\section{What simpler comparisons recover}\label{sec:controls}

\subsection{First-order predictions and feasible losses}

In Sections~S9 and S10, $[L,U]$ bounds the minimum \emph{lead}
$B_2$ in points. The endpoints here are scores, distinct from
endpoints for a weight ratio. Write $b=B^{\rm lin}_2$, let $v$
minimise the first-order score and put $V=F(v)$. A predictor
reports protection when its score exceeds $\tau$.
The main article compares Linear ($b$), Rescore ($V$), Veto
($\min(b,V)$), Search (the lowest lead found by a short search)
and Corners (the lowest lead among all corners). We exclude $D\le\tau$ before
comparing predictions. We leave the reference open when $L\le\tau<U$.

Search starts at equal weights and evaluates at most \SearchSteps{}
vectors. After each evaluation it sets $w_i=2$ for negative
partial derivatives of $F$ and $w_i=1$ otherwise, stopping at a
fixed point. It selects the lowest floating-point score seen and
recomputes the score at that vector using integer counts. It
matched $U$ on \SearchEqual{} of \PairN{} pairs. The largest excess
was \SearchGap{} points to five decimal places. It supplied a
feasible refutation for every recorded loss. The search helped
construct the reference. Its agreement is therefore a check on
what the additional work proves, not independent validation.
Enumerating corners agreed on all \CornerN{} eligible grouped
requests. Neither search excludes a better interior point.

\begin{table}[htbp]
\centering\small
\caption{Direction of first-order error at two and performance of
one exact evaluation. Above means $b>U$, below means $b<L$, and
inside includes the endpoints. Near counts $V-U\le 0.02$.
Detected counts $V<b$ among the cases above.}
\label{tab:dirTwo}
\begin{tabular}{@{}lrrrrr@{}}
\toprule
Panel & Above & Below & Inside & Near & Detected\\\midrule
\DirectionRows
\midrule
All & \Optimistic & \Cautious & \Overlap & \DirectNear & \HitN\\\bottomrule
\end{tabular}
\end{table}

An overestimate can give a false assurance only when a requirement
falls in the discrepancy. Table~\ref{tab:dirTwo} identifies
\IndividualAbove{} overestimates on \IndividualN{} individually
weighted pairs and \GroupedAbove{} on \GroupedN{} grouped pairs.
The largest observed $b-U$ is \OverGap{} points to four decimals.
Rescoring caught both grouped false assurances but yielded
\FalseV{} false assurances for individual weights across all
panels and requirements. Section~\ref{sec:rescore} examines why.

\paragraph{Two false assurances on grouped MUSES.}
On grouped MUSES, Mask2Former Swin-L leads SegFormer B3 by
2.248 points. Linear predicts a worst lead of 0.561 points.
Doubling the weights of clear days, foggy nights, rainy days
and snowy days leaves 0.441 points, refuting a half-point
requirement. For OneFormer-L over Swin-L, Linear predicts
2.012 points and a weighting leaves 1.972. The second failure
concerns one rival. Linear already declines a two-point margin
against the full field because of SegFormer B5. Neither example
reverses the sign. The first discrepancy disappears if the
linear approximation uses the mean over groups. The second
survives narrowly, with a prediction of 2.00014 points.

\subsection{Sign predictions from the original gap}

These retrospective checks use the four ungrouped panels in
Sections~S4 and S5. COCO has no matching bootstrap. We call a
sign protected when $D>c$. On each panel choose the smallest $c$
among zero and the observed leads that minimises errors on the
resolved signs. Table~\ref{tab:cut} also evaluates the same fixed
cutoff of 3.4 points on all four panels. Refitting each panel
separately gives an error count of \GapErrors{} overall, rising to \GapOut{}
when each tested pair is omitted in turn.

A second rule predicts protection when $D>\kappa s$. We use
either the bootstrap interval width divided by 3.92 (the width
of a central 95\% Gaussian interval in standard deviations),
denoted by $s_w$, or the sample standard deviation of the
\Resamples{} paired differences from Section~S4. In each case
$\kappa$ is the panel median of the standardised drop
\[
     k_i(s_i)=\frac{D_i-(L_i+U_i)/2}{s_i}.
\]
We use all verified intervals to estimate the median without assuming
their midpoints are minima. Only resolved signs count towards errors.

\begin{table}[htbp]
\centering\small
\caption{Original-lead and width-based sign predictions.
$n$ counts resolved signs. For $D>c$, Fit uses the entire panel and
Out refits $c$ without the tested pair. The column 3.4 counts
errors at the common cutoff. For the width proxy, Round gives the
multiplier to one decimal place and Err counts its errors. The last
column refits the unrounded multiplier without the tested pair.
All scores retain full precision. Only Err rounds the multiplier.}
\label{tab:cut}
\setlength{\tabcolsep}{3.2pt}
\begin{tabular}{@{}lrrrrrrrrr@{}}
\toprule
& & \multicolumn{4}{c}{Original lead} & \multicolumn{4}{c}{Width proxy}\\
\cmidrule(lr){3-6}\cmidrule(l){7-10}
Panel & $n$ & $c$ & Fit & Out & 3.4 & $\kappa_w$ & Round & Err & Out\\
\midrule
\CutRows
\bottomrule
\end{tabular}
\end{table}

\begin{table}[htbp]
\centering\small
\caption{Variation in the original lead. Cross counts percentile
intervals containing zero and Rev counts feasible reversals at two.
The three middle statistics are medians of $(D-U)/s$, $k_i(s)$
and $(D-L)/s$, respectively, using the actual paired sample
standard deviations. Fit and Out count errors as in Table~\ref{tab:cut}.}
\label{tab:sd}
\begin{tabular}{@{}lrrrrrrr@{}}
\toprule
Panel & Cross & Rev & Lower & $\kappa$ & Upper & Fit & Out\\\midrule
\ScaleRows
\bottomrule
\end{tabular}
\end{table}

The rounded multipliers for the width proxy reproduced all
\Resolved{} resolved signs. Omitting one pair at a time gave
\ProxyOut{} errors. With actual standard deviations we found
\DirectErrors{} errors in sample and \DirectOut{} after omission,
all on VOC (Table~\ref{tab:sd}). The omitted-pair errors
were missed guarantees for \OutMissed{}. Tables~\ref{tab:scale-voc-bdd}
and~\ref{tab:scale-city-muses} give the drops by pair.
All \BootCross{} intervals containing zero occurred among the
\RevN{} feasible reversals. The other certified pairs share images
and often a checkpoint with the omitted pair, so this test cannot
establish transfer across panels. Neither multiplier gives a confidence
level for a selected winner, a worst lead or a reversal threshold.

\newcommand{\scalecomparison}[4]{%
\begin{table}[p]
\centering\footnotesize
\caption{#1 and #2. Each pair lists the leader first. The original
gap $D$ and paired bootstrap standard deviation $s$ are in points.
The twofold drop $k_i$ is in units of $s$. The two halves list
pairs independently.}\label{#4}
\setlength{\tabcolsep}{5pt}
\begin{tabular}{@{}lrrr@{\qquad}lrrr@{}}
\toprule
\multicolumn{4}{c}{#1} & \multicolumn{4}{c}{#2}\\
\cmidrule(r){1-4}\cmidrule(l){5-8}
Pair & $D$ & $s$ & $k_i$ & Pair & $D$ & $s$ & $k_i$\\\midrule
#3
\bottomrule
\end{tabular}
\end{table}}
\scalecomparison{VOC}{BDD100K}{\SELeft}{tab:scale-voc-bdd}
\scalecomparison{Cityscapes frames}{MUSES recordings}{\SERight}{tab:scale-city-muses}
\FloatBarrier
\subsection{Matched comparisons of the original quadratic}\label{sec:matched}

\paragraph{Shared design.}
We fixed the comparisons, steps and checks before the matched runs.
The primary panel and reuse results were known. For every primary
pair we retain the original twofold search vector $v$ and its
feasible lead $H=F(v)$. This common reference can exceed an
improved feasible score found later. The paired fit P uses the two
products of Eq.~(10) at $v$. The separate fit I instead writes
the remainder of the linear term for a class as
\[
 -\frac{(x_0^\top z)(\beta_0^\top z)}{\nu_0}
 -\frac{((-x_1)^\top z)(\beta_1^\top z)}{\nu_1}.
\]
The reciprocal caps are $1/\sum_i\beta_{ji}$ for the respective
terms. Thus I uses the same anchor, common weights and number of
squares as P. Only the product decomposition changes. The third
fit O uses the paired products at the equal-weight anchor.
All three are judged against the same $H$.

Each fit receives 180 optimisation steps and 40 translation
updates, one CPU thread and the same integer acceptance checks
(Section~S2). We rotate the order by pair. Timings on the cluster
include fitting and the first numerical checks. They exclude data
loading, the common search, saving records and the independent
replay. We allow one diagonal inflation and count any remaining
failure as no proof. For strict decisions at each of the five
margins, we first exclude $D\le\tau$, then count a loss if
$H\le\tau$, a win if the checked lower endpoint exceeds $\tau$
and an open case otherwise. No decision uses the timing.

\paragraph{Smaller boxes.}
On the same \ReuseN{} inner requests as the study in Section~\ref{sec:si-fit}, we fix the lower
face at one. At the original anchor, \textsf{D} refits the diagonal and
translation with the original product scales, while \textsf{S} also refits
the scales. Both expansions and allowances use the original
outer box. The anchor can lie outside the requested box.
At a fresh search anchor, \textsf{N} keeps the original product scales
and refits the diagonal and translation on the requested box.
We compare these with retuning the translation alone, reusing a
profile fitted at the smallest witnessed factor and fully refitting
at the requested factor. All comparisons are conditional on these
particular fits. Their differences can reflect interactions among
the choices and optimisation error.

\begin{table}[htbp]
\centering\small
\caption{Widths $H-L$ in points from the three twofold fits.
Quartiles use the 12th, 23rd and 34th order statistics of each
panel of 45 pairs. Time is the median per fit in seconds.}
\label{tab:matWidths}
\setlength{\tabcolsep}{3.8pt}
\begin{tabular}{@{}llrrrrrr@{}}
\toprule
Panel & Fit & Min & Q1 & Median & Q3 & Max & Time\\\midrule
\MatchedWidths
\bottomrule
\end{tabular}
\end{table}

\begin{table}[htbp]
\centering\small
\caption{Differences between P and each control. The first three
counts compare lower endpoints by pair. Median is the median
paired difference in points. The last two columns count
guarantees unique to either fit across eligible requests.}
\label{tab:matContrast}
\setlength{\tabcolsep}{4pt}
\begin{tabular}{@{}lcrrrrrr@{}}
\toprule
Panel & Other & Higher & Lower & Tied & Median & P only & Other only\\\midrule
\MatchedContrasts
\bottomrule
\end{tabular}
\end{table}

\begin{table}[htbp]
\centering\small
\caption{Twofold decisions. Initial denotes $D\le\tau$.
Loss denotes $H\le\tau<D$. The final three columns give
verified wins/open requests after those two exclusions.}
\label{tab:matWins}
\setlength{\tabcolsep}{4pt}
\begin{tabular}{@{}lrrrrrr@{}}
\toprule
Panel & $\tau$ & Initial & Loss & Paired P & Separate I & Equal O\\\midrule
\MatchedWins
\bottomrule
\end{tabular}
\end{table}

\begin{table}[htbp]
\centering\small
\caption{Positive proofs at the smaller factors. Face and Centre
retune only translation. D, S and N are the three matched
partial refits. Reuse uses the profile fitted once at the
witnessed factor. Fresh fits all parameters at the target.
Excluded is the subset ruled out by the fixed-family ceiling.}
\label{tab:matInner}
\setlength{\tabcolsep}{4pt}
\begin{tabular}{@{}lrrrrrrrr@{}}
\toprule
Target & $n$ & Face & Centre & D & S & N & Reuse & Fresh\\\midrule
\InnerRows
\bottomrule
\end{tabular}
\end{table}

\paragraph{Results of the matched controls.}
Table~\ref{tab:matWidths} measures each interval from its lower
bound to the common feasible score $H$. Table~\ref{tab:matContrast}
compares lower bounds for the same pair at the same factor.
The paired fit P reproduced every earlier twofold lower endpoint
exactly. At zero margin (Table~\ref{tab:matWins}), it proved
\PSigns{} signs, against \ISigns{} with separate
terms I and \OSigns{} with the equal-weight anchor O. Relative to
I it proved \Padded{} additional requests across \PairGain{} pairs,
including \ExtraSigns{} additional signs. Every win proved by I was also proved by P.
I gave a tighter bound on \PairLoss{} VOC pairs without changing
any decision at the tested margins. The common witness
refuted \MatchedLoss{} of \MatchedEligible{} eligible claims.
P left \OpenP{} open. The number of wins depends on both the
selected comparisons and the margins. It is not a count of
independent observations.

In Table~\ref{tab:matInner}, refitting the diagonal and translation
at the old anchor confirmed precisely the same requests as retuning
the translation on the fixed face. Also refitting the scales proved
one of the \Excluded{} excluded requests (VOC \RenewedPair{}, at
95\% of the distance to $U$). This changes the square rows, outside
the scope of Theorem~2. Keeping the old scales but constructing
the quadratic at a fresh anchor on the smaller box proved
\AnchorExcluded{} of those \Excluded{} requests. It agreed with
full refitting on every query. The smaller outer box changes the
rounding allowance, and the product bounds and diagonal can change
with the anchor. The experiment cannot isolate an anchor effect
from those changes.

We checked \MatchedFits{} new fits and replayed \ReplayOld{}
original endpoints using the integer inputs. The independent
checker rebuilt the signed rows and gradient, verified the matrix
condition, and recovered each lower bound by the slope of the
chord on every coordinate. It also recomputed the feasible score
and checked the fixed scales where applicable. No proposal needed a diagonal
inflation and none was rejected. Pair-level records include all
comparisons, timings and exceptions.

\subsection{How close a short search comes to the minimum}
Let $H$ be the score returned by Search, $U$ the smallest feasible
score in the combined record and $L$ the verified lower endpoint.
For the true minimum $B$, $L\le B\le U\le H$. Hence
\[
 H-U\le H-B\le H-L.
\]
The three counts below use $H-L\le\epsilon$, $H-U>\epsilon$
and the remaining cases, respectively. They cover the 315 original
pair and weighting combinations at two, including COCO. Fixed
shares are a separate follow-up.
\begin{center}
\small
\begin{tabular}{@{}rrrr@{}}
\toprule
Tolerance (points) & Within & Outside & Open\\\midrule
0.02 & 166 & 1 & 148\\
0.05 & 239 & 0 & 76\\
0.10 & 286 & 0 & 29\\
0.25 & 314 & 0 & 1\\\bottomrule
\end{tabular}
\end{center}
On 12 pairs, $U<H$. The largest difference was 0.03082 points
to five decimals. Any required lead in $[U,H)$ on such a pair
would expose a false assurance if the feasible value $H$ alone
were used to declare protection. The original grid missed these
intervals. The combined record includes Search candidates.
Of 994 certified wins, 8, 14 and 37 had $H$ within 0.05, 0.10
and 0.25 points of the required margin, respectively.

\paragraph{Two normalisations.}
With one weight per group, scaling by the mean across the original
units preserves the source frequencies in the first-order
approximation. Scaling instead by the unweighted mean of group
weights changes its extrapolation. Of 122 eligible positive-margin
requests on Cityscapes the two conventions respectively missed
two and one guarantees. On 171 such MUSES requests they gave
two and one false assurances. Both conventions agreed with all
90 resolved signs. The exact score always uses group sums.

\paragraph{A direct cutoff on the standardised gap.}
As a separate retrospective check, predict protection if $D/s>z$.
On each panel minimise sign errors over zero and the observed
standardised gaps among resolved cases, taking the smallest
minimiser. The fitted cutoffs on VOC, BDD100K, Cityscapes and
MUSES were 3.689, 9.194, 2.922 and 1.763 to three decimals.
Using unrounded values made no in-sample errors. Refitting
without each tested pair made one error per panel. The three
omission errors in Table~\ref{tab:sd} instead use a median
standardised drop. If the threshold is the midpoint between the largest
standardised loss and smallest standardised win, both the full
fit and the omission check give zero errors. The midpoint
cutoffs range from 2.03 to 10.50. These differences show why
a cutoff needs an explicit tie-breaking convention. None of the
checks tests a fresh benchmark.

\paragraph{Why resampling and composition can disagree.}
Let $g$ be the gradient at unit weights. Homogeneity implies
$\sum_i g_i=0$. On $[1,1+\delta]^n$ the linear term falls by
$\delta\|g\|_1/2$ if the weights of units with negative derivative
increase to the cap. For ordinary multinomial resampling, the
covariance of the multiplicities is
$I-\ones\ones^\top/n$. The variance of the linear term is thus
$\|g\|_2^2$. For $g\ne0$ the ratio of the first-order drop to
the linearised standard deviation is
\[
 \frac{\delta\sqrt{n}}2\,
 \frac{n^{-1}\sum_i|g_i|}{\sqrt{n^{-1}\sum_i g_i^2}} .
\]
At two, the observed panel medians of the midpoint drop divided
by the paired bootstrap standard deviation are 5.61, 10.13,
3.11 and 2.05 in the order above. Dividing by $\sqrt n$ gives
0.147, 0.121, 0.139 and 0.198. These rescale a pooled statistic.
We never measure a standard deviation of per-image IoUs.

\subsection{Range bounds at the same vertex and reuse at fixed caps}
At two we evaluated the paired quadratic P and the polygon
range bound of Section~S10 at exactly the same Search vertex.
Both had the same 107 feasible refutations among 427 eligible
requests. The earlier range bound at Linear's vertex proved
269 wins. Using Search instead proved 272. P proved 316,
including 44 additional guarantees across 23 pairs and no
loss of a guarantee. Of 69 unrefuted signs, P proved all 69
and the range bound proved 62. Their median interval widths
to the shared feasible value were 0.0389 and 0.9112 points.
P gave a higher lower bound on all 90 pairs. No fit failed.
The measurements below include data preparation, search,
proof construction, saving where applicable and replay on one
thread per pair. They exclude import, scheduling and final export.
The two methods share an input and a vertex, with different costs.

\begin{center}
\small
\begin{tabular}{@{}lrrrrrr@{}}
\toprule
&\multicolumn{2}{c}{Wins}&\multicolumn{2}{c}{Median seconds}&\multicolumn{2}{c}{Total seconds}\\
Panel & P & Range & P & Range & P & Range\\\midrule
VOC & 157 & 148 & 1.287 & 0.289 & 59.46 & 13.46\\
BDD100K & 159 & 124 & 4.967 & 2.479 & 230.28 & 118.77\\
\bottomrule
\end{tabular}
\end{center}

\paragraph{Reusing a twofold fit on a fixed grid.}
For each of 90 VOC and BDD100K pairs, query ratios 1.25, 1.50,
1.75 and 2 at each successive margin of 0.25, 0.5, 1 and 2.
The grid is independent of witness availability. We added the
centred and maximum comparisons after observing the fixed-face
and fresh results. Recheck the same stored fits and witnesses.
At target ratio $a$, the fixed box is $[1,a]^n$ and the centred
box is $[3/(1+a),3a/(1+a)]^n$. Homogeneity makes both valid for
the same target. For each stored quadratic, independently rebuild
its integer matrix check and minimise each coordinate over the
two endpoints. Check these values against the two profiles. Take
their maximum before comparing with any margin. Fresh uses a
separate fit for each distinct ratio. The following counts are
cumulative across queries. The last four columns count proofs.

\begin{center}\small
\setlength{\tabcolsep}{4pt}
\begin{tabular}{@{}rrrrrrr@{}}
\toprule
Queries & Eligible & Refuted & Carried & Centred & Maximum & Fresh\\\midrule
1 & 90 & 11 & 68 & 77 & 77 & 79\\
2 & 180 & 26 & 136 & 151 & 151 & 154\\
4 & 360 & 68 & 272 & 288 & 288 & 291\\
16 & 1,348 & 247 & 988 & 1,080 & 1,080 & 1,097\\
\bottomrule
\end{tabular}
\end{center}
Carried repeats the twofold proof at every queried ratio.
Checking the original fixed-face profile adds no further decision.
Of 1,440 requests, 92 fail at baseline. Among the 270 inner
boxes, the fresh endpoint always exceeded the centred one,
which always exceeded the fixed one. At two all 90 tied.
This ordering is empirical. Centring recovered 92 of the 109
fixed-face misses. Of the remaining 17, 15 came from the 21
pairs with an earlier negative twofold witness and two from
the other 69. The four requests open with Fresh were open
under each method in this table.

The times below sum the costs of each strategy over 90 pairs.

\begin{center}\small
\begin{tabular}{@{}lrrrr@{}}
\toprule
Component seconds & Carried & Centred & Maximum & Fresh\\\midrule
First query & 478.4 & 478.5 & 479.1 & 323.8\\
First two & 575.3 & 575.3 & 576.6 & 599.0\\
Four or sixteen & 668.3 & 668.2 & 670.0 & 1,159.3\\
\bottomrule
\end{tabular}
\end{center}
The sums combine archived input, search, scoring,
fitting and saving times with measured replay and profile work
from a separate run. They do not measure end-to-end latency.
Every rule searches and checks each queried cap. Reuse also
pays for discovery at two from the first query, one outer fit,
its verification, profile setup and one full outer recheck
per distinct inner ratio. Maximum shares that recheck and pays
for both endpoint checks. Centred spent 290.8 seconds on these
rechecks and 1.6 on inner endpoint checks. Fresh replays each
fit. Each strategy caches by cap and does all work even on
initial failures and refutations. Further margin comparisons,
job start-up and output collation are excluded.

\paragraph{Transferring a scalar bound.}
We added this comparison after examining the reuse results.
Let $L$ be the verified lower bound at two, $s=1/3$ and
$t=(\Lambda-1)/(\Lambda+1)$ for $1<\Lambda\le 2$.
Since $t/s>0$, \eqref{eq:si-transfer} and nesting give
\[
 B_\Lambda\ge
 \max\left\{L,\ D+\frac{t}{s}(L-D)-
 \frac{200t(s-t)}{3\sqrt{3}(1-t)(1-s)}\right\}.
\]
The Transfer column uses this maximum. For the second term,
subtract the required margin from the affine part. Require a
positive difference before squaring to compare it with the
remainder in rational arithmetic. The calculation uses only
$D$ and $L$ once the twofold proof is available. We did not
time this additional comparison.

\paragraph{Retuning on the same grid.}
The fixed-face calculation carries 247 twofold proofs to each ratio.
We repeated the grid after reoptimising only the translation at
each ratio for a fixed face (TF) or a centred box (TC). We kept
the original anchor, square rows, diagonal and rounding allowance.
For each placement use the 512 updates of Section~\ref{sec:si-fit},
starting at the midpoint of the displacement box. Round the clipped
iterate to a denominator equal to the least common multiple of
$25\cdot 2^{40}$ and the two face denominators. Check the lower
endpoint in integers and independently as the shifted convex
objective minus its first-order gap. The largest gap was below
$0.000004$ points. At two the placements coincide. The common
retuned endpoint can still differ from the stored one.

\begin{center}\small
\setlength{\tabcolsep}{3.25pt}
\begin{adjustbox}{max width=\linewidth}
\begin{tabular}{@{}lrrrrrrrrr@{}}
\toprule
Ratio & Eligible & Refuted & Carried & Transfer & Centred & TF & TC & Fresh & Excl.\\
\midrule
1.25 & 337 & 34 & 247/56 & 266/37 & 291/12 & 295/8 & 297/6 & 303/0 & 6\\
1.50 & 337 & 54 & 247/36 & 249/34 & 278/5 & 278/5 & 279/4 & 283/0 & 2\\
1.75 & 337 & 73 & 247/17 & 247/17 & 264/0 & 264/0 & 264/0 & 264/0 & 0\\
2.00 & 337 & 86 & 247/4 & 247/4 & 247/4 & 247/4 & 247/4 & 247/4 & 4\\
All & 1,348 & 247 & 988/113 & 1,009/92 & 1,080/21 & 1,084/17 & 1,087/14 & 1,097/4 & 12\\
\bottomrule
\end{tabular}
\end{adjustbox}
\end{center}
Carried through Fresh give
proofs/open requests. Each row uses 90 pairs.
Transfer proved 21 more requests than Carried.
Centred retained every Transfer guarantee and added 71.
Taking the larger retuned bound (Best) gave the same decisions as TC. Excl.\ counts unrefuted
requests where the ceiling precludes proof in the stored family.
For each of the two retuned iterates, map the iterate back to a
weighting with lower face one. Maximise the shifted objective
along that ray over allowed placements by testing the endpoints
and any interior maximum. Take the smaller of these two maxima.
The ceiling excluded 259 requests from 40 pairs, including
247 already refuted. An exclusion alone says nothing about
the sign of the true lead.

Compared with Centred, TF gained 4 proofs on 4 pairs and
lost none. TC added 3 more on 3 pairs. Best left 14
requests open, of which Fresh proved 10 on 9 pairs. The
remaining 4 were unresolved throughout. Excluding VOC model 9
removed 144 guarantees from every total and changed no difference.

\begin{center}\small
\setlength{\tabcolsep}{3.5pt}
\begin{adjustbox}{max width=\linewidth}
\begin{tabular}{@{}lrrrrrrr@{}}
\toprule
Queries & Carried & Centred & TF & TC & Best & Fresh & With ceiling\\
\midrule
1 & 478.4 & 478.5 & 471.5 & 471.9 & 486.4 & 323.8 & 491.8\\
2 & 575.3 & 575.3 & 582.3 & 583.1 & 612.0 & 599.0 & 622.9\\
4 or 16 & 668.3 & 668.2 & 704.0 & 705.1 & 748.5 & 1,159.3 & 767.6\\
\bottomrule
\end{tabular}
\end{adjustbox}
\end{center}
The same component accounting in seconds now charges retuning
for reconstructing the fit arrays once, then for optimisation,
integer evaluation and the gap check per placement. Best pays
for both placements, sharing the work at two. The last column
charges the same placements with the ray checks and the smaller
ceiling in place of taking the larger proof. The cost of the first
query includes discovery at two for every reuse method.
This retrospective test defined at least 1,071 TF guarantees
as close to or above the stored centred total. TF cleared that
threshold with four different decisions. The archive reports
each pairwise comparison by request and by distinct pair.

\FloatBarrier
\section{What one exact evaluation establishes}\label{sec:rescore}

\subsection{A test of rescoring at the first-order weights}

Retain the notation of Section~\ref{sec:controls}. Let
$E(w)=F(w)-F_{\rm lin}(w)$ and $\rho=V-B_2$. Then
\[
 B_2-b=E(v)-\rho,\qquad
 \max(0,V-U)\le\rho\le V-L.
\]
A large error at the chosen weights can be detected directly.
Even a zero error there leaves the possible improvement $\rho$
unmeasured.

We fixed the following criteria before completing the rescoring
comparison. The reference outcomes were already known, including
the directions of the discrepancies and a previous BDD100K check.
The exercise was retrospective. A preliminary computation had
used an earlier set of endpoints. We discarded it and repeated
all cases with the final reference scores and matching witnesses.
All criteria used the same primary comparisons and source masses.
There was no external registration.

\paragraph{Arithmetic check.}
For one model and class write $X,Y$ for equal-weight intersection
and union totals, and $X_w,Y_w$ for their weighted totals. Put
$g=(X_wY-Y_wX)/Y^2$, $s=Y/Y_w$, and let $h$ be the reciprocal of
the source-weighted mean weight. With signed coefficients
$c=\pm100/K$, direct subtraction gives
\[
 F_{\rm lin}(w)=D+h\sum c g,\quad
 E(w)=\sum c(s-h)g,\quad
 \Delta(w)=\sum |c(s-h)g|.
\]
We require exact identities at the first-order vertex and the
archived witness, optimality for the linear score, agreement with
the stored feasible score and $V\ge L$. At zero reduced cost we
use the smaller weight. The independent arithmetic checks passed
for \VerifiedVectors{} evaluations across \ConventionN{} cases,
including \AltN{} alternative group normalisations.

\paragraph{Accuracy and sign criteria.}
The primary test required $V-U\le0.02$ on at least \SmallTarget{}
of \PairN{} pairs. Only \DirectNear{} qualified, comprising
\GroupedNear{} of \GroupedN{} grouped pairs and \IndividualNear{}
of \IndividualN{} individually weighted pairs. No evaluation
improved $U$. A second requirement was $V<b$ on at least
\SignTarget{} of the \Optimistic{} cases with $b>U$, including
\GroupTarget{} of \GroupedAbove{} grouped cases. We found
\HitN{} and \GroupedHit{}, respectively. Neither requirement
passed. For every individually weighted pair with $b>U$,
rescoring gave $V\ge b$ (Table~\ref{tab:unsafe}).
The separate check of both MUSES errors passed. Rescoring
gave \FogLead{} points for 9/4 at a half-point requirement and
\SnowLead{} for 10/9 at two points. Changing the mean to equal
mass per group gave \AltNear{} near scores in \AltN{} pairs and
detected \AltDetect{} of \AltAbove{} overestimates. These rows
do not enter the primary test.

\begin{table}[htbp]
\centering\small
\caption{Every individual case with $b>U$. The true minimum is
at most $U$, but evaluation at the first-order vertex gives
$V\ge b$ every time. All three columns are in points.}
\label{tab:unsafe}
\begin{tabular}{@{}llrrr@{}}
\toprule
Panel & Pair & $b$ & $U$ & $V$\\\midrule
\UnsafeRows
\bottomrule
\end{tabular}
\end{table}

\paragraph{Distance from the true minimum.}
Call a case close when $V-L\le t$, distant when $V-U>t$ and
otherwise open. At $t=0.02$ the counts are \FlatClose{},
\FlatFar{} and \FlatOpen{}. At $t=\max\{0.02,(D-L)/20\}$ they
are \ScaledClose{}, \ScaledFar{} and \ScaledOpen{}. The larger
tolerance uses an upper bound on the drop. A strong pass required
both primary criteria, both MUSES corrections and at most
\SignedLimit{} distant and \OpenLimit{} open cases at the scaled
tolerance. Even the weaker criterion requiring only arithmetic,
accuracy and sign detection failed.

As a descriptive check, among the \SpreadN{} strictly positive
distances $\max(L-b,b-U,0)$, Spearman's correlation with
$\Delta(v)$ was \SpreadR{} (target at least 0.6). The median of
$\Delta(v)/|D-b|$ for each grouped scheme exceeded every
individual scheme's median. Correlation does not control $\rho$.

\subsection{Equal scores at the chosen weights and opposite decisions}

For truth on rows, assign to one unit the three-class matrix
\[
 C(x,y,z)=\begin{pmatrix}
 x&960-x/2&960-x/2\\
 y&z&1920-y-z\\
 y&1920-y-z&z
 \end{pmatrix}.
\]
The two comparisons use $A$ or $A'$ against the same rival $T$.
The triples below specify all entries.
\begin{center}\small
\begin{tabular}{@{}lccc@{}}
\toprule Model & Unit 1 & Unit 2 & Unit 3\\\midrule
\CaseRows
\bottomrule
\end{tabular}
\end{center}

All rows sum to 1,920. The pooled matrices for the two leaders
coincide. Classes two and three have constant IoU $1/3$. In
class one the leaders have union vectors $(2880,2112,3648)$
and $(2880,2880,2880)$, the same pooled ratio $1/3$ and the
same residual $t-u/3=(-384,-80,464)$. Hence the equal-weight
class gradients agree. The rival's first ratio is $443/1477$.
Both leads equal $\CaseLead$ points. Mean normalisation replaces
the first denominator by $2880\sum_i w_i$. The linear score
is therefore exact for $A'$ and has its unique minimum at
$v=(2,1,1)$ by the signs $(-,+,+)$ of its residual there.
Both actual denominators coincide there, giving $V=b=\CaseV$.

For $A$, subtract $85/284$ times its union vector from the first
intersection vector. The signs $(-,-,+)$ make $(2,2,1)$ minimise
this linear residual at zero. Since the denominator is positive,
the exact minimum lead is $\CaseOpt$ and $\rho=\CaseDiff$.
At the reversal threshold use the rival ratio instead. With
$e=1477t-443u$, the minimum residual on $[1,\Lambda]^3$ is
$\sum_{e_i>0} e_i+\Lambda\sum_{e_i<0}e_i$. Setting it to zero
gives $\FirstThreshold$ for $A$ and $\SecondThreshold$ for $A'$.
Even the exact score at $v$ cannot determine on which side of
two the threshold lies.

\subsection{Bounding the remaining improvement}

The following bound uses pixel counts beyond the information in
the preceding example. It concerns a single factor of two. Put
$d_i=3-2v_i$ so every feasible $w$ can be written
$w_i=v_i+d_i y_i$ with $0\le y_i\le1$. For each class set
\[
 \beta_{jk}=\frac{u_{jk}}{u_{jk}^{\top}v},\qquad
 x_{jk}=\frac{t_{jk}-R_{jk}(v)u_{jk}}{u_{jk}^{\top}v},\qquad
 \nu_{jk}=\beta_{jk}^{\top} w .
\]
Take $p\ge0$ with $p^\top v=1$, proportional here to the source
unit masses. Write $q=p^\top w$ and $r_j=q/\nu_{jk}$ within a
class. Enclose each $r_j$ by its range over the box and intersect
the resulting rectangle with
\[
 \ell_k r_1\le r_0\le h_k r_1,\qquad
 [\ell_k,h_k]=\operatorname{range}(\nu_{1k}/\nu_{0k}).
\]
The resulting polygon $P_k$ may degenerate to a segment or point.
For each coordinate put
\[
 a_i=\sum_k\min_{(r_0,r_1)\in P_k}
 d_i(x_{0ki}r_0-x_{1ki}r_1).
\]
\noindent\textbf{Bound T2.}
Take the smallest $s\ge0$ satisfying
\begin{equation}\label{eq:rhoT}
 \sum_i\max(0,-a_i-s p_i d_i)\le s .
\end{equation}
Then $0\le\rho\le R=100s/K$. Dropping the two joint
inequalities gives a valid, weakly larger radius.

\begin{proof}
The identity
$R_{jk}(w)-R_{jk}(v)=x_{jk}^{\top}(w-v)/\nu_{jk}$
and $r_0/r_1=\nu_{1k}/\nu_{0k}$ put each feasible pair in
$P_k$. Since $y_i\ge0$, dropping the requirement that the
coordinate minima be attained together yields
$qK(F(w)-V)/100\ge a^\top y$.
The maximum of $-a^\top y-sq$ over the unit box is the left
side of \eqref{eq:rhoT} minus $s$, as $q=1+\sum_i p_i d_i y_i$.
This maximum of affine functions of $s$ is continuous and has
slopes at most $-1/2$ because $q\ge1/2$. It starts nonnegative
and tends to $-\infty$. The unique root thus bounds the possible
decrease. Enlarging any polygon can only reduce $a_i$ and increase
the root weakly. In particular $a_i\ge0$ for all $i$ certifies
that $v$ is a global minimiser.
\end{proof}

\paragraph{Evaluation and refinement.}
For a ratio $c^\top w/z^\top w$ with positive denominator,
the sign of $\max_w(c-hz)^\top w$ tests an endpoint $h$.
Each coordinate takes one of its endpoints. Sorting the breakpoints
of the residual therefore suffices, with a similar calculation for
the minimum and for \eqref{eq:rhoT}. The unrefined construction
takes $O(Kn\log n)$ arithmetic operations by sorting, excluding
bit growth. Our implementation iterated exact ratio residuals and
checked the final inequality. It rounded each class contribution
to $a_i$ down on the grid $2^{-56}$. This can only weaken the
bound. At fixed ranges the loss is at most $200n/2^{56}$ points
since $q\ge1/2$.

Any global minimiser must satisfy $a^\top y\le0$ because
$F(w)\le V$ there. For small groups we restricted the denominator
ranges to this halfspace, intersected them with the previous
ranges and repeated the calculation up to three times. The
retained polytope has only original corners and intersections of
edges with the cutting plane as vertices. Indeed, a single cut
through the interior of a face of dimension at least two leaves
a segment through that point. Each single ratio attains an
extremum at a vertex by positivity of its denominator. These
new ranges need only contain the minimisers, for which the same
proof applies. The final scalar check can still use the whole
box. Refinement costs exponentially many corner and edge tests.
We used it only for groups.

\begin{table}[htbp]
\centering\small
\caption{Certificates from $V-R$. Exact counts pairs with zero
radius. Wins require $V-R>\tau$ on eligible requests. Columns
0, 1 and F use independent ranges, paired ranges and the final
bound, respectively. Only groups receive refinement. Prior counts
wins from the original audit.}
\label{tab:Ttwo}
\setlength{\tabcolsep}{4pt}
\begin{tabular}{@{}lrrrrrrrrr@{}}
\toprule
& Pairs & \multicolumn{3}{c}{Exact} & Requests &
\multicolumn{3}{c}{Wins} & Prior\\
\cmidrule(lr){3-5}\cmidrule(lr){7-9}
Weights && 0 & 1 & F && 0 & 1 & F & \\\midrule
\TwoRows
\bottomrule
\end{tabular}
\end{table}

Table~\ref{tab:Ttwo} shows the effect of keeping the two
denominators together in this bound. All \ExactGrouped{} exact
minima were already enclosed within 0.0001 points. None of the
wins was new relative to the earlier audit. No individual
minimum was proved exact. The reduction in radius can improve a
proof without changing any decision. The matched comparison of
the article's quadratic in Section~\ref{sec:controls} tests a
different use of pairing.

\subsection{A replication with different VOC images}

We chose the replication criteria after the preceding results and
before evaluating the new images. We applied the first \RepModels{}
semantic pipelines in Section~S3 to \RepSize{} images on the
VOC 2012 training list, preserving the predictions' native
evaluation geometry. All classes were represented. We found no
exact decoded RGB duplicates within the list or against the
previously checked image pools. Each cohort shared a weight.
The first four digits of the image identifiers (2007--2011)
gave \RepCohorts{} groups. Their sizes in order were \RepSizes{}. We also allowed
individual weights on the same images. Weights could differ by
a factor of two in both cases. Table~\ref{tab:repeats} compares
the two weighting rules across all five lead requirements and
all \RepN{} pairs.

\begin{table}[htbp]
\centering\small
\caption{Replication. The notation follows Table~\ref{tab:Ttwo}.
Losses have a search witness and open cases have neither a
refutation nor a guarantee from the final bound.}
\label{tab:repeats}
\setlength{\tabcolsep}{4pt}
\begin{tabular}{@{}lrrrrrrrrr@{}}
\toprule
 & \multicolumn{3}{c}{Exact} & Requests &
\multicolumn{3}{c}{Wins} & Losses & Open\\
\cmidrule(lr){2-4}\cmidrule(lr){6-8}
Weights & 0 & 1 & F && 0 & 1 & F &&\\\midrule
\RepRows
\bottomrule
\end{tabular}
\end{table}

Success required at least three exact cohort minima, one
additional cohort win over the independent ranges and no
validity failure. We obtained \RepExact{} exact minima and no
contradictions, but the gain was \RepLift{} wins. Even the first
bound plus feasible refutations settled all \RepReq{} eligible
cohort requests, agreeing with continuous subdivision.
The test failed. We applied no subdivision to individual images.

After inspecting these outcomes we compared the weighting units
at zero margin. Of \RepKept{} protected cohort signs,
\RepChanged{} could reverse individually, \RepSafe{} remained
protected and \RepOpen{} stayed open. For FCN ResNet-101 over
LR-ASPP MobileNetV3 Large, $D=\RepLead$ and the exact cohort
minimum was \RepHigh{}. The feasible image score $\RepLow$ proves
a reversal without locating its minimum. Search also matched
the best corner on every cohort comparison. For pairs
\InnerCases{}, continuous subdivision found feasible scores
\InteriorGains{} points below those corners, respectively.
Neither difference changed a decision. The same archive,
unknown training exposure and artificial grouping limit the
interpretation of this comparison.

\FloatBarrier
\section{A fixed protocol on Foggy Driving}\label{sec:fog}

\paragraph{What we fixed before prediction.}
After examining the earlier panels, we chose one additional collection
with a partition defined by its providers. We recorded the full
procedure privately before running any of our models on this
collection. We did not register it externally.
\citet{sakaridis2018fog} provide 101 real images with 33 fine and
68 coarse annotations. The dense-fog list contains 21 images
\citep{sakaridis2018dense}. We use that list and the other 80
images as two groups. The complement need not have uniform
visibility. The annotations, sources and scene content may also
differ between the two groups. Our question is whether any
strictly positive group-only guarantee at two accompanies a
strictly negative score at unchanged group shares. One verified
pair would demonstrate that possibility on this collection.
Ruling it out on all 45 pairs would give a negative result.
Without a verified example, any open candidate would leave the
check inconclusive.

\paragraph{A one-point requirement.}
We selected the example in the Introduction after the analysis.
It illustrates a loss of margin in a comparison whose ordering survives.
For models 3 and 1 the original interval was
$[\FrontFogLow,\FrontFogHigh]$. At twofold weighting, the lower bound with
group-only weights was \FrontFogGroup{} points rounded down.
With shares fixed the minimum lay in
$[\FrontFogFixedLower,\FrontFogFixedUpper]$ after outward rounding.
The feasible scores with fixed and unrestricted weights were
\FrontFogExactFixed{} and \FrontFogExactFull{}, respectively.
Their agreement to three decimals does not establish equality
of the two minima. The advance test concerned the existence
of a reversal, irrespective of the interval. It did not require
a one-point loss or use this pair as its endpoint.

\paragraph{Inputs.}
We used the December 2019 archive linked from the
\href{https://people.ee.ethz.ch/~csakarid/SFSU_synthetic/}{Foggy Driving project}.
We checked every image against its train-ID mask at native resolution.
Mapping raw Cityscapes labels to IDs 0--18 and void 255 agreed on
every pixel. All 19 classes were present in the full collection,
with support on 6 to 101 images per class. We used all 101 images
in lexicographic path order. Their decoded RGB hashes were distinct
and differed from those of all 17,913 earlier images checked
(8,000 BDD100K train and validation, 500 Cityscapes validation,
1,500 MUSES training, 2,913 VOC segmentation train and validation,
5,000 COCO validation). This does not exclude near-duplicates,
shared locations or exposure during pretraining.

\paragraph{Predictions and sampling.}
We used the same ten checkpoints, revisions, semantic processing
and class order as for BDD100K in Section~\ref{sec:si-data}.
All ten pipelines reproduced four reference label maps apiece
before evaluation. We verified the prediction and ground-truth
marginals of the confusion matrices and each diagonal count.
The ten images used to measure throughput appear once in the
final 101. Their scores played no part in deciding to continue.
We pooled counts using one weight per image, then averaged the 19 class ratios.
We held each original pair direction fixed. For the descriptive
intervals we used 2,000 shared resamples of 101 images with
replacement, using NumPy PCG64 with seed sequence
$(20261216,119,0)$. Within each pair we retained only draws
with all 19 class unions positive for both models and used linear
interpolation at the two percentiles. Nearby views may be dependent.

\paragraph{Search and verification.}
We used the same twofold Search anchor and rounded paired fit as
in Section~\ref{sec:matched}. We used the original lower face
for the three smaller caps and the chords of Section~\ref{sec:quota}
for fixed shares. For group-only weights write $r$ for the weight
on each listed image divided by that on each other image.
For each signed class term the derivative of $(a+br)/(c+dr)$
has constant sign because $c+dr>0$. Its minimum on an interval
is therefore at an endpoint. Sum these minima to bound the lead.
Start with $[1/\Lambda,\Lambda]$ and evaluate both endpoints and
one. Bisect the interval with the smallest lower bound until the
five requested margins are settled or 1,024 leaves remain. We
verified each partition and recomputed its signed minima by
integer cross-products. We transferred bounds by set inclusion
and retained every open decision. No additional benchmark was
selected after these checks.

\newcommand{\FogSigns}{%
1.25 & 34/5/6 & 44/1/0 & 34/5/6 & 4 & 34/0/0 & 34/0/0 & 34/0/0 & 0 \\
1.50 & 34/8/3 & 43/2/0 & 34/8/3 & 6 & 34/0/0 & 34/0/0 & 34/0/0 & 0 \\
1.75 & 34/9/2 & 43/2/0 & 34/9/2 & 7 & 34/0/0 & 34/0/0 & 34/0/0 & 0 \\
2.00 & 34/11/0 & 42/3/0 & 34/11/0 & 8 & 34/0/0 & 34/0/0 & 34/0/0 & 0 \\
}
\newcommand{\FogMargins}{%
0.25 & 3 & 34/8/0 & 41/1/0 & 34/8/0 \\
0.5 & 5 & 34/6/0 & 40/0/0 & 34/6/0 \\
1 & 6 & 31/7/1 & 37/2/0 & 31/7/1 \\
2 & 8 & 30/7/0 & 37/0/0 & 30/7/0 \\
}
\newcommand{\FogAccuracy}{%
0.02 & 9/0/36 & 1/1/43 & 6/0/39 \\
0.05 & 22/0/23 & 1/0/44 & 18/0/27 \\
0.10 & 37/0/8 & 2/0/43 & 35/0/10 \\
0.25 & 44/0/1 & 4/0/41 & 44/0/1 \\
}

\paragraph{Joint outcomes.}
At two, 34 pairs were protected under both restrictions, three
reversed under both and eight met the primary criterion
(Table~\ref{tab:fog-signs}). Among those eight, feasible
deficits exceeded 0.25, 0.50, 1 and 2 points in 6, 6, 5 and
1 cases, respectively. For instance, SegFormer B5 led B3 by
0.786. Its group-only lower bound exceeded 0.504. With the
shares fixed it fell more than 1.62 points behind.
All 34 pairs whose intervals were above zero were protected
under all three regimes at every tested cap. Ten pairs retained
all 2,000 bootstrap draws. The other 35 retained 1,996 to
1,999. The intervals for those pairs are conditional on complete
class support.

\begin{table}[htbp]
\centering
\caption{Foggy Driving. Each triple counts protected, strictly
reversed and open leads. I permits arbitrary image weights, G
allows only group weights and F fixes both group shares. The
column $J$ counts pairs protected under G and reversed under F.
The last four columns condition on a positive resampling interval.
There were no ties.}
\label{tab:fog-signs}
\small\setlength{\tabcolsep}{3.7pt}
\begin{tabular}{@{}rrrrrrrrr@{}}
\toprule
&\multicolumn{4}{c}{All 45 pairs}&\multicolumn{4}{c}{34 positive intervals}\\
\cmidrule(lr){2-5}\cmidrule(lr){6-9}
$\Lambda$ & I & G & F & $J$ & I & G & F & $J$\\\midrule
\FogSigns
\bottomrule
\end{tabular}
\end{table}

\paragraph{The original winner.}
In the numbering of Section~\ref{sec:si-data}, the original
order was 10, 9, 6, 4, 8, 5, 7, 3, 2, 1. Doubling the weight
of the 21 listed images changed their share from $21/101$ to
$42/122$. This reversed 10/9 and 4/8. The original 10/9 lead
was 0.06735, with a percentile interval of $[-1.535,1.685]$.
The other eight rivals remained behind under every restriction
and cap. Models 10 and 9 could exchange places at fixed shares
even at 1.25, with a feasible lead below $-0.355$.
Group-only weights protected 10/9 through 1.75 and reversed
it at two. Hence the winner comparison meets the joint criterion
at the three smaller caps and falls outside it at two.

\begin{table}[htbp]
\centering
\caption{Foggy Driving at twofold weights. Left, the original
failures ($D\le\tau$) and counts above, strictly below or open
for each required margin among the remaining pairs. Right,
Search error proved within tolerance, proved outside, or open,
over all 45 pairs per scheme. All thresholds are in mIoU points.}
\label{tab:fog-margins}
\footnotesize\setlength{\tabcolsep}{2.6pt}
\begin{tabular}{@{}rrrrr@{}}
\toprule
$\tau$ & Initial & I & G & F\\\midrule
\FogMargins
\bottomrule
\end{tabular}\hspace{1em}
\begin{tabular}{@{}rrrr@{}}
\toprule
Tolerance & I & G & F\\\midrule
\FogAccuracy
\bottomrule
\end{tabular}
\end{table}

\paragraph{Search and remaining uncertainty.}
For each cap, 609 requests met the original strict requirement
across the three schemes and five margins. At caps of 1.25,
1.50, 1.75 and 2, Search refuted 33, 54, 71 and 84. The
verified bounds protected 526, 525, 524 and 523, leaving
50, 30, 14 and 2 open. No further refutation was found. At two,
both open requests were for model 3 against 2 at one point.
Outward brackets were $[0.9954,1.0242]$ under image weights
and $[0.9954,1.0458]$ with the shares fixed. The aggregate
grid gives every bracket and margin decision.

A decided sign need not locate the minimum closely
(Table~\ref{tab:fog-margins}). For 8/1 under group weights
at two, Search gave 8.563 while another feasible value was
8.523. At 0.10 points, 43 group errors remained unresolved.
The subdivision stopped on decisions. It did not target narrow
brackets. Across pairs, the three searches took 0.10, 0.07 and
0.76 summed seconds in I, G and F order. Group subdivision and
its replay took 0.28 and 0.22 seconds. The shared paired fit
and its replay took 9.89 and 17.52 seconds. Evaluation on four
CPU workers took 9.42 elapsed seconds, excluding prediction,
with no failed proof checks.

\newcommand{\CityReplayRows}{%
1 & SegFormer B0 & 76.19014 & 76.45825 & 10 & 10\\
2 & SegFormer B1 & 78.38318 & 78.47526 & 9 & 9\\
3 & SegFormer B2 & 80.82471 & 81.28202 & 8 & 7\\
4 & SegFormer B3 & 81.49945 & 81.01636 & 7 & 8\\
5 & SegFormer B4 & 82.48435 & 82.53331 & 3 & 3\\
6 & SegFormer B5 & 82.21741 & 82.29890 & 4 & 5\\
7 & Mask2Former Swin-T & 81.75555 & 81.79937 & 6 & 6\\
8 & Mask2Former Swin-S & 82.17204 & 82.31785 & 5 & 4\\
9 & Mask2Former Swin-L & 82.88968 & 83.08758 & 1 & 1\\
10 & OneFormer-L & 82.75234 & 82.97092 & 2 & 2\\
}
\newcommand{\CityClassRows}{%
0 & 342268939 & 347445676 & 341971439 & 347739554 & 27037454574 & 27450661124 & 27022758321 & 27465858459\\
1 & 46295584 & 52896877 & 46185476 & 53407484 & 3658996598 & 4189630755 & 3657584638 & 4216950472\\
2 & 194938854 & 208457929 & 194989607 & 208675674 & 15336624487 & 16404343264 & 15349331330 & 16404841364\\
3 & 4749390 & 7303518 & 4877502 & 7394967 & 319332101 & 520795621 & 342035212 & 523383115\\
4 & 5752169 & 8537923 & 5339589 & 8486848 & 469695600 & 684578002 & 444847762 & 678765590\\
5 & 10823163 & 15710830 & 10759849 & 15708566 & 846325644 & 1237160244 & 841521320 & 1234921396\\
6 & 1550677 & 2064232 & 1564671 & 2087369 & 116505953 & 156750618 & 117822749 & 158074245\\
7 & 5398581 & 6619052 & 5409748 & 6661916 & 418372889 & 512818447 & 419877478 & 515329698\\
8 & 154367218 & 165755200 & 154095666 & 165573733 & 12231885889 & 13151506566 & 12213258371 & 13127345433\\
9 & 5674904 & 8592106 & 5600879 & 8689914 & 472916920 & 721967491 & 479044098 & 724629744\\
10 & 30291648 & 31770814 & 30259956 & 31720714 & 2431300443 & 2547944073 & 2429765705 & 2544360333\\
11 & 11000383 & 13081615 & 10983687 & 13067086 & 835767035 & 1000410660 & 835462155 & 993760252\\
12 & 1513270 & 2321010 & 1531970 & 2344151 & 108100014 & 171733307 & 113850225 & 173186185\\
13 & 58491656 & 61235610 & 58480841 & 61270388 & 4720119205 & 4947262079 & 4721551314 & 4948592265\\
14 & 2431497 & 2845236 & 2413334 & 2891978 & 223415072 & 264506854 & 224692058 & 266851098\\
15 & 3382602 & 3740129 & 3379674 & 3768873 & 262388288 & 292844015 & 263064278 & 293135422\\
16 & 925285 & 1085712 & 903260 & 1100850 & 99816550 & 114329136 & 98493744 & 114879730\\
17 & 601639 & 848653 & 609491 & 853546 & 42389648 & 61534810 & 43572268 & 61188492\\
18 & 5881220 & 7386177 & 5863504 & 7373224 & 459464198 & 576808880 & 459089490 & 574781245\\
}
\newcommand{\CityPairHash}{\texttt{d1dbe63dbd5c9fa2c7ce74d6a2724d7972202c674efa3cc6f8f038c5db84bb8f}}
\newcommand{\CityWeightHash}{\texttt{3bef1f8b579b62c87149a7a3c453069cf5ecfbde31212470a4908941380d9b0e}}

\section{What the group restrictions change}\label{sec:matched-groups}

\subsection{Which calculations settle the requests}

We joined the original 45 leader-first pairs on each of Cityscapes,
MUSES and Foggy Driving. This retrospective comparison includes
all twofold requests at 0, 0.25, 0.5, 1 and 2 points. Of 675
requests per scheme, 89 fail at the original weights. We keep
one common set of 586. Table~\ref{tab:decisions-by-rule} compares
outcomes on these same requests. A guaranteed lead needs $L>\tau$.
A checked score $H\le\tau$ suffices to refute it. There were no
equalities. An unsuccessful search alone leaves the request open.

\begin{table}[htbp]
\centering\small
\caption{Attribution at two before retuning (Section~S15). Search supplied all refutations.
Extra counts protections beyond those inherited from the
unrestricted box. The last two columns count Linear predictions
of protection on refutations and of loss on protections.
Open requests are excluded from both errors.}
\label{tab:decisions-by-rule}
\setlength{\tabcolsep}{4pt}
\begin{tabular}{@{}lrrrrrr@{}}
\toprule
Weights & Protected & Refuted & Open & Extra & False & Missed\\\midrule
Unrestricted & 436 & 146 & 4 & --- & 0 & 5\\
Group only & 555 & 31 & 0 & 119 & 2 & 2\\
Fixed shares & 436 & 144 & 6 & 0 & 0 & 4\\
\bottomrule
\end{tabular}
\end{table}

\paragraph{Direct proof versus inherited protection.}
Both restricted calculations also prove the 436 inherited
guarantees independently. Of the 119 extra group guarantees,
115 correspond to unrestricted refutations and four to open
cases. At fixed shares, 113 of the 115 are still refuted. The
other two, MUSES 9/4 at zero and 10/6 at one point, remain open.
All 31 group refutations also hold at fixed shares, sometimes
with different weights. At zero, direct group bounds and Search
at fixed shares establish all 33 contrasts. On MUSES these
are 8/3, 5/4 and 6/5. The last two hit the direct box limit but
already have strictly positive lower bounds.

\paragraph{The first-order comparison.}
Normalise by the mean weight across the original observations.
For fixed shares, use $t$ and $z$ from Section~\ref{sec:quota}.
At two, Linear is $\sum_i p_i(1+z_i)/[n(1+t)]$, with
$p_i=D+n\nabla_i F(\ones)$. Sort the $p_i$ in each group.
Between consecutive knots the minimum numerator is affine
in $t$. The denominator is positive and affine, so the ratio is
monotone or constant on that interval. Enumerate the knots.
For a candidate minimum $a$, independently check that the minimum
of $\sum_i(p_i-a)(1+z_i)$ is zero by the slope calculation.
All Linear errors concern positive margins. On grouped MUSES
9/4 and 10/9 the surrogate minima were 0.561 and 2.012 points.
Search found 0.441 and 1.972, refuting margins 0.5 and 2.

\paragraph{Precision and work.}
Median widths in points were 0.02379 unrestricted, 0.000089
for groups and 0.06049 at fixed shares. These compare different
domains. Holding the fixed-share upper endpoint unchanged, the
chord improved all 135 endpoints from the same outer fit and
132 after including stronger unrestricted proofs. The median
increase over the best unrestricted lower bound was
$1.84\times10^{-7}$ points and the largest was below
$7.75\times10^{-5}$. The direct group lower bound exceeded the
unrestricted feasible endpoint in 123 pairs. The original fixed-share
lower bound did so in none. The constrained fit subsequently
established three separations (Section~S15). Overlapping intervals cannot settle
whether the two minima differ.

In Table~\ref{tab:si-nodes}, direct and augmented subdivision
proved the same 358 protections and refuted the same 25 requests
on 90 pairs. Adding the paired bound reduced processed boxes
on all 90, from 2,926,849 to 24,617 in total. At stopping the
lower endpoint was higher on 37 pairs, unchanged on 48 and lower
on five. The runs can stop on different boxes. All feasible upper
endpoints agreed. Direct and augmented times summed to 1.44 and
0.08 seconds on Cityscapes, 367.35 and 8.26 on MUSES. Only direct
time includes finding the common seed. Neither includes independent
replay. These times do not establish an end-to-end speed ratio.
Foggy Driving used direct subdivision alone, with 182 final
leaves at two and timings over all four caps in Section~\ref{sec:fog}.

\subsection{Reassignment at fixed group sizes}

Do the recorded groups constrain a reversal more than other
partitions of the same sizes? We specified the following analysis
after observing the recorded outcomes and before running the
reassignments. For Cityscapes, MUSES and Foggy Driving let
$p=0,1,2$, respectively. The ordered group sizes were
$(267,59,174)$, $(18,16,7,10,18,6,23,9)$ and $(80,21)$.
For replicate $b=1,\ldots,199$, permute each panel's original
group labels with the NumPy 1.26.2 PCG64 generator initialised
from \texttt{SeedSequence([20261216,120,p,b])}. Retain the
original observation order and the same assignment for all 45
pairs within a panel. The recorded labels define replicate zero.
In this first analysis only the fixed-share constraint changes. The design preserves
the number of free directions and the size of every group.

A simple calculation explains why few random groups can leave
much of the variation within groups. For the linearised unit
scores $p_i$ let $V=\sum_i(p_i-D)^2$. Under a uniform assignment
of fixed sizes, each group mean $\bar p_g$ is a mean of a sample
without replacement. Its variance is
$(1-n_g/n)V/[n_g(n-1)]$. Summing over the $G$ groups gives
\[
 \mathbb E\sum_g n_g(\bar p_g-D)^2=\frac{G-1}{n-1}V.
\]
The expected between-group fraction is therefore 0.4\% on
Cityscapes, 6.6\% on MUSES and 1.0\% on Foggy Driving, to nearest
tenth of a percent when $V>0$. This describes squared variation
in a linear approximation. It gives no bound on a nonlinear
worst lead.

Use the same twofold search in all 200 assignments per panel.
Start at equal weights, take up to twelve proposals, stop on a
repeat and check group sums and the pooled score exactly.
Do not import a better witness from a smaller cap. Rebuild the
same twofold quadratic for a pair and minimise its chord for
each partition. Check the optimum by enumerating knots. With
$H_j$ the feasible score for pair $j$, $L_j$ this lower bound
and $B_j$ the unknown minimum, the mean worst drop satisfies
\[
 \frac1{45}\sum_j (D_j-H_j)
 \ \le\ \frac1{45}\sum_j(D_j-B_j)
 \ \le\ \frac1{45}\sum_j (D_j-L_j).
\]
We call the left side the attained drop. Each pair can use its
own weights. These are descriptive averages over dependent
comparisons.

\begin{table}[htbp]
\centering\small
\caption{Fixed shares under observed and reassigned labels.
Each triple gives protected, reversed and open counts at zero.
The control counts hold on all 199 reassignments. For mean
attained drops in points, columns 5, 100 and 195 give sorted
control ranks. The last column counts controls at or below the
recorded drop.}
\label{tab:random-groups}
\setlength{\tabcolsep}{3pt}
\begin{tabular}{@{}lrr@{\quad}l@{}}
\toprule
Panel & Recorded & Reassigned & Pair changing status\\\midrule
Cityscapes & 21/23/1 & 21/23/1 & None\\
MUSES & 39/5/1 & 39/6/0 & 9/4\\
Foggy Driving & 34/11/0 & 34/11/0 & None\\
\bottomrule
\end{tabular}

\smallskip
\begin{tabular}{@{}lrrrrr@{}}
\toprule
Panel & Recorded & 5 & 100 & 195 & Count\\\midrule
Cityscapes & 1.33521 & 1.33554 & 1.33659 & 1.33712 & 3\\
MUSES & 1.73935 & 1.92025 & 1.94652 & 1.96114 & 0\\
Foggy Driving & 2.68514 & 2.68399 & 2.68998 & 2.69235 & 6\\
\bottomrule
\end{tabular}
\end{table}

There were no ties. At the recorded labels, the respective
numbers of witnesses more than 0.25, 0.5, 1 and 2 points
behind were $(19,13,3,0)$, $(3,3,2,0)$ and $(9,9,8,2)$.
The control medians matched these counts except that every
MUSES control had one witness more than two points behind.
For MUSES 9/4 the control witnesses ranged from
$-0.222$ to $-0.045$ points, rounded to three decimals. The
recorded interval contains both signs (Section~\ref{sec:quota}).

The recorded mean worst drops lie in $[1.3352,1.3484]$,
$[1.7393,2.0564]$ and $[2.6851,2.7590]$, rounded outwards.
Each overlaps every corresponding control interval. Even the
MUSES difference in Table~\ref{tab:random-groups} could reflect
search quality. The ranks describe a specified procedure on
these panels. They carry no probability interpretation for
future benchmarks.

For 135 recorded comparisons the three Linear predictions
together took 2.13 summed seconds. The fixed-share search took
1.51 seconds, including its exact score check. Reconstructing
and checking the stored profiles took 60.37 seconds, including
a first check at the recorded groups. Evaluating and checking
the chords separately took 0.29 seconds. The 26,865 reassigned
comparisons added 289.51 search seconds and 59.60 chord seconds.
These are sums of measured components across workers. They
exclude the original fit.

\subsection{Both restrictions under the same reassignment}
\label{sec:joint-control}

The first reassignment analysis changed the fixed-share calculation.
In a retrospective follow-up we also varied the group-only weights
under each of those same partitions. We preserved the panel order,
the 45 ordered comparisons and the cap of two. We verified the
assignment hashes before pairing the two results. A joint case
means that the lead must stay positive under group weights
and can become strictly negative at fixed shares. Both conditions
must hold for the same pair and partition.

Write $[L_g,U_g]$ and $[L_f,U_f]$ for the group-only and
fixed-share brackets. Count a demonstrated case if $L_g>0>U_f$.
Every true case must satisfy $U_g>0>L_f$. The latter test gives
an upper count even if the two calculations leave different
claims open.

We summed intersections and unions over each group before taking
ratios. For Cityscapes and MUSES we used the direct subdivision in
Section~S5 with the same initial search, stopping when the sign
was decided or the search visited 240,000 boxes. For Foggy Driving
we retained the two-group calculation in Section~S11 with at most
1,024 leaves. Within each panel these rules applied to the recorded
partition and all 199 controls. We checked attained values by
assigning the group weights back to the original units. No
group-only sign remained open. The recorded decisions agreed
with Table~\ref{tab:random-groups} for fixed shares and with the
original group-only audit. The following counts compare joint
cases under the recorded partition and its reassignments.

\begin{center}\small
\setlength{\tabcolsep}{4pt}
\begin{tabular}{@{}lrrrrr@{}}
\toprule
Panel & Recorded & Controls & Same count & Same pairs & Incompatible\\\midrule
Cityscapes & 22--23 & 19/22/23 & 123 & 120 & 79\\
MUSES & 3--4 & 3/5/5 & 1 & 0 & 164\\
Foggy Driving & 8 & 5/8/11 & 66 & 16 & 183\\
\bottomrule
\end{tabular}
\end{center}

Recorded gives the lower and upper counts. Controls gives the
minimum, median and maximum demonstrated counts. The next two
columns give numbers of controls matching the demonstrated count
or the exact set of demonstrated pairs. Incompatible means that
one partition demonstrates a case the other rules out. Even
resolving every open claim cannot reconcile those sets. There
was one possible additional case in each Cityscapes partition
and none in the MUSES or Foggy Driving controls.

On MUSES, one reassignment demonstrated three cases, 40
demonstrated four and 158 demonstrated five. The recorded
partition can have at most four even if the open comparison
9/4 reverses. On Foggy Driving, 50 reassignments matched the
count of eight but changed at least one pair. These comparisons
describe the tested partitions, which reuse the same outcomes.

The next comparison measures the mean attained drop in points
under group-only weights. Each pair can use its own weights.

\begin{center}\small
\setlength{\tabcolsep}{4pt}
\begin{tabular}{@{}lrrrrr@{}}
\toprule
Panel & Recorded & Minimum & Median & Maximum & At or below\\\midrule
Cityscapes & 0.12245 & 0.08109 & 0.13638 & 0.26051 & 62\\
MUSES & 1.20834 & 0.49364 & 0.68829 & 0.95446 & 199\\
Foggy Driving & 0.44033 & 0.12423 & 0.33928 & 0.60619 & 167\\
\bottomrule
\end{tabular}
\end{center}

The last column counts controls at or below the recorded drop.
For MUSES the recorded groups allow a larger
attained drop than any control under group-only changes and a
smaller one than any control at fixed shares. In both comparisons
the bounds on the true mean worst drops overlap. Among the
demonstrated joint cases, 12, one and six respectively admit
fixed-share deficits exceeding half a point. The corresponding
control medians are 12, two and six. These counts include every
eligible sign, irrespective of the original resampling interval.

\subsection{One weighting across the entire Cityscapes panel}

We selected the fixed-share witness for SegFormer B3 against
B2 on Cityscapes, then evaluated all ten pipelines
with exactly that weighting (Table~\ref{tab:city-replay}).
Integer weights range from 58 to 116. Frankfurt, Lindau and
M\"unster receive 21,093, 4,661 and 13,746 of 39,500 units
of weight. Dividing by the frame counts gives 79 for each
city. Dividing every weight by 58 places it in $[1,2]$ without
changing any score.

\begin{table}[htbp]
\centering\small
\caption{The same fixed-share change for all ten Cityscapes
models. Scores in mIoU points are rounded for display.
The order changes only for pairs 4/3 and 6/8.}
\label{tab:city-replay}
\setlength{\tabcolsep}{4pt}
\begin{tabular}{@{}rlrrrr@{}}
\toprule
& & \multicolumn{2}{c}{Score} & \multicolumn{2}{c}{Rank}\\
ID & Model & Original & Weighted & Original & Weighted\\\midrule
\CityReplayRows
\bottomrule
\end{tabular}
\end{table}

The 4/3 lead changes from 0.674737 to $-0.265660$ points.
The 6/8 lead changes from 0.045376 to $-0.018953$.
Mask2Former Swin-L remains first, with its lead over OneFormer-L
falling from 0.137337 to 0.116662. The separate witnesses against
the winner in the article apply to different weightings.

\paragraph{Recomputing the Cityscapes example.}
For the original and reweighted 4/3 leads, compute the following
quantity for each block of Table~\ref{tab:city-class}.
\[
 \frac{100}{19}\sum_{c=0}^{18}
  \left(\frac{T_{4c}}{U_{4c}}-\frac{T_{3c}}{U_{3c}}\right).
\]
These are exact pooled counts. They cannot establish which frames
received which weights.

\begin{table}[htbp]
\centering
\caption{Cityscapes 4/3. Each row is one training class ID.
$T$ counts intersections and $U$ counts unions. The weighted
columns use the integer weights above. Divide within each
column pair before averaging over classes.}
\label{tab:city-class}
\begingroup
\setlength{\tabcolsep}{1.55pt}
\footnotesize
\begin{adjustbox}{max width=\linewidth}
\begin{tabular}{@{}r rrrr rrrr@{}}
\toprule
& \multicolumn{4}{c}{Original counts}&\multicolumn{4}{c}{Weighted counts}\\
\cmidrule(lr){2-5}\cmidrule(lr){6-9}
$c$ & $T_{4c}$ & $U_{4c}$ & $T_{3c}$ & $U_{3c}$
    & $T_{4c}$ & $U_{4c}$ & $T_{3c}$ & $U_{3c}$\\\midrule
\CityClassRows
\bottomrule
\end{tabular}
\end{adjustbox}
\endgroup
\end{table}

\paragraph{Replay and provenance.}
From pooled totals alone, \texttt{city\_check.py} verifies all
20 scores and 45 pair orderings in exact arithmetic.
For full replay, sort all 500 validation frame keys lexicographically.
Use the 19 training IDs in order and ignore true label 255.
The archived SegFormer pipeline took
$1024\times1024$ crops at horizontal offsets 0, 768 and 1024,
resized logits bilinearly without aligning corners, averaged
overlaps and took the largest logit at native resolution.

The original label listed B2 first. Matching ordered count digests
across each model's nine pairs identified the columns. Supply B3
then B2 or all ten in ID order. The four searches in
\texttt{city\_replay.py} check weight and count digests and the
score (\texttt{CITY.md}). This starts from counts. Historical
repository revisions cannot authenticate weights loaded by name.

For SHA-256, prefix each row-major array of signed little-endian
64-bit integers by its Python shape string in ASCII. Hash
intersections then unions, each \texttt{(500, 2, 19)}. Hash the
\texttt{(500,)} witness separately.
\begin{center}\scriptsize
\begin{tabular}{@{}ll@{}}
Pair & \CityPairHash\\
Weights & \CityWeightHash
\end{tabular}
\end{center}

\paragraph{Independent check of the two claims.}
With authorised counts, \texttt{city22.py replay} pools by city and
weight level, verifies the cap and equal means, and reconstructs
Table~\ref{tab:city-class}. It then pools by city alone and fixes
each city in turn at one. On a square in $[1,2]^2$, write $w$
as a mixture of its corners with coefficients $\lambda_i$.
For a class ratio $R$ with union $U$,
\[
 R(w)-\sum_i\lambda_iR_i
 =\sum_{i<j}\lambda_i\lambda_j
 \frac{(U_i-U_j)(R_i-R_j)}{U(w)} .
\]
Corner unions bound the denominator. Summing signed corrections
and subdividing gives at least $0.54126401092$ points per square.
Of 19 squares across three faces, the 15 leaves and a feasible
corner enclose the city-only minimum in $[0.54134,0.54135]$ points.
See \texttt{CITY22.md}. Without frame counts, \texttt{verify}
checks only the recorded scalars and digests.

\paragraph{A check without frame data.}
For each model and class, \texttt{city23.py} uses city intersections
and unions divided by the pooled union, rounded down to multiples
of $10^{-5}$. With weights in $[1,2]$, the omitted parts
$\delta_T,\delta_U$ each lie in $[0,6\times10^{-5}]$.
For the rounded ratio $r$, $T/U-r=(\delta_T-r\delta_U)/U$.
As $U\ge1$ and $0\le r\le1$, the absolute error is at most
$6\times10^{-5}$ per ratio or 0.012 points in the lead.
Seven squares prove a lead above 0.53549 on the rounded shares,
hence above 0.52349 on the original. The public check uses
reported city totals and weight extrema. Verifying the cap and
assignment on every frame requires authorised inputs.

\clearpage
\subsection{Class contributions to each witnessed change}\label{sec:class-effects}

The drop $D-H$ is the sum of the signed class drops in IoU
points divided by 19. We rank the top four and eight by signed drop,
the largest five by the leader's original unions, breaking ties
by smaller ID. For each set, $u$ gives its share of those unions
and $d$ its share of the drop. The latter may exceed 100\% if
other classes offset the loss.

In Cityscapes 4/3 at fixed shares, wall, rider, terrain and
motorcycle give 54.6\% of the drop with 2.0\% of unions.
Road, building, vegetation, car and sidewalk give 4.6\% with
88.2\%. Replacing sidewalk with sky gives 2.2\% with 86.0\%.
For the 39 fixed-share reversals the median top-four shares
are 56.1\% of the drop and 2.0\% of unions. These retrospective
comparisons describe particular witnesses and cannot establish causality.

\begin{table}[!htbp]
\centering\scriptsize
\setlength{\tabcolsep}{2.9pt}\renewcommand{\arraystretch}{1.02}
\caption{Fixed shares on Cityscapes (C), MUSES (M) and Foggy Driving (F). Each row is a reversal except F~3/1, where the lead falls below one point. Shares are percentages. IDs rank the four largest contributors.}
\label{tab:class-fixed}
\begin{adjustbox}{max width=\linewidth,max totalheight=0.62\textheight}
\begin{tabular}{@{}llrrlrrrrrr@{}}\toprule
&&&&& \multicolumn{2}{c}{Top four} & \multicolumn{2}{c}{Top eight} & \multicolumn{2}{c}{Largest five}\\
\cmidrule(lr){6-7}\cmidrule(lr){8-9}\cmidrule(l){10-11}
Set & Pair & $D$ & $H$ & Four IDs & $u$ & $d$ & $u$ & $d$ & $u$ & $d$\\\midrule
C & 4/3 & $0.675$ & $-0.266$ & 3,12,9,17 & $2.0$ & $54.6$ & $3.7$ & $86.2$ & $88.2$ & $4.6$\\
C & 5/4 & $0.985$ & $-0.017$ & 3,16,14,9 & $2.1$ & $49.0$ & $3.7$ & $85.3$ & $88.2$ & $5.2$\\
C & 5/6 & $0.267$ & $-0.661$ & 3,12,14,16 & $1.4$ & $50.8$ & $3.7$ & $86.3$ & $88.2$ & $5.3$\\
C & 5/7 & $0.729$ & $-0.313$ & 3,17,4,16 & $1.9$ & $49.1$ & $3.7$ & $82.6$ & $88.2$ & $7.0$\\
C & 5/8 & $0.312$ & $-0.871$ & 3,4,16,9 & $2.7$ & $49.8$ & $3.7$ & $80.6$ & $88.2$ & $6.7$\\
C & 6/4 & $0.718$ & $-0.186$ & 3,12,9,16 & $2.1$ & $57.9$ & $3.7$ & $87.1$ & $88.2$ & $4.7$\\
C & 6/7 & $0.462$ & $-0.694$ & 14,3,9,4 & $2.9$ & $53.5$ & $3.7$ & $83.6$ & $88.2$ & $6.0$\\
C & 6/8 & $0.045$ & $-1.248$ & 3,14,9,16 & $2.1$ & $54.0$ & $3.7$ & $82.8$ & $88.2$ & $5.5$\\
C & 7/3 & $0.931$ & $-0.382$ & 3,17,14,9 & $2.1$ & $53.1$ & $3.8$ & $84.2$ & $88.1$ & $6.0$\\
C & 7/4 & $0.256$ & $-1.004$ & 3,17,4,9 & $2.7$ & $52.9$ & $3.8$ & $84.4$ & $88.1$ & $5.5$\\
C & 8/4 & $0.673$ & $-0.631$ & 3,16,14,4 & $2.1$ & $53.8$ & $3.8$ & $86.2$ & $88.1$ & $3.9$\\
C & 8/7 & $0.416$ & $-0.576$ & 3,16,9,17 & $1.9$ & $54.5$ & $9.0$ & $84.2$ & $88.1$ & $5.4$\\
C & 9/4 & $1.390$ & $-0.103$ & 3,9,16,4 & $2.8$ & $57.8$ & $3.8$ & $87.8$ & $88.1$ & $3.7$\\
C & 9/5 & $0.405$ & $-0.955$ & 16,3,9,4 & $2.8$ & $60.6$ & $9.1$ & $85.1$ & $88.1$ & $5.2$\\
C & 9/6 & $0.672$ & $-0.633$ & 9,3,4,16 & $2.8$ & $59.3$ & $3.8$ & $85.9$ & $88.1$ & $5.6$\\
C & 9/7 & $1.134$ & $-0.124$ & 9,3,16,17 & $1.9$ & $59.4$ & $3.8$ & $84.3$ & $88.1$ & $5.2$\\
C & 9/8 & $0.718$ & $-0.375$ & 9,3,4,16 & $2.8$ & $57.6$ & $3.8$ & $83.7$ & $88.1$ & $4.6$\\
C & 9/10 & $0.137$ & $-0.941$ & 3,9,17,16 & $1.9$ & $58.1$ & $4.3$ & $84.9$ & $88.1$ & $6.0$\\
C & 10/4 & $1.253$ & $-0.333$ & 3,16,9,17 & $2.0$ & $56.0$ & $4.2$ & $86.3$ & $88.1$ & $5.2$\\
C & 10/5 & $0.268$ & $-1.208$ & 3,16,17,9 & $2.0$ & $56.1$ & $4.2$ & $84.7$ & $88.1$ & $6.1$\\
C & 10/6 & $0.535$ & $-0.905$ & 16,3,9,17 & $2.0$ & $55.7$ & $4.2$ & $86.2$ & $88.1$ & $5.9$\\
C & 10/7 & $0.997$ & $-0.371$ & 9,3,16,17 & $2.0$ & $60.9$ & $4.2$ & $86.0$ & $88.1$ & $5.2$\\
C & 10/8 & $0.580$ & $-0.571$ & 9,3,17,4 & $2.8$ & $58.6$ & $9.6$ & $84.1$ & $88.1$ & $8.1$\\
\addlinespace[2pt]
M & 5/4 & $1.053$ & $-0.059$ & 17,14,12,15 & $0.5$ & $72.0$ & $7.0$ & $94.0$ & $87.0$ & $4.4$\\
M & 6/5 & $1.022$ & $-0.053$ & 17,15,12,16 & $0.8$ & $53.5$ & $4.2$ & $87.2$ & $86.1$ & $-0.6$\\
M & 8/3 & $0.746$ & $-0.665$ & 14,12,15,17 & $0.8$ & $68.8$ & $24.1$ & $95.8$ & $86.8$ & $-0.7$\\
M & 9/5 & $1.195$ & $-1.002$ & 15,17,12,11 & $0.6$ & $61.1$ & $2.2$ & $84.1$ & $86.2$ & $7.7$\\
M & 9/6 & $0.173$ & $-1.949$ & 15,17,14,12 & $0.6$ & $61.8$ & $4.9$ & $84.3$ & $86.2$ & $6.3$\\
\addlinespace[2pt]
F & 2/1 & $0.131$ & $-2.014$ & 16,3,12,4 & $1.4$ & $52.6$ & $20.8$ & $75.1$ & $89.2$ & $16.4$\\
F & 3/1 & $3.083$ & $0.602$ & 16,3,15,12 & $1.2$ & $47.4$ & $21.6$ & $67.5$ & $88.9$ & $21.3$\\
F & 4/5 & $0.352$ & $-1.286$ & 3,15,18,1 & $4.8$ & $48.8$ & $17.6$ & $73.4$ & $89.1$ & $14.4$\\
F & 4/7 & $3.081$ & $-0.053$ & 17,16,3,15 & $1.2$ & $60.8$ & $6.4$ & $82.8$ & $89.1$ & $7.5$\\
F & 4/8 & $0.279$ & $-2.074$ & 17,15,3,18 & $0.7$ & $49.9$ & $35.3$ & $74.7$ & $89.1$ & $15.3$\\
F & 5/7 & $2.729$ & $-0.068$ & 17,3,16,15 & $1.2$ & $55.3$ & $17.6$ & $75.0$ & $89.2$ & $14.0$\\
F & 6/4 & $0.786$ & $-1.622$ & 17,12,3,16 & $0.8$ & $63.9$ & $23.8$ & $83.7$ & $88.9$ & $9.7$\\
F & 6/5 & $1.138$ & $-1.086$ & 17,12,3,2 & $12.1$ & $64.4$ & $17.5$ & $80.3$ & $88.9$ & $10.5$\\
F & 6/8 & $1.065$ & $-1.491$ & 12,17,3,15 & $0.7$ & $59.3$ & $32.3$ & $82.9$ & $88.9$ & $12.9$\\
F & 7/3 & $2.698$ & $-0.749$ & 16,3,15,14 & $2.5$ & $61.2$ & $17.8$ & $81.5$ & $88.6$ & $13.0$\\
F & 8/5 & $0.073$ & $-1.792$ & 15,17,3,12 & $0.8$ & $57.4$ & $4.6$ & $80.2$ & $88.6$ & $11.6$\\
F & 10/9 & $0.067$ & $-1.277$ & 17,12,18,3 & $0.5$ & $55.0$ & $2.3$ & $80.0$ & $88.6$ & $6.5$\\
\bottomrule\end{tabular}
\end{adjustbox}
\end{table}

\clearpage
\paragraph{Class key and scope.}
Training IDs from 0 to 18 denote road, sidewalk, building, wall,
fence, pole, traffic light, traffic sign, vegetation, terrain, sky,
person, rider, car, truck, bus, train, motorcycle and bicycle, in
that order. Tables~\ref{tab:class-fixed} and~\ref{tab:class-other}
cover the recorded group panels of Table~\ref{tab:decisions-by-rule}.
The aggregate record gives all 19 signed changes per witness.
Percentages use the unrounded scores.

\begin{table}[!htbp]
\centering\scriptsize
\setlength{\tabcolsep}{2.9pt}\renewcommand{\arraystretch}{1.02}
\caption{Unrestricted and group-only reversals. Columns and panel codes follow Table~\ref{tab:class-fixed}. The weights can differ between rows and restrictions. M~9/4 remains open at fixed shares.}
\label{tab:class-other}
\begin{adjustbox}{max width=\linewidth,max totalheight=0.73\textheight}
\begin{tabular}{@{}llrrlrrrrrr@{}}\toprule
&&&&& \multicolumn{2}{c}{Top four} & \multicolumn{2}{c}{Top eight} & \multicolumn{2}{c}{Largest five}\\
\cmidrule(lr){6-7}\cmidrule(lr){8-9}\cmidrule(l){10-11}
Set & Pair & $D$ & $H$ & Four IDs & $u$ & $d$ & $u$ & $d$ & $u$ & $d$\\\midrule
\multicolumn{11}{@{}l}{\textit{Unrestricted}}\\
C & 4/3 & $0.675$ & $-0.267$ & 3,12,9,17 & $2.0$ & $54.7$ & $3.7$ & $86.2$ & $88.2$ & $4.6$\\
C & 5/4 & $0.985$ & $-0.018$ & 3,16,9,14 & $2.1$ & $49.0$ & $3.7$ & $85.3$ & $88.2$ & $5.2$\\
C & 5/6 & $0.267$ & $-0.662$ & 3,12,14,16 & $1.4$ & $50.7$ & $3.7$ & $85.9$ & $88.2$ & $5.3$\\
C & 5/7 & $0.729$ & $-0.313$ & 3,17,4,12 & $2.0$ & $49.2$ & $3.7$ & $82.6$ & $88.2$ & $7.1$\\
C & 5/8 & $0.312$ & $-0.875$ & 3,4,16,9 & $2.7$ & $49.5$ & $3.7$ & $80.1$ & $88.2$ & $7.1$\\
C & 6/4 & $0.718$ & $-0.187$ & 3,12,9,16 & $2.1$ & $57.9$ & $3.7$ & $86.9$ & $88.2$ & $4.7$\\
C & 6/7 & $0.462$ & $-0.697$ & 3,14,9,4 & $2.9$ & $52.9$ & $3.7$ & $83.4$ & $88.2$ & $6.5$\\
C & 6/8 & $0.045$ & $-1.251$ & 3,14,9,16 & $2.1$ & $53.9$ & $3.7$ & $82.6$ & $88.2$ & $5.6$\\
C & 7/3 & $0.931$ & $-0.384$ & 3,14,17,9 & $2.1$ & $53.1$ & $3.8$ & $84.3$ & $88.1$ & $6.0$\\
C & 7/4 & $0.256$ & $-1.005$ & 3,17,4,9 & $2.7$ & $52.9$ & $3.8$ & $84.4$ & $88.1$ & $5.5$\\
C & 8/4 & $0.673$ & $-0.631$ & 3,16,14,4 & $2.1$ & $53.8$ & $3.8$ & $86.2$ & $88.1$ & $3.9$\\
C & 8/7 & $0.416$ & $-0.579$ & 3,16,9,17 & $1.9$ & $54.5$ & $9.0$ & $84.3$ & $88.1$ & $5.4$\\
C & 9/4 & $1.390$ & $-0.107$ & 3,9,16,4 & $2.8$ & $57.6$ & $3.8$ & $87.6$ & $88.1$ & $3.7$\\
C & 9/5 & $0.405$ & $-0.960$ & 16,3,9,4 & $2.8$ & $60.2$ & $3.8$ & $84.5$ & $88.1$ & $5.3$\\
C & 9/6 & $0.672$ & $-0.634$ & 9,3,4,16 & $2.8$ & $59.4$ & $3.8$ & $85.9$ & $88.1$ & $5.6$\\
C & 9/7 & $1.134$ & $-0.128$ & 9,3,16,17 & $1.9$ & $59.3$ & $3.8$ & $83.8$ & $88.1$ & $5.3$\\
C & 9/8 & $0.718$ & $-0.377$ & 9,3,4,16 & $2.8$ & $57.2$ & $3.8$ & $83.5$ & $88.1$ & $4.7$\\
C & 9/10 & $0.137$ & $-0.942$ & 3,9,17,16 & $1.9$ & $58.0$ & $4.3$ & $84.6$ & $88.1$ & $6.1$\\
C & 10/4 & $1.253$ & $-0.339$ & 3,16,9,17 & $2.0$ & $55.8$ & $4.2$ & $86.3$ & $88.1$ & $4.8$\\
C & 10/5 & $0.268$ & $-1.210$ & 3,16,17,9 & $2.0$ & $56.1$ & $4.2$ & $84.7$ & $88.1$ & $6.1$\\
C & 10/6 & $0.535$ & $-0.908$ & 16,3,9,17 & $2.0$ & $55.7$ & $4.2$ & $86.4$ & $88.1$ & $5.8$\\
C & 10/7 & $0.997$ & $-0.373$ & 9,3,16,17 & $2.0$ & $60.4$ & $4.2$ & $85.4$ & $88.1$ & $5.4$\\
C & 10/8 & $0.580$ & $-0.574$ & 9,3,17,4 & $2.8$ & $58.4$ & $4.2$ & $83.9$ & $88.1$ & $7.9$\\
\addlinespace[2pt]
M & 5/4 & $1.053$ & $-0.142$ & 17,14,12,15 & $0.5$ & $67.3$ & $7.0$ & $86.8$ & $87.0$ & $8.1$\\
M & 6/5 & $1.022$ & $-0.098$ & 17,15,12,16 & $0.8$ & $52.3$ & $4.2$ & $85.9$ & $86.1$ & $-0.1$\\
M & 8/3 & $0.746$ & $-0.770$ & 14,12,17,15 & $0.8$ & $63.7$ & $3.9$ & $95.4$ & $86.8$ & $1.4$\\
M & 9/4 & $2.248$ & $-0.229$ & 15,17,11,14 & $0.9$ & $59.8$ & $4.9$ & $82.7$ & $86.2$ & $5.7$\\
M & 9/5 & $1.195$ & $-1.396$ & 17,15,11,12 & $0.6$ & $56.4$ & $4.9$ & $82.5$ & $86.2$ & $8.3$\\
M & 9/6 & $0.173$ & $-2.243$ & 15,17,11,14 & $0.9$ & $59.0$ & $7.6$ & $88.7$ & $86.2$ & $4.5$\\
\addlinespace[2pt]
F & 2/1 & $0.131$ & $-2.016$ & 16,3,12,4 & $1.4$ & $52.5$ & $20.8$ & $74.5$ & $89.2$ & $17.2$\\
F & 4/5 & $0.352$ & $-1.286$ & 3,15,18,1 & $4.8$ & $48.8$ & $17.6$ & $73.4$ & $89.1$ & $14.4$\\
F & 4/7 & $3.081$ & $-0.068$ & 17,16,3,15 & $1.2$ & $60.5$ & $6.4$ & $81.3$ & $89.1$ & $7.6$\\
F & 4/8 & $0.279$ & $-2.145$ & 17,15,3,18 & $0.7$ & $48.3$ & $35.3$ & $74.1$ & $89.1$ & $16.5$\\
F & 5/7 & $2.729$ & $-0.076$ & 17,3,16,15 & $1.2$ & $55.2$ & $17.6$ & $74.9$ & $89.2$ & $13.9$\\
F & 6/4 & $0.786$ & $-1.623$ & 17,12,3,16 & $0.8$ & $63.8$ & $23.8$ & $83.7$ & $88.9$ & $9.7$\\
F & 6/5 & $1.138$ & $-1.086$ & 17,12,3,2 & $12.1$ & $64.4$ & $17.5$ & $80.3$ & $88.9$ & $10.5$\\
F & 6/8 & $1.065$ & $-1.502$ & 12,17,3,15 & $0.7$ & $59.1$ & $32.3$ & $82.5$ & $88.9$ & $13.0$\\
F & 7/3 & $2.698$ & $-0.754$ & 16,3,15,14 & $2.5$ & $61.2$ & $17.8$ & $81.4$ & $88.6$ & $13.1$\\
F & 8/5 & $0.073$ & $-1.796$ & 15,17,3,12 & $0.8$ & $57.1$ & $4.6$ & $79.8$ & $88.6$ & $11.6$\\
F & 10/9 & $0.067$ & $-1.277$ & 17,12,18,3 & $0.5$ & $55.1$ & $2.3$ & $80.2$ & $88.6$ & $6.5$\\
\midrule
\multicolumn{11}{@{}l}{\textit{Group only}}\\
C & 6/8 & $0.045$ & $-0.147$ & 14,3,16,12 & $1.5$ & $100.0$ & $8.6$ & $115.5$ & $88.2$ & $5.7$\\
\addlinespace[2pt]
M & 9/5 & $1.195$ & $-0.609$ & 11,15,17,13 & $3.4$ & $65.1$ & $17.5$ & $89.0$ & $86.2$ & $6.6$\\
M & 9/6 & $0.173$ & $-1.447$ & 11,17,7,15 & $1.0$ & $69.5$ & $25.5$ & $100.2$ & $86.2$ & $1.8$\\
\addlinespace[2pt]
F & 4/8 & $0.279$ & $-0.400$ & 14,2,10,6 & $30.8$ & $81.7$ & $36.0$ & $101.0$ & $89.1$ & $41.6$\\
F & 8/5 & $0.073$ & $-0.279$ & 3,14,2,10 & $30.8$ & $109.9$ & $75.1$ & $137.4$ & $88.6$ & $50.4$\\
F & 10/9 & $0.067$ & $-0.001$ & 7,14,15,2 & $12.7$ & $192.3$ & $36.1$ & $234.5$ & $88.6$ & $21.2$\\
\bottomrule\end{tabular}
\end{adjustbox}
\end{table}
\FloatBarrier

\FloatBarrier
\section{Sensitivity under observable strata}\label{sec:strat-study}

\paragraph{Design.}
This retrospective pilot used the same 135 pairs and 586 eligible
requests as Section~\ref{sec:matched-groups}. The stopping rules
were set privately after inspecting the unrestricted results and
before computing the new partitions. We kept all five margins.
Each panel contributed the same 45 pairs to every comparison.
Repeated margins and pairs share observations.

For each of 19 classes, divide the unit's true pixel count by the
panel total for that class. Apply Ward clustering with Euclidean
distance to these vectors, cutting the same tree at 2, 4, 8 and
16 clusters (C). Separately, group units by the presence pattern
of the one to four classes with fewest labelled pixels, breaking
ties by class ID (R). Keep every occupied cell. Both designs use
only ground truth. For MUSES, a unit is a recording and the vectors
also reflect length. C8 membership explained 67.2\% of the
variation in recording length using the ratio of between-group
to total sums of squares.

\paragraph{First-order comparison.}
At a twofold cap we divided the drop in the exact linear minimum
under each restriction by its unrestricted counterpart. Both
drops are relative to the original lead. This ratio describes
the linear approximation. Actual losses below use pooled scores.
We permuted memberships preserving sizes 199 times for each primary
partition (C8 and R3) and 49 times otherwise. Each permutation
was shared across pairs. For comparison we also sorted units
by their influence for each pair, breaking ties by unit index
and forming consecutive blocks in decreasing order of size.
Sorting uses model outcomes and has no optimality guarantee.
Table~\ref{tab:strat-drop} compares the fraction of the drop
remaining under these three ways of forming groups.

\begin{table}[!htbp]
\caption{Fraction of first-order drop remaining at fixed shares.
Each triple gives the median over pairs (Obs.), median of matched
random medians (Rand.) and median after sorting by influence
(Sort.). Primary designs are bold. The recorded groups here have
49 controls, separate from the earlier 199 in Section~\ref{sec:matched-groups}.}
\label{tab:strat-drop}
\centering\small
\setlength{\tabcolsep}{3.5pt}
\begin{adjustbox}{max width=\linewidth}
\begin{tabular}{@{}l*{9}{r}@{}}
\toprule
&\multicolumn{3}{c}{Cityscapes}&\multicolumn{3}{c}{MUSES}&\multicolumn{3}{c}{Foggy Driving}\\
\cmidrule(lr){2-4}\cmidrule(lr){5-7}\cmidrule(l){8-10}
Design & Obs. & Rand. & Sort. & Obs. & Rand. & Sort. & Obs. & Rand. & Sort.\\\midrule
C2 & 0.977 & 0.999 & 0.965 & 0.952 & 0.996 & 0.830 & 0.940 & 0.996 & 0.937\\
C4 & 0.954 & 0.996 & 0.923 & 0.917 & 0.984 & 0.730 & 0.859 & 0.979 & 0.859\\
\textbf{C8} & 0.928 & 0.991 & 0.811 & 0.843 & 0.955 & 0.604 & 0.771 & 0.949 & 0.722\\
C16 & 0.898 & 0.984 & 0.614 & 0.648 & 0.885 & 0.574 & 0.639 & 0.876 & 0.592\\
R1 & 0.998 & 1.000 & 0.867 & 0.970 & 0.997 & 0.799 & 0.987 & 0.997 & 0.892\\
R2 & 0.987 & 0.998 & 0.778 & 0.960 & 0.987 & 0.563 & 0.946 & 0.980 & 0.758\\
\textbf{R3} & 0.981 & 0.994 & 0.573 & 0.936 & 0.961 & 0.436 & 0.889 & 0.958 & 0.705\\
R4 & 0.963 & 0.987 & 0.408 & 0.876 & 0.913 & 0.360 & 0.881 & 0.953 & 0.650\\
Recorded & 0.997 & 0.999 & 0.733 & 0.878 & 0.962 & 0.369 & 0.977 & 0.997 & 0.853\\
\bottomrule
\end{tabular}
\end{adjustbox}
\end{table}

\paragraph{Decision criteria.}
Start from 146 feasible unrestricted losses, including 40
sign reversals. A candidate requires the fixed-share linear minimum
to exceed the requested margin by more than 0.3 points. Only 103
requests could meet this condition even with no drop. Starting at
equal weights, we tried up to 12 share-preserving search steps per
pair and design. A pooled lead at or below the margin refutes the
request. We verified these scores in exact arithmetic. Surviving
this search leaves a request unresolved.

A primary design had to produce at least 30 candidates including
10 reversals, beat all 199 control medians by rank and their
median by at least 0.15 in two panels, produce at least five
candidates on each of two panels, and retain at least 80\% of
a nonempty candidate set after search. Comparisons used unrounded
values. No criterion could be pooled across designs.

\begin{table}[!htbp]
\caption{Primary partitions. Max is the largest cell, One the
number of singleton cells and Small the percentage of units in cells
of fewer than five. Gain is Rand.\ minus Obs.\ in
Table~\ref{tab:strat-drop}. Rank counts control medians at or
below Obs. Cand.\ counts candidates with the 0.3-point guard.}
\label{tab:strat-primary}
\centering\small
\begin{adjustbox}{max width=\linewidth}
\begin{tabular}{@{}llrrrrrrr@{}}
\toprule
Rule & Panel & Cells & Max & One & Small & Gain & Rank & Cand.\\\midrule
\textbf{C8} & Cityscapes & 8 & 465 & 0 & 1.6 & 0.063 & 0 & 0\\
\textbf{C8} & MUSES & 8 & 69 & 1 & 11.2 & 0.111 & 0 & 0\\
\textbf{C8} & Foggy Driving & 8 & 85 & 5 & 5.0 & 0.177 & 0 & 5\\
\textbf{R3} & Cityscapes & 7 & 211 & 1 & 0.2 & 0.014 & 2 & 0\\
\textbf{R3} & MUSES & 8 & 37 & 1 & 0.9 & 0.025 & 12 & 0\\
\textbf{R3} & Foggy Driving & 7 & 82 & 3 & 9.9 & 0.068 & 3 & 0\\
\bottomrule
\end{tabular}
\end{adjustbox}
\end{table}

\begin{table}[!htbp]
\caption{Sensitivity to the guard in points. Signs and Pairs
refer to the 0.3-point candidates, all of which survived search.
Lost counts demonstrated losses among the original 146.
Open counts the remainder, with sign reversals as a subset.
Extra counts newly predicted losses under group-only weights
relative to the recorded group-only linear rule across all 586
eligible requests. These predictions are unverified.}
\label{tab:strat-counts}
\centering\small
\begin{adjustbox}{max width=\linewidth}
\begin{tabular}{@{}l*{9}{r}@{}}
\toprule
&\multicolumn{3}{c}{Candidates}&\multicolumn{2}{c}{At 0.3}&
\multicolumn{1}{c}{Lost}&\multicolumn{2}{c}{Open}&Group\\
Design & 0 & 0.1 & 0.3 & Signs & Pairs & All & All & Signs & Extra\\\midrule
C2 & 2 & 1 & 0 & 0 & 0 & 143 & 3 & 2 & 6\\
C4 & 6 & 4 & 3 & 2 & 2 & 141 & 5 & 3 & 11\\
\textbf{C8} & 11 & 7 & 5 & 2 & 2 & 131 & 15 & 7 & 16\\
C16 & 26 & 21 & 15 & 5 & 9 & 120 & 26 & 7 & 38\\
R1 & 0 & 0 & 0 & 0 & 0 & 145 & 1 & 1 & 2\\
R2 & 2 & 0 & 0 & 0 & 0 & 143 & 3 & 2 & 7\\
\textbf{R3} & 2 & 0 & 0 & 0 & 0 & 143 & 3 & 2 & 10\\
R4 & 4 & 1 & 0 & 0 & 0 & 140 & 6 & 4 & 23\\
Recorded & 1 & 0 & 0 & 0 & 0 & 144 & 2 & 1 & 0\\
\bottomrule
\end{tabular}
\end{adjustbox}
\end{table}

\paragraph{Interpretation.}
C8 fell below every random median on all panels, but cleared the
0.15 difference only on Foggy Driving (Table~\ref{tab:strat-primary}).
One cluster held 465 of 500 Cityscapes frames and another held
85 of 101 Foggy Driving
images. All 5 candidates came from 2 Foggy Driving pairs and
included 2 sign reversals. R3 produced none. Neither design
qualified. Table~\ref{tab:strat-counts} shows how the candidate
counts change with the guard. The search alone leaves at most
15 and 3 possible new protections, including at most 7 and 2
signs respectively.
Even the exploratory C16 cut leaves only 26 possible protections.
The remaining requests are open under these searches. We did
not construct a new certificate for any of these partitions.

Some partitions contain single observations. We report summary
results and withhold the detailed partition records.
The random comparisons describe these panels without a
population significance claim.
\FloatBarrier

\FloatBarrier
\section{Decision gains and sizes of losses}\label{sec:stakes-extra}

\paragraph{Overlap of the matched proofs.}
On VOC and BDD100K we matched the twofold calculations in
Section~\ref{sec:matched} and Section~S9.5 by panel and ordered pair.
All \MatchedN{} original leads $D$, Search scores $H$ and paired lower
bounds agreed exactly. Let R denote the polygon range bound at the
Search vertex, I the separate expansions and P the paired expansion.
Every R or I guarantee was also proved by P. The four proof columns
below partition these \Pwin{} guarantees by which controls also
proved them. \emph{P only} means neither control succeeded.
Refutations use $H\le\tau<D$.

\begin{center}\small
\setlength{\tabcolsep}{4pt}
\begin{tabular}{@{}rrrrrrrr@{}}
\toprule
$\tau$ & Eligible & Refuted & R, I, P & R, P & I, P & P only & Open\\\midrule
\StakesOverlapRows
\bottomrule
\end{tabular}
\end{center}

The \StakesBothGain{} claims proved by P alone span
\StakesBothPairs{} pairs. Of the \StakesSeparateSigns{} signs that
P proved beyond I, R missed just one, VOC 7/2.
For the VOC winner, R also leaves the one-point claim against
model 5 open (lower bound \StakesOtherRival{} rounded down).
I clears it. Both leave 10/8 open, where P gives
$[\StakesWinnerP,\StakesWinnerH]$ points after outward rounding.
The same rival determines both endpoints over the field.
These guarantees were already in the full audit.
The comparison isolates what each bound proves at the common vertex.
Median widths to $H$ over all pairs were \StakesWidthR{},
\StakesWidthI{} and \StakesWidthP{} points for R, I and P.
I gave a higher lower bound than P on \PairLoss{} pairs.
A paired fit anchored at equal weights proved \Owin{} claims.

\paragraph{Cost of resolving the remaining requests.}
We reconstructed the following sequences from the R and P timings
in Section~S9.5. Each row pays once for preparing all pairs, finding
$H$ and verifying its score. Each subsequent stage pays once per
pair with any undecided margin. We include the range calculation
and replay for R, and fitting, checking, saving and replay for P.
Search refutes the same \MatchedLoss{} requests in every row.

\begin{center}\small
\begin{tabular}{@{}lrrrrr@{}}
\toprule
Sequence & R pairs & P pairs & Proved & Open & Seconds\\\midrule
\StakesStageRows
\bottomrule
\end{tabular}
\end{center}

R on \StakesSearchPairs{} pairs adds \StakesRangeTime{} seconds.
P on the remaining \StakesRangePending{} adds \StakesPairedTime{}.
We measured both methods on every pair. These sums omit scheduling,
imports, final export and any overhead of switching methods.
They describe the observed work on these pairs, with no timing
trial of an adaptive implementation. The I timings in
Section~\ref{sec:matched} cover fewer operations and enter no sum.

\paragraph{Original percentile filters.}
The following triples count protected, refuted and open claims
$F(w)>\tau$ on Cityscapes, MUSES and Foggy Driving at two, before
retuning the fixed-share bound.
Every row requires $D>\tau$. The upper block requires the
original paired interval to lie above zero, the lower block
above the required margin. The two filters coincide at zero.
Rows reuse pairs. Retuning (Section~S15) changes just one
entry. At $\tau=1$ the fixed-share triple for a positive interval
becomes 82/14/2. The lower percentile for MUSES 10/9 is 0.938,
so the stricter filter excludes it.

\begin{center}\small
\setlength{\tabcolsep}{4pt}
\begin{tabular}{@{}lrrrrr@{}}
\toprule
Lower limit & $\tau$ & Pairs & Unrestricted & Group only & Fixed shares\\\midrule
\CtxMarginRows
\bottomrule
\end{tabular}
\end{center}

\paragraph{One-point losses with a protected ordering.}
Of the \CtxStrictMargin{} leads whose intervals clear one point,
the table lists every case where the original fixed-share bound
did not clear one. The original lower percentile is rounded to nearest.
$G$ is a group-only lower bound. $L,U$ enclose the fixed-share
minimum. All bounds are rounded outwards in points. The five
rows marked lost each have $L>0$ and a feasible lead below one.
Both the original and retuned lower bounds for Foggy Driving 3/2
fall short of one.

\begin{center}\small
\setlength{\tabcolsep}{4pt}
\begin{tabular}{@{}llrrrrl@{}}
\toprule
Panel & Pair & Percentile & $G$ & $L$ & $U$ & Margin\\\midrule
\StakesMarginDetails
\bottomrule
\multicolumn{7}{@{}l@{}}{\footnotesize Foggy Driving 3/2 uses the retuned $L$ (0.99836). Original $L$ was 0.99545 (Section~S15).}\\
\end{tabular}
\end{center}

The bounds and counterexamples for an individual pair do not
depend on its percentile. For the smaller caps the sign counts
include inherited unrestricted guarantees as in Section~\ref{sec:quota}.
A sign alone supplies no numerical margin.

\paragraph{Sensitivity to the number of bootstrap draws.}
We reused each panel's 2,000 shared score vectors, preserving
the original orientation and excluding a draw for a pair only
when a score was undefined. The original interpolated endpoints
agreed to $10^{-10}$ points on all 225 pairs. For a pair with
$n$ valid draws we replaced the lower percentile in the filter
by the 37th or 65th smallest lead, counting from one. When
independent resamples have a continuous distribution, the
probability that these endpoints bracket its 2.5th percentile is
\[
 \Pr\{37\le X<65\},\qquad X\sim\operatorname{Binomial}(n,0.025).
\]
For $1{,}996\le n\le2{,}000$ this probability lies between
0.95538 and 0.95543. At an atom the two tail probabilities
cannot increase, using the probabilities strictly below and at
or below the quantile, respectively. The reference distribution
here is the resampling distribution conditional on valid scores.

Each triple below gives protected, refuted and open counts after
retuning, at a cap of two. Include pairs whose selected lower
endpoint exceeds the cutoff and whose original lead exceeds $\tau$.

\begin{center}\small
\setlength{\tabcolsep}{5pt}
\begin{tabular}{@{}lrrccc@{}}
\toprule
Weights & Cutoff & $\tau$ & Rank 37 & Original & Rank 65\\\midrule
Individual, primary & 0 & 0 & 120/25/1 & 120/25/1 & 120/26/1\\
Fixed shares & 0 & 0 & 94/11/1 & 94/11/1 & 94/13/1\\
Fixed shares & 0 & 1 & 82/14/2 & 82/14/2 & 82/16/2\\
Fixed shares & 1 & 1 & 76/3/1 & 78/5/1 & 80/6/1\\
\bottomrule
\end{tabular}
\end{center}

The first row uses the four original panels excluding
VOC model 9. The other rows use the three grouped panels.
At rank 65, BDD100K 8/4 enters the first row and Foggy Driving
4/7 and 5/7 enter the second. The count of deficits exceeding
half a point in the second row stays at one under all three
filters. For the opening Foggy Driving pair 3/1 the corresponding
lower endpoints are 0.981, 1.131 and 1.236 points. Its inclusion
in the last row changes, while its feasible lead of 0.602 points
does not. These are pointwise checks of simulation noise. The
triples are dependent and the columns give no joint confidence
interval for the counts or guarantee for a future image.

\FloatBarrier

\subsection{Incremental guarantees against the earlier bounds}
\label{sec:expanded-matched}

How many of the guarantees attributed to pairing could an organiser
already obtain by combining the earlier calculations? We revisited
all 45 pairs on each of VOC, BDD100K and COCO. We knew the original
decisions, including those on COCO. This comparison measures the
incremental value of each proof on the same requests.

\paragraph{Common decisions.}
For each nominal leader, we used the same twofold Search vertex
and checked its score $H$ once. For each of the five margins,
we required $D>\tau$, recorded a loss when $H\le\tau$ and credited
a guarantee only for a lower endpoint strictly above $\tau$.
A pair could therefore supply several requests. We used no
alternative upper endpoints to improve any one method's decisions.
The original leads, common upper endpoints and paired lower bounds
agreed with their earlier records on all three panels.

\paragraph{Controls.}
We recomputed R, I and P as above, extending the comparison to
COCO with the two matrix checks in Section~S8. We also recomputed
the earlier combination M of affine and classwise bounds on all
three panels. We took the larger of a mixture
of affine bounds after 96 updates (Section~\ref{par:affine26})
and the eight-band bound detailed below. We checked each
independently. Neither needs a fit at the Search vertex.

We also retained the earlier lower endpoints S from Sections~S6
and S8. In particular, the earlier BDD100K work included further
quadratic checks on difficult cases. We used the recorded
precision for S. Its nearest distance to a decision boundary
exceeded 0.003 points. Let $C$ denote the union of guarantees
from M, S, R and I. This is a retrospective comparison with all
four sources of evidence. It need not be possible to obtain the
union at the cost of any one procedure. The counts below compare
each method with the combined controls. The last column counts
claims proved by P and left open by $C$.

\begin{center}
\small\setlength{\tabcolsep}{4pt}
\begin{tabular}{@{}lrrrrrrrrr@{}}
\toprule
Panel & Eligible & Lost & M & S & R & I & $C$ & P & P only\\\midrule
VOC & 215 & 56 & 152 & 152 & 148 & 142 & 152 & 157 & 5\\
BDD100K & 212 & 51 & 128 & 144 & 124 & 146 & 154 & 159 & 5\\
Both & 427 & 107 & 280 & 296 & 272 & 288 & 306 & 316 & 10\\
COCO & 190 & 141 & 30 & 30 & 20 & 33 & 33 & 47 & 14\\
\bottomrule
\end{tabular}
\end{center}

Every guarantee in $C$ was also proved by P. On VOC and BDD100K
the union of R and I proved 295 claims. Adding M raised that
number to 298. Adding S as well raised it to 306. Of the 21 gains
over R and I, 11 were therefore already available using the wider
comparison. Excluding VOC model 9 removes 45 claims common to all
methods. P then gives 271 guarantees against 261 for $C$.

\paragraph{Decisions by required margin.}
Each entry below is the number of additional guarantees from P
over $C$. A zero margin asks only for a strictly positive lead.
The last column counts distinct pairs across the row.
\begin{center}\small
\begin{tabular}{@{}lrrrrrr@{}}
\toprule
Panel & 0 & 0.25 & 0.5 & 1 & 2 & Pairs\\\midrule
VOC & 1 & 0 & 2 & 1 & 1 & 5\\
BDD100K & 0 & 0 & 0 & 2 & 3 & 5\\
COCO & 5 & 3 & 4 & 2 & 0 & 7\\
\bottomrule
\end{tabular}
\end{center}

For a winner we require a proof against every rival. The earlier
affine and classwise procedure already gives a lower bound above
1.0032 points against all nine VOC rivals. On BDD100K a witness
reverses the nominal winner. On COCO the best control bound for
10/4 is $-0.57511$ points, rounded down. Pairing raises this
to 0.21883 and proves a larger lead against each of the eight
others. The feasible value for 10/4 is at most 0.27759.
The sign follows, while a quarter-point requirement stays open.
Linear also predicts the correct winner.

\paragraph{Time per pair.}
These are medians in seconds for constructing the bound and
replaying its checks, excluding the shared search, loading and
archive output. We rotated the order of the four methods by pair.
Each used one CPU thread. Both quadratic fits passed their checks
on all 135 pairs without a retry. The archived S endpoints have no timing
in this comparison.
\begin{center}\small
\begin{tabular}{@{}lrrrr@{}}
\toprule
Panel & M & R & I & P\\\midrule
VOC & 2.23 & 0.20 & 1.25 & 1.23\\
BDD100K & 20.99 & 2.01 & 4.57 & 4.47\\
COCO & 52.36 & 3.86 & 23.18 & 22.41\\
\bottomrule
\end{tabular}
\end{center}
The band replay and the quadratic replay use different arithmetic.
The earlier timing summaries in Sections~S6, S8 and S9 use different
operations. These measurements describe this implementation and
do not establish a general speed ordering.

\paragraph{The eight denominator bands.}
Here $P,Q,V,B,C$ are the one-class vectors of the affine
relaxation in Section~\ref{par:affine26}, with $B,C$ the two
normalised union vectors. The plain letters P and C elsewhere
denote methods. Put $q=Q^\top w$, $y=V^\top w/(C^\top w)$ and
$r=(P^\top w-yq)/(B^\top w)$. Enclose $y$ by ratio iteration
on $[1,2]^n$ and round outwards to multiples of $10^{-15}$,
giving $Y=[\alpha,\beta]$. At both endpoints of $Y$ bound
the ratio defining $r$ in the same way. Take the outermost
endpoints to form $R=[u,v]$.

For $j=0,\ldots,7$ restrict $B^\top w$ to
$[\ell,a]=[1+j/8,1+(j+1)/8]$. Then $z=w-\ones$ satisfies
$0\le z_i\le1$, $B^\top z\le a-1$ and
$B^\top(\ones-z)\le2-\ell$. For a vector $h$ define
\[
 \Phi(h,b)=\min_{\lambda\ge0}
 \left\{\lambda b+\sum_i(h_i-\lambda B_i)_+\right\}.
\]
If $B^\top z\le b$, subtracting $\lambda B^\top z$ from
$h^\top z$ and bounding each residual separately gives
$h^\top z\le \Phi(h,b)$. Evaluate at zero and the positive
breakpoints $h_i/B_i$ for $B_i>0$. Positive terms with
$B_i=0$ remain in the sum. Since $h^\top\ones=0$ for
$h=P,Q,V$, both budgets give the interval
\[
 I_h=\left[-\min\{\Phi(-h,a-1),\Phi(h,2-\ell)\},
            \min\{\Phi(h,a-1),\Phi(-h,2-\ell)\}\right]
\]
for $h^\top w$. With interval operations set
\[
 J=([\ell,a]-I_Q)\cap[1,2],\quad
 Y_j=(I_V/J)\cap Y,\quad
 R_j=((I_P-Y_j I_Q)/[\ell,a])\cap R.
\]
Products and quotients take the extreme endpoint combinations.
In particular, divide a negative lower numerator by the smaller
positive denominator. Let $b_k$ be the smallest lower endpoint
of $R_j$ across the eight bands for class $k$, rounded down to
a multiple of $10^{-15}$. Thus $r_k\ge b_k$ on the whole box.

\paragraph{Combining classes.}
For each class let $m=(\alpha+\beta)/2$,
$e=(\beta-\alpha)\|Q\|_1/8$ and $a_k$ be the vector
$(P-mQ-b_k B)/2$ rounded componentwise down on the same grid.
Since $|q|\le\|Q\|_1/2$ and
$(r-b_k)B^\top w\le 2(r-b_k)$, we have
$r\ge b_k-e+a_k^\top w$. Rounding preserves this inequality
because weights are positive. Put $A=\sum_k a_k$ and
$E_k=\max(|u|,|v|)+\max(|\alpha|,|\beta|)\|Q\|_1$
using class $k$ throughout. The classwise calculation returns
$D+100\,T/K$ for $K$ classes, where
\begin{align*}
 T=\max\Big\{&\sum_k u_k,\ \sum_k b_k,\
 \sum_k (b_k-e_k)+\sum_i\min(A_i,2A_i),\\
 &-\big(\|\textstyle\sum_k P_k\|_1+\textstyle\sum_k E_k\big)/3\Big\}.
\end{align*}
For the last term, $P-yQ-rB$ has dot product zero with $w$
and coordinate sum $-r$. Take its dot product with
$w-1.5\ones$, sum across classes, then use
$\|w-1.5\ones\|_\infty\le1/2$. The first term is redundant
but retained for replay. Apart from the stated rounding, the
band check uses rational arithmetic. M takes the larger of
this score and the 96-update affine bound. We export lower
endpoints rounded down to $10^{-12}$ points.

\paragraph{Additional checks on the two original panels.}
With the same Search vertex, the range bound proved
\StakesRangeWins{} claims and separate expansions proved
\Iwin{}. Pairing gained \StakesRangeGain{} over the former
on \StakesRangePairs{} pairs, including \StakesRangeSigns{}
signs, and \StakesSeparateGain{} over the latter on
\StakesSeparatePairs{} pairs. The gains overlap. For VOC 7/2
the controls gave no positive lower bound and pairing proved
at least 0.16532 points.

\FloatBarrier
\section{Retuning with fixed shares}\label{sec:restricted-extra}
\newcommand{\RestrictionRows}{%
Cityscapes & 8/3 & 0 & $-0.01435$ & $0.00964$ & $-0.01435$ & $-0.01424$ & $-0.01423$\\
MUSES & 2/7 & 1/2 & $0.43007$ & $0.67534$ & $0.42959$ & $0.44251$ & $0.44252$\\
MUSES & 9/4 & 0 & $-0.26218$ & $0.23654$ & $-0.26065$ & $-0.11954$ & $-0.11953$\\
MUSES & 10/6 & 1 & $0.66683$ & $1.02512$ & $0.66686$ & $0.74335$ & $0.74336$\\
MUSES & 10/9 & 1 & $0.98698$ & $1.10447$ & $0.98687$ & $1.01459$ & $1.01460$\\
Foggy Driving & 3/2 & 1 & $0.99545$ & $1.04579$ & $0.99563$ & $0.99836$ & $0.99837$\\
}
\newcommand{\RestrictionChecks}{%
Cityscapes & 8/3 & 0 & $-0.01435$ & $-0.01434$ & $0.293$ & $0.209$ & $0.09371$ & $0.00893$\\
MUSES & 2/7 & 1/2 & $0.42959$ & $0.42960$ & $0.253$ & $0.303$ & $1.04462$ & $0.64374$\\
MUSES & 9/4 & 0 & $-0.26065$ & $-0.26064$ & $0.264$ & $0.200$ & $0.64324$ & $-0.22905$\\
MUSES & 10/6 & 1 & $0.66686$ & $0.66687$ & $0.382$ & $0.257$ & $1.26690$ & $0.72709$\\
MUSES & 10/9 & 1 & $0.98687$ & $0.98688$ & $0.248$ & $0.201$ & $1.28564$ & $1.00357$\\
Foggy Driving & 3/2 & 1 & $0.99563$ & $0.99564$ & $0.123$ & $0.130$ & $1.44829$ & $1.02415$\\
}

\paragraph{Which optimum the corollary identifies.}
In the article, $z=w-v$ denotes displacement from the anchor.
At a fixed scale, subtracting the tangent plane $L_y$ from
$H_s$ gives $(z-y)^\top M(z-y)$ for any translation $y$.
Thus the plane equals $P_y(z)+\sum_i e_i(z_i-l_i)(z_i-u_i)$.
On the box the coordinate chords agree with $P_y$ at every
vertex. The same argument would fail on a slice through that box.

For example, let $x\in[0,1]^3$ with groups $\{1\}$ and $\{2,3\}$,
so that $2x_1=x_2+x_3$. Take $E=I$, $W=0$ and $q=2(x_2-x_3)$.
At $y=(1/2,0,1)$ the shifted convex function has value $-9/4$
and gradient $(0,1,-1)$. Its tangent is smallest at $y$.
Set $x_1$ to the mean of $x_2$ and $x_3$. At the four vertices
with $(x_2,x_3)=(0,0),(0,1),(1,0),(1,1)$, the values of
$P_y=q-\|x-y\|^2$ are $-5/4,-2,0,-5/4$, respectively.
By concavity its minimum is $-2$. No translation can improve on
that value because $P_y\le q$ and $\min q=-2$. The best chord
therefore falls strictly below the best separable minimum.
This algebraic example concerns the relaxation itself.

\paragraph{Six fixed comparisons.}
We selected all six open fixed-share requests from
Table~\ref{tab:decisions-by-rule} before retuning. The original
outcomes were known. We held the groups, cap, anchor, square rows,
diagonal and error allowance fixed. At outer and requested cap
two the only scale is one. Both fits started at all weights $1.5$.
We minimised $H_1$ with and without equal group means using SLSQP
with analytical gradients, a common objective scaling for each
pair, tolerance $10^{-13}$ and at most 512 iterations. In both
fits the returned coordinates were rounded on a grid of step
$1/(25\cdot2^{40})$. For the constrained fit we corrected each
group's integer sum to its size times a common rounded mean.
We checked the cap and masses by integer arithmetic.

The translation from the free fit gives a valid plane on the
restricted set even if its point violates a group equality. We
only use its function value to bound the free optimum. For the
constrained fit we used the exact group oracle of
Section~\ref{sec:quota}, checked it by a separate knot sweep and
reconstructed both endpoints of each coordinate chord from the
counts. The normalised plane minimum and the feasible evaluation
of $H_1$ include the same rounding allowance. Each row uses a
different pair and all scores are in mIoU points.

\begin{center}\small
\setlength{\tabcolsep}{3.4pt}
\begin{tabular}{@{}llrrrrrr@{}}
\toprule
Panel & Pair & $\tau$ & Old $L$ & Old $U$ & Control & New $L$ & Ceiling\\\midrule
\RestrictionRows
\bottomrule
\end{tabular}
\end{center}

Old $L$ includes inherited guarantees. Old $U$ is an attained
score, retained throughout. Control minimises the free fit's
plane with fixed shares. New $L$ uses the constrained fit and
improves both other lower bounds on every row. Bounds are rounded
outwards. The last two columns bracket the best possible chord
minimum. The ceiling cannot refute a claim about the actual score.
Only MUSES 10/9 clears its margin. The ceiling precludes a chord
proof in the other five cases. The gains over old $L$ range
from 0.00011 to 0.14264 points and those over the control from
0.00011 to 0.14110, rounded to nearest.
The largest gain occurs for
MUSES 9/4, whose sign remains open.

The next comparison checks the free and constrained fits on
these same six pairs. The columns $g_f,g_c$ bound the respective
oracle gaps in millionths of a point.

\begin{center}\footnotesize
\setlength{\tabcolsep}{3pt}
\begin{tabular}{@{}llrrrrrrr@{}}
\toprule
Panel & Pair & $\tau$ & Free $L$ & Free ceiling & $g_f$ & $g_c$ & $F(w_c)$ & Free $U$\\\midrule
\RestrictionChecks
\bottomrule
\end{tabular}
\end{center}

The free columns use no group constraints.
The free Cityscapes fit reached its iteration limit. Its gap
remained below $3\times10^{-7}$ points. The other eleven fits
reported convergence. The twelve proposals took 276 seconds
on one CPU core, of which the Cityscapes pair took 270 seconds.
The proofs use exact endpoints in every
case. The score at the constrained iterate $w_c$ never improved
the archived witness. No further search was made.

\paragraph{Separation of the two minima.}
A secondary comparison uses the earlier unrestricted witness
in the final column. Subtracting it from the new fixed-share
lower bound proves minimum increases of at least 0.10951, 0.01626
and 0.01102 points on MUSES 9/4, 10/6 and 10/9, respectively,
using unrounded fractions. These are the chord guarantees before the next check.
The original bounds separated none
of the 135 pairs. We retuned only six. These small separations
give no frequency estimate. The unrestricted one-point request
for 10/9 remains open.
\texttt{six\_check.py} verifies the scalar arithmetic and reproduces
both tables. Recomputing the planes requires authorised unit counts
and the original fitted coefficients.

\paragraph{Direct minimisation at the fitted translation.}
Is the gap between the polynomial and its chords large enough to
settle another request? We revisited the same six cases after
inspecting the preceding results. Write $x_i=w_i-1\in[0,1]$.
With the translation held fixed the verified separable polynomial,
including the original allowance and expressed in points, is
\[
 c+\sum_i\{a_i x_i+b_i x_i(1-x_i)\},\qquad b_i\ge0.
\]
Here $c$ is the value at $w=\ones$, $a_i$ is the increment
between the two endpoints and $b_i$ is the negative of the
quadratic coefficient. Dropping the last term gives the chords.
Holding group shares fixed imposes
$\sum_{i\in g}x_i=n_g t$ for one common $t\in[0,1]$.

A concave function on this polytope has a minimum at a vertex.
If a group had two fractional entries, small opposite changes to
those entries would preserve every constraint in both directions.
If every group had one fractional entry, changing that entry by
$n_g\epsilon$ in each group would allow both signs of a small
change $\epsilon$ in $t$. Neither configuration is a vertex.
At least one group is therefore integral, so an optimum occurs
at a knot in $\bigcup_g\{j/n_g:0\le j\le n_g,\ j\in\mathbb Z\}$.

For each knot and group write $n_gt=j+r$ with $j$ integral and
$0\le r<1$. If $r=0$, add the $j$ smallest increments $a_i$.
Otherwise try each fractional index $i$, paying $r a_i+b_i r(1-r)$
plus the $j$ smallest increments among the remaining indices.
Keep the least group cost, sum at the same knot and minimise
over knots. Sorting each group once suffices. When a fractional
index displaces a member of the cheapest $j$, the next cheapest
replaces it. The computation uses integer numerators and rational
comparisons. Evaluating the original matrix expression at the
selected vertex gave the same value in every case. The comparison
below gives the direct minimum and the best chord's upper bound
in mIoU points.

\begin{center}\small
\setlength{\tabcolsep}{4pt}
\begin{tabular}{@{}llrrrrr@{}}
\toprule
Panel & Pair & $\tau$ & Knots & Ceiling & Polynomial & Gain\\\midrule
Cityscapes & 8/3 & 0 & 497 & $-0.014234$ & $-0.014232$ & 0.000003\\
MUSES & 2/7 & 0.5 & 69 & 0.442520 & 0.448397 & 0.005878\\
MUSES & 9/4 & 0 & 69 & $-0.119538$ & $-0.113409$ & 0.006130\\
MUSES & 10/6 & 1 & 69 & 0.743351 & 0.748103 & 0.004753\\
MUSES & 10/9 & 1 & 69 & 1.014597 & 1.017422 & 0.002826\\
Foggy Driving & 3/2 & 1 & 101 & 0.998368 & 0.998381 & 0.000014\\
\bottomrule
\end{tabular}
\end{center}

Ceiling rounds the upper bound on the best chord upwards.
Polynomial rounds the direct minimum downwards. Gain is relative
to the fitted chord before rounding, to nearest. We reconstructed
the constrained fits because only scalar checks had been retained.
For each fit the unrestricted and constrained plane minima, the
ceiling and the pooled score at the iterate agreed exactly with
the saved fractions. This verifies those quantities without
establishing coordinatewise identity of the fitted translations.

All six direct bounds exceed the corresponding chord ceilings.
None changes a decision. Even for Foggy Driving 3/2 the lower
bound stays below one point and the feasible score exceeds it.
This calculation does not optimise the polynomial minimum over
translations or identify the exact minimum of the pooled score.
The archive includes the knot algorithm and synthetic checks.

\clearpage
\section{Matched decoder training and margin checks}\label{sec:decoder-extra}

Before fitting, we fixed the three seeds, losses, training schedule
and comparison of the range (R), separate (I) and paired (P)
bounds. We had used both datasets and the feature cache before.
We retained all six final heads without validation selection.
These comparisons are separate from the checkpoint grids.

\paragraph{Inputs and decoder.}
We froze the Cityscapes-supervised SegFormer-B0 encoder
\citep{xie2021} from the public checkpoint
\texttt{nvidia/segformer-b0-finetuned-cityscapes-1024-1024}.
We bilinearly resized RGB images to $512\times256$ pixels
(width by height) on Cityscapes and $512\times288$ on MUSES
and used the checkpoint normalisation. We stored its four
feature maps in half precision. The decoder converted them
to single precision and projected the 32, 64, 160 and 256
channels to 32 each by $1\times1$ convolutions. Bilinear
upsampling aligned them at a quarter of the input resolution
along each axis. After concatenation, a bias-free $1\times1$
convolution reduced 128 channels to 64. Group normalisation
with eight groups, GELU and a final $1\times1$ convolution
gave 19 logits per location.

\paragraph{Matching and fitting.}
For each seed in Table~\ref{tab:decoders} we used the same initial
parameters, shuffled batches and horizontal flips of the feature
maps and labels in both runs. We verified the initial state and
training order by their digests. Each epoch used a permutation of
all 2,975 Cityscapes training frames and a fair flip per frame
from the same NumPy stream initialised with the seed and 20261213.
Nearest-neighbour sampling gave $128\times64$ training labels.
We ignored void pixels. Both runs used cross-entropy (CE).
The second added 0.5 times the Lov\'asz-Softmax loss
\citep{berman2018lovasz}, averaged over present classes within
each image and then over the batch. AdamW with weight decay 0.01
and batches of 16 made 1,488 updates over eight epochs, including
each final partial batch. The learning rate followed a cosine
schedule from $10^{-3}$ to $10^{-5}$.

\paragraph{Scoring.}
We interpolated logits bilinearly to the native label resolution
before taking the largest logit at each pixel. We used
\texttt{align\_corners=False} for both logits and features. We evaluated
the 500 Cityscapes validation frames individually and pooled
the 1,500 MUSES frames into 107 recordings before weighting.
A weight applies to both models and all classes in its unit.
We oriented each pair by its original winner on that dataset.
At $\Lambda=2$ we tested the five margins
$0,0.25,0.5,1,2$ on that lead $D$, retaining only $D>\tau$.
We used the same Search weights for the three proofs and the
same quadratic fitting budgets as in Section~\ref{sec:expanded-matched}.

\paragraph{Recount.}
The archive's \texttt{study/decoder24.py} checks each decision
from scalar endpoints in trillionths of a point. Recomputing
the proofs requires authorised unit counts.

\newcommand{\DecoderResults}{%
Cityscapes & 23001 & $54.2983$ & $55.2346$ & $+0.93631$ & $0.21587$ & $0.21587$ & $0.44837$ & $0.45058$\\
Cityscapes & 23002 & $54.2914$ & $55.1780$ & $+0.88659$ & $0.12826$ & $0.14295$ & $0.38631$ & $0.38924$\\
Cityscapes & 23003 & $54.0134$ & $54.9213$ & $+0.90789$ & $0.19951$ & $0.21193$ & $0.44443$ & $0.44952$\\
MUSES & 23001 & $33.2087$ & $32.9455$ & $-0.26325$ & $-0.17917$ & $-0.17917$ & $0.01839$ & $0.02691$\\
MUSES & 23002 & $33.0143$ & $32.9895$ & $-0.02477$ & $-0.36770$ & $-0.36770$ & $-0.21584$ & $-0.21412$\\
MUSES & 23003 & $32.8932$ & $32.6239$ & $-0.26925$ & $-0.13661$ & $-0.13661$ & $-0.00242$ & $0.00011$\\
}

\begin{table}[t]
\caption{Matched fits in mIoU points. CE+ adds the loss term.
The signed change $\Delta$ is CE+ minus CE before rounding.
For the original winner, $B$ takes the better lower bound from
R and I. $B'$ also includes both later controls. $P$ and $H$
bracket the worst lead from below and above. All bounds are
rounded outwards.}
\label{tab:decoders}
\centering
\small\setlength{\tabcolsep}{2.8pt}
\begin{tabular}{@{}llrrrrrrr@{}}
\toprule
Panel & Seed & CE & CE+ & $\Delta$ & $B$ & $B'$ & $P$ & $H$\\
\midrule
\DecoderResults
\bottomrule
\end{tabular}
\end{table}

\paragraph{What the decisions count.}
Cityscapes contributed nine eligible requests. Each pair kept
its sign under R, cleared 0.25 points under P and fell below
0.5 at an attained weighting. MUSES contributed five requests.
CE led by more than 0.25 on seeds 23001 and 23003, but neither
margin survived. For seed 23001 pairing still guaranteed a
positive lead. For 23002 an explicit weighting reversed the
order. On 23003 the bracket straddles zero. Separate expansions
proved none of the 14 claims. Thus the four gains over R and I
concern four distinct comparisons from three seeds.

\paragraph{Controls added after seeing these results.}
On all six pairs the affine and classwise bound M of
Section~\ref{sec:expanded-matched} proved only the three Cityscapes
signs. A linear relaxation proved no claim. All four gains survived
these exploratory checks. We used only the root relaxation.
\citet{kuno2005revision} corrects an earlier equivalence claim
and describes a further tightening procedure.
Section~\ref{sec:contest} describes our own tightening and
branching comparison.

Write the negative of the winner's lead in points as
$100/19$ times a sum of signed terms
$r=y^\top w/(d^\top w)$, with negative intersections for
the winner and positive ones for the rival, and union vector
$d$. Let $a,b$ be the exact minimum and maximum of $r$ on
$[1,2]^n$. They follow by optimising $(y-rd)^\top w$
at successive attained ratios until its optimum is zero.
We applied the two planes of \citet{kuno2002ratios} to the
positive ratio $r+2$ and subtracted 2 from each bound.
The shifted numerator plus the denominator is
$(y+3d)^\top w$, which accounts for the $+3$ terms below.
Set $u=\sum_i(y_i+3d_i)$. Since
$u\le(r+3)d^\top w\le2u$, each of the following planes
bounds $r$ above.
\[
 a+\frac{b+3}{u}(y-ad)^\top w,\qquad
 b+\frac{a+3}{2u}(y-bd)^\top w .
\]
One linear programme maximised the sum of the smaller planes
at common weights. Each convex blend also bounds its ratio above.
We clipped the first dual weight to $[0,1]$ and used its
complement for the second. We rebuilt each blend from rational
inputs and rounded each coefficient upwards to a multiple of
$2^{-120}$. Since weights are positive, the exact box maximum
of the summed affine bound times $-100/19$ gives a lower bound
on the lead regardless of solver accuracy.

\clearpage
\section{A stronger linear relaxation and a time limit per pair}\label{sec:contest}

We revisited all 135 pairs in Section~\ref{sec:expanded-matched}
and six in Section~\ref{sec:decoder-extra}. We knew the previous
results. We kept the original orientation, the cap of two, the
five margins and the same checked Search score $H$. We fixed the
new algorithm and its budgets before running it. The first pair
on each checkpoint panel and both pairs for seed 23001 checked
the implementation and remained in the totals. This comparison
tests the proof of a positive margin once the feasible score is
available. It gives the same counterexamples to both methods.

\paragraph{Tighter upper planes for each signed ratio.}
Use the notation at the end of Section~\ref{sec:decoder-extra}.
Write $D_d=\sum_i d_i>0$, $t=d^\top w$, $r_0=y^\top\ones/D_d$
and let $a\le r\le b$ hold on the current part of the weight box.
Since $D_d\le t\le2D_d$, two upper bounds for $r$ are
\[
 f=a+\frac{(y-ad)^\top w}{D_d},\qquad
 g=b+\frac{(y-bd)^\top w}{2D_d}.
\]
Indeed $f-r=(r-a)(t/D_d-1)$ and
$g-r=(b-r)(1-t/(2D_d))$. At the root,
$a\le r_0\le b$. Relative to the earlier planes, the first
residual's multiplier falls from $(b+3)/(r_0+3)$ to one after
factoring out $1/D_d$. The second rises from $(a+3)/(r_0+3)$
to one after factoring out $1/(2D_d)$. The residuals have
opposite signs. Both changes weakly tighten the relaxation.
This comparison of planes need not order two numerical fits.

\paragraph{Splitting a ratio interval.}
We maximised the sum of auxiliary variables, each bounded by
both planes, in one linear programme. We used the dual simplex
method of HiGHS through SciPy. At the proposed weights we selected
the term with the largest excess of its auxiliary variable over
its actual ratio, among terms with nonzero interval width.
Bisecting $[a,b]$ covers the parent. Each child uses its own
planes and retains all inherited restrictions. A new lower
endpoint requires $(y-ad)^\top w\ge0$ and an upper endpoint
requires $(bd-y)^\top w\ge0$.

\paragraph{Checking the proof.}
For each term we used the clipped dual blend from
Section~\ref{sec:decoder-extra} and added the last two nonnegative
residuals, each divided by $D_d$ and multiplied by a nonnegative
dual price. This preserves the upper bound on that child even if
the proposed prices are poor. After rounding each resulting
intercept and signed coefficient up to the $2^{-120}$ grid,
the sum has form $c+s^\top w$. A lower bound on the lead in points is
\[
 -\frac{100}{K}\left[c+\sum_i\{s_i+\max(0,s_i)\}\right].
\]
We inherited the larger of the parent and child bounds. We split
the leaf with the smallest bound and replaced it only when both
children passed. The smallest bound among remaining leaves is
valid for the entire box. An incomplete split or a numerical
infeasibility report cannot remove a leaf. A separate reader
reconstructed the extrema by sorting coordinate ratios, then
checked the rational combinations, tree coverage and inherited
bounds. It does not reconstruct elapsed time.

\paragraph{Accounting.}
Both arms used one CPU thread per pair and the same wall time
allowance, chosen from earlier timings. We charged each for the
same Search and verification, then for its own construction and
checks. We excluded loading, preparation of common counts and a
subsequent independent audit. The order alternated by pair.
Pairing (P) used one 180-step fit with replay. The linear
relaxation (L) used the strengthened root followed by at most
128 complete splits. A late root or fit earned no guarantee.
If a solve or check overran the allowance, only the last
completed in-time bound counted. Neither the linear relaxation
nor a finite tree purports to solve the global problem exactly.

\paragraph{Which decisions changed.}
Table~\ref{tab:contest} separates the two methods run under the
same allowance from the union of earlier controls. Branching
tightened the specialist bound on all 141 pairs. It proved
18 additional claims, all already covered by the earlier controls.
The paired lower bound exceeded the final linear bound on every
pair. The 28 gains over the enlarged union consist of seven signs
and 21 positive margins across 21 distinct pairs. They include
multiple claims on the same COCO pairs. Removing the nine VOC
pairs involving the pipeline scoring 3.24 removes 45 guarantees
from each of the four proof columns and changes none of the gains.

\begin{table}[htbp]
\caption{Twofold comparison. $N$ counts requests with $D>\tau$.
Lost counts requests refuted by the common feasible score.
$L_0$ is the strengthened root and L includes completed splits.
P is the paired proof. C combines the earlier controls in
Sections~\ref{sec:expanded-matched} and~\ref{sec:decoder-extra}
within each panel. Extra counts claims proved by P and left open
by both C and L. Open means unresolved by all methods.}
\label{tab:contest}
\centering
\small\setlength{\tabcolsep}{3pt}
\begin{tabular}{@{}lrrrrrrrr@{}}
\toprule
Panel & $N$ & Lost & $L_0$ & L & P & C & Extra & Open\\
\midrule
VOC & 215 & 56 & 106 & 121 & 157 & 152 & 5 & 2\\
BDD100K & 212 & 51 & 74 & 77 & 159 & 154 & 5 & 2\\
COCO & 190 & 141 & 0 & 0 & 47 & 33 & 14 & 2\\
Decoder pairs & 14 & 6 & 0 & 0 & 7 & 3 & 4 & 1\\
\midrule
Total & 631 & 254 & 180 & 198 & 370 & 342 & 28 & 7\\
\bottomrule
\end{tabular}
\end{table}

For COCO 10/4 the lower bound rose from $-4.42608$ at the root
to $-4.28901$ points after branching. The best earlier bound
was $-0.57511$ and P gave $0.21883$, all rounded down.
The quarter-point margin stays open. On the six decoder pairs
even the strongest final L bound was negative. Thus the three
Cityscapes quarter-point margins and the MUSES sign gained
in Section~\ref{sec:decoder-extra} survive this comparison.

\paragraph{Time and precision.}
Every root and paired fit finished within its allowance.
We counted 9,422 complete splits. Twelve trees reached the
128-split limit. The rest stopped for time, including 64
solver stops, 51 late child checks and 14 deadline checks.
The largest overrun was less than 0.117 seconds. The table
reports medians of realised seconds, completed splits and
widths $H-\text{lower bound}$ in points. Time includes the
common check. A small width sharpens the estimate even if the
margin decision stays the same.

\begin{center}
\small\setlength{\tabcolsep}{2.9pt}
\begin{tabular}{@{}lrrrrrrrr@{}}
\toprule
& &\multicolumn{3}{c}{Seconds} & & \multicolumn{3}{c}{Width}\\
\cmidrule(lr){3-5}\cmidrule(l){7-9}
Panel & Limit & $L_0$ & L & P & Splits & $L_0$ & L & P\\
\midrule
VOC & 5 & 0.046 & 5.003 & 1.252 & 121 & 2.511 & 1.792 & 0.067\\
BDD100K & 15 & 0.776 & 15.043 & 4.997 & 18 & 4.531 & 4.028 & 0.018\\
COCO & 60 & 0.976 & 60.019 & 25.220 & 60 & 4.978 & 4.836 & 0.048\\
Decoder pairs & 3 & 0.038 & 2.865 & 0.555 & 90 & 3.940 & 3.108 & 0.003\\
\bottomrule
\end{tabular}
\end{center}

The linear root is inexpensive. It can be useful when its
bound already clears the margin. These trees use one choice of
branching variable and no additional cutting planes, warm starts
or reductions of the feasible set. The comparison concerns this
implementation under the stated budgets. Other algorithms
for sums of ratios may give different results.

\paragraph{All nonnegative margins.}
The five requirements in Table~\ref{tab:contest} can miss
differences in either direction. We therefore compared the
intervals of strict margins after seeing the grid results.
For each pair let $L_C$ be the greater of the earlier combined
bound C and the in-time branching bound L. Let $L_P$ be the
in-time paired bound. Clip each endpoint to $[0,D]$,
writing $c=\max(0,\min(D,L_C))$ and $p=\max(0,\min(D,L_P))$.
If $p>c$, exactly the requirements $\tau\in[c,p)$ are certified
by pairing alone. At $\tau=c$ the control cannot prove a
strict improvement. At $\tau=p$ neither lower bound suffices.
If $c>p$, the converse holds on $[p,c)$. A tie includes cases
in which neither bound is positive. This comparison uses the
exported endpoints at $10^{-12}$ points, retaining the original
precision of earlier results. It compares the recorded proofs,
without attributing equal cost to a collection of controls.
The comparison below groups pairs by which method certified
a wider range of margins. Widths are in points.

\begin{center}\small
\setlength{\tabcolsep}{3.7pt}
\begin{tabular}{@{}lrrrrrrr@{}}
\toprule
& \multicolumn{3}{c}{Pairing wider} & Same &
\multicolumn{3}{c}{Controls wider}\\
\cmidrule(lr){2-4}\cmidrule(l){6-8}
Panel & Pairs & Median & Max & Pairs & Pairs & Median & Max\\\midrule
VOC & 25 & 0.314 & 0.539 & 11 & 9 & 0.101 & 0.185\\
BDD100K & 31 & 0.367 & 0.784 & 12 & 2 & 0.002 & 0.004\\
COCO & 13 & 0.591 & 0.826 & 32 & 0 & --- & ---\\
Cityscapes fits & 3 & 0.233 & 0.243 & 0 & 0 & --- & ---\\
MUSES fits & 1 & 0.018 & 0.018 & 2 & 0 & --- & ---\\\midrule
All & 73 & 0.363 & 0.826 & 57 & 11 & 0.093 & 0.185\\
\bottomrule
\end{tabular}
\end{center}

Median and maximum use only the pairs favouring that method
and are rounded to nearest. In 52 pairs the increase for
pairing reaches at least a quarter point. No increase for the
controls reaches that width. The nine VOC exceptions all involve
model 9. Separate expansions improve a guarantee already above
59 points. The other two exceptions come from the archived
BDD100K proofs for 5/7 and 9/6, which improve the paired bound
by 0.000043 and 0.003645 points respectively, to nearest.
None of these eleven intervals contains a tested grid margin.

Restricting the comparison after inspection to $0\le\tau\le2$
retains a difference on 31 pairs for pairing and two for
controls. In 19 cases the interval favouring pairing still
spans at least a quarter point within that range. A long interval
above two does not benefit an organiser considering smaller gains.
These lengths imply no distribution of requested margins.

\paragraph{Winner and shared requirements.}
Take the minimum lower bound over rivals separately for each
policy, combining the controls within each pair first. All three
original winners are model 10 in their respective panels. The
minimum feasible score across rivals supplies an upper bound.
The same calculation with seeds in place of rivals asks whether
every Cityscapes fit exceeds the specified gain. The five later
comparisons in Section~\ref{sec:choice} use a different loss
change and are excluded. The bounds below apply to the smallest
lead across rivals or seeds, in mIoU points.

\begin{center}\small
\setlength{\tabcolsep}{5pt}
\begin{tabular}{@{}lrrrr@{}}
\toprule
Claim & Pairs & $L_C$ & $L_P$ & Feasible upper\\\midrule
VOC winner & 9 & 1.00322 & 1.26415 & 1.29202\\
BDD100K winner & 9 & $-2.78390$ & $-1.94838$ & $-1.85199$\\
COCO winner & 9 & $-0.57511$ & 0.21883 & 0.27759\\
Three Cityscapes loss fits & 3 & 0.14295 & 0.38631 & 0.38924\\
\bottomrule
\end{tabular}
\end{center}

Bounds are rounded outwards. For instance a strict 1.2-point
requirement would distinguish the VOC proofs, although the
one-point grid request does not. The BDD100K winner can lose.
The files \texttt{cases25.json}, \texttt{intervals26.py} and
\texttt{ranges26.json} in \texttt{study} give the input endpoints,
calculation and full half-open intervals in integer trillionths
of a point.

\clearpage
\section{A replacement rule fixed before training}\label{sec:choice}

We considered a hypothetical benchmark organiser deciding
whether to change how a training loss pools its pixels.
We held inference cost and architecture fixed. For each
validation image give the original contribution weight one
and allow up to one extra contribution to a priority subset.
An image can belong fractionally to that subset. Pooling both
contributions before computing the ratios gives precisely
$w_i=1+p_i$ with $0\le p_i\le1$. A single weighting applies
to both decoders. This policy permits all and only the weights
in the twofold box.

\paragraph{The criterion.}
The \href{https://github.com/mcordts/cityscapesScripts/blob/8b9cba917c6e0a2d12edb0152c49d7343b4f0f1d/cityscapesscripts/evaluation/evalPixelLevelSemanticLabeling.py\#L511-L515}{Cityscapes evaluation script}
prints the mean IoU to three decimal places on a unit scale.
A strict gain above 0.10 points exceeds one displayed increment
and rules out a tie at that precision. We adopted this
reporting criterion ourselves. It is neither a competition
requirement nor a measure of deployment utility.

For each matched fit the difference is always minibatch minus
per-image. Switch only if all five worst differences exceed
0.10. Retain the incumbent if any feasible vector gives at
most 0.10, including equal weights. Otherwise leave the
decision open. The direction, threshold, weights, losses,
seeds and stopping rule were fixed internally before fitting.
The benchmark and the encoder had been studied previously.

\paragraph{Change of training objective.}
We used the same encoder, feature cache, data split, initialisation
scheme, paired order and eight-epoch schedule as in
Section~\ref{sec:decoder-extra}. Both methods add 0.5 times
a Lov\'asz-Softmax term to cross-entropy
\citep{berman2018lovasz}. The incumbent computes the term
separately on each image. The candidate sorts errors across
all valid pixels in the batch for each class present in that
batch, then averages the resulting class losses. The final
partial batch follows the same rule. A separate computation
on compact arrays of valid pixels checked the value and
gradient, including absent classes and ignored pixels.
We kept the final heads for seeds 25001 through 25005.
The comparison uses all 500 validation images. The controls
use the same feasible weighting as P and L. The latter two
have the same three-second budget per pair.

\begin{figure}[htbp]
\centering
\begin{tikzpicture}[x=7.0cm,y=0.52cm,font=\fontsize{8}{9.5}\selectfont]
  \definecolor{switchblue}{HTML}{135878}
  \definecolor{switchred}{HTML}{AC4827}
  \foreach \x in {-.6,-.4,-.2,0,.2,.4,.6,.8} {
    \draw[black!13] (\x,-.45) -- (\x,4.42);
    \node[below] at (\x,-.45) {$\pgfmathprintnumber[fixed,precision=1]{\x}$};}
  \draw[black!68] (0,-.45) -- (0,4.42);
  \draw[black,dashed] (.10,-.45) -- (.10,4.42);
  \node[anchor=east] at (-.64,5) {Seed};
  \node[switchred] at (-.37,5) {Search weights};
  \node[anchor=east] at (0,5) {Tie};
  \node[anchor=west] at (.07,5) {$0.10$};
  \node[switchblue] at (.46,5) {Equal weights};
  \newcommand{\matchline}[4]{
    \node[anchor=east] at (-.64,#1) {#2};
    \draw[black!42,line width=.7pt] (#3,#1) -- (#4,#1);
    \fill[switchred] (#3,#1) ++(-2pt,-2pt) rectangle ++(4pt,4pt);
    \fill[switchblue] (#4,#1) circle[radius=2.2pt];}
  \matchline{0}{25005}{-0.2121845}{0.6592120}
  \matchline{1}{25004}{-0.5837564}{0.2454099}
  \matchline{2}{25003}{-0.4642500}{0.3967752}
  \matchline{3}{25002}{-0.3439570}{0.4622824}
  \matchline{4}{25001}{-0.2558569}{0.6059089}
  \node at (0,-1.85) {Minibatch minus per-image mIoU (points)};
\end{tikzpicture}
\caption{All five gains exceed the reporting requirement (dashed)
at equal weights (circles). Each line joins two attained differences for one
seed. The square uses its own feasible priority weights. The length
of a line measures sensitivity to the change in weights. \figcode}
\label{fig:choice}
\end{figure}
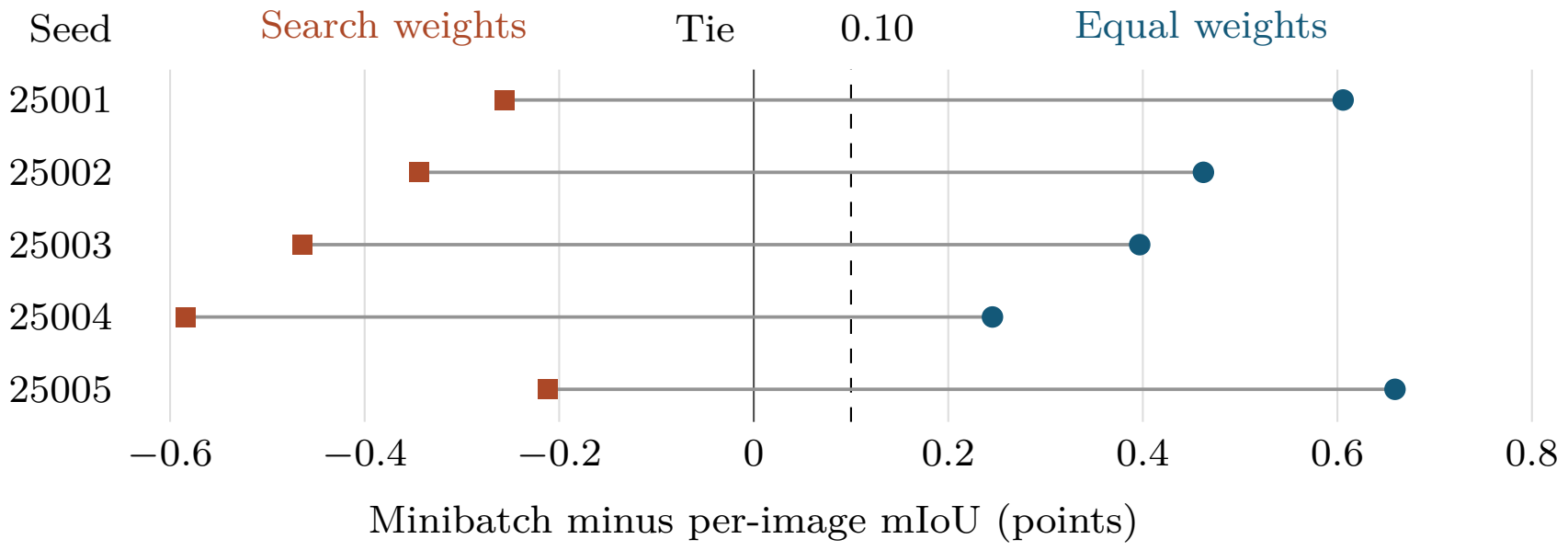

\paragraph{Decision.}
Equal weighting favoured switching on all five seeds. Search
found a weighting for each pair that reversed the sign. Thus
the fixed rule retains the per-image loss. One such weighting
would suffice. Figure~\ref{fig:choice} shows the five changes. Each pair can use its own
weights. Whether a single weighting reverses every lead remains
untested.

\clearpage

\begin{table}[htbp]
\caption{Minibatch minus per-image performance on Cityscapes.
The first block reports the scores and difference $D$ at equal
weights, rounded independently. The paired lower bound P and
feasible upper bound $H$ enclose the worst difference. The
second block gives alternative lower bounds from the range,
separate expansions, affine and classwise controls, strengthened
linear root and finite tree. All bounds are rounded outwards
in points.}
\centering\label{tab:choice}
\small\setlength{\tabcolsep}{4pt}
\begin{tabular}{@{}lrrrrr@{}}
\toprule
Seed & Per image & Minibatch & $D$ & P & $H$\\
\midrule
25001 & 54.9642 & 55.5701 & 0.6059 & -0.2613 & -0.2558\\
25002 & 55.1423 & 55.6046 & 0.4623 & -0.3571 & -0.3439\\
25003 & 55.0283 & 55.4250 & 0.3968 & -0.4705 & -0.4642\\
25004 & 55.2292 & 55.4746 & 0.2454 & -0.5968 & -0.5837\\
25005 & 55.4695 & 56.1288 & 0.6592 & -0.2241 & -0.2121\\
\midrule
Seed & R & I & M & $L_0$ & L\\
\midrule
25001 & -0.5222 & -1.1564 & -0.5321 & -4.4058 & -3.6086\\
25002 & -0.6785 & -1.5073 & -0.6125 & -4.4934 & -3.6923\\
25003 & -0.7525 & -1.4458 & -0.7401 & -4.5930 & -3.7848\\
25004 & -0.9345 & -1.5047 & -0.8917 & -4.7134 & -3.9152\\
25005 & -0.4998 & -1.1912 & -0.4761 & -4.3283 & -3.5259\\
\bottomrule
\end{tabular}
\end{table}

All five paired fits and strengthened roots finished within
three seconds each, including the common search and check.
The trees completed between 50 and 51 splits. Each paired
interval in Table~\ref{tab:choice} is narrower than 0.014
points before display rounding. Thus the proof limits the
possible additional loss beyond the exhibited reversals.
It changes no selection decision. All five comparisons reuse
the same training and validation sets and the same encoder.
Neither the frequency of such changes on other benchmarks nor
their practical cost follows from these five fits.

\clearpage

\clearpage
\setlength{\bibsep}{0.32em}
\urlstyle{same}
\small
\bibliographystyle{plainnat}
\bibliography{references_submission}
\end{document}